\documentclass{article}

\usepackage{iclr2027_conference,times}

\usepackage{amsmath,amsfonts,bm}

\def\eqref#1{equation~\ref{#1}}

\def\1{\bm{1}}

\DeclareMathAlphabet{\mathsfit}{\encodingdefault}{\sfdefault}{m}{sl}
\SetMathAlphabet{\mathsfit}{bold}{\encodingdefault}{\sfdefault}{bx}{n}

\usepackage[T1]{fontenc}
\usepackage[utf8]{inputenc}
\usepackage{amsmath,amssymb,amsfonts}
\usepackage{graphicx}
\usepackage{capt-of}
\usepackage{placeins}
\usepackage{booktabs}
\usepackage{array,tabularx}
\usepackage{multirow}
\usepackage{xcolor}
\usepackage{microtype}
\usepackage[colorlinks=true,linkcolor=blue,citecolor=blue,urlcolor=blue]{hyperref}

\hypersetup{
  pdftitle={EarthDataBench: Benchmarking LLM Agents for Long-Horizon Scientific Data Production},
  pdfauthor={Hao Chen and Zhe Jiang and Jun Zhu and Feng Liu and Fenghua Ling and Peiqin Zhuang and Haobo Li and Xinyu Gu and Lei Bai},
  pdfsubject={Benchmarking LLM agents for long-horizon scientific data production},
  pdfkeywords={LLM agents, Earth science, benchmark, scientific data production, evaluation}
}

\newcommand{\gdb}{EarthDataBench}

\title{EarthDataBench: Benchmarking LLM Agents for Long-Horizon Scientific Data Production}

\author{
\begin{tabular}[t]{@{}p{\dimexpr\textwidth-2\tabcolsep\relax}@{}}
\centering
Hao Chen$^{1}$, Zhe Jiang$^{2}$, Jun Zhu$^{1,3}$, Feng Liu$^{4}$, Fenghua Ling$^{1}$, \\
Peiqin Zhuang$^{1}$, Haobo Li$^{1}$, Xinyu Gu$^{1}$, Lei Bai$^{1}$ \\[4pt]
$^{1}$Shanghai Artificial Intelligence Laboratory, Shanghai, China \\
$^{2}$Fudan University, Shanghai, China \\
$^{3}$East China Normal University, Shanghai, China \\
$^{4}$Shanghai Jiao Tong University, Shanghai, China
\end{tabular}
}

\iclrfinalcopy

\begin{document}

\maketitle

\lhead{Accepted at ICLR 2027.}

\begin{abstract}
Transforming heterogeneous Earth data into reliable scientific products requires complex, labor-intensive processing, limiting the pace and scale of research. Although large language model (LLM) agents have demonstrated success in automating a range of scientific tasks, their ability to produce research-quality Earth-science data remains insufficiently assessed. We introduce \gdb{}, a benchmark of 40 executable, paper-derived tasks spanning seven Earth-science topics and diverse data sources, processing mechanisms, and product types. Tasks require agents to complete long-horizon scientific workflows, integrating heterogeneous data and implementing domain-specific methods to produce research-quality datasets. Unlike existing QA benchmarks that rely on matching reference answers, our evaluation combines comparisons with expert products and validation against independent observations, enabling assessment of whether agent-generated products match or surpass expert-reference quality. Across 11 LLMs and 17 model--harness configurations, 59.2\% of outcomes pass scientific-consistency checks, but only 15.0\% reach expert-reference quality or higher and 0.7\% outperform expert references on independent validation. Our empirical results suggest that reliable execution remains a key bottleneck in scientific data production, even when methods are prescribed. EarthDataBench provides a testbed for advancing research-ready data production in Earth science and assessing improvements beyond expert references.
\end{abstract}

\section{Introduction}
\label{sec:introduction}

Earth science studies the atmosphere, oceans, land, ice, and living systems, and how they interact. Understanding these processes supports weather and climate prediction, disaster risk reduction, and the management of water, ecosystems, and mineral resources \citep{nasa2026earthresearch,usgs2021mission}. These activities depend on reliable datasets that describe the state and changes of the Earth. However, satellite measurements, field observations, reanalysis products, and model outputs often require substantial processing before they can be used together. Producing high-quality datasets requires researchers to clean and combine data, align measurements in space and time, and apply suitable scientific methods. Automating this work could expand the scale of research, provided that the resulting data remain scientifically reliable.

LLM agents offer a promising way to automate parts of this process by combining scientific reasoning, programming, and tool use. Codex and Claude Code have supported scientific software development \citep{openai2026scientificcomputing}, while Claude Science brings analysis tools and computing resources into multi-step research workflows \citep{anthropic2026claudescience}. Within Earth science, OpenEarthAgent and OpenEarth-Agent support geospatial analysis through tool use and tool creation \citep{shabbir2026openearthagent,zhao2026openearthagent}, while EarthLink combines planning and code execution with climate analysis, including an investigation of Atlantic Ni\~no precursors \citep{guo2025earthlink}. More directly, SciDataCopilot automates scientific data preparation and reports efficiency gains over manual workflows in selected cases, including polar meteorological data processing \citep{rao2026scidatacopilot}. These advances make systematic evaluation of scientific data-production quality increasingly important.

Many Earth-science benchmarks focus on question answering or short analytical tasks, leaving complete data-production workflows from published research underexplored \citep{xu2025earthse,wang2025omniearthbench,feng2025earthagent}. Moreover, reference-matching scores measure agreement with expert answers or products, but cannot establish improvements beyond them. This leaves a central question: can LLM agents produce research-quality Earth-science datasets that match or surpass expert-produced references?

We introduce \gdb{}, a benchmark of 40 data-production tasks derived from published Earth-science workflows. Built through expert-guided human--AI collaboration, it covers seven scientific topics, six input source or product families with 29 subtypes, and ten processing mechanisms. Each task requires agents to transform supplied inputs into a complete scientific product, testing their ability to carry out the processing steps needed in real research.

To assess product quality, \gdb{} combines expert references with independent validation data in every task. A staged, quantitative scoring scheme checks product usability, scientific consistency, and reference-level quality. By evaluating agent and expert products against the same independent observations, it also measures improvements beyond the expert reference under predefined validation criteria.

We evaluate 11 LLMs in 17 configurations using Codex, Claude Code, Open-Science \citep{syntheticsciences2026openscience}, and EvoScientist \citep{zhang2026evoscientist}. Across the 25 Base result sets, 59.2\% of outcomes reach the scientific-consistency threshold, but only 15.0\% reach expert-reference quality. Method guidance does not consistently close this gap, highlighting the challenge of translating scientific methods into reliable data products.

Our contributions are threefold:
\begin{enumerate}
    \item We introduce EarthDataBench, a benchmark of 40 paper-derived, long-horizon tasks across seven Earth-science topics for evaluating LLM agents’ scientific data-production capabilities.
    \item We develop a systematic evaluation protocol combining expert products and independent observations to assess whether agent-generated products match or surpass expert-reference quality.
    \item We evaluate 11 LLMs using four agent harnesses, revealing limitations of current agents in scientific data production and identifying directions for improving their reliability.
\end{enumerate}

\section{Related Work}
\label{sec:related_work}

\noindent\textbf{LLM and MLLM evaluation in Earth science.} Text-based benchmarks probe domain knowledge and scientific reasoning through questions and research discussions, as in EarthSE, and geographic and spatiotemporal understanding, as in GeoBenchLLM \citep{xu2025earthse,rodrigues2026geobenchllm}. Multimodal evaluations extend this focus to reasoning over weather observations and Earth imagery \citep{ma2024weatherqa,wang2025omniearthbench,xu2026earthspatialbench}, as well as interpreting scientific figures and signals in MSEarth and the Earth-science tasks of Scientists' First Exam \citep{zhao2025msearth,zhou2025sfe}. These evaluations largely use question answering or related prediction tasks to assess knowledge, perception, and reasoning. They establish prerequisites for scientific work, but do not test whether models can turn source data into scientifically reliable datasets, the capability targeted by \gdb{}.

\noindent\textbf{Agent evaluation for Earth-science workflows.} Agent benchmarks extend model evaluation to planning, tool execution, and result delivery. ThinkGeo, Earth-Bench, OpenEarthAgent, and Earth-Bench-Pro evaluate tool execution and the correctness of answers to geospatial questions \citep{shabbir2025thinkgeo,feng2025earthagent,shabbir2026openearthagent,lv2026earthagentpro}. OpenEarth-Bench checks outputs against expert-verified references using metadata criteria and numerical tolerances \citep{zhao2026openearthagent}, while TerraBench scores numerical results by their deviation from reference values \citep{nguyen2026terrabench}. Because expert-generated scientific products may contain errors \citep{merchant2017uncertainty,loew2017validation}, comparison with them alone makes it difficult to determine whether an agent's product surpasses expert quality. \gdb{} addresses this gap by combining scientific validity checks with evaluation of agent and expert products against the same independent observations. Most tasks involve complex scientific workflows, for which expert effort is estimated at hours to weeks (Table~\ref{tab:related_comparison}).

\noindent\textbf{General agentic evaluation.}
Recent benchmarks evaluate agents through increasingly complete workflows. Agents' Last Exam tests professional work with objective outcome checks, while Terminal-Bench and DeepResearch Bench target command-line execution and web research \citep{sun2026agentslastexam,merrill2026terminalbench,du2025deepresearch}. Within science, PaperBench and ResearchClawBench assess research replication and scientific re-discovery using structured expert rubrics \citep{starace2025paperbench,xu2026researchclawbench}. ScienceAgentBench, MLE-bench, and DSBench instead focus on scientific coding, ML engineering, and data analysis \citep{chen2024scienceagentbench,chan2024mlebench,jing2024dsbench}. These settings span professional work, scientific research, and data-science practice. EarthDataBench complements them by requiring reusable Earth-science data products and evaluating agent and expert products on the same withheld observations, enabling direct assessment of whether agents can match or surpass expert-level scientific quality.

\noindent\textbf{Scientific validation of Earth-science data products.} Quality control and evaluation are essential to the scientific reliability of Earth-science data. The CF conventions, NASA's Data Product Development Guide, QARTOD, and QA4EO provide complementary guidance on data semantics, plausibility checks, and traceable uncertainty information \citep{hassell2017cf,ramapriyan2024dpdg,ioos2020qartod,qa4eo,merchant2017uncertainty}. Independent observational validation assesses accuracy against external measurements, accounting for measurement uncertainty and differences in spatial and temporal scales \citep{loew2017validation,gruber2020validation,munozsabater2021era5land}. These practices support \gdb{}'s product-structure and semantic checks, task-specific scientific checks, expert-product comparison, and evaluation of both agent and expert products against the same withheld observations. Improvements are defined on the specified validation data and metrics, subject to their uncertainty and coverage limits.

\begin{table*}[t]
\centering
\caption{General and Earth-science benchmarks grouped by evaluation setting.}
\label{tab:related_comparison}
\small
\setlength{\tabcolsep}{2pt}
\renewcommand{\arraystretch}{1.05}
\begin{tabularx}{\textwidth}{@{}>{\raggedright\arraybackslash}p{110pt}>{\raggedright\arraybackslash}p{34pt}>{\raggedright\arraybackslash}X>{\raggedright\arraybackslash}p{56pt}*{4}{>{\centering\arraybackslash}p{22pt}}@{}}
\toprule
Benchmark & Domain & Task formulation & Effort (est.) & Exec. & Paper & Sci. & Ind. \\
\midrule
\multicolumn{8}{@{}l}{\textit{General agentic evaluation}} \\
Agents' Last Exam \citeyearpar{sun2026agentslastexam} & General & Professional work & hrs--weeks & \checkmark & $\times$ & $\triangle$ & $\times$ \\
ScienceAgentBench \citeyearpar{chen2024scienceagentbench} & GS & Scientific coding tasks & hrs & \checkmark & \checkmark & $\triangle$ & $\times$ \\
MLE-bench \citeyearpar{chan2024mlebench} & DS/ML & ML engineering & weeks+ & \checkmark & $\times$ & $\triangle$ & $\times$ \\
DSBench \citeyearpar{jing2024dsbench} & DS & Data Analysis & mins--hrs & \checkmark & $\times$ & $\triangle$ & $\times$ \\
\midrule
\multicolumn{8}{@{}l}{\textit{Earth-science evaluation}} \\
\multicolumn{8}{@{}l}{\quad\textit{Model evaluation}} \\
EarthSE \citeyearpar{xu2025earthse} & ES & Text QA & mins & $\times$ & $\times$ & $\times$ & $\times$ \\
OmniEarth-Bench \citeyearpar{wang2025omniearthbench} & ES & Multimodal QA & mins & $\times$ & $\times$ & $\times$ & $\times$ \\
\midrule
\multicolumn{8}{@{}l}{\quad\textit{Agent evaluation}} \\
ThinkGeo \citeyearpar{shabbir2025thinkgeo} & EO & Tool-based QA & mins--hrs & \checkmark & $\times$ & $\times$ & $\times$ \\
Earth-Bench \citeyearpar{feng2025earthagent} & EO & Tool-based QA & mins--hrs & \checkmark & $\times$ & $\times$ & $\times$ \\
Earth-Bench-Pro \citeyearpar{lv2026earthagentpro} & EO & Tool-based QA & mins--hrs & \checkmark & $\times$ & $\times$ & $\times$ \\
OpenEarthAgent \citeyearpar{shabbir2026openearthagent} & EO/GIS & Tool-based QA & mins--hrs & \checkmark & $\times$ & $\triangle$ & $\times$ \\
OpenEarth-Bench \citeyearpar{zhao2026openearthagent} & EO & Workflow execution & hrs--days & \checkmark & $\times$ & $\triangle$ & $\times$ \\
DORA \citeyearpar{wang2026dora} & Disaster & Tool-based QA & mins--hrs & \checkmark & $\times$ & $\triangle$ & $\times$ \\
TerraBench \citeyearpar{nguyen2026terrabench} & ES & Tool-based QA & hrs--days & \checkmark & $\triangle$ & $\triangle$ & $\times$ \\
\midrule
\textbf{\gdb{} (ours)} & ES & \textbf{Scientific data production} & \mbox{\textbf{hrs--weeks}} & \checkmark & \checkmark & \checkmark & \checkmark \\
\bottomrule
\end{tabularx}
\vspace{3pt}

\begin{minipage}{\textwidth}
\footnotesize
\textbf{Labels.} ES: Earth sciences, EO: Earth observation, GS: general science, DS/ML: data science and machine learning. Scientific data production constructs reusable datasets from heterogeneous inputs under structural, physical, and statistical constraints.
Exec.: tool/code execution. Paper: paper-derived workflows. Sci.: artifact-level scientific validity beyond reference matching. Ind.: agent and expert products tested on the same withheld observations.
\checkmark: reported. $\triangle$: partial or related support (numerical/spatial checks or scientific rubrics for Sci.). $\times$: not reported under these definitions.
\textbf{Effort (est.):} coarse estimates of expert active time per task (mins: minutes, hrs: hours, days/weeks: working time), based on workflow scope and available runtime evidence.
\end{minipage}
\end{table*}

\section{\gdb{}: Tasks, Evaluation, and Construction}
\label{sec:benchmark}

\subsection{Benchmark Overview}
\label{sec:overview}
\begin{figure*}[t]
\centering
\includegraphics[width=\textwidth]{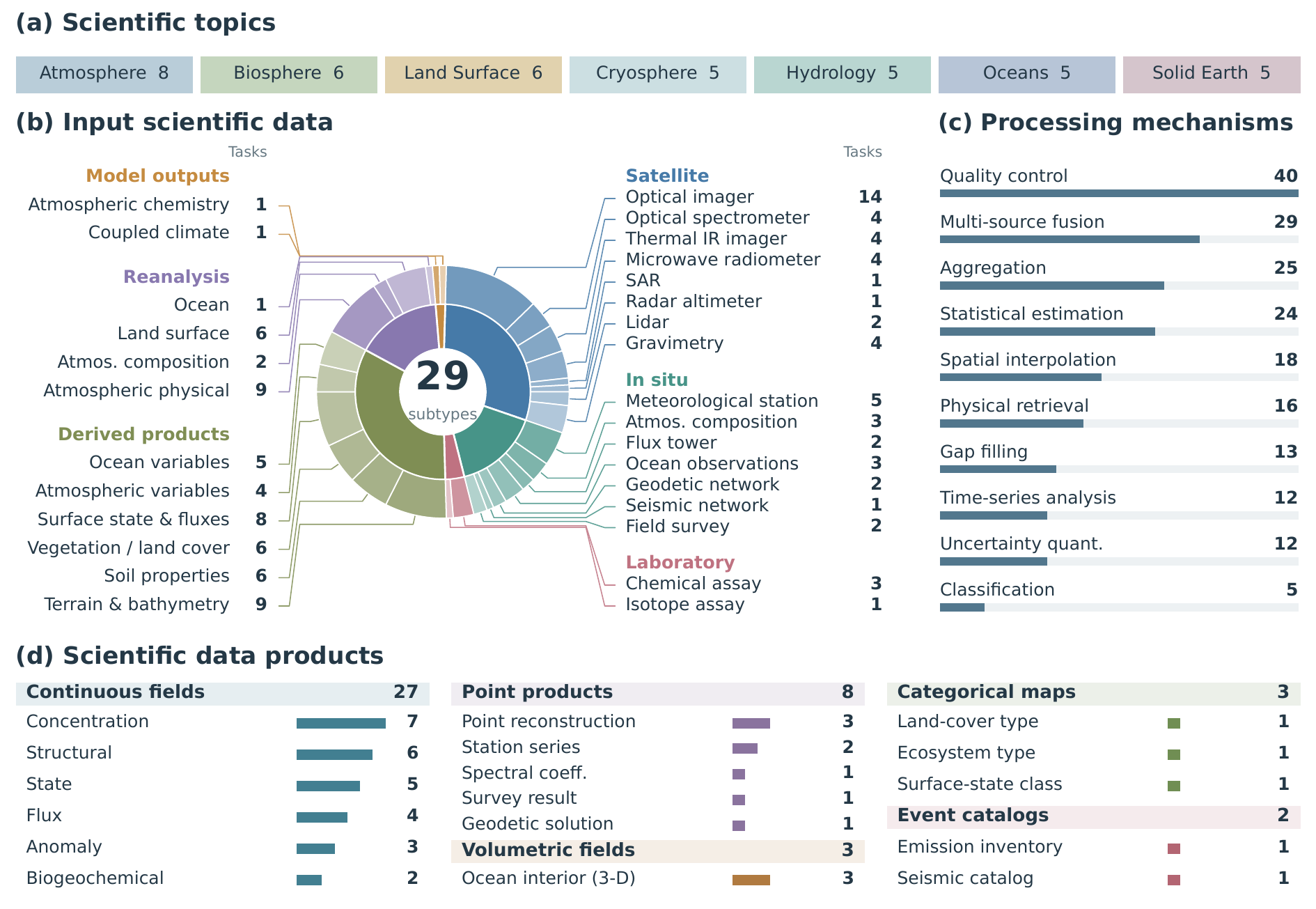}
\caption{\textbf{Coverage of the 40 \gdb{} tasks.} Panels summarize (a) scientific topics, (b) scientific inputs, (c) processing mechanisms, and (d) target scientific products. Each task has one primary topic and may carry multiple labels in the other panels. Subtype counts indicate distinct tasks carrying each label. Supporting code, reports, and visualizations are excluded from (d).}
\label{fig:overview}
\end{figure*}

\gdb{} comprises 40 Earth-science data-production tasks derived from published research. The tasks span seven scientific topics based on the Topic level of NASA's GCMD Science Keywords \citep{nasa_gcmd}: Atmosphere, Biosphere, Land Surface, Cryosphere, Terrestrial Hydrosphere (Hydrology), Oceans, and Solid Earth (Figure~\ref{fig:overview}a). Most tasks involve multi-stage workflows that transform heterogeneous Earth-science inputs (Figure~\ref{fig:overview}b), through a combination of data-processing methods (Figure~\ref{fig:overview}c), into scientific data products (Figure~\ref{fig:overview}d).

Scientific inputs cover 29 subtypes across six source or product families: satellite observations, in-situ observations, laboratory data, model outputs, reanalysis, and derived products. Twenty-six tasks (65\%) combine inputs from multiple families, requiring agents to integrate heterogeneous scientific data.

The tasks involve ten processing mechanisms, with 194 task--mechanism assignments supported by 162 concrete workflow steps. Each label is grounded in the full task prompt, public output contract, or referenced starter code. Quality control covers all 40 tasks, including input decoding, support masks, physical-range checks, and reproducibility audits. Multi-source fusion (29 tasks), aggregation (25), and statistical estimation (24) are the next most frequent. Labels are non-exclusive: each task can involve several mechanisms, and one workflow step can support several labels.

The target products cover five families and 17 subtypes. Continuous fields are the most common (27 tasks), including estimates of concentrations, physical states, and fluxes. Other targets include point products (8 tasks), categorical maps (3), volumetric fields (3), and event catalogs (2).

Sections~\ref{sec:task_formulation}, \ref{sec:evaluation}, and~\ref{sec:construction} describe the task formulation, scientific quality evaluation, and human--AI benchmark construction, respectively. Figure~\ref{fig:task_protocol} provides an overview of these components. Appendix~\ref{app:task_examples} illustrates the task interface and case-specific scoring with concrete task briefs for Atmosphere, Cryosphere, Biosphere, Hydrology, Land Surface, Oceans, and Solid Earth.

\subsection{Task Formulation}
\label{sec:task_formulation}
\begin{figure*}[t]
\centering
\includegraphics[width=\textwidth]{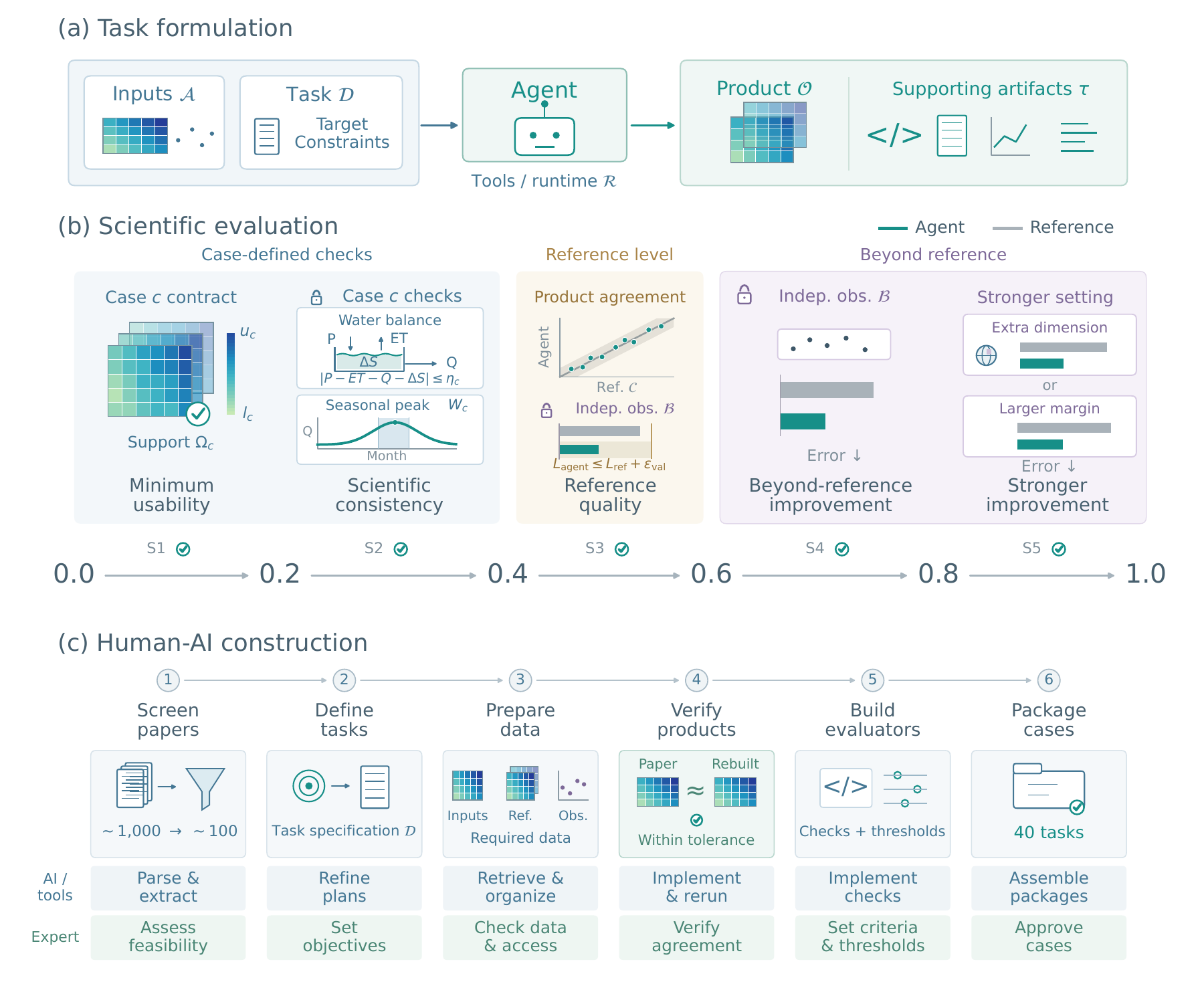}
\caption{\textbf{Task definition, evaluation, and construction.} (a) The agent uses the supplied data, task instructions, and runtime environment to produce a scientific data product and supporting materials. (b) Evaluation progresses from minimum usability and scientific consistency to expert-reference quality, assessed using both product $\mathcal{C}$ and independent observations $\mathcal{B}$. Higher levels require improvement over the reference under predefined validation settings. Level 5 adds improvement on another validation dimension or a larger margin under the same setting. Water-budget and seasonal checks, error bars, and validation settings are illustrative. (c) Experts construct benchmark cases with AI assistance, following six stages from paper screening to packaging. Reconstructed products are scientifically verified before evaluator implementation. Criteria and validation settings are fixed before model comparison.}
\label{fig:task_protocol}
\end{figure*}

For each task $c$, we provide input data, a task specification, and a controlled execution environment. The agent uses these resources to produce the requested scientific data product and supporting materials (Figure~\ref{fig:task_protocol}a). This process is written as
\begin{equation}
(\mathcal{O}_{c,r}, \tau_{c,r})
=
\operatorname{Agent}(\mathcal{A}_c,\mathcal{D}_c;\mathcal{R}_c).
\end{equation}
Here, $\mathcal{A}_c$ denotes the input data, $\mathcal{D}_c$ the task specification, and $\mathcal{R}_c$ the execution environment. The outputs are the scientific product $\mathcal{O}_{c,r}$ and supporting materials $\tau_{c,r}$, where $r$ indexes the agent run. Supporting materials include reproducible code and execution logs, with method reports and figures when required. Expert reference products and independent validation observations are withheld from the agent and used for the evaluation described in Section~\ref{sec:evaluation}.

The task specification has three required components: a scientific production goal, a description of the supplied data, and output requirements. The goal defines the target variables and spatial and temporal coverage. The input description explains what datasets are available and how they are organized. Output requirements specify the files to submit, their formats and scientific metadata, and the supporting materials needed to reproduce the product. The specification may also provide methodological guidance, such as a recommended scientific procedure. The corresponding Base and Open variants are introduced in Section~\ref{sec:experimental_setup}.

\subsection{Scientific Quality Evaluation}
\label{sec:evaluation}

We assess scientific data products and supporting materials using a cumulative five-level scoring scheme. The evaluation first checks whether a submission is usable and scientifically consistent, then determines whether its quality matches or exceeds an expert reference using independent observations (Table~\ref{tab:quality_levels}). For task $c$ and agent run $r$, the score is
\begin{equation}
\label{eq:evaluator_score}
s_{c,r}
=
\mathcal{E}_c\!\left(
\mathcal{O}_{c,r},\tau_{c,r};
\mathcal{C}_c,\mathcal{B}_c
\right)
=
0.2\,k^\star_{c,r}.
\end{equation}
Here, $\mathcal{E}_c$ is the task-specific evaluator, $\mathcal{O}_{c,r}$ is the submitted scientific product, and $\tau_{c,r}$ contains its supporting materials. The evaluator uses the expert reference product $\mathcal{C}_c$ and independent observations $\mathcal{B}_c$, which are withheld from the agent. The integer $k^\star_{c,r}\in\{0,\ldots,5\}$ is the highest level for which all requirements up to that level are satisfied. A submission that fails the first level receives 0.0.

The five levels distinguish minimum usability (0.2), scientific consistency (0.4), expert-reference quality (0.6), improvement beyond the reference (0.8), and stronger improvement (1.0). The protocol requires task-specific criteria, thresholds, and the validation evidence needed for higher levels to be fixed before model comparison through the construction and calibration process in Section~\ref{sec:construction}.

\begin{table}[htbp]
\centering
\caption{Cumulative scientific-quality levels. Each level requires all preceding levels to pass.}
\label{tab:quality_levels}
\small
\begingroup
\renewcommand{\arraystretch}{1.08}
\begin{tabularx}{\textwidth}{@{}rlX@{}}
\toprule
Score & Level & Requirement \\
\midrule
0.0 & --- & \textbf{No usable submission:} no submission, or failure to meet minimum usability requirements. \\
0.2 & S1 & \textbf{Minimum usability:} required supporting materials are complete, and the scientific product meets basic readability, structure, coverage, and numerical requirements. \\
0.4 & S2 & \textbf{Scientific consistency:} the product passes task-specific checks of scientific meaning, physical relationships, and coarse spatial or temporal patterns. \\
0.6 & S3 & \textbf{Expert-reference quality:} both agreement with the expert product and performance on independent observations meet predefined tolerances. \\
0.8 & S4 & \textbf{Beyond-reference improvement:} independent validation error is lower than the expert reference by at least a predefined positive margin. \\
1.0 & S5 & \textbf{Stronger improvement:} in addition to meeting Level 4, the product improves on an additional validation dimension or exceeds a larger improvement margin under the same setting. \\
\bottomrule
\end{tabularx}
\endgroup
\end{table}

\textbf{Minimum usability (0.2)} has two components. First, all supporting materials required by the task, such as code, logs, reports, and figures, must be present and readable. Second, the scientific product must contain the required variables and coordinates, provide interpretable units and missing-value information, and meet minimum spatial and temporal coverage and valid-data requirements. Empty or numerically degenerate outputs do not qualify. \textbf{Scientific consistency (0.4)} then checks whether the product satisfies the scientific relationships and broad patterns required by the task. For example, the hydrological illustrations in Figure~\ref{fig:task_protocol}b check whether the water-budget residual lies within a specified tolerance and whether the seasonal peak falls within an expected time window. These metrics and acceptance ranges depend on the task.

\textbf{Expert-reference quality (0.6)} requires agreement with the expert product and comparable-or-better performance against independent observations. The criteria are
\begin{equation}
\label{eq:reference_quality}
\begin{aligned}
d_c(\mathcal{O},\mathcal{C})
&\leq \epsilon_{\mathrm{ref},c},\\
L_c(\mathcal{O},\mathcal{B})
&\leq L_c(\mathcal{C},\mathcal{B})+\epsilon_{\mathrm{val},c}.
\end{aligned}
\end{equation}
Here, $d_c$ measures disagreement on the prescribed scientific quantities, while $L_c$ measures validation error against the independent observations, with lower values indicating better performance. Both products use the same observations, spatial and temporal matching, and coverage rules. The nonnegative tolerances $\epsilon_{\mathrm{ref},c}$ and $\epsilon_{\mathrm{val},c}$ specify the allowed product discrepancy and validation-error gap, respectively. When a task specifies multiple required metrics, each must meet its own threshold. Improvement in one metric cannot compensate for failure in another.

\textbf{Beyond expert-reference quality (0.8 and 1.0)} is assessed under two predefined validation settings. Both use the same criterion: the agent's validation error must be lower than the reference by a setting-specific positive margin,
\begin{equation}
\label{eq:quality_gates}
\begin{aligned}
\Delta_{c,k}
&=
L_{c,k}(\mathcal{C},\mathcal{B}_{c,k})
-
L_{c,k}(\mathcal{O},\mathcal{B}_{c,k}),\\
\Delta_{c,k}
&\geq\delta_{c,k}>0,
\qquad k\in\{4,5\}.
\end{aligned}
\end{equation}
Here, $k=4$ and $k=5$ correspond to the 0.8 and 1.0 levels, respectively. For each setting, $\mathcal{B}_{c,k}$ denotes the designated independent observations, $L_{c,k}$ the validation-error measure, $\Delta_{c,k}$ the improvement over the expert reference, and $\delta_{c,k}$ the required improvement margin. Level 4 evaluates improvement in the primary validation setting. Level 5 requires improvement on an additional validation dimension or a larger improvement under the same setting. In the latter case, the observations and error measure remain the same, with $\delta_{c,5}>\delta_{c,4}$. Validation settings and thresholds are fixed before model comparison.

\subsection{Human--AI Collaborative Construction}
\label{sec:construction}

We construct \gdb{} through a six-stage human--AI workflow (Figure~\ref{fig:task_protocol}c). We first download approximately 1,000 papers published in \emph{Earth System Science Data} (ESSD) over the past five years and parse all papers into a machine-readable format for AI-assisted analysis. We shortlist around 100 papers based on the availability of production and validation data and the feasibility of processing them at the required scale. Experts then define research objectives, which AI refines into task plans. We prepare the required data, reconstruct and scientifically verify reference products, implement evaluators, and package the accepted cases for release. This process yields the 40 tasks in \gdb{}.

\paragraph{Candidate paper screening.}
AI extracts each paper's production goal, data sources, methods, and validation approach. Experts assess scientific relevance, check the reported data-access conditions, and estimate the data volume and computational requirements. This screening identifies studies that are suitable for task construction.

\paragraph{Task definition.}
Experts select a scientific production goal from each candidate paper and define its spatial and temporal scope. AI develops a preliminary plan and drafts the task specification $\mathcal{D}$, including input descriptions, output requirements, and optional method guidance. Experts review the draft to ensure that the goal is clear and the proposed workflow is feasible.

\paragraph{Data preparation.}
AI and tools help retrieve and organize production inputs $\mathcal{A}$, available published reference products, and independent validation data $\mathcal{B}$. Experts check data quality, coverage, provenance, and permitted use. If essential data cannot be obtained or license restrictions prevent their use in the benchmark, we replace the candidate.

\paragraph{Scientific verification.}
AI assists with implementing and running the paper's method to reconstruct the target product. Experts examine the scientific assumptions and physical or statistical validity of the reconstruction, then compare it with the published product. A case passes only if the reconstructed product agrees with the published product within task-specific tolerances and repeated runs produce stable results. Accepted cases proceed to evaluator implementation.

\paragraph{Evaluator implementation.}
AI translates the task-specific scientific checks into the executable evaluator $\mathcal{E}$. Experts define the metrics and thresholds for all five scoring levels, covering minimum usability, scientific consistency, expert-reference quality, and the two levels of improvement beyond the reference. Expert-reference products, baselines, deliberately flawed outputs, and constructed oracle test cases are used to calibrate each evaluator across score levels. Oracle tests verify that the cumulative requirements for 0.8 and 1.0 can be satisfied. The criteria and thresholds are fixed before model comparison.

\paragraph{Packaging and release.}
Each accepted case is packaged with public inputs, task instructions, and a runtime environment. Reference products, independent validation data, and evaluators are retained for private evaluation. Supporting code, provenance, and construction records are archived with a fixed case version.

\section{Experiments and Results}
\label{sec:experiments}
\suppressfloats[t]

\subsection{Experimental Setup}
\label{sec:experimental_setup}
\paragraph{Models and agent harnesses.}
We compare 11 models: GPT-6-Astra \citep{openai2026gpt6astra}, GPT-6-Luna \citep{openai2026gpt6luna}, GPT-5.6-Sol \citep{openai2026gpt56sol}, GLM-5.3 \citep{zai2026glm53card}, GLM-5.3-Flash \citep{zai2026glm53flashcard}, GLM-5-Turbo \citep{zai2026glm5turbo}, DeepSeek-V4.1-Flash, DeepSeek-V4-Flash \citep{deepseek2026v4flashcard}, Qwen3.8-27B \citep{qwen2026qwen38card}, Kimi K3.1 Pro, and Kimi K2.6 \citep{moonshot2026kimik26card}. All models are evaluated with Codex. We additionally evaluate GLM-5.3, GLM-5.3-Flash, DeepSeek-V4.1-Flash, and Kimi K3.1 Pro with Claude Code, and GLM-5.3 with two scientific-agent harnesses, Open-Science \citep{syntheticsciences2026openscience} and EvoScientist \citep{zhang2026evoscientist}. Every configuration is evaluated on the same 40 tasks. The main comparison uses the method-specified \textbf{Base} condition, which provides the scientific objective, input data, constraints, and a prescribed method. Section~\ref{sec:method_guidance} examines the \textbf{Open} condition, where no specific method is prescribed. Separately, we evaluate a domain-adapted Codex configuration augmented with three Earth-science skills under Base (Appendix~\ref{app:domain_adaptation}). Appendix~\ref{app:task_resources} details the execution environment and per-task resource limits.

\paragraph{Evaluation metrics.}
Table~\ref{tab:overall_results} summarizes scientific quality and resource use. All Base and Open performance comparisons use the same current scientific evaluator. \textbf{Score} is the mean task score multiplied by 100. \textbf{Delivery} is the percentage of tasks that enter scientific scoring. Scientifically scored zeros count as delivered, whereas delivery failures remain zero in Score. All performance rates use the full 40-task denominator. We report the \textbf{scientific-consistency pass rate} ($s\geq0.4$), the proportion \textbf{matching or exceeding expert-reference quality} ($s\geq0.6$), and the proportion \textbf{exceeding expert-reference quality} ($s>0.6$), following the scoring levels in Section~\ref{sec:evaluation}. Resource metrics comprise total tool calls, total input and output tokens, and summed execution time across tasks.

The appendices provide task definitions and limitations (Appendix~\ref{app:task_examples}), additional experiments (Appendix~\ref{app:processing_results}), failure and success analysis (Appendix~\ref{app:additional_analysis}), agent outputs and expert comparisons (Appendix~\ref{app:qualitative_outputs}), and execution environment and resource limits (Appendix~\ref{app:task_resources}).

\subsection{Overall Data-Production Performance}
\label{sec:base_results}
\label{sec:method_guidance}

\paragraph{Frontier agents remain far from expert-level data production.}
Across the 17 configurations and 25 Base result sets in Table~\ref{tab:overall_results}, the mean Score is 31.4 and Delivery is 86.0\%. Scientific consistency reaches 59.2\%, but only 15.0\% of outcomes reach expert-reference quality and 0.7\% exceed it. Expert-level attainment ranges from 2.5\% to 25.0\% across configurations. The large gap between scientific consistency and expert-level attainment shows that passing basic scientific checks frequently fails to translate into expert-quality products.

\begin{table}[!ht]
\centering
\captionof{table}{Overall performance, delivery, and resource usage in the Base setting. Starred configurations report means over three runs. Individual results and standard deviations are provided in Appendix~\ref{app:repeatability}. Resource totals refer to one 40-task run. The pooled row weights all 25 runs equally. Bold denotes column maxima. N/A denotes unavailable telemetry.}
\label{tab:overall_results}
\begingroup
\fontsize{8}{10}\selectfont
\setlength{\tabcolsep}{1.6pt}
\renewcommand{\arraystretch}{1.08}
\begin{tabular*}{\linewidth}{@{\extracolsep{\fill}}llrrrrrrrr@{}}
\toprule
Harness & Model & \shortstack{Score\\(0--100)} & \shortstack{Delivery\\(\%)} & \shortstack{Sci. cons.\\$\geq0.4$ (\%)} & \shortstack{Expert\\$\geq0.6$ (\%)} & \shortstack{Beyond\\$>0.6$ (\%)} & \shortstack{Tool calls\\(total)} & \shortstack{Tokens\\(M)} & \shortstack{Time\\(h)} \\
\midrule
Codex & GPT-6-Astra$^{\ast}$ & \textbf{35.5} & 94.2 & 69.2 & 15.8 & 0.8 & 915 & 79.55 & 10.17 \\
Codex & GPT-6-Luna & 27.0 & 80.0 & 47.5 & 10.0 & 0.0 & 758 & 39.13 & 8.50 \\
Codex & GPT-5.6-Sol & 28.5 & 85.0 & 45.0 & 12.5 & 0.0 & 699 & 38.86 & 8.07 \\
Codex & GLM-5.3$^{\ast}$ & 34.2 & 91.7 & 61.7 & 19.2 & 0.0 & 2,437 & 279.05 & 28.73 \\
Codex & GLM-5.3-Flash & 29.0 & 85.0 & 52.5 & 12.5 & 0.0 & 2,103 & 242.93 & 35.03 \\
Codex & GLM-5-Turbo & 28.0 & 82.5 & 50.0 & 15.0 & 0.0 & 1,967 & 216.11 & 29.51 \\
Codex & DeepSeek-V4.1-Flash & \textbf{35.5} & 90.0 & 65.0 & \textbf{25.0} & 0.0 & 3,874 & 603.11 & 46.60 \\
Codex & DeepSeek-V4-Flash & 31.5 & 85.0 & 57.5 & 15.0 & 0.0 & 2,532 & 247.27 & 25.47 \\
Codex & Qwen3.8-27B & 24.5 & 72.5 & 45.0 & 10.0 & 0.0 & 2,746 & 199.75 & 48.03 \\
Codex & Kimi K3.1 Pro$^{\ast}$ & \textbf{35.5} & \textbf{95.0} & \textbf{70.0} & 15.8 & 0.8 & 1,189 & 124.60 & 24.39 \\
Codex & Kimi K2.6 & 24.5 & 72.5 & 45.0 & 10.0 & 0.0 & 5,875 & 583.25 & 29.82 \\
\midrule
Claude Code & GLM-5.3$^{\ast}$ & 32.8 & 85.0 & 65.0 & 15.8 & \textbf{2.5} & N/A & 226.62 & 51.06 \\
Claude Code & GLM-5.3-Flash & 30.5 & 80.0 & 55.0 & 17.5 & \textbf{2.5} & N/A & 302.54 & 65.73 \\
Claude Code & DeepSeek-V4.1-Flash & 33.0 & 82.5 & 67.5 & 17.5 & 0.0 & N/A & 223.12 & 29.47 \\
Claude Code & Kimi K3.1 Pro & 33.5 & \textbf{95.0} & 65.0 & 12.5 & 0.0 & N/A & 180.56 & 38.66 \\
\midrule
Open-Science & GLM-5.3 & 15.0 & 62.5 & 32.5 & 2.5 & 0.0 & N/A & 130.86 & 25.31 \\
\midrule
EvoScientist & GLM-5.3 & 29.5 & 80.0 & 55.0 & 15.0 & \textbf{2.5} & N/A & 254.97 & 33.70 \\
\midrule
\multicolumn{2}{l}{Pooled (17 configurations, 25 sets)} & 31.4 & 86.0 & 59.2 & 15.0 & 0.7 & --- & --- & --- \\
\bottomrule
\end{tabular*}
\endgroup

\end{table}

\begin{figure}[!ht]
\centering
\includegraphics[width=\textwidth]{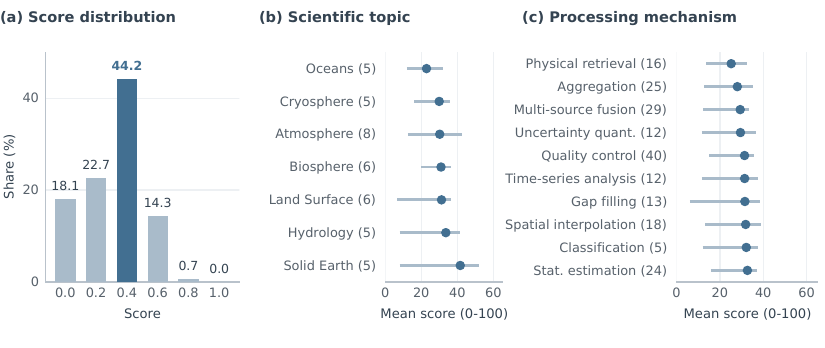}
\caption{\textbf{Overall performance across task categories.} (a) Percentage at each score level across 1,000 Base outcomes from 25 result sets covering the same 40 tasks and 17 configurations. (b) Scores by scientific topic. (c) Scores by processing mechanism. Points pool the 25 result sets, matching Table~\ref{tab:overall_results}. Horizontal lines show the minimum--maximum of 17 configuration means after averaging repeats within each configuration. Processing labels overlap. Quality control covers all 40 tasks and reproduces the overall mean.}
\label{fig:base_topic_profile}
\end{figure}

\paragraph{Stronger general-purpose models also perform well on scientific tasks.}
Under Codex, GPT-6-Astra, Kimi K3.1 Pro, and DeepSeek-V4.1-Flash lead in mean Score (35.5 each). Kimi K3.1 Pro and GPT-6-Astra achieve the highest scientific-consistency pass rates (70.0\% and 69.2\%). Within model families, GLM-5.3 outperforms GLM-5.3-Flash (29.0) and GLM-5-Turbo (28.0), while GPT-6-Astra outperforms GPT-5.6-Sol (28.5) and GPT-6-Luna (27.0). These comparisons suggest that stronger general reasoning and coding capabilities can benefit scientific data production.

\paragraph{The harness also affects expert-level attainment.}
With GLM-5.3-Flash, Claude Code achieves a mean score of 30.5 and expert-level attainment of 17.5\%, compared with 29.0 and 12.5\% under Codex. This 5.0-percentage-point difference in expert-level attainment highlights the relevance of the execution framework when evaluating scientific agents. The direction varies across models: Claude Code has lower mean Scores than Codex for GLM-5.3, DeepSeek-V4.1-Flash, and Kimi K3.1 Pro. With GLM-5.3, Open-Science and EvoScientist score 15.0 and 29.5, respectively, versus 34.2 under Codex and 32.8 under Claude Code. These results do not establish a general advantage for scientific-agent harnesses. Under Base, augmenting GLM-5.3/Codex with Earth-science skills yields mixed changes across quality thresholds (Table~\ref{tab:earth_skills}).

\begin{table}[!htbp]
\begin{minipage}[t]{0.57\textwidth}
\vspace{0pt}
\begingroup
\centering
\captionof{table}{Method guidance: Open $\to$ Base.}
\label{tab:base_open}
\fontsize{8}{10}\selectfont
\setlength{\tabcolsep}{2pt}
\renewcommand{\arraystretch}{1.10}
\begin{tabular*}{\linewidth}{@{\extracolsep{\fill}}lcccc@{}}
\toprule
Model & \shortstack{Score\\(0--100)} & \shortstack{Delivery\\(\%)} & \shortstack{Sci. cons.\\$\geq0.4$ (\%)} & \shortstack{Expert\\$\geq0.6$ (\%)} \\
\midrule
GPT-6-Astra & $35.5\!\to\!35.5$ & $90.0\!\to\!94.2$ & $62.5\!\to\!69.2$ & $25.0\!\to\!15.8$ \\
GPT-6-Luna & $23.5\!\to\!27.0$ & $77.5\!\to\!80.0$ & $32.5\!\to\!47.5$ & $17.5\!\to\!10.0$ \\
GLM-5.3 & $31.0\!\to\!34.2$ & $85.0\!\to\!91.7$ & $52.5\!\to\!61.7$ & $20.0\!\to\!19.2$ \\
\shortstack[l]{GLM-5.3-\\Flash} & $30.5\!\to\!29.0$ & $87.5\!\to\!85.0$ & $52.5\!\to\!52.5$ & $15.0\!\to\!12.5$ \\
GLM-5-Turbo & $28.5\!\to\!28.0$ & $85.0\!\to\!82.5$ & $45.0\!\to\!50.0$ & $15.0\!\to\!15.0$ \\
\shortstack[l]{DeepSeek-\\V4.1-Flash} & $31.5\!\to\!35.5$ & $90.0\!\to\!90.0$ & $52.5\!\to\!65.0$ & $20.0\!\to\!25.0$ \\
\midrule
\textbf{Mean} & $30.1\!\to\!31.5$ & $85.8\!\to\!87.2$ & $49.6\!\to\!57.6$ & $18.8\!\to\!16.3$ \\
\textbf{$\Delta$} & \textbf{+1.4} & \textbf{+1.4} & \textbf{+8.1} & \textbf{-2.5} \\
\bottomrule
\end{tabular*}
\par\vspace{3pt}
\parbox{\linewidth}{\footnotesize Six Codex models without skills, with 40 tasks each. Repeated Base runs are averaged within model. $\Delta$ is Base $-$ Open.}
\par\endgroup

\end{minipage}\hfill
\begin{minipage}[t]{0.39\textwidth}
\vspace{0pt}
\raggedright
\paragraph{Method guidance mainly improves scientific consistency.}
Across six Codex models, Base improves scientific consistency by 8.1 percentage points, versus modest gains in Score (+1.4 points) and Delivery (+1.4 percentage points), while expert-level attainment decreases by 2.5 percentage points (Table~\ref{tab:base_open}). Classification and aggregation show the largest mean-score gains. Aggregation improves all six models. Explicit procedures may reduce implementation ambiguity without ensuring expert-quality products (Appendix~\ref{app:processing_guidance}).
\end{minipage}
\end{table}

\begin{samepage}
\subsection{Experimental Analysis}
\label{sec:experimental_analysis}
\label{sec:failure_analysis}

\paragraph{Most zero-score outcomes occur before scientific scoring.}
Across 1,000 Base outcomes, 181 (18.1\%) receive zero. Delivery errors account for 140 (77.3\%): 87 incomplete deliveries, 33 format or structure errors, and 20 inference or execution failures. The other 41 fail minimum scientific validity. All 442 outcomes at 0.4 fail requirements for expert-reference fidelity or independent validation. Appendices~\ref{app:failure_progression}--\ref{app:delivery_rescoring} detail failure causes and product quality.

\end{samepage}

\paragraph{Scientific task execution remains a weakness.}
Physical-retrieval tasks receive lower scores than other task groups under Base (Figure~\ref{fig:base_topic_profile}c). Even among nonzero outcomes, only 5.5\% reach expert-level quality, compared with 18.3\% overall (Appendix~\ref{app:processing_difficulty}). This gap may reflect the difficulty of implementing complex, multi-step scientific workflows, which require agents to translate physical relationships into numerical calculations and apply data corrections consistently across stages. These results suggest that reliably executing scientific details remains a key challenge in turning prescribed methods into expert-quality data products.

\paragraph{Recorded resource use varies substantially across agents.}
GPT-6-Luna and GPT-5.6-Sol achieve scores of 27.0 and 28.5 using roughly 39M tokens, whereas Kimi K2.6 scores 24.5 despite consuming nearly 600M tokens (Table~\ref{tab:overall_results}). GPT agents also make fewer recorded tool calls and have shorter summed execution times. These comparisons describe recorded resource use. Unavailable telemetry is not treated as zero cost.

\paragraph{Aggregate performance is stable across repeated evaluations.}
We evaluate four configurations three times each under Base. Mean Score has a standard deviation of 0.29--1.15 points on the 0--100 scale (Appendix~\ref{app:repeatability}). This low variation supports aggregate stability and the robustness of the observed gap between scientific consistency and expert-level quality.

\FloatBarrier
\section{Conclusion}
\label{sec:conclusion}
\label{sec:discussion}
In this paper, we introduce \gdb{}, a benchmark of 40 paper-derived, long-horizon data-production tasks spanning seven Earth-science topics. Its evaluation combines expert products and independent observations to assess whether agent-generated datasets match or surpass expert-reference quality. Evaluations of 11 LLMs using four harnesses reveal a persistent gap between passing scientific checks and producing expert-quality datasets, which methodological guidance alone does not substantially narrow. We hope \gdb{} will serve as a standardized testbed for tracking progress, identifying capability gaps, and guiding the development of more reliable LLM agents for Earth-science data production. See Appendix~\ref{app:task_examples} for limitations.

\subsection*{AI use statement}
In this work, we used generative AI tools for polishing the paper. We reviewed all AI-assisted work and take responsibility for the final content, including text, claims, and artifacts produced with AI assistance.

\subsection*{Ethics statement}
\gdb{} is intended to advance research on LLM agents for scientific data production in Earth science. We aim to evaluate whether these agents can produce scientific data products that match or surpass expert references, with quality assessed against independent observations. We plan to release the benchmark upon paper acceptance, subject to applicable data licenses and access restrictions. The authors declare no conflicts of interest related to this work.

\subsection*{Reproducibility statement}
We will release the full dataset and accompanying evaluation script upon paper acceptance to support reproducible evaluation. We hope that EarthDataBench will serve as a standardized testbed for tracking progress and guiding the development of LLM agents for scientific data production in Earth science.

\bibliography{references}

\begin{thebibliography}{49}
\providecommand{\natexlab}[1]{#1}
\providecommand{\url}[1]{\texttt{#1}}
\expandafter\ifx\csname urlstyle\endcsname\relax
  \providecommand{\doi}[1]{doi: #1}\else
  \providecommand{\doi}{doi: \begingroup \urlstyle{rm}\Url}\fi

\bibitem[{Anthropic}(2026)]{anthropic2026claudescience}
{Anthropic}.
\newblock {Claude Science}, an {AI} workbench for scientists, is now available.
\newblock \url{https://www.anthropic.com/news/claude-science-ai-workbench},
  2026.
\newblock June 30, 2026. Accessed September 25, 2026.

\bibitem[Chan et~al.(2024)Chan, Chowdhury, Jaffe, Aung, Sherburn, Mays,
  Starace, Liu, Maksin, Patwardhan, Weng, and Mądry]{chan2024mlebench}
Jun~Shern Chan, Neil Chowdhury, Oliver Jaffe, James Aung, Dane Sherburn, Evan
  Mays, Giulio Starace, Kevin Liu, Leon Maksin, Tejal Patwardhan, Lilian Weng,
  and Aleksander Mądry.
\newblock Mle-bench: Evaluating machine learning agents on machine learning
  engineering.
\newblock arXiv:2410.07095, 2024.
\newblock URL \url{https://arxiv.org/abs/2410.07095}.

\bibitem[Chen et~al.(2024)Chen, Chen, Ning, Zhang, Wang, Yu, Li, Liao, Wei, Lu,
  et~al.]{chen2024scienceagentbench}
Ziru Chen, Shijie Chen, Yuting Ning, Qianheng Zhang, Boshi Wang, Botao Yu,
  Yifei Li, Zeyi Liao, Chen Wei, Zitong Lu, et~al.
\newblock Scienceagentbench: Toward rigorous assessment of language agents for
  data-driven scientific discovery.
\newblock arXiv:2410.05080, 2024.
\newblock URL \url{https://arxiv.org/abs/2410.05080}.

\bibitem[{Committee on Earth Observation Satellites}(2010)]{qa4eo}
{Committee on Earth Observation Satellites}.
\newblock A quality assurance framework for earth observation: Principles.
\newblock Technical report, Committee on Earth Observation Satellites, 2010.
\newblock URL \url{https://qa4eo.org/docs/QA4EO_Principles_v4.0.pdf}.
\newblock Version 4.0, 14 January 2010.

\bibitem[{DeepSeek-AI}(2026)]{deepseek2026v4flashcard}
{DeepSeek-AI}.
\newblock {DeepSeek-V4-Flash} model card.
\newblock \url{https://huggingface.co/deepseek-ai/DeepSeek-V4-Flash}, 2026.
\newblock Accessed 2026-09-26.

\bibitem[Du et~al.(2025)Du, Xu, Zhu, Wang, and Mao]{du2025deepresearch}
Mingxuan Du, Benfeng Xu, Chiwei Zhu, Xiaorui Wang, and Zhendong Mao.
\newblock Deepresearch bench: A comprehensive benchmark for deep research
  agents.
\newblock arXiv:2506.11763, 2025.
\newblock URL \url{https://arxiv.org/abs/2506.11763}.

\bibitem[Feng et~al.(2025)Feng, Lv, Ye, Wang, Huo, Yu, Xu, Zhang, Bai, He, and
  Li]{feng2025earthagent}
Peilin Feng, Zhutao Lv, Junyan Ye, Xiaolei Wang, Xinjie Huo, Jinhua Yu, Wanghan
  Xu, Wenlong Zhang, Lei Bai, Conghui He, and Weijia Li.
\newblock Earth-agent: Unlocking the full landscape of earth observation with
  agents.
\newblock arXiv:2509.23141, 2025.
\newblock URL \url{https://arxiv.org/abs/2509.23141}.

\bibitem[{Global Change Master Directory (GCMD)}(2026)]{nasa_gcmd}
{Global Change Master Directory (GCMD)}.
\newblock {GCMD} keywords, version 24.8.
\newblock \url{https://www.earthdata.nasa.gov/data/tools/gcmd-keyword-viewer},
  2026.
\newblock Accessed 2026-09-25.

\bibitem[Gruber et~al.(2020)Gruber, De~Lannoy, Albergel, Al-Yaari, Brocca,
  Calvet, Colliander, Cosh, Crow, Dorigo, et~al.]{gruber2020validation}
A.~Gruber, G.~De~Lannoy, C.~Albergel, A.~Al-Yaari, L.~Brocca, J.-C. Calvet,
  A.~Colliander, M.~Cosh, W.~Crow, W.~Dorigo, et~al.
\newblock Validation practices for satellite soil moisture retrievals: What are
  (the) errors?
\newblock \emph{Remote Sensing of Environment}, 244:\penalty0 111806, 2020.
\newblock \doi{10.1016/j.rse.2020.111806}.
\newblock URL \url{https://doi.org/10.1016/j.rse.2020.111806}.

\bibitem[Guo et~al.(2025)Guo, Wang, Ling, Wei, Yue, Jiang, Xu, Luo, Cheng, Ham,
  Song, Gentine, Yamagata, Fei, Zhang, Gu, Li, Wang, Chen, Ouyang, Zhou, and
  Bai]{guo2025earthlink}
Zijie Guo, Jiong Wang, Fenghua Ling, Wangxu Wei, Xiaoyu Yue, Zhe Jiang, Wanghan
  Xu, Jing-Jia Luo, Lijing Cheng, Yoo-Geun Ham, Fengfei Song, Pierre Gentine,
  Toshio Yamagata, Ben Fei, Wenlong Zhang, Xinyu Gu, Chao Li, Yaqiang Wang, Tao
  Chen, Wanli Ouyang, Bowen Zhou, and Lei Bai.
\newblock A self-evolving {AI} agent system for climate science.
\newblock arXiv:2507.17311, 2025.
\newblock URL \url{https://arxiv.org/abs/2507.17311}.

\bibitem[Hassell et~al.(2017)Hassell, Gregory, Blower, Lawrence, and
  Taylor]{hassell2017cf}
David Hassell, Jonathan Gregory, Jon Blower, Bryan~N. Lawrence, and Karl~E.
  Taylor.
\newblock A data model of the climate and forecast metadata conventions
  ({CF}-1.6) with a software implementation (cf-python v2.1).
\newblock \emph{Geoscientific Model Development}, 10:\penalty0 4619--4646,
  2017.
\newblock \doi{10.5194/gmd-10-4619-2017}.
\newblock URL \url{https://gmd.copernicus.org/articles/10/4619/2017/}.

\bibitem[Jing et~al.(2024)Jing, Huang, Wang, Yao, Yu, Ma, Zhang, Du, and
  Yu]{jing2024dsbench}
Liqiang Jing, Zhehui Huang, Xiaoyang Wang, Wenlin Yao, Wenhao Yu, Kaixin Ma,
  Hongming Zhang, Xinya Du, and Dong Yu.
\newblock Dsbench: How far are data science agents from becoming data science
  experts?
\newblock arXiv:2409.07703, 2024.
\newblock URL \url{https://arxiv.org/abs/2409.07703}.

\bibitem[{K-Dense Inc.}(2026)]{kdense2026scientificskills}
{K-Dense Inc.}
\newblock {Scientific Agent Skills}.
\newblock \url{https://github.com/K-Dense-AI/scientific-agent-skills}, 2026.
\newblock Open-source software. Accessed 2026-11-16.

\bibitem[Loew et~al.(2017)Loew, Bell, Brocca, Bulgin, Burdanowitz, Calbet,
  Donner, Ghent, et~al.]{loew2017validation}
Alexander Loew, William Bell, Luca Brocca, Claire~E. Bulgin, J{\"o}rg
  Burdanowitz, Xavier Calbet, Reik~V. Donner, Darren Ghent, et~al.
\newblock Validation practices for satellite-based earth observation data
  across communities.
\newblock \emph{Reviews of Geophysics}, 55, 2017.
\newblock \doi{10.1002/2017RG000562}.
\newblock URL
  \url{https://agupubs.onlinelibrary.wiley.com/doi/10.1002/2017RG000562}.

\bibitem[Lv et~al.(2026)Lv, Dang, Feng, Gong, Wang, Ye, He, and
  Li]{lv2026earthagentpro}
Zhutao Lv, Chenhao Dang, Yi~Feng, Yanpei Gong, Xiaolei Wang, Junyan Ye, Conghui
  He, and Weijia Li.
\newblock {Earth-Agent-Pro}: Towards real-world full-chain earth observation
  with agents.
\newblock arXiv:2609.12533, 2026.
\newblock URL \url{https://arxiv.org/abs/2609.12533}.

\bibitem[Ma et~al.(2024)Ma, Hua, Anderson-Frey, Iyer, Liu, and
  Qin]{ma2024weatherqa}
Chengqian Ma, Zhanxiang Hua, Alexandra Anderson-Frey, Vikram Iyer, Xin Liu, and
  Lianhui Qin.
\newblock {WeatherQA}: Can multimodal language models reason about severe
  weather?
\newblock arXiv:2406.11217, 2024.
\newblock URL \url{https://arxiv.org/abs/2406.11217}.

\bibitem[Merchant et~al.(2017)Merchant, Paul, Popp, Ablain, Bontemps, Defourny,
  Hollmann, Lavergne, Laeng, de~Leeuw, Mittaz, Poulsen, Povey, Reuter,
  Sathyendranath, Sandven, Sofieva, and Wagner]{merchant2017uncertainty}
Christopher~J. Merchant, Frank Paul, Thomas Popp, Michael Ablain, Sophie
  Bontemps, Pierre Defourny, Rainer Hollmann, Thomas Lavergne, Alexandra Laeng,
  Gerrit de~Leeuw, Jonathan Mittaz, Caroline Poulsen, Adam~C. Povey, Max
  Reuter, Shubha Sathyendranath, Stein Sandven, Viktoria~F. Sofieva, and
  Wolfgang Wagner.
\newblock Uncertainty information in climate data records from earth
  observation.
\newblock \emph{Earth System Science Data}, 9:\penalty0 511--527, 2017.
\newblock \doi{10.5194/essd-9-511-2017}.
\newblock URL \url{https://essd.copernicus.org/articles/9/511/2017/}.

\bibitem[Merrill et~al.(2026)Merrill, Shaw, Carlini, Li, Raj, Bercovich, Shi,
  Shin, Walshe, Buchanan, et~al.]{merrill2026terminalbench}
Mike~A. Merrill, Alexander~G. Shaw, Nicholas Carlini, Boxuan Li, Harsh Raj,
  Ivan Bercovich, Lin Shi, Jeong~Yeon Shin, Thomas Walshe, E.~Kelly Buchanan,
  et~al.
\newblock Terminal-bench: Benchmarking agents on hard, realistic tasks in
  command line interfaces.
\newblock arXiv:2601.11868, 2026.
\newblock URL \url{https://arxiv.org/abs/2601.11868}.

\bibitem[{Moonshot AI}(2026)]{moonshot2026kimik26card}
{Moonshot AI}.
\newblock {Kimi-K2.6} model card.
\newblock \url{https://huggingface.co/moonshotai/Kimi-K2.6}, 2026.
\newblock Accessed 2026-09-26.

\bibitem[Mu{\~n}oz-Sabater et~al.(2021)Mu{\~n}oz-Sabater, Dutra,
  Agust{\'i}-Panareda, Albergel, Arduini, Balsamo, Boussetta, Choulga,
  Harrigan, Hersbach, Martens, Miralles, Piles, Rodr{\'i}guez-Fern{\'a}ndez,
  Zsoter, Buontempo, and Th{\'e}paut]{munozsabater2021era5land}
Joaqu{\'i}n Mu{\~n}oz-Sabater, Emanuel Dutra, Anna Agust{\'i}-Panareda,
  Cl{\'e}ment Albergel, Gabriele Arduini, Gianpaolo Balsamo, Souhail Boussetta,
  Margarita Choulga, Shaun Harrigan, Hans Hersbach, Brecht Martens, Diego~G.
  Miralles, Mar{\'i}a Piles, Nemesio~J. Rodr{\'i}guez-Fern{\'a}ndez, Ervin
  Zsoter, Carlo Buontempo, and Jean-No{\"e}l Th{\'e}paut.
\newblock {ERA5-Land}: a state-of-the-art global reanalysis dataset for land
  applications.
\newblock \emph{Earth System Science Data}, 13:\penalty0 4349--4383, 2021.
\newblock \doi{10.5194/essd-13-4349-2021}.
\newblock URL \url{https://essd.copernicus.org/articles/13/4349/2021/}.

\bibitem[{NASA}(2026)]{nasa2026earthresearch}
{NASA}.
\newblock Earth system science research.
\newblock \url{https://science.nasa.gov/earth-science/research/}, 2026.
\newblock Updated September 24, 2026. Accessed September 25, 2026.

\bibitem[Nguyen et~al.(2026)Nguyen, Nguyen, Maani, Le, Sheikh, Saeed, Khan, and
  Khan]{nguyen2026terrabench}
Dat~Tien Nguyen, Thao Nguyen, Fadillah~Adamsyah Maani, Huy~M. Le, Muhammad~Umer
  Sheikh, Numan Saeed, Muhammad~Haris Khan, and Salman Khan.
\newblock {TerraBench}: Can agents reason over heterogeneous earth-system data?
\newblock arXiv:2606.13148, 2026.
\newblock URL \url{https://arxiv.org/abs/2606.13148}.

\bibitem[{OpenAI}(2026{\natexlab{a}})]{openai2026gpt56sol}
{OpenAI}.
\newblock {GPT-5.6 Sol} model.
\newblock \url{https://developers.openai.com/api/docs/models/gpt-5.6-sol},
  2026{\natexlab{a}}.
\newblock Accessed 2026-09-26.

\bibitem[{OpenAI}(2026{\natexlab{b}})]{openai2026gpt6astra}
{OpenAI}.
\newblock {GPT-6 Astra}: A new generation of intelligence.
\newblock \url{https://openai.com/index/gpt-6-astra/}, 2026{\natexlab{b}}.
\newblock Accessed 2026-09-26.

\bibitem[{OpenAI}(2026{\natexlab{c}})]{openai2026gpt6luna}
{OpenAI}.
\newblock {GPT-6 Luna} model.
\newblock \url{https://developers.openai.com/api/docs/models/gpt-6-luna},
  2026{\natexlab{c}}.
\newblock Accessed 2026-09-26.

\bibitem[{OpenAI}(2026{\natexlab{d}})]{openai2026scientificcomputing}
{OpenAI}.
\newblock Scientific computing in the age of agentic {AI}.
\newblock \url{https://openai.com/index/scientific-computing-agentic-ai/},
  2026{\natexlab{d}}.
\newblock July 28, 2026. Accessed September 25, 2026.

\bibitem[{Qwen Team}(2026)]{qwen2026qwen38card}
{Qwen Team}.
\newblock {Qwen3.8-27B} model card.
\newblock \url{https://huggingface.co/Qwen/Qwen3.8-27B}, 2026.
\newblock Accessed 2026-09-26.

\bibitem[Ramapriyan et~al.(2024)Ramapriyan, Leonard, Armstrong, Khalsa, Smith,
  Iredell, Wright, Huffman, and Walker]{ramapriyan2024dpdg}
H.~K. Ramapriyan, P.~J.~T. Leonard, E.~M. Armstrong, S.~J.~S. Khalsa, D.~K.
  Smith, L.~F. Iredell, D.~M. Wright, G.~J. Huffman, and T.~R. Walker.
\newblock Data product development guide for data producers.
\newblock Technical Report ESDS-RFC-041, NASA Earth Science Data and
  Information System Standards Office, 2024.
\newblock URL \url{https://doi.org/10.5067/DOC/ESCO/RFC-041VERSION2}.
\newblock Version 2.0.

\bibitem[Rao et~al.(2026)Rao, Qiu, Zhang, Deng, Sun, Ling, Chen, Dong, Gao,
  Sun, Li, Zhou, Wang, Wu, He, Wang, Shao, Liu, Zhu, Liu, Zheng, Zhang, Wu,
  Wang, Tang, Zhang, Zhang, Ouyang, Zhao, Song, Bai, and
  Zhang]{rao2026scidatacopilot}
Jiyong Rao, Yicheng Qiu, Jiahui Zhang, Juntao Deng, Shangquan Sun, Fenghua
  Ling, Hao Chen, Nanqing Dong, Zhangyang Gao, Siqi Sun, Yuqiang Li, Dongzhan
  Zhou, Guangyu Wang, Lijun Wu, Conghui He, Xuhong Wang, Jing Shao, Xiang Liu,
  Yu~Zhu, Mianxin Liu, Qihao Zheng, Yinghui Zhang, Jiamin Wu, Xiaosong Wang,
  Shixiang Tang, Wenlong Zhang, Bo~Zhang, Wanli Ouyang, Runkai Zhao, Chunfeng
  Song, Lei Bai, and Chi Zhang.
\newblock {SciDataCopilot}: An agentic data preparation framework for
  {AGI}-driven scientific discovery.
\newblock arXiv:2602.09132, 2026.
\newblock URL \url{https://arxiv.org/abs/2602.09132}.

\bibitem[Rodrigues et~al.(2026)Rodrigues, Radouane, Moreno, and
  Tamine]{rodrigues2026geobenchllm}
Rodrigo~Ferreira Rodrigues, Karim Radouane, Jose~G. Moreno, and Lynda Tamine.
\newblock {GeoBenchLLM}: A comprehensive benchmark for evaluating {LLMs} on
  geo-related tasks.
\newblock arXiv:2608.07411, 2026.
\newblock URL \url{https://arxiv.org/abs/2608.07411}.

\bibitem[Shabbir et~al.(2025)Shabbir, Munir, Dudhane, Sheikh, Khan, Fraccaro,
  Moreno, Khan, and Khan]{shabbir2025thinkgeo}
Akashah Shabbir, Muhammad~Akhtar Munir, Akshay Dudhane, Muhammad~Umer Sheikh,
  Muhammad~Haris Khan, Paolo Fraccaro, Juan~Bernabe Moreno, Fahad~Shahbaz Khan,
  and Salman Khan.
\newblock Thinkgeo: Evaluating tool-augmented agents for remote sensing tasks.
\newblock arXiv:2505.23752, 2025.
\newblock URL \url{https://arxiv.org/abs/2505.23752}.

\bibitem[Shabbir et~al.(2026)Shabbir, Sheikh, Munir, Debary, Fiaz, Zaheer,
  Fraccaro, Khan, Khan, Zhu, and Khan]{shabbir2026openearthagent}
Akashah Shabbir, Muhammad~Umer Sheikh, Muhammad~Akhtar Munir, Hiyam Debary,
  Mustansar Fiaz, Muhammad~Zaigham Zaheer, Paolo Fraccaro, Fahad~Shahbaz Khan,
  Muhammad~Haris Khan, Xiao~Xiang Zhu, and Salman Khan.
\newblock {OpenEarthAgent}: A unified framework for tool-augmented geospatial
  agents.
\newblock arXiv:2602.17665, 2026.
\newblock URL \url{https://arxiv.org/abs/2602.17665}.

\bibitem[Starace et~al.(2025)Starace, Jaffe, Sherburn, Aung, Chan, Maksin,
  Dias, Mays, Kinsella, Thompson, Heidecke, Glaese, and
  Patwardhan]{starace2025paperbench}
Giulio Starace, Oliver Jaffe, Dane Sherburn, James Aung, Jun~Shern Chan, Leon
  Maksin, Rachel Dias, Evan Mays, Benjamin Kinsella, Wyatt Thompson, Johannes
  Heidecke, Amelia Glaese, and Tejal Patwardhan.
\newblock Paperbench: Evaluating ai's ability to replicate ai research.
\newblock arXiv:2504.01848, 2025.
\newblock URL \url{https://arxiv.org/abs/2504.01848}.

\bibitem[Sun et~al.(2026)Sun, Han, Zhang, Pang, Wang, Cao, Huang, Duroiu,
  Zhang, Lin, et~al.]{sun2026agentslastexam}
Yiyou Sun, Xinyang Han, Weichen Zhang, Yuanbo Pang, Tianyu Wang, Yuhan Cao,
  Yixiao Huang, Chris Duroiu, Haoyun Zhang, Jeffrey Lin, et~al.
\newblock Agents' last exam.
\newblock arXiv:2606.05405, 2026.
\newblock URL \url{https://arxiv.org/abs/2606.05405}.

\bibitem[{Synthetic Sciences}(2026)]{syntheticsciences2026openscience}
{Synthetic Sciences}.
\newblock Openscience: An open-source ai workbench for scientific research.
\newblock \url{https://github.com/synthetic-sciences/openscience}, 2026.
\newblock Research software.

\bibitem[{U.S. Geological Survey}(2021)]{usgs2021mission}
{U.S. Geological Survey}.
\newblock 120.1---creation, authority, mission, and functions.
\newblock
  \url{https://www.usgs.gov/survey-manual/1201-creation-authority-mission-and-functions},
  2021.
\newblock Survey Manual. Issued January 15, 2021. Accessed September 25, 2026.

\bibitem[{U.S. IOOS}(2020)]{ioos2020qartod}
{U.S. IOOS}.
\newblock Manual for real-time quality control of in-situ temperature and
  salinity data.
\newblock Technical report, U.S. Integrated Ocean Observing System, National
  Oceanic and Atmospheric Administration, 2020.
\newblock URL
  \url{https://cdn.ioos.noaa.gov/media/2020/03/QARTOD_TS_Manual_Update2_200324_final.pdf}.
\newblock Version 2.1.

\bibitem[Wang et~al.(2025)Wang, Chen, He, Zhang, Li, Liu, Guo, Hu, Wang, Xu,
  Li, Gong, Wang, Ling, Fei, Li, Lan, and Yang]{wang2025omniearthbench}
Fengxiang Wang, Mingshuo Chen, Xuming He, Yi-Fan Zhang, Yueying Li, Feng Liu,
  Zijie Guo, Zhenghao Hu, Jiong Wang, Jingyi Xu, Zhangrui Li, Junchao Gong,
  Di~Wang, Fenghua Ling, Ben Fei, Weijia Li, Long Lan, and Wenjing Yang.
\newblock Omniearth-bench: Towards holistic evaluation of earth's six spheres
  and cross-spheres interactions with multimodal observational earth data.
\newblock arXiv:2505.23522, 2025.
\newblock URL \url{https://arxiv.org/abs/2505.23522v3}.
\newblock Version 3, revised 2026.

\bibitem[Wang et~al.(2026)Wang, Xuan, Qi, Dai, Liu, Chen, Zheng, Xia, Ermon,
  and Yokoya]{wang2026dora}
Junjue Wang, Weihao Xuan, Heli Qi, Pengyu Dai, Kunyi Liu, Hongruixuan Chen,
  Zhuo Zheng, Junshi Xia, Stefano Ermon, and Naoto Yokoya.
\newblock Can {LLM} agents respond to disasters? benchmarking heterogeneous
  geospatial reasoning in emergency operations.
\newblock arXiv:2605.11633, 2026.
\newblock URL \url{https://arxiv.org/abs/2605.11633}.

\bibitem[Xu et~al.(2025)Xu, Zhao, Zhou, Yue, Fei, Ling, Zhang, and
  Bai]{xu2025earthse}
Wanghan Xu, Xiangyu Zhao, Yuhao Zhou, Xiaoyu Yue, Ben Fei, Fenghua Ling,
  Wenlong Zhang, and Lei Bai.
\newblock {EarthSE}: A benchmark for evaluating earth scientific exploration
  capability of {LLM}s.
\newblock arXiv:2505.17139, 2025.
\newblock URL \url{https://arxiv.org/abs/2505.17139}.

\bibitem[Xu et~al.(2026{\natexlab{a}})Xu, Li, Ye, Cao, Chen, Gao, Wang, Li, Li,
  Xu, et~al.]{xu2026researchclawbench}
Wanghan Xu, Shuo Li, Tianlin Ye, Qinglong Cao, Yixin Chen, Hengjian Gao, Yiheng
  Wang, Qi~Li, Kun Li, Sheng Xu, et~al.
\newblock Researchclawbench: A benchmark for end-to-end autonomous scientific
  research.
\newblock arXiv:2606.07591, 2026{\natexlab{a}}.
\newblock URL \url{https://arxiv.org/abs/2606.07591}.

\bibitem[Xu et~al.(2026{\natexlab{b}})Xu, Zhang, Adhikari, Islam, Xiao, Liu,
  Chen, Yan, and Jiang]{xu2026earthspatialbench}
Zelin Xu, Yupu Zhang, Saugat Adhikari, Saiful Islam, Tingsong Xiao, Zibo Liu,
  Shigang Chen, Da~Yan, and Zhe Jiang.
\newblock {EarthSpatialBench}: Benchmarking spatial reasoning capabilities of
  multimodal {LLMs} on earth imagery.
\newblock arXiv:2602.15918, 2026{\natexlab{b}}.
\newblock URL \url{https://arxiv.org/abs/2602.15918}.

\bibitem[{Z.ai}(2026{\natexlab{a}})]{zai2026glm53card}
{Z.ai}.
\newblock {GLM-5.3} model card.
\newblock \url{https://huggingface.co/zai-org/GLM-5.3}, 2026{\natexlab{a}}.
\newblock Accessed 2026-09-23.

\bibitem[{Z.ai}(2026{\natexlab{b}})]{zai2026glm53flashcard}
{Z.ai}.
\newblock {GLM-5.3-Flash} model card.
\newblock \url{https://huggingface.co/zai-org/GLM-5.3-Flash},
  2026{\natexlab{b}}.
\newblock Accessed 2026-09-23.

\bibitem[{Z.ai}(2026{\natexlab{c}})]{zai2026glm5turbo}
{Z.ai}.
\newblock {GLM-5-Turbo}: Overview.
\newblock \url{https://docs.z.ai/guides/llm/glm-5-turbo}, 2026{\natexlab{c}}.
\newblock Accessed 2026-09-26.

\bibitem[Zhang(2026)]{zhang2026evoscientist}
Xi~Zhang.
\newblock Evoscientist.
\newblock \url{https://github.com/EvoScientist/EvoScientist}, 2026.
\newblock Research software.

\bibitem[Zhao et~al.(2026)Zhao, Liu, Zhang, Chen, Gu, Jiang, Ling, Fei, Zhang,
  Wang, Xuan, Xiao, Yokoya, and Bai]{zhao2026openearthagent}
Sijie Zhao, Feng Liu, Xueliang Zhang, Hao Chen, Xinyu Gu, Zhe Jiang, Fenghua
  Ling, Ben Fei, Wenlong Zhang, Junjue Wang, Weihao Xuan, Pengfeng Xiao, Naoto
  Yokoya, and Lei Bai.
\newblock {OpenEarth-Agent}: From tool calling to tool creation for
  open-environment earth observation.
\newblock arXiv:2603.22148, 2026.
\newblock URL \url{https://arxiv.org/abs/2603.22148}.

\bibitem[Zhao et~al.(2025)Zhao, Xu, Liu, Zhou, Ling, Fei, Yue, Bai, Zhang, and
  Wu]{zhao2025msearth}
Xiangyu Zhao, Wanghan Xu, Bo~Liu, Yuhao Zhou, Fenghua Ling, Ben Fei, Xiaoyu
  Yue, Lei Bai, Wenlong Zhang, and Xiao-Ming Wu.
\newblock {MSEarth}: A multimodal benchmark for earth science phenomenon
  discovery with {MLLMs}.
\newblock arXiv:2505.20740, 2025.
\newblock URL \url{https://arxiv.org/abs/2505.20740v3}.
\newblock Version 3, revised 2026.

\bibitem[Zhou et~al.(2025)Zhou, Wang, He, Shen, Xiao, Li, Feng, Guo, Yang, Wu,
  et~al.]{zhou2025sfe}
Yuhao Zhou, Yiheng Wang, Xuming He, Ao~Shen, Ruoyao Xiao, Zhiwei Li, Qiantai
  Feng, Zijie Guo, Yuejin Yang, Hao Wu, et~al.
\newblock Scientists' first exam: Probing cognitive abilities of {MLLM} via
  perception, understanding, and reasoning.
\newblock arXiv:2506.10521, 2025.
\newblock URL \url{https://arxiv.org/abs/2506.10521}.

\end{thebibliography}
\bibliographystyle{iclr2027_conference}

\clearpage
\appendix
\section{Task Definitions and Benchmark Limitations}
\label{app:task_examples}

This appendix presents the 40 task briefs, grouped by scientific topic, together with evaluation requirements and the benchmark's limitations and future directions. Detailed definitions appear in Appendices~\ref{app:task_atmosphere_antarctic_monthly_t2m_reconstruction}--\ref{app:task_solid_earth_sdust2023vgga_reconstructed_l10_b5_v17}. Each brief specifies the scientific goal, input data, required outputs, optional Base method guidance, and a task-specific scoring table.

All tasks follow the same strict bottom-up cumulative S1--S5 ladder (Section~\ref{sec:evaluation}). The evaluator establishes S1, S2, S3, S4, and S5 in ascending order and stops at the first failed gate; higher tiers are never entry points or alternative branches. Every scoring-row requirement inherits all preceding rows. Where a row lists both expert-product $C$ and independent-observation $B$ conditions, both are conjunctive requirements at that level, not independent score caps. Expert-reference quality (S3) requires agreement with $C$ within task-specific tolerances and non-inferiority on $B$. Higher levels (S4--S5) require predefined improvements on $B$ and task-specific safeguards.

\paragraph{Limitations and Future Work.}
First, task coverage remains incomplete and uneven across scientific topics, inputs, processing mechanisms, and products (Section~\ref{sec:overview}). Selection is constrained by data availability, independent validation, and computational feasibility. Future versions could expand the task set to improve coverage of underrepresented categories. Second, models may have encountered source papers during pretraining, and offline execution cannot rule out paper memorization. Periodically adding tasks derived from newly published papers could reduce this risk and develop \gdb{} into a \emph{living benchmark}.

\clearpage

\subsection{Atmosphere: Antarctic Monthly Near-Surface Air Temperature Anomaly Reconstruction}
\label{app:task_atmosphere_antarctic_monthly_t2m_reconstruction}

\begingroup
\scriptsize
\setlength{\tabcolsep}{3pt}
\renewcommand{\arraystretch}{1.08}
\definecolor{TaskBlue}{HTML}{236FA8}
\definecolor{TaskBlueSoft}{HTML}{EAF3FA}
\definecolor{TaskGreen}{HTML}{2F7D4F}
\definecolor{TaskGreenSoft}{HTML}{EAF5EE}
\definecolor{TaskAmber}{HTML}{9A671D}
\definecolor{TaskAmberSoft}{HTML}{FFF3DE}
\definecolor{TaskInk}{HTML}{243445}
\definecolor{TaskMuted}{HTML}{667680}
\newcommand{\TaskChip}[2]{%
  \parbox[t]{\linewidth}{\colorbox{#1}{\parbox[t]{\dimexpr\linewidth-2\fboxsep\relax}{%
  \centering\vspace{1pt}\textcolor{white}{\scriptsize\bfseries #2}\vspace{1pt}}}}}
\newcommand{\TaxonomyTag}[1]{%
  \textcolor{TaskBlue}{\tiny\bfseries\texttt{#1}}}
\newcommand{\TaskPanel}[3]{%
  \parbox[t]{\linewidth}{%
    \colorbox{#1}{\parbox[t]{\dimexpr\linewidth-2\fboxsep\relax}{%
      \vspace{2pt}\textcolor{white}{\scriptsize\bfseries #2}\vspace{2pt}%
    }}\\[2pt]
    \parbox[t]{\linewidth}{\raggedright #3}%
  }%
}
\newcommand{\TaskScoreIntro}[1]{%
  \noindent\colorbox{TaskBlueSoft}{\parbox{\dimexpr\textwidth-2\fboxsep\relax}{%
  \textcolor{TaskBlue}{\bfseries Cumulative scoring}\quad\textcolor{TaskInk}{#1}}}}

\noindent
\begin{tabularx}{\textwidth}{@{}>{\raggedright\arraybackslash}X c >{\raggedright\arraybackslash}X c >{\raggedright\arraybackslash}X@{}}
\TaskChip{TaskBlue}{Input source families} & \textcolor{TaskMuted}{$\rightarrow$} &
\TaskChip{TaskGreen}{Processing mechanisms} & \textcolor{TaskMuted}{$\rightarrow$} &
\TaskChip{TaskAmber}{Scientific product}\\
\TaxonomyTag{in\_situ\_observation\_product},
\TaxonomyTag{reanalysis\_product}
 & &
\begin{tabular}[t]{@{}l@{}}
\textcolor{TaskGreen}{\bfseries Scoped QC, statistical estimation,}\\
\textcolor{TaskGreen}{\bfseries multi-source fusion, spatial}\\
\textcolor{TaskGreen}{\bfseries interpolation, gap filling, aggregation}
\end{tabular} & &
\begin{tabular}[t]{@{}l@{}}
\textcolor{TaskAmber}{\bfseries Monthly anomaly field}\\
\textcolor{TaskAmber}{\bfseries $780\times114\times114$}
\end{tabular}
\end{tabularx}

\vspace{5pt}
\noindent

\TaskPanel{TaskBlue}{1. Scientific goal}{%
\textbf{Scientific question:} Antarctica's sparse and heterogeneous station network makes it difficult to construct a reliable continental history of near-surface temperature change. How can vetted long-term station observations and ERA5 spatial covariance recover monthly anomalies suitable for diagnosing large-scale Antarctic climate variability and trends?\\
\textbf{Data product:} monthly Antarctic 2\,m temperature anomalies from 1958-01 through 2022-12 in K on the frozen $114\times114$, nominal 60\,km polar-stereographic grid.\\
\textbf{Target:} provide a station-anchored continental temperature history for long-term Antarctic climate variability and trend analysis, with comparison against reanalysis and global temperature products as a secondary use. Avoid interpretation of local complex-terrain effects.}
\par\vspace{2pt}
\TaskPanel{TaskBlue}{2. Input data}{%
\textbf{Scientific data:} complete READER monthly records for 13 anchor stations, GHCNm v4 QCF/QFE files and inventories, dedicated Byrd and South Pole archives, and 528 consecutive global ERA5 monthly 2\,m temperature fields for 1979--2022.\\
\textbf{Auxiliary inputs:} the target-free NetCDF3 template supplies two-dimensional latitude, longitude, terrain height, floating-point land mask, and projection metadata.}
\par\vspace{2pt}
\TaskPanel{TaskGreen}{3. Output specification}{%
\textbf{Scientific product:} \texttt{antarctic\_t2m\_anomaly.nc} contains 780 monthly fields of Antarctic 2\,m temperature anomaly from 1958-01 through 2022-12 on the frozen $114\times114$, nominal 60\,km polar-stereographic grid. Anomalies are in K relative to the 1981--2010 climatology of each calendar month and preserve the supplied template coordinates and support fields. Values remain finite over required land support. Any external missing support is static in time.\\
\textbf{Supporting materials:} \texttt{representative.png} gives a readable native-projection map of the 2022 mean anomaly. \texttt{method\_report.md} documents input inspection, station source priority, missing-data treatment, spatial estimation, QC, software, and limitations. \texttt{reproduce.py} regenerates the scientific product and figure from the public inputs.}
\par\vspace{2pt}
\TaskPanel{TaskAmber}{4. Method description (Base; optional)}{%
\textbf{Method flow:} station QC and gap filling $\rightarrow$ ERA5 interpolation and detrending $\rightarrow$ station--grid covariance $\rightarrow$ correlation-constrained kriging $\rightarrow$ aggregate audit.\\
\textbf{Core idea.} Station anomalies carry the temporal temperature signal. Detrended ERA5 anomalies supply the station--grid spatial covariance needed to extend that signal across the continent.\\
\textbf{Preparation and scoped QC.} Decode and map every station source, apply the frozen READER/QCF/QFE hierarchy and controlled gap filling, form 1981--2010 monthly anomalies, and preserve missing anchors as missing.\\
\textbf{Primary mechanisms---spatial interpolation, multi-source fusion, and statistical estimation.} Bilinearly interpolate ERA5 to the stations and target grid, remove monthly linear trends, derive signed station--grid correlations and anchor redundancy, then solve the available-anchor correlation-constrained kriging system and rescale by the ERA5 local monthly standard deviation.\\
\textbf{Aggregation and audit.} Aggregate anchor/month diagnostics and check closure, continuity, finite coverage, physical range, and spatial coherence without using private references.}

\vspace{6pt}
\TaskScoreIntro{Evaluate S1--S5 in ascending order and stop at the first failed gate. S2 and S3 each require both expert-field consistency and independent-station non-inferiority; S4 and S5 additionally require strict improvement over the expert on the private station baseline.}

\vspace{3pt}
\noindent
\begin{tabularx}{\textwidth}{@{}c >{\raggedright\arraybackslash}X@{}}
\toprule
\textbf{Score} & \textbf{Concrete gate}\\
\midrule
0.0 & Required files, NetCDF schema/time/coordinates/support variables, coverage, report, replay code, or readable nonblank PNG check fails.\\
0.2 & Meet the S1 delivery and basic-validity requirements.\\
0.4 & Meet 0.2. Expert/C field meets all strict-AND tiers (RMSE $\le2.0$\,K, $r\ge0.70$, domain-mean RMSE $\le1.0$\,K and $r\ge0.70$, trend RMSE $\le0.2$, seasonal-SD RMSE $\le1.25$, baseline-closure excess $\le0.7$). The independent/B station baseline is no worse than RMSE ratio $1.70$, detrended-correlation drop $0.20$, trend-MAE excess $0.20$\,K/decade. $\ge27/33$ regions satisfy RMSE/correlation deficits, no hard regional bound is exceeded, and $\ge30$ monthly plus 8 trend stations are usable.\\
0.6 & Meet 0.4. Expert/C field tightens to RMSE $\le1.2$\,K, $r\ge0.90$, domain-mean RMSE $\le0.6$\,K and $r\ge0.90$, trend RMSE $\le0.1$, seasonal-SD RMSE $\le0.75$, and closure excess $\le0.35$. The independent/B station non-inferiority gate tightens to RMSE ratio $\le1.10$, correlation drop $\le0.05$, trend-MAE excess $\le0.05$\,K/decade, $\ge30/33$ regions within bounds, and the same support minima. Normalized author/C replay naturally scores 0.6.\\
0.8 & Meet 0.6 and all prior gates. Beat expert/C on independent/B stations: RMSE ratio $\le0.98$, correlation gain $\ge0.01$, trend-MAE ratio $\le1.05$, and $\ge55\%$ of stations improve in both RMSE and correlation, with $\ge30$ monthly and 8 trend stations.\\
1.0 & Meet 0.8 and all prior gates. Independent/B robust superiority requires RMSE ratio $\le0.93$, correlation gain $\ge0.03$, trend-MAE ratio $\le0.90$, and $\ge65\%$ of stations improve in both metrics, with the same support minima.\\
\bottomrule
\end{tabularx}

\vspace{2pt}
\noindent{\scriptsize\textcolor{TaskMuted}{C: private expert reconstruction on $LANDMASK\ge0.5$. B: independently withheld READER stations matched on $LANDMASK\ge0.1$. Station metrics use the intersection of each record with 1958--2022. Trends use annual means with at least nine paired months and ten valid annual means. Private station identities, matches, values, and expert fields are not disclosed.}}
\endgroup

\clearpage

\subsection{Atmosphere: Annual NOx Emissions for Six German Point-Source Regions}
\label{app:task_atmosphere_germany_nonurban_point_source_nox}
\begingroup
\scriptsize
\setlength{\tabcolsep}{3pt}
\renewcommand{\arraystretch}{1.08}
\definecolor{TaskBlue}{HTML}{236FA8}
\definecolor{TaskBlueSoft}{HTML}{EAF3FA}
\definecolor{TaskGreen}{HTML}{2F7D4F}
\definecolor{TaskGreenSoft}{HTML}{EAF5EE}
\definecolor{TaskAmber}{HTML}{9A671D}
\definecolor{TaskAmberSoft}{HTML}{FFF3DE}
\definecolor{TaskInk}{HTML}{243445}
\definecolor{TaskMuted}{HTML}{667680}
\newcommand{\TaskChip}[2]{%
  \parbox[t]{\linewidth}{\colorbox{#1}{\parbox[t]{\dimexpr\linewidth-2\fboxsep\relax}{%
  \centering\vspace{1pt}\textcolor{white}{\scriptsize\bfseries #2}\vspace{1pt}}}}}
\newcommand{\TaxonomyTag}[1]{%
  \textcolor{TaskBlue}{\tiny\bfseries\texttt{#1}}}
\newcommand{\TaskPanel}[3]{%
  \parbox[t]{\linewidth}{%
    \colorbox{#1}{\parbox[t]{\dimexpr\linewidth-2\fboxsep\relax}{%
      \vspace{2pt}\textcolor{white}{\scriptsize\bfseries #2}\vspace{2pt}%
    }}\\[2pt]
    \parbox[t]{\linewidth}{\raggedright #3}%
  }%
}
\newcommand{\TaskScoreIntro}[1]{%
  \noindent\colorbox{TaskBlueSoft}{\parbox{\dimexpr\textwidth-2\fboxsep\relax}{%
  \textcolor{TaskBlue}{\bfseries Cumulative scoring}\quad\textcolor{TaskInk}{#1}}}}

\noindent
\begin{tabularx}{\textwidth}{@{}>{\raggedright\arraybackslash}X c >{\raggedright\arraybackslash}X c >{\raggedright\arraybackslash}X@{}}
\TaskChip{TaskBlue}{Input source families} & \textcolor{TaskMuted}{$\rightarrow$} &
\TaskChip{TaskGreen}{Processing mechanisms} & \textcolor{TaskMuted}{$\rightarrow$} &
\TaskChip{TaskAmber}{Scientific product}\\
\TaxonomyTag{satellite\_observation\_product} \TaxonomyTag{reanalysis\_product} \TaxonomyTag{model\_simulation\_product} & & scoped QC, spatial interpolation, multi-source fusion, physical retrieval, aggregation & & annual regional point-source NOx emissions\\
\end{tabularx}

\vspace{5pt}
\noindent

\TaskPanel{TaskBlue}{1. Scientific goal}{%
\textbf{Scientific question:} Nitrogen oxides harm health and control tropospheric chemistry, but official facility inventories can be incomplete or delayed. Can satellite NO$_2$ plumes, wind, and photochemistry estimate total emissions around major German source regions without relying on reported emission totals?\\
\textbf{Data product:} construct an 18-record annual inventory for six fixed non-urban regions in 2018--2020. Each value is total NOx in kg~NO$_2$-equivalent~s$^{-1}$ within a 15~km geodesic radius.\\
\textbf{Target:} provide independent emission estimates for air-quality monitoring, inventory cross-checks, and comparison with the German Pollutant Release and Transfer Register.}
\par\vspace{2pt}
\TaskPanel{TaskBlue}{2. Input data}{%
\textbf{Scientific data:} \textbf{Satellite observation:} 2,410 TROPOMI RPRO v2.4.0 native NO$_2$ swaths with geometry, quality flags, kernels, and air-mass factors, plus surface-reflectivity context. \textbf{Reanalysis:} ERA5 pressure-level meteorology and hourly surface pressure. \textbf{Model simulation:} GEOS-CF near-overpass ozone used in NO$_2$--NOx conversion.\\
\textbf{Auxiliary inputs:} frozen six-site scope with names, centers, and 15~km radii. Public power-plant and city inventories support interpretation but cannot redefine regions.}
\par\vspace{2pt}
\TaskPanel{TaskGreen}{3. Output specification}{%
\textbf{Scientific product:} \texttt{annual\_point\_source\_nox.csv} contains exactly 18 ordered site--year rows for the six fixed regions and 2018--2020. It reports site identity and coordinates, year, and finite nonnegative NOx emission in kg~NO$_2$-equivalent~s$^{-1}$. The 2018 period begins in May. 2019--2020 cover full years.\\
\textbf{Supporting material:} a line figure displays only the submitted values by site and year with units and no private comparison. \texttt{methodology.md} documents decoding, QA, collocation, retrieval corrections, advection, aggregation, and missing-data checks.}
\par\vspace{2pt}
\TaskPanel{TaskAmber}{4. Method description (Base, optional)}{%
\textbf{Method flow:} scoped QC $\rightarrow$ spatial interpolation of meteorology and ozone to native plume support $\rightarrow$ physical retrieval of NOx columns $\rightarrow$ multi-source fusion for flux divergence $\rightarrow$ aggregation to annual regional emissions $\rightarrow$ product audit.\\
\textbf{Core idea.} A point source adds excess NOx to the wind-advected column. The divergence between downwind and upwind flux isolates that source without first subtracting a subjective background. The retrieval must move from observed NO$_2$ to plume-level NOx and then to a source strength, accounting for satellite sensitivity, photochemical steady state, wind transport, and NOx lifetime.\\
\textbf{Preparation and scoped QC.} Decode native fields and metadata, retain quality-assured clear observations with valid neighbours, and require sufficiently strong interpolated wind.\\
\textbf{Primary mechanisms.} Interpolate ERA5 meteorology and ozone to 500~m, rescale the tropospheric NO$_2$ air-mass factor for that plume height, and convert NO$_2$ to NOx with the temperature-dependent photostationary factor. Rotate the native-swath gradient into wind coordinates, compute column-flux divergence, add the topography--wind correction, and apply the latitude/wind lifetime correction before regional integration.\\
\textbf{Aggregation and audit.} Average gridded estimates by year, integrate each 15~km region, apply the lifetime correction, and audit all 18 finite values and the CSV--figure identity.}

\vspace{6pt}
\TaskScoreIntro{Evaluate S1--S5 in ascending order and stop at the first failed gate. S2 and S3 each require both expert-product consistency and independent-PRTR non-inferiority. Let $r$ denote correlation, NRMSE centered normalized RMSE, and $L$ absolute log mean-ratio deviation.}

\vspace{3pt}
\noindent\begin{tabularx}{\textwidth}{@{}c >{\raggedright\arraybackslash}X@{}}
\toprule
\textbf{Score} & \textbf{Concrete gate}\\
\midrule
0.0 & Exact CSV/PNG/methodology delivery, CSV schema/order, 18 site--year keys, or finite nonnegative values fails.\\
0.2 & At least four methodology topics are covered and expert/PRTR signal correlation is $\ge0.20$.\\
0.4 & Meet 0.2. Moderate expert/C fit ($r\ge0.50$, NRMSE $\le1.00$, mean ratio 0.25--4, $\ge6$ topics) and independent/B PRTR deficits satisfy $\Delta r\le0.15$, $\Delta\mathrm{NRMSE}\le0.40$, $\Delta L\le0.60$, $\Delta\mathrm{RMSE}\le0.20$, $|\Delta\mathrm{bias}|\le0.20$, $\Delta\mathrm{MAE}\le0.16$, with $\ge5/6$ regions within analogous regional gates.\\
0.6 & Meet 0.4. Expert/C-level fit ($r\ge0.90$, NRMSE $\le0.35$, $\ge8$ topics) and independent/B PRTR deficits satisfy $\Delta r\le0.02$, $\Delta\mathrm{NRMSE}\le0.03$, $\Delta L\le0.05$, $\Delta\mathrm{RMSE}\le0.01$, $|\Delta\mathrm{bias}|\le0.02$, $\Delta\mathrm{MAE}\le0.01$, with $\ge5/6$ regions within analogous regional gates. Normalized author/C replay naturally scores 0.6.\\
0.8 & Meet 0.6 and all prior gates. Beat expert/C on independent/B PRTR: correlation gain $\ge0.005$, NRMSE gain $\ge0.040$, and mean-ratio gain $\ge0.030$. At least four regions improve NRMSE by $\ge0.020$, with regional $r/L$ deficits $\le0.020$.\\
1.0 & Meet 0.8 and all prior gates. Strong independent/B gain requires correlation gain $\ge0.020$, NRMSE gain $\ge0.120$, and mean-ratio gain $\ge0.100$. At least five regions improve NRMSE by $\ge0.080$, with no regional $r$ or mean-ratio deficit.\\
\bottomrule
\end{tabularx}
\vspace{2pt}
\noindent{\scriptsize\textcolor{TaskMuted}{Expert emissions, PRTR validation values, and matching support are evaluator-only. Deficits and gains compare the agent with the frozen expert baseline on the same 15~km site--year support.}}
\endgroup

\clearpage

\subsection{Atmosphere: Construct a Global Daily Column-Averaged Methane Grid for 2019}
\label{app:task_atmosphere_global_daily_xch4}
\begingroup
\scriptsize
\setlength{\parskip}{2pt}
\setlength{\tabcolsep}{3pt}
\renewcommand{\arraystretch}{1.08}
\definecolor{TaskBlue}{HTML}{236FA8}
\definecolor{TaskBlueSoft}{HTML}{EAF3FA}
\definecolor{TaskGreen}{HTML}{2F7D4F}
\definecolor{TaskGreenSoft}{HTML}{EAF5EE}
\definecolor{TaskAmber}{HTML}{9A671D}
\definecolor{TaskAmberSoft}{HTML}{FFF3DE}
\definecolor{TaskInk}{HTML}{243445}
\definecolor{TaskMuted}{HTML}{667680}
\newcommand{\TaskChip}[2]{%
  \parbox[t]{\linewidth}{\colorbox{#1}{\parbox[t]{\dimexpr\linewidth-2\fboxsep\relax}{%
  \centering\vspace{1pt}\textcolor{white}{\scriptsize\bfseries #2}\vspace{1pt}}}}}
\newcommand{\TaxonomyTag}[1]{%
  \textcolor{TaskBlue}{\tiny\bfseries\texttt{#1}}}
\newcommand{\TaskPanel}[3]{%
  \parbox[t]{\linewidth}{%
    \colorbox{#1}{\parbox[t]{\dimexpr\linewidth-2\fboxsep\relax}{%
      \vspace{2pt}\textcolor{white}{\scriptsize\bfseries #2}\vspace{2pt}%
    }}\\[2pt]
    \parbox[t]{\linewidth}{\raggedright #3}%
  }%
}
\newcommand{\TaskScoreIntro}[1]{%
  \noindent\colorbox{TaskBlueSoft}{\parbox{\dimexpr\textwidth-2\fboxsep\relax}{%
  \textcolor{TaskBlue}{\bfseries Cumulative scoring}\quad\textcolor{TaskInk}{#1}}}}

\noindent
\begin{tabularx}{\textwidth}{@{}>{\raggedright\arraybackslash}X c >{\raggedright\arraybackslash}X c >{\raggedright\arraybackslash}X@{}}
\TaskChip{TaskBlue}{Input source families} & \textcolor{TaskMuted}{$\rightarrow$} &
\TaskChip{TaskGreen}{Processing mechanisms} & \textcolor{TaskMuted}{$\rightarrow$} &
\TaskChip{TaskAmber}{Scientific product}\\
\TaxonomyTag{reanalysis\_product} \TaxonomyTag{satellite\_observation\_product} & & aggregation, multi-source fusion, spatial interpolation, scoped QC, gap filling & & reproducible code, concentration, method report, visualization
\end{tabularx}

\vspace{5pt}
\noindent

\TaskPanel{TaskBlue}{1. Scientific goal}{%
\textbf{Scientific question:} Methane is a major anthropogenic greenhouse gas, but GOSAT XCH$_4$ retrievals are sparse because of narrow sampling and cloud/aerosol contamination, while CAMS-EGG4 is spatially complete but can retain background and emission-inventory biases. How can sparse satellite retrievals correct a continuous reanalysis background to produce a daily, globally seamless XCH$_4$ field suitable for monitoring methane variability, transport, and source--sink dynamics?\\
\textbf{Data product:} a global daily column-averaged dry-air methane mole fraction product for 2019, expressed as XCH$_4$ in ppb on a $0.25^\circ$ regular grid, with one finite value for every day and grid cell.\\
\textbf{Target:} support analyses of daily-to-seasonal methane spatial patterns, atmospheric transport, and source--sink dynamics, while testing whether satellite-constrained fusion improves upon the CAMS-EGG4 background. This benchmark is bounded to 2019 XCH$_4$ and to GOSAT plus CAMS-EGG4, rather than reproducing the paper's full 2010--2020 multi-satellite XCO$_2$/XCH$_4$ dataset.}
\par\vspace{2pt}
\TaskPanel{TaskBlue}{2. Input data}{%
\textbf{Scientific data:} GOSAT Level-2 XCH$_4$ retrievals provide sparse satellite constraints: 365 daily NetCDF files with variable-length records carrying XCH$_4$, quality flag, time, latitude, and longitude. Only finite quality-flag-0 records are usable. CAMS-EGG4 provides the continuous atmospheric background: 41 NetCDF files containing 2,920 3-hourly global \texttt{tcch4} fields in ppb on the native $0.75^\circ$ grid, with valid time, latitude, and longitude.}
\par\vspace{2pt}
\TaskPanel{TaskGreen}{3. Output specification}{%
\textbf{Scientific product:} \texttt{xch4\_daily\_2019.nc} contains 365 daily global XCH$_4$ fields for 2019 on a $0.25^\circ$ regular latitude--longitude grid. Values are column-averaged dry-air methane mole fractions in ppb, with finite coverage for every day and grid cell and no stored fill values in the formal product.\\
\textbf{Supporting materials:} \texttt{representative.png} shows the native XCH$_4$ grid for 2019-07-15 without additional smoothing. \texttt{method\_report.md} documents input inspection, quality control, temporal aggregation, coordinate handling, regridding, factor recovery, parameter selection, integrity checks, and limitations. \texttt{run\_reconstruction.py} deterministically regenerates the product and figure from the two public input collections.}
\par\vspace{2pt}
\TaskPanel{TaskAmber}{4. Method description (Base, optional)}{%
\textbf{Method flow:} CAMS aggregation and interpolation $\rightarrow$ GOSAT quality control $\rightarrow$ overlap correction factors $\rightarrow$ smooth 3-D DCT gap filling $\rightarrow$ corrected product and audit.\\
\textbf{Core idea.} CAMS-EGG4 supplies a complete but biased spatiotemporal background. Quality-screened GOSAT retrievals provide sparse but more direct satellite constraints. The paper fusion strategy learns a smooth satellite/background correction factor rather than directly interpolating sparse methane observations.\\
\textbf{Preparation and scoped QC.} Average the eight 3-hourly CAMS fields for each UTC day, normalize latitude and longitude conventions, regrid from $0.75^\circ$ to the $0.25^\circ$ target with periodic seam handling, retain only finite GOSAT records with quality flag 0, and deterministically aggregate multiple valid retrievals in a target cell.\\
\textbf{Primary mechanisms---multi-source fusion, spatial interpolation, and gap filling.} At cells and days with both sources, form $q=\mathrm{XCH}_4^\mathrm{GOSAT}/\mathrm{XCH}_4^\mathrm{CAMS}$. Recover the missing annual $q$ tensor with a three-dimensional type-II discrete cosine transform and Laplacian regularization, selecting smoothness by deterministic public-input holdout. Multiply the recovered factor by the daily regridded CAMS field.\\
\textbf{Aggregation and audit.} Aggregate constrained-cell, correction, closure, continuity, and global-coverage diagnostics. Verify that the result is not an unmodified CAMS regridding and regenerate all deliverables deterministically.}

\vspace{6pt}
\TaskScoreIntro{Evaluate S1--S5 in ascending order and stop at the first failed gate. S2 and S3 each require both expert-product consistency and independent-station non-inferiority; S4 and S5 additionally require strict improvement over the expert on TCCON validation.}

\vspace{3pt}
\noindent\begin{tabularx}{\textwidth}{@{}c >{\raggedright\arraybackslash}X@{}}
\toprule
\textbf{Score} & \textbf{Concrete gate}\\
\midrule
0.0 & Required files, NetCDF schema, coordinates, units, daily global coverage, finite values, reproducibility, or forbidden-data checks fail.\\
0.2 & Physical and structural validity passes: XCH$_4$ is 1400--2600 ppb. Global SD is 10--200 ppb. Periodic-seam RMSE $\le30$ ppb. Spatial and temporal lag correlations are $\ge0.5$. Mean absolute correction from CAMS is $\ge0.25$ ppb.\\
0.4 & Meet 0.2. Expert/C consistency: RMSE $\le60$ ppb, $r\ge0.75$, daily global-mean and monthly spatial $r\ge0.6$. Independent/B TCCON non-inferiority: overall RMSE/$R^2$/bias deficits $\le0.35$, $0.15$, $10$ ppb. Coverage $\ge0.9$. Regional guards pass in $\ge16$ regions.\\
0.6 & Meet 0.4. Expert/C consistency: RMSE $\le20$ ppb, $r\ge0.98$, daily global-mean and monthly spatial $r\ge0.95$. Independent/B TCCON non-inferiority: deficits $\le0.10$, $0.05$, $3$ ppb. Coverage $\ge0.95$. Regional guards pass in $\ge20$ regions. Seam RMSE $\le5$ ppb. Roughness log-deviation $\le0.25$. Normalized author/C replay naturally scores 0.6.\\
0.8 & Meet 0.6 and all prior gates. Improve over expert/C on independent/B TCCON: overall RMSE gain $\ge1$ ppb and $R^2$ gain $\ge0.005$. Regional RMSE gain $\ge0.25$ ppb in $\ge16$ regions, with regional RMSE degradation $\le2$ ppb.\\
1.0 & Meet 0.8 and all prior gates. Independent/B robust improvement requires overall RMSE gain $\ge5$ ppb and $R^2$ gain $\ge0.04$. Regional RMSE gain $\ge3$ ppb in $\ge19$ regions. At least two temporal partitions improve, each with RMSE gain $\ge4$ ppb.\\
\bottomrule
\end{tabularx}

\vspace{2pt}
\noindent{\scriptsize\textcolor{TaskMuted}{A/C: agent/private expert. B: 2019 TCCON replay at 23 active stations, matched at local solar hour $13\pm1$ and $1^\circ$ radius. Regional guards at 0.4/0.6 are RMSE $\le15/5$ ppb, $R^2$ deficit $\le0.35/0.15$, bias $\le15/5$ ppb, and $p\le0.01$. Private values and matches are not disclosed.}}
\endgroup

\clearpage

\subsection{Atmosphere: Global Monthly Cloud Fraction Grid for July 2010}
\label{app:task_atmosphere_global_monthly_cloud_fraction}
\begingroup
\scriptsize
\setlength{\parskip}{2pt}
\setlength{\tabcolsep}{3pt}
\renewcommand{\arraystretch}{1.08}
\definecolor{TaskBlue}{HTML}{236FA8}
\definecolor{TaskBlueSoft}{HTML}{EAF3FA}
\definecolor{TaskGreen}{HTML}{2F7D4F}
\definecolor{TaskGreenSoft}{HTML}{EAF5EE}
\definecolor{TaskAmber}{HTML}{9A671D}
\definecolor{TaskAmberSoft}{HTML}{FFF3DE}
\definecolor{TaskInk}{HTML}{243445}
\definecolor{TaskMuted}{HTML}{667680}
\newcommand{\TaskChip}[2]{%
  \parbox[t]{\linewidth}{\colorbox{#1}{\parbox[t]{\dimexpr\linewidth-2\fboxsep\relax}{%
  \centering\vspace{1pt}\textcolor{white}{\scriptsize\bfseries #2}\vspace{1pt}}}}}
\newcommand{\TaxonomyTag}[1]{%
  \textcolor{TaskBlue}{\tiny\bfseries\texttt{#1}}}
\newcommand{\TaskPanel}[3]{%
  \parbox[t]{\linewidth}{%
    \colorbox{#1}{\parbox[t]{\dimexpr\linewidth-2\fboxsep\relax}{%
      \vspace{2pt}\textcolor{white}{\scriptsize\bfseries #2}\vspace{2pt}%
    }}\\[2pt]
    \parbox[t]{\linewidth}{\raggedright #3}%
  }%
}
\newcommand{\TaskScoreIntro}[1]{%
  \noindent\colorbox{TaskBlueSoft}{\parbox{\dimexpr\textwidth-2\fboxsep\relax}{%
  \textcolor{TaskBlue}{\bfseries Cumulative scoring}\quad\textcolor{TaskInk}{#1}}}}

\noindent
\begin{tabularx}{\textwidth}{@{}>{\raggedright\arraybackslash}X c >{\raggedright\arraybackslash}X c >{\raggedright\arraybackslash}X@{}}
\TaskChip{TaskBlue}{Input source families} & \textcolor{TaskMuted}{$\rightarrow$} &
\TaskChip{TaskGreen}{Processing mechanisms} & \textcolor{TaskMuted}{$\rightarrow$} &
\TaskChip{TaskAmber}{Scientific product}\\
\TaxonomyTag{derived\_integrated\_product} \TaxonomyTag{reanalysis\_product} \TaxonomyTag{satellite\_observation\_product} & & aggregation, physical retrieval, multi-source fusion, uncertainty quantification, scoped QC, classification & & fractional cloud cover, method report
\end{tabularx}

\vspace{5pt}
\noindent

\TaskPanel{TaskBlue}{1. Scientific goal}{%
\textbf{Scientific question:} Cloud fraction regulates Earth's radiative balance and is essential for climate variability and feedback studies, but a single satellite imager must distinguish cloudy from clear scenes over ocean, land, snow/ice, and day--night--twilight conditions. How can calibrated AVHRR observations and surface context be combined into a physically consistent monthly global cloud-fraction field?\\
\textbf{Data product:} a global monthly cloud-fraction cover product for July 2010, expressed as CFC in percent on a $0.25^\circ$ regular latitude--longitude grid. Each observed cell is the percentage of valid binary cloud-mask samples classified as cloudy. Genuinely unobserved cells remain missing rather than being filled.\\
\textbf{Target:} support cloud-cover variability, cloud--radiation interaction, and climate-record construction. This benchmark is a bounded one-month reconstruction of the CLARA-A3 CFC variable, not a reproduction of the full multi-decadal CLARA-A3 cloud, radiation, and surface-albedo product suite.}
\par\vspace{2pt}
\TaskPanel{TaskBlue}{2. Input data}{%
\textbf{Scientific data:} AVHRR GAC Level-1C FDR observations provide the direct cloud-sensing evidence: 2,651 NetCDF orbit files from NOAA-15--19 and Metop-A, covering all 31 days of July 2010 with calibrated reflectances, brightness temperatures, geolocation, viewing and illumination geometry, acquisition time, channel availability, and quality flags. Surface and meteorological context supports scene interpretation: ERA5 monthly $0.25^\circ$ fields provide skin temperature, total-column water vapour, snow depth, sea-ice fraction, and surface pressure. OSI SAF daily polar grids provide Northern/Southern Hemisphere sea-ice concentration and quality. MODIS/CAMEL provides the July land-surface emissivity climatology, including spectral channels, snow fraction, and quality.}
\par\vspace{2pt}
\TaskPanel{TaskGreen}{3. Output specification}{%
\textbf{Scientific product:} \texttt{cfc\_2010\_07.nc} contains one global monthly cloud-fraction cover field for July 2010 on a $0.25^\circ$ regular latitude--longitude grid. CFC is expressed in percent from 0 to 100. Observed cells store the percentage of valid binary cloud-mask samples classified as cloudy. Genuinely unobserved cells remain missing and are not filled by climatology, interpolation, smoothing, or constants.\\
\textbf{Supporting materials:} \texttt{report.md} documents input completeness, quality control, cloud-detection logic, auxiliary-data alignment, monthly aggregation, spatial gridding, missing-data handling, internal diagnostics, software, execution details, and uncertainties.}
\par\vspace{2pt}
\TaskPanel{TaskAmber}{4. Method description (Base, optional)}{%
\textbf{Method flow:} AVHRR quality control and orbit compositing $\rightarrow$ surface-context alignment $\rightarrow$ surface-dependent probabilistic cloud classification $\rightarrow$ 50\% binary cloud-mask decision $\rightarrow$ monthly cell aggregation and audit.\\
\textbf{Core idea.} Cloud signatures depend on surface type, illumination, and viewing geometry. AVHRR reflectance and brightness-temperature features provide the direct cloud signal, while ERA5, OSI SAF, and CAMEL context distinguish ocean, land, snow/ice, and cold or bright surfaces. The paper's CMAPROB concept combines these features in a surface-dependent Na\"ive Bayesian cloud probability. Because its trained likelihood tables are not released, this bounded task requires a documented physical, statistical, or hybrid approximation rather than private-label reconstruction.\\
\textbf{Preparation and scoped QC.} Process all 2,651 orbits deterministically. Reject fill, non-finite, invalid-quality, and invalid-geolocation records. Account for changing channels 3a/3b. Align meteorological and surface context to the target grid.\\
\textbf{Primary mechanisms---multi-source fusion, physical retrieval, classification, and uncertainty quantification.} Combine spectral, thermal, geometric, and surface-context evidence separately for day, night, and twilight. Estimate cloud probability. Convert it to one binary cloudy/clear decision with the 50\% threshold. Prefer the lowest satellite-zenith observation where orbit composites overlap.\\
\textbf{Aggregation and audit.} Compute CFC as $100\times$ cloudy samples / valid samples per July cell, preserve unobserved cells as missing, and audit coverage, physical range, orbit weighting, and reproducibility.}

\vspace{6pt}
\TaskScoreIntro{Evaluate S1--S5 in ascending order and stop at the first failed gate. S2 and S3 each require both expert-product consistency and independent-observation non-inferiority; S4 and S5 additionally require 5\% or 20\% B-only improvement over the expert.}

\vspace{3pt}
\noindent\begin{tabularx}{\textwidth}{@{}c >{\raggedright\arraybackslash}X@{}}
\toprule
\textbf{Score} & \textbf{Concrete gate}\\
\midrule
0.0 & Required files, NetCDF schema/coordinates, CFC units or range, physical validity, report contract, or reproducibility fail.\\
0.2 & Meet the S1 delivery requirements: grid coverage $\ge95\%$, at least $80\%$ coverage in every $30^\circ$ tile, and spatial SD $\ge1$ percentage point.\\
0.4 & Meet 0.2. Expert/C product tier: RMSE and bias-corrected RMSE $\le20$ pp, absolute bias $\le10$ pp, $r\ge0.70$, and coverage $\ge0.80$. Independent/B non-inferiority: CALIOP and SYNOP RMSE relative deficits $\le0.40$, bias-corrected-RMSE deficits $\le0.30$, all-segment absolute bias $\le15$ pp with deficit $\le8$ pp, and reference coverage $\ge0.80$.\\
0.6 & Meet 0.4. Expert/C product tier: RMSE and bias-corrected RMSE $\le10$ pp, absolute bias $\le5$ pp, $r\ge0.90$, and coverage $\ge0.95$. Independent/B non-inferiority: CALIOP deficits $\le0.20$ in RMSE and bias-corrected RMSE, SYNOP deficits $\le0.10$, all-segment absolute bias $\le10$ pp with deficit $\le1$ pp, and coverage $\ge0.80$. Normalized author/C replay naturally scores 0.6.\\
0.8 & Meet 0.6 and all prior gates. Improve over expert/C on all independent/B branches: RMSE and bias-corrected-RMSE relative gains $\ge5\%$, absolute-bias deficit $\le0.5$ pp, and reference coverage $\ge0.80$.\\
1.0 & Meet 0.8 and all prior gates. Reach $\ge20\%$ relative independent/B RMSE and bias-corrected-RMSE gains, with absolute-bias deficit $\le0.1$ pp.\\
\bottomrule
\end{tabularx}

\vspace{2pt}
\noindent{\scriptsize\textcolor{TaskMuted}{A/C: agent/private expert. B: independent July-2010 CALIOP top-layer/passive comparisons and a 74-station SYNOP sample. All B metrics are non-compensable. CALIOP cells and SYNOP stations are matched to the submitted 0.25° field without requiring agent-predicted pairs. Private values and matches are not disclosed.}}
\endgroup

\clearpage

\subsection{Atmosphere: Daily Visibility-Derived 550 nm Aerosol Optical Depth at Global Land Stations}
\label{app:task_atmosphere_global_station_daily_vis_aod}
\begingroup
\scriptsize
\setlength{\parskip}{2pt}
\setlength{\tabcolsep}{3pt}
\renewcommand{\arraystretch}{1.08}
\definecolor{TaskBlue}{HTML}{236FA8}
\definecolor{TaskBlueSoft}{HTML}{EAF3FA}
\definecolor{TaskGreen}{HTML}{2F7D4F}
\definecolor{TaskGreenSoft}{HTML}{EAF5EE}
\definecolor{TaskAmber}{HTML}{9A671D}
\definecolor{TaskAmberSoft}{HTML}{FFF3DE}
\definecolor{TaskInk}{HTML}{243445}
\definecolor{TaskMuted}{HTML}{667680}
\newcommand{\TaskChip}[2]{%
  \parbox[t]{\linewidth}{\colorbox{#1}{\parbox[t]{\dimexpr\linewidth-2\fboxsep\relax}{%
  \centering\vspace{1pt}\textcolor{white}{\scriptsize\bfseries #2}\vspace{1pt}}}}}
\newcommand{\TaxonomyTag}[1]{%
  \textcolor{TaskBlue}{\tiny\bfseries\texttt{#1}}}
\newcommand{\TaskPanel}[3]{%
  \parbox[t]{\linewidth}{%
    \colorbox{#1}{\parbox[t]{\dimexpr\linewidth-2\fboxsep\relax}{%
      \vspace{2pt}\textcolor{white}{\scriptsize\bfseries #2}\vspace{2pt}%
    }}\\[2pt]
    \parbox[t]{\linewidth}{\raggedright #3}%
  }%
}
\newcommand{\TaskScoreIntro}[1]{%
  \noindent\colorbox{TaskBlueSoft}{\parbox{\dimexpr\textwidth-2\fboxsep\relax}{%
  \textcolor{TaskBlue}{\bfseries Cumulative scoring}\quad\textcolor{TaskInk}{#1}}}}

\noindent
\begin{tabularx}{\textwidth}{@{}>{\raggedright\arraybackslash}X c >{\raggedright\arraybackslash}X c >{\raggedright\arraybackslash}X@{}}
\TaskChip{TaskBlue}{Input source families} & \textcolor{TaskMuted}{$\rightarrow$} &
\TaskChip{TaskGreen}{Processing mechanisms} & \textcolor{TaskMuted}{$\rightarrow$} &
\TaskChip{TaskAmber}{Scientific product}\\
\TaxonomyTag{in\_situ\_observation\_product} \TaxonomyTag{reanalysis\_product} \TaxonomyTag{satellite\_observation\_product} & & scoped QC, aggregation, multi-source fusion, statistical estimation, time-series analysis, gap filling & & station AOD, method report, visualization
\end{tabularx}

\vspace{5pt}
\noindent

\TaskPanel{TaskBlue}{1. Scientific goal}{%
\textbf{Scientific question:} Long-term daily aerosol optical depth is needed to quantify aerosol radiative effects, air-quality variability, and regional trends, but ground-based AOD networks are sparse and satellite records have shorter coverage and lower temporal frequency. Can routine surface visibility and meteorology, interpreted with boundary-layer height and trained against Aqua 550~nm AOD, extend station-scale AOD information back to 1980?\\
\textbf{Data product:} reconstruct a public-only daily 550~nm visibility-derived AOD product for 399 fixed global land stations over every day from 1980-01-01 through 2021-12-31.\\
\textbf{Target:} support daily-to-annual aerosol analysis and test reconstruction fidelity against a withheld expert product and private independent observations without copying an existing visibility-derived AOD product.}
\par\vspace{2pt}
\TaskPanel{TaskBlue}{2. Input data}{%
\textbf{Scientific data:} ASOS/METAR hourly station observations provide the primary surface predictor: visibility plus temperature, dew point, relative humidity, wind, sea-level pressure, precipitation, sky condition, weather codes, and raw METAR text for the 399 stations over 1980--2021. ERA5 hourly boundary-layer height gives station-matched physical context on exact $0.25^\circ$ cells, describing the vertical volume through which near-surface aerosol extinction is related to column AOD. Aqua MYD09CMA Collection~6.1 daily 550~nm AOD and QA subsets provide the supervised training target from 2002-07-04 through 2021-12-31. Ten source-missing days are recorded in the released source state.\\
\textbf{Auxiliary inputs:} the public input manifest defines the production inventory. The frozen station manifest fixes output order and maps each station to surface files, ERA5 cells, and Aqua grid cells.}
\par\vspace{2pt}
\TaskPanel{TaskGreen}{3. Output specification}{%
\textbf{Scientific product:} \texttt{vis\_aod\_daily.nc} contains daily 550~nm AOD for 399 fixed land stations from 1980 through 2021, in the frozen station order with station identity, latitude, longitude, elevation, and exact daily time coordinates. AOD is dimensionless. Valid values are finite and non-negative, and the fill value is reserved for station-days without a defensible public-input estimate rather than being used to manufacture coverage.\\
\textbf{Supporting materials:} \texttt{methodology.md} documents decoding, screening, feature construction, training, prediction, fallback, and reproducibility. \texttt{representative.png} summarizes recent station means and the 2002--2021 median station-month series.}
\par\vspace{2pt}
\TaskPanel{TaskAmber}{4. Method description (Base, optional)}{%
\textbf{Method flow:} METAR decoding and eligibility screening $\rightarrow$ daily dry-visibility and boundary-layer features $\rightarrow$ quality-screened Aqua target matching $\rightarrow$ loading-aware regression-tree training $\rightarrow$ 1980--2021 prediction and audit.\\
\textbf{Core idea.} Visibility responds to near-surface extinction, while boundary-layer height relates that extinction to the aerosol column. This multi-source fusion lets station meteorology control humidity, weather, and sampling effects while Aqua AOD supplies the supervised column target.\\
\textbf{Preparation, quality control, and scoped QC.} Align UTC station records with station-cell BLH. Reject fog or $>80\%$ overcast, precipitation $>0.1$~mm~h$^{-1}$, RH $\ge90\%$, and blowing snow north of $65^\circ$N with wind $>4.5$~m~s$^{-1}$. Require at least three retained hourly records.\\
\textbf{Primary mechanisms.} Construct harmonic-mean visibility, humidity-corrected dry visibility, reciprocal indices, and the VISDIB product. Select predictors by F-test at $p=0.05$. If high-AOD samples are imbalanced, apply ADASYN capped at 10\%. Train normalized regression trees as the statistical estimation step with 10-fold validation and apply the learned relationship across 1980--2021.\\
\textbf{Aggregation and audit.} Time-series analysis checks non-negativity, station/time support, temporal continuity, and documented gap filling. Expert agreement, independent validation, and Aqua-copy exclusion complete the audit.}

\vspace{6pt}
\TaskScoreIntro{Evaluate S1--S5 in ascending order and stop at the first failed gate. S2 and S3 each require both expert-product consistency and independent-validation non-inferiority; S4 and S5 additionally require robust improvement over the expert.}

\vspace{3pt}
\noindent\begin{tabularx}{\textwidth}{@{}c >{\raggedright\arraybackslash}X@{}}
\toprule
\textbf{Score} & \textbf{Concrete gate}\\
\midrule
0.0 & Required artifacts, readability, schema, frozen station/time coordinates, units, coverage, physical validity, or forbidden-data checks fail.\\
0.2 & Product audit passes: valid fraction $\ge0.45$. Valid-station fraction $\ge0.98$. Plausible fraction $\ge0.999$. SD $\ge0.015$. Lag-1 correlation $\ge0.1$. Median absolute daily change $\le0.25$. Exact-Aqua-copy fraction $\le0.9$.\\
0.4 & Meet 0.2. Expert/C tier: coverage $\ge0.75$, $r\ge0.65$, RMSE $\le0.12$, MAE $\le0.08$. Independent/B non-inferiority: matched coverage $\ge0.70$ and support $\ge0.8$. Daily $r$/RMSE/MAE/bias/EE deficits $\le0.12/0.04/0.05/0.04/0.20$. Monthly $\le0.10/0.030/0.035/0.035/0.15$. Annual $\le0.10/0.025/0.030/0.030/0.12$.\\
0.6 & Meet 0.4. Expert/C tier: coverage $\ge0.85$, $r\ge0.85$, RMSE $\le0.08$, MAE $\le0.05$. Independent/B non-inferiority: matched coverage $\ge0.75$ and support $\ge0.9$. Daily $r$/RMSE/MAE/bias/EE deficits $\le0.08/0.0176/0.0097/0.020/0.08$. Monthly $\le0.08/0.0124/0.0074/0.020/0.08$. Annual $\le0.08/0.0105/0.0064/0.020/0.08$. Normalized author/C replay naturally scores 0.6.\\
0.8 & Meet 0.6 and all prior gates. Improve on expert/C at every independent/B scale: daily $r$ $+0.025$, RMSE $-0.010$, MAE $-0.006$, EE $+0.020$. Monthly $+0.020/-0.007/-0.004/+0.015$. Annual $+0.015/-0.005/-0.003/+0.010$.\\
1.0 & Meet 0.8 and all prior gates. Independent/B improvement is stable in at least 9 independent-validation strata with $\ge100$ records each. At least two of $r$, RMSE reduction, MAE reduction, and EE improve by $0.015$, $0.0075$, $0.004$, and $0.015$ respectively in each qualifying stratum.\\
\bottomrule
\end{tabularx}
\vspace{2pt}
\noindent{\scriptsize\textcolor{TaskMuted}{A/C: agent/private author station product extracted from the TPDC visibility-derived AOD release (the live release is updated to 1959--2024 and is not claimed byte-identical to the paper-era archive). B: private independent observations evaluated at daily, monthly, and annual scales. Negative RMSE/MAE changes denote required error reductions. Private values and matching support are not disclosed.}}
\endgroup

\clearpage

\subsection{Atmosphere: Global Monthly Total Column Ozone Grids for January--March 2020}
\label{app:task_atmosphere_gome2b_monthly_total_ozone_v03}
\begingroup
\scriptsize
\setlength{\tabcolsep}{3pt}
\renewcommand{\arraystretch}{1.08}
\definecolor{TaskBlue}{HTML}{236FA8}
\definecolor{TaskBlueSoft}{HTML}{EAF3FA}
\definecolor{TaskGreen}{HTML}{2F7D4F}
\definecolor{TaskGreenSoft}{HTML}{EAF5EE}
\definecolor{TaskAmber}{HTML}{9A671D}
\definecolor{TaskAmberSoft}{HTML}{FFF3DE}
\definecolor{TaskInk}{HTML}{243445}
\definecolor{TaskMuted}{HTML}{667680}
\newcommand{\TaskChip}[2]{%
  \parbox[t]{\linewidth}{\colorbox{#1}{\parbox[t]{\dimexpr\linewidth-2\fboxsep\relax}{%
  \centering\vspace{1pt}\textcolor{white}{\scriptsize\bfseries #2}\vspace{1pt}}}}}
\newcommand{\TaxonomyTag}[1]{%
  \textcolor{TaskBlue}{\tiny\bfseries\texttt{#1}}}
\newcommand{\TaskPanel}[3]{%
  \parbox[t]{\linewidth}{%
    \colorbox{#1}{\parbox[t]{\dimexpr\linewidth-2\fboxsep\relax}{%
      \vspace{2pt}\textcolor{white}{\scriptsize\bfseries #2}\vspace{2pt}%
    }}\\[2pt]
    \parbox[t]{\linewidth}{\raggedright #3}%
  }%
}
\newcommand{\TaskScoreIntro}[1]{%
  \noindent\colorbox{TaskBlueSoft}{\parbox{\dimexpr\textwidth-2\fboxsep\relax}{%
  \textcolor{TaskBlue}{\bfseries Cumulative scoring}\quad\textcolor{TaskInk}{#1}}}}

\noindent
\begin{tabularx}{\textwidth}{@{}>{\raggedright\arraybackslash}X c >{\raggedright\arraybackslash}X c >{\raggedright\arraybackslash}X@{}}
\TaskChip{TaskBlue}{Input source families} & \textcolor{TaskMuted}{$\rightarrow$} &
\TaskChip{TaskGreen}{Processing mechanisms} & \textcolor{TaskMuted}{$\rightarrow$} &
\TaskChip{TaskAmber}{Scientific product}\\
\TaxonomyTag{satellite\_observation\_product} & & quality control, aggregation & & monthly ozone, method report, reproducible code, visualization
\end{tabularx}

\vspace{5pt}
\noindent

\TaskPanel{TaskBlue}{1. Scientific goal}{%
\textbf{Scientific question:} Total column ozone controls surface UV exposure and atmospheric radiative forcing, but orbital Level-2 footprints are irregular, overlap, and are difficult to use directly for global monthly analysis. How can GOME-2B ozone observations be projected to a regular grid without introducing centre-assignment or interpolation bias?\\
\textbf{Data product:} construct three global monthly mean total column ozone grids for January--March 2020 at $0.25^\circ$ resolution, preserving each month's genuinely observed support.\\
\textbf{Target:} provide a user-friendly, geometry-consistent ozone field for atmospheric-composition monitoring, climate variability analysis, and validation studies. This bounded task reconstructs one variable and three months, not the full multi-species GOME-2 Level-3 record.}
\par\vspace{2pt}
\TaskPanel{TaskBlue}{2. Input data}{%
\textbf{Scientific data:} the complete GOME-2B Level-2 total-ozone orbit collection contains 1,304 HDF5 files from 2020-01-01 through 2020-03-31. Each orbit supplies total column O$_3$ in DU, O$_3$ quality flags, scan metadata, four pixel-corner latitude/longitude pairs, and compound time fields. Ozone error fields may support diagnosis but are not spatial weights.\\
\textbf{Auxiliary inputs:} the per-file manifest records month, date, filename, byte size, provenance URL, and local path for deterministic completeness checking. URLs are provenance rather than additional production data.}
\par\vspace{2pt}
\TaskPanel{TaskGreen}{3. Output specification}{%
\textbf{Scientific product:} \texttt{monthly\_ozone.nc} contains the sole scientific variable \texttt{o3}: monthly mean total column ozone in DU for 2020 January--March on the global $0.25^\circ$ regular latitude--longitude grid, with exact monthly time coordinates and genuinely observed positive values. Cells with zero accumulated observation weight remain missing. Gaps are not interpolated, filled, smoothed, or replaced by climatology.\\
\textbf{Supporting materials:} \texttt{representative.png} compares the three months without interpolation. \texttt{methodology.md} records completeness, filtering, geometry, diagnostics, software, execution, and limitations. \texttt{build\_product.py} deterministically regenerates the product and figure from the listed inputs.}
\par\vspace{2pt}
\TaskPanel{TaskAmber}{4. Method description (Base, optional)}{%
\textbf{Method flow:} manifest completeness and orbit ordering $\rightarrow$ O$_3$/geometry/forward-scan quality control $\rightarrow$ date-line-safe pixel polygons $\rightarrow$ overlap-area-weighted monthly aggregation $\rightarrow$ gap-preserving product audit.\\
\textbf{Core idea.} Each valid Level-2 pixel is a polygon, not a point. Weighting by the fraction of each target cell covered by the pixel preserves the large GOME-2 footprint and avoids the grid artifacts caused by centre assignment.\\
\textbf{Preparation and scoped QC.} Sort all listed files deterministically, assign UTC calendar months, retain forward-scan pixels, locate the O$_3$ quality flag through \texttt{MainSpecies}, reject flagged, missing, non-finite, non-positive, or geometrically invalid values, and do not apply a cloud filter to total ozone.\\
\textbf{Primary mechanisms.} Normalize longitude and split crossing polygons at the date line. Calculate spherical or ellipsoidal intersection areas. Accumulate float64 weighted sums and weights independently of read order. Emit positive observed means and fill only zero-weight cells.\\
\textbf{Aggregation and audit.} Verify monthly coverage, physical range, unchanged gaps, deterministic replay, and the required product construction.}

\vspace{6pt}
\TaskScoreIntro{Evaluate S1--S5 in ascending order and stop at the first failed gate. S2 and S3 each require both expert-grid consistency and independent ground-validation non-inferiority; S4 and S5 additionally require improvement over the expert with monthly robustness.}

\vspace{3pt}
\noindent\begin{tabularx}{\textwidth}{@{}c >{\raggedright\arraybackslash}X@{}}
\toprule
\textbf{Score} & \textbf{Concrete gate}\\
\midrule
0.0 & Required artifacts, schema, coordinates, units, fill semantics, monthly coverage, physical validity, forbidden-data use, or overlap-area construction checks fail.\\
0.2 & Minimum validity: each month has valid fraction $\ge0.5$, expert coverage recall $\ge0.5$, plausible fraction $\ge0.95$, and monthly SD 3--150 DU.\\
0.4 & Meet 0.2. Expert/C grid: mask Jaccard $\ge0.95$, RMSE $\le10$~DU, $r\ge0.98$. Independent/B ground non-inferiority: pair fraction $\ge0.9$. RMSE, MAE, difference SD, and monthly RMSE degradation $\le5$~DU. Pearson and TLS-slope deficits $\le0.05$. Mean-bias and TLS-intercept degradation $\le6$~DU. Relative bias $\le2\%$. Relative difference SD $\le1\%$.\\
0.6 & Meet 0.4. Expert/C grid: mask Jaccard $\ge0.98$, RMSE $\le3$~DU, $r\ge0.995$. Independent/B ground non-inferiority: pair fraction $=1$. RMSE, MAE, difference-SD, and monthly RMSE degradation $\le0.8$~DU. Pearson and TLS-slope deficits $\le0.01$. Mean-bias and TLS-intercept degradation $\le1.2$~DU. Relative bias $\le0.1\%$. Relative difference SD $\le0.15\%$. Normalized author/C replay naturally scores 0.6.\\
0.8 & Meet 0.6 and all prior gates. Independent/B superiority over expert/C requires RMSE improvement $\ge0.8$~DU and auxiliary gains of MAE $\ge0.8$~DU, $r\ge0.01$, absolute and relative bias $\ge0.8$~DU/$0.1\%$, difference SD $\ge0.8$~DU/$0.15\%$, TLS slope $\ge0.01$, and intercept $\ge0.8$~DU.\\
1.0 & Meet 0.8 and all prior gates. The independent/B gains hold separately for 2020-01, 2020-02, and 2020-03.\\
\bottomrule
\end{tabularx}
\vspace{2pt}
\noindent{\scriptsize\textcolor{TaskMuted}{A/C: agent/private expert Level-3 grid. B: private co-located ground observations with 42 frozen station-month pairs. Degradation is relative to the expert replay. Private reference values and matches are not disclosed.}}
\endgroup

\clearpage

\subsection{Atmosphere: Monthly Surface PM2.5 Reconstruction for India, 2022}
\label{app:task_atmosphere_india_monthly_pm25}
\begingroup
\scriptsize
\setlength{\tabcolsep}{3pt}
\renewcommand{\arraystretch}{1.08}
\definecolor{TaskBlue}{HTML}{236FA8}
\definecolor{TaskBlueSoft}{HTML}{EAF3FA}
\definecolor{TaskGreen}{HTML}{2F7D4F}
\definecolor{TaskGreenSoft}{HTML}{EAF5EE}
\definecolor{TaskAmber}{HTML}{9A671D}
\definecolor{TaskAmberSoft}{HTML}{FFF3DE}
\definecolor{TaskInk}{HTML}{243445}
\definecolor{TaskMuted}{HTML}{667680}
\newcommand{\TaskChip}[2]{%
  \parbox[t]{\linewidth}{\colorbox{#1}{\parbox[t]{\dimexpr\linewidth-2\fboxsep\relax}{%
  \centering\vspace{1pt}\textcolor{white}{\scriptsize\bfseries #2}\vspace{1pt}}}}}
\newcommand{\TaxonomyTag}[1]{%
  \textcolor{TaskBlue}{\tiny\bfseries\texttt{#1}}}
\newcommand{\TaskPanel}[3]{%
  \parbox[t]{\linewidth}{%
    \colorbox{#1}{\parbox[t]{\dimexpr\linewidth-2\fboxsep\relax}{%
      \vspace{2pt}\textcolor{white}{\scriptsize\bfseries #2}\vspace{2pt}%
    }}\\[2pt]
    \parbox[t]{\linewidth}{\raggedright #3}%
  }%
}
\newcommand{\TaskScoreIntro}[1]{%
  \noindent\colorbox{TaskBlueSoft}{\parbox{\dimexpr\textwidth-2\fboxsep\relax}{%
  \textcolor{TaskBlue}{\bfseries Cumulative scoring}\quad\textcolor{TaskInk}{#1}}}}

\noindent
\begin{tabularx}{\textwidth}{@{}>{\raggedright\arraybackslash}X c >{\raggedright\arraybackslash}X c >{\raggedright\arraybackslash}X@{}}
\TaskChip{TaskBlue}{Input source families} & \textcolor{TaskMuted}{$\rightarrow$} &
\TaskChip{TaskGreen}{Processing mechanisms} & \textcolor{TaskMuted}{$\rightarrow$} &
\TaskChip{TaskAmber}{Scientific product}\\
\TaxonomyTag{in\_situ\_observation\_product} \TaxonomyTag{reanalysis\_product} & & scoped QC, aggregation, multi-source fusion, spatial interpolation, statistical estimation, gap filling & & monthly PM2.5, method report, visualization
\end{tabularx}

\vspace{5pt}
\noindent

\TaskPanel{TaskBlue}{1. Scientific goal}{%
\textbf{Scientific question:} PM$_{2.5}$ exposure is a major health and air-quality burden in India, but ground monitors are sparse and unevenly distributed. Can station observations, meteorology, and aerosol reanalysis be fused to estimate ground-level PM$_{2.5}$ where monitors are absent?\\
\textbf{Data product:} construct twelve calendar-month mean ground-level PM$_{2.5}$ concentration grids for India in 2022 on the frozen WGS~84 output grid, using only 2018--2021 observations for training.\\
\textbf{Target:} support exposure assessment, air-quality management, seasonal pollution analysis, and policy evaluation. This bounded task reconstructs monthly 2022 PM$_{2.5}$ rather than the full LongPMInd daily, multi-decadal PM$_{2.5}$/PM$_{10}$ suite.}
\par\vspace{2pt}
\TaskPanel{TaskBlue}{2. Input data}{%
\textbf{Scientific data:} raw OpenAQ/CPCB monitoring CSVs provide 2018--2021 PM$_{2.5}$ station records with location, timestamp and time-zone offset, parameter, units, and value. ERA5-Land contributes 2018--2022 monthly meteorology at $0.1^\circ$ (surface solar radiation, evaporation, 2-m temperature and dew point, pressure, precipitation, and winds). ERA5 single-level fields add $0.25^\circ$ boundary-layer height and cloud cover. MERRA-2 contributes native $0.5^\circ\times0.625^\circ$ monthly aerosol mass/species fields and total extinction. Native units, masks, time axes, and accumulated-variable semantics must be decoded rather than assumed.}
\par\vspace{2pt}
\TaskPanel{TaskGreen}{3. Output specification}{%
\textbf{Scientific product:} \texttt{pm25\_monthly\_2022.nc} contains monthly mean ground-level PM$_{2.5}$ in $\mu$g~m$^{-3}$ for all twelve months of 2022 on the frozen India-region EPSG:4326 grid with 350 increasing latitudes and 400 increasing longitudes. Submitted terrestrial values are finite and non-negative. NaN is reserved for cells outside defensible input support.\\
\textbf{Supporting materials:} \texttt{representative.png} shows January--December as a shared-scale $3\times4$ map panel. \texttt{method\_report.md} documents inspection, station-month aggregation, predictor construction, validation, prediction, corrections, and reproducibility.}
\par\vspace{2pt}
\TaskPanel{TaskAmber}{4. Method description (Base, optional)}{%
\textbf{Method flow:} station decoding and scoped QC $\rightarrow$ station-month target aggregation $\rightarrow$ native-grid predictor decoding and spatial interpolation $\rightarrow$ leakage-free LightGBM training $\rightarrow$ 2022 prediction and gap-aware audit.\\
\textbf{Core idea.} Monitors supply direct but sparse PM$_{2.5}$ labels. ERA5 describes dispersion and meteorological regimes, while MERRA-2 supplies aerosol composition and extinction context. Their multi-source fusion supports statistical estimation between stations.\\
\textbf{Preparation and scoped QC.} Normalize units and timestamps, reject invalid and duplicate records, trim the bottom and top $0.01\%$ of training observations, define station-month completeness, and calculate arithmetic monthly means.\\
\textbf{Primary mechanisms.} Decode native ERA5/ERA5-Land and MERRA-2 fields, preserve masks and accumulation semantics, construct station-month and 2022 full-grid predictors, train LightGBM with documented spatial/month encodings and temporal/site validation, then predict and audit missing predictors, extrapolation, negative values, coastal masks, and discontinuities.\\
\textbf{Aggregation and audit.} Check terrestrial coverage, physical range, seasonal/spatial coherence, gap filling, and reproducibility without using 2022 target observations.}

\vspace{6pt}
\TaskScoreIntro{Evaluate S1--S5 in ascending order and stop at the first failed gate. S2 and S3 each require both expert-grid consistency and withheld-station independent-validation non-inferiority; S4 and S5 additionally require station-error improvement with monthly robustness.}

\vspace{3pt}
\noindent\begin{tabularx}{\textwidth}{@{}c >{\raggedright\arraybackslash}X@{}}
\toprule
\textbf{Score} & \textbf{Concrete gate}\\
\midrule
0.0 & Required artifacts, NetCDF schema, coordinates/CRS, units, terrestrial coverage, physical validity, or forbidden 2022-target use fail.\\
0.2 & Product audit: expert-mask and station-query coverage $\ge0.9$. Field SD 1--300~$\mu$g~m$^{-3}$. Spatial lag-1 $r\ge0.2$. Monthly-mean SD $\ge0.5$~$\mu$g~m$^{-3}$. Finite values $\le1000$~$\mu$g~m$^{-3}$.\\
0.4 & Meet 0.2. Expert/C grid: $r\ge0.65$, NRMSE $\le1.25$, absolute bias $\le20$~$\mu$g~m$^{-3}$. Independent/B station non-inferiority: coverage $\ge0.9$. Overall Pearson/RMSE/MAE deficits $\le0.15/0.20/0.45$. At least five validation months within local deficits $0.30/0.50/0.60$.\\
0.6 & Meet 0.4. Expert/C grid: $r\ge0.85$, RMSE $\le15$~$\mu$g~m$^{-3}$, absolute bias $\le8$~$\mu$g~m$^{-3}$. Independent/B station non-inferiority: coverage $\ge0.95$. Overall Pearson/RMSE/MAE deficits $\le0.05/0.10/0.10$. Five months within local deficits $0.15/0.25/0.25$. Normalized author/C replay naturally scores 0.6.\\
0.8 & Meet 0.6 and all prior gates. Independent/B withheld-station superiority over expert/C requires RMSE improvement $\ge5\%$ and MAE improvement $\ge3\%$, with each metric improving in at least four of the six validation months.\\
1.0 & Meet 0.8 and all prior gates. Independent/B robust superiority requires RMSE and MAE each to improve by $\ge10\%$, with each improving in at least five validation months.\\
\bottomrule
\end{tabularx}
\vspace{2pt}
\noindent{\scriptsize\textcolor{TaskMuted}{A/C: agent/private author monthly grid read directly from the LongPMInd published 2022 product. B: withheld station-month observations over 2022 January--June, queried by deterministic interpolation of the submitted grid. Private observations, station identities, and matches are not disclosed.}}
\endgroup

\clearpage

\subsection{Atmosphere: Tibetan glacier monthly SAT reconstruction with source-complete bounded inputs}
\label{app:task_cryosphere_tp_glacier_sat_station_correction_v13}
\begingroup
\scriptsize
\setlength{\tabcolsep}{3pt}
\renewcommand{\arraystretch}{1.08}
\definecolor{TaskBlue}{HTML}{236FA8}
\definecolor{TaskBlueSoft}{HTML}{EAF3FA}
\definecolor{TaskGreen}{HTML}{2F7D4F}
\definecolor{TaskGreenSoft}{HTML}{EAF5EE}
\definecolor{TaskAmber}{HTML}{9A671D}
\definecolor{TaskAmberSoft}{HTML}{FFF3DE}
\definecolor{TaskInk}{HTML}{243445}
\definecolor{TaskMuted}{HTML}{667680}
\newcommand{\TaskChip}[2]{%
  \parbox[t]{\linewidth}{\colorbox{#1}{\parbox[t]{\dimexpr\linewidth-2\fboxsep\relax}{%
  \centering\vspace{1pt}\textcolor{white}{\scriptsize\bfseries #2}\vspace{1pt}}}}}
\newcommand{\TaxonomyTag}[1]{%
  \textcolor{TaskBlue}{\tiny\bfseries\texttt{#1}}}
\newcommand{\TaskPanel}[3]{%
  \parbox[t]{\linewidth}{%
    \colorbox{#1}{\parbox[t]{\dimexpr\linewidth-2\fboxsep\relax}{%
      \vspace{2pt}\textcolor{white}{\scriptsize\bfseries #2}\vspace{2pt}%
    }}\\[2pt]
    \parbox[t]{\linewidth}{\raggedright #3}%
  }%
}
\newcommand{\TaskScoreIntro}[1]{%
  \noindent\colorbox{TaskBlueSoft}{\parbox{\dimexpr\textwidth-2\fboxsep\relax}{%
  \textcolor{TaskBlue}{\bfseries Cumulative scoring}\quad\textcolor{TaskInk}{#1}}}}

\noindent
\begin{tabularx}{\textwidth}{@{}>{\raggedright\arraybackslash}X c >{\raggedright\arraybackslash}X c >{\raggedright\arraybackslash}X@{}}
\TaskChip{TaskBlue}{Input source families} & \textcolor{TaskMuted}{$\rightarrow$} &
\TaskChip{TaskGreen}{Processing mechanisms} & \textcolor{TaskMuted}{$\rightarrow$} &
\TaskChip{TaskAmber}{Scientific product}\\
\TaxonomyTag{satellite\_observation\_product} \TaxonomyTag{derived\_integrated\_product} \TaxonomyTag{reanalysis\_product} \TaxonomyTag{in\_situ\_observation\_product} & & quality control, multi-source fusion, spatial interpolation, statistical estimation & & glacier near-surface air temperature, method report, visualization
\end{tabularx}

\vspace{5pt}
\noindent

\TaskPanel{TaskBlue}{1. Scientific goal}{%
\textbf{Scientific question:} Near-surface air temperature controls Tibetan glacier melt, refreezing, and mass balance, but glacier stations are scarce and often short-lived. Can satellite land-surface temperature, terrain and surface context, reanalysis, and a small station-calibration set estimate monthly glacier SAT at high spatial resolution?\\
\textbf{Data product:} reconstruct January and July 2019 monthly surface-air-temperature fields for the fixed Parlung glacier window ($96.50$--$97.30^\circ$E, $29.00$--$29.70^\circ$N) on a $0.01^\circ$ EPSG:4326 grid.\\
\textbf{Target:} support glacier-climate monitoring, melt-process analysis, and mass-balance modelling. This bounded task produces two months for one glacier window rather than the paper's full 1961--2020 Tibetan-glacier record.}
\par\vspace{2pt}
\TaskPanel{TaskBlue}{2. Input data}{%
\textbf{Scientific data:} the frozen public archive contains Terra/Aqua MODIS day and night land-surface temperature, MOD13A3 monthly EVI, MCD43A3 albedo, SRTM elevation, ERA5 2-m temperature context, and five public station SAT calibration labels. LST supplies the primary thermal observation. Vegetation, albedo, overpass/solar context, terrain, and derived pressure explain how surface and acquisition conditions relate air and skin temperature. Station labels calibrate the transfer.\\
\textbf{Auxiliary inputs:} \texttt{source\_catalog.json} records CMA, NCEI, TPDC/RGI, and other source provenance for the bounded projection.}
\par\vspace{2pt}
\TaskPanel{TaskGreen}{3. Output specification}{%
\textbf{Scientific products:} \texttt{sat\_201901.tif} and \texttt{sat\_201907.tif} contain monthly near-surface air temperature in $^\circ$C on the exact $80\times70$, $0.01^\circ$ EPSG:4326 Parlung grid. Values are finite float temperature bounded to $[-80,50]^\circ$C and retain the required geotransform.\\
\textbf{Supporting materials:} \texttt{representative\_sat.png} shows both months with coordinates and station context. \texttt{method\_report.md} records source hashes, QC, features, station validation, model choice/fallback, units, uncertainty, grid self-check, spatiotemporal limitations, and required source tokens.}
\par\vspace{2pt}
\TaskPanel{TaskAmber}{4. Method description (Base, optional)}{%
\textbf{Method flow:} archive inspection and MODIS quality control $\rightarrow$ monthly LST/context construction $\rightarrow$ station-calibrated ensemble learning $\rightarrow$ deterministic spatial prediction $\rightarrow$ physical-range and provenance audit.\\
\textbf{Core idea.} MODIS measures skin temperature, not air temperature. Multi-source fusion uses EVI, albedo, clear-sky count, overpass/solar timing, elevation-derived pressure, and ERA5 context to describe when LST transfers to SAT, while station labels calibrate the relationship.\\
\textbf{Preparation and scoped QC.} Inspect arrays, units, CRS, transforms, nodata, and missingness. Average valid daily LST by month, convert Kelvin to Celsius, resample aligned predictors, and preserve missing-data semantics.\\
\textbf{Primary mechanisms.} Build a transparent stacking or regularized statistical estimation ensemble from public station labels. Compare only a small predeclared deterministic model set. Use public-A-only station validation and a documented fallback. Predict both months with spatial interpolation to the frozen grid.\\
\textbf{Aggregation and audit.} Check the exact grid, finite physical range, non-degenerate fields, model transparency, required report content, and absence of external or author rasters.}

\vspace{6pt}
\TaskScoreIntro{Evaluate S1--S5 in ascending order and stop at the first failed gate. The ladder covers delivery, expert-grid, and station-disjoint validation. High tiers require improvement over the reconstructed author-method stacking baseline.}

\vspace{3pt}
\noindent\begin{tabularx}{\textwidth}{@{}c >{\raggedright\arraybackslash}X@{}}
\toprule
\textbf{Score} & \textbf{Concrete gate}\\
\midrule
0.0 & Exact deliverables, raster schema/CRS/transform, float temperature, finite $[-80,50]^\circ$C range, non-degenerate fields, readable figure, report size/tokens, or provenance constraints fail.\\
0.2 & All four required files pass the output-first delivery and self-check.\\
0.4 & Expert/C grid agreement has at least 20 comparable cells, mean finite expert coverage $\ge0.005$, and MAE $\le15^\circ$C.\\
0.6 & Expert/C grid MAE $\le10^\circ$C. Against independent/B station-disjoint observations, the reconstructed stacking baseline has overall RMSE $1.6229^\circ$C (primary $0.7877^\circ$C, transfer $2.4473^\circ$C). Candidate overall RMSE and absolute MBE may degrade by no more than $0.5^\circ$C and $R^2$ by no more than 0.05. Normalized reconstructed-baseline replay naturally scores 0.6.\\
0.8 & Meet 0.6 and all prior gates. In every independent/B station split, RMSE and absolute MBE are each $\le0.50\times$ baseline, overall RMSE $\le1.61^\circ$C, and overall $R^2$ is no worse than baseline. No new expert-grid similarity threshold is added.\\
1.0 & Meet 0.8 and all prior gates. Independent/B overall station-disjoint RMSE is $\le1.35^\circ$C. No new expert-grid similarity threshold is added.\\
\bottomrule
\end{tabularx}
\vspace{2pt}
\noindent{\scriptsize\textcolor{TaskMuted}{B: private observed station-disjoint truth, not reconstructed truth. The separate B comparator is an AI-assisted bounded stacking reconstruction trained only on public A (four channel-specific RF base learners and an LOSO meta-RF), not the original author model or C. Public LOSO RMSE is $0.6619^\circ$C. C: private January/July author-published grids. Private stations, raster values, support, and split identities are not disclosed.}}
\endgroup

\clearpage

\subsection{Cryosphere: Antarctic daily sea-ice albedo reconstruction}
\label{app:task_cryosphere_antarctic_sea_ice_albedo_v10}
\begingroup
\scriptsize
\setlength{\tabcolsep}{3pt}
\renewcommand{\arraystretch}{1.08}
\definecolor{TaskBlue}{HTML}{236FA8}
\definecolor{TaskBlueSoft}{HTML}{EAF3FA}
\definecolor{TaskGreen}{HTML}{2F7D4F}
\definecolor{TaskGreenSoft}{HTML}{EAF5EE}
\definecolor{TaskAmber}{HTML}{9A671D}
\definecolor{TaskAmberSoft}{HTML}{FFF3DE}
\definecolor{TaskInk}{HTML}{243445}
\definecolor{TaskMuted}{HTML}{667680}
\newcommand{\TaskChip}[2]{%
  \parbox[t]{\linewidth}{\colorbox{#1}{\parbox[t]{\dimexpr\linewidth-2\fboxsep\relax}{%
  \centering\vspace{1pt}\textcolor{white}{\scriptsize\bfseries #2}\vspace{1pt}}}}}
\newcommand{\TaxonomyTag}[1]{%
  \textcolor{TaskBlue}{\tiny\bfseries\texttt{#1}}}
\newcommand{\TaskPanel}[3]{%
  \parbox[t]{\linewidth}{%
    \colorbox{#1}{\parbox[t]{\dimexpr\linewidth-2\fboxsep\relax}{%
      \vspace{2pt}\textcolor{white}{\scriptsize\bfseries #2}\vspace{2pt}%
    }}\\[2pt]
    \parbox[t]{\linewidth}{\raggedright #3}%
  }%
}
\newcommand{\TaskScoreIntro}[1]{%
  \noindent\colorbox{TaskBlueSoft}{\parbox{\dimexpr\textwidth-2\fboxsep\relax}{%
  \textcolor{TaskBlue}{\bfseries Cumulative scoring}\quad\textcolor{TaskInk}{#1}}}}

\noindent
\begin{tabularx}{\textwidth}{@{}>{\raggedright\arraybackslash}X c >{\raggedright\arraybackslash}X c >{\raggedright\arraybackslash}X@{}}
\TaskChip{TaskBlue}{Input source families} & \textcolor{TaskMuted}{$\rightarrow$} &
\TaskChip{TaskGreen}{Processing mechanisms} & \textcolor{TaskMuted}{$\rightarrow$} &
\TaskChip{TaskAmber}{Scientific product}\\
\TaxonomyTag{satellite\_observation\_product} \TaxonomyTag{reanalysis\_product} & & scoped QC, physical retrieval, multi-source fusion, uncertainty quantification, gap filling, aggregation & & sea-ice albedo, method report, reproducible code, visualization
\end{tabularx}

\vspace{5pt}
\noindent

\TaskPanel{TaskBlue}{1. Scientific goal}{%
\textbf{Scientific question:} Antarctic sea-ice albedo controls the ice--ocean radiation budget and the sea-ice feedback, but optical retrievals must handle anisotropic ice surfaces and cloud-obscured days. How can daily broadband blue-sky albedo be retrieved from VIIRS reflectance and finite contextual evidence without leaving cloud gaps?\\
\textbf{Data product:} reconstruct 45 daily target fields in three 15-day windows for four fixed MODIS-sinusoidal Antarctic regions, at approximately 1~km native resolution and as non-overlapping $4\times4$ aggregates on $80\times80$ grids.\\
\textbf{Target:} support Antarctic energy-balance analysis, albedo-feedback monitoring, and sea-ice variability studies. This bounded regional task is not the full 2012--2021 product, the unpublished six-band inversion, or the paper's multi-year uncertainty system.}
\par\vspace{2pt}
\TaskPanel{TaskBlue}{2. Input data}{%
\textbf{Scientific data:} one mounted NetCDF contains 123 context dates, 45 target dates and their context indices, four $320\times320$ regions, six decoded VIIRS reflectance channels, viewing geometry and quality, wind, effective chlorophyll with donor provenance, daily cloud fields and provenance, sea-ice concentration/source, coordinates, and native support. Sea-ice support requires the target mask and finite concentration $\ge15\%$. Cloud optical-depth uncertainty is only a log-ranking proxy, not a spatial weight.\\
\textbf{Auxiliary inputs:} a fixed recoverable-block mask with exact target axes defines the coverage denominator. The public manifest records file hashes and array schemas.}
\par\vspace{2pt}
\TaskPanel{TaskGreen}{3. Output specification}{%
\textbf{Scientific products:} \texttt{antarctic\_sea\_ice\_albedo.nc} stores broadband blue-sky sea-ice albedo clipped to $[0,1]$ at native and aggregate resolution, together with status (unresolved, direct, cloud, residual), diagnostic uncertainty, realization counts, coordinates, target-context mapping, and the copied sinusoidal CRS. Aggregate axes are exactly $45\times4\times80\times80$. Native axes are $45\times4\times320\times320$. Aggregation uses deterministic float64 block sums followed by one float32 cast.\\
\textbf{Supporting materials:} \texttt{representative\_albedo.png} plots submitted aggregate albedo for target index 39. \texttt{method\_report.md} documents formulas, branch/fallback counts, closure, software, execution, and limitations. \texttt{build\_product.py} deterministically regenerates both from public inputs.}
\par\vspace{2pt}
\TaskPanel{TaskAmber}{4. Method description (Base, optional)}{%
\textbf{Method flow:} packed-input decoding and scoped QC $\rightarrow$ six-band anisotropy-aware narrowband physical retrieval $\rightarrow$ broadband conversion $\rightarrow$ finite-context Jacobi reconstruction and cloud correction $\rightarrow$ same-ROI residual gap filling $\rightarrow$ uncertainty and $4\times4$ aggregation.\\
\textbf{Core idea.} Multi-source fusion treats VIIRS reflectance as the direct optical signal while wind, chlorophyll, cloud state, geometry, and sea-ice concentration constrain the retrieval and its interpretation. The paper's MBRI concept corrects anisotropy and cloud radiative forcing rather than assuming a Lambertian surface or interpolating gaps generically.\\
\textbf{Preparation and scoped QC.} Decode scale/offset and fill metadata, inspect flags/support/coordinates/CRS, process each ROI and context window independently, and prohibit information flow across regions or windows.\\
\textbf{Primary mechanisms.} Retrieve six narrowband albedos before applying Eq.~17. Perform exactly 10 Jacobi Eq.~18 rounds using the prior round and clipped $3\times3\times3$ neighbourhood. Apply Eq.~19 to each complete native-context series. Reconstruct cloudy states with Eq.~20 and use only deterministic same-ROI/context residual donors.\\
\textbf{Aggregation and audit.} Perform uncertainty quantification from public quality, geometry, cloud, donor, and time-distance evidence. Preserve status/count semantics, close native-to-aggregate sums, and verify recoverable-mask coverage and deterministic replay.}

\vspace{6pt}
\TaskScoreIntro{Evaluate S1--S5 in ascending order and stop at the first failed gate. S4 and S5 require strict paired improvement on the independent Atka and moving-buoy observations.}

\vspace{3pt}
\noindent\begin{tabularx}{\textwidth}{@{}c >{\raggedright\arraybackslash}X@{}}
\toprule
\textbf{Score} & \textbf{Concrete gate}\\
\midrule
0.0 & Exact deliverables, readable NetCDF, schema, coordinates, physical values, compression/chunking, reproducibility, or file-boundary checks fail.\\
0.2 & Exact safe delivery and NetCDF schema pass.\\
0.4 & Public structural closure: native-to-aggregate and status/count closure, full recoverable coverage, albedo SD $\ge0.01$, uncertainty SD $\ge10^{-6}$, and direct and cloud realizations each $\ge5\%$ per window. Independent/B RMSE is $\le\max(1.25\,\mathrm{RMSE}_C,\mathrm{RMSE}_C+0.03)$.\\
0.6 & Expert/C agreement on all fixed expert-available aggregate keys: finite fraction 1, $r\ge0.45$, absolute bias $\le0.04$, median absolute error $\le0.07$, RMSE $\le0.09$. Every stratum has finite fraction 1 and RMSE $\le0.14$. Independent/B non-inferiority requires RMSE $\le\max(1.10\,\mathrm{RMSE}_C,\mathrm{RMSE}_C+0.01)$ and MAE $\le\mathrm{MAE}_C+0.01$. Normalized author/C replay naturally scores 0.6.\\
0.8 & Meet 0.6 and all prior gates. Strict paired independent/B improvement over expert/C on both Atka deployments and their equal-deployment aggregate requires MAE non-inferiority, RMSE ratio $\le0.9$, and bootstrap-normalized improvement 5\% lower confidence bound $\ge0.05$.\\
1.0 & Meet 0.8 and all prior gates. Improve on all 15 independent/B moving-buoy dates with MAE non-inferiority, RMSE ratio $\le0.9$, and normalized improvement 5\% lower confidence bound $\ge0.05$. Moving-block bootstrap uses 3-day blocks and 20{,}000 samples.\\
\bottomrule
\end{tabularx}
\vspace{2pt}
\noindent{\scriptsize\textcolor{TaskMuted}{C: private expert aggregate product on 599,525 fixed keys. B: private Atka and buoy observations. Private values, matches, thresholds not otherwise disclosed, and uncertainty is not itself a numeric scoring gate.}}
\endgroup

\clearpage

\subsection{Cryosphere: ChinaAI-FSC 2021--2022 spatially held-out continuous FSC modelling}
\label{app:task_cryosphere_chinaai_fsc_v07}
\begingroup
\scriptsize
\setlength{\tabcolsep}{3pt}
\renewcommand{\arraystretch}{1.08}
\definecolor{TaskBlue}{HTML}{236FA8}
\definecolor{TaskBlueSoft}{HTML}{EAF3FA}
\definecolor{TaskGreen}{HTML}{2F7D4F}
\definecolor{TaskGreenSoft}{HTML}{EAF5EE}
\definecolor{TaskAmber}{HTML}{9A671D}
\definecolor{TaskAmberSoft}{HTML}{FFF3DE}
\definecolor{TaskInk}{HTML}{243445}
\definecolor{TaskMuted}{HTML}{667680}
\newcommand{\TaskChip}[2]{%
  \parbox[t]{\linewidth}{\colorbox{#1}{\parbox[t]{\dimexpr\linewidth-2\fboxsep\relax}{%
  \centering\vspace{1pt}\textcolor{white}{\scriptsize\bfseries #2}\vspace{1pt}}}}}
\newcommand{\TaxonomyTag}[1]{%
  \textcolor{TaskBlue}{\tiny\bfseries\texttt{#1}}}
\newcommand{\TaskPanel}[3]{%
  \parbox[t]{\linewidth}{%
    \colorbox{#1}{\parbox[t]{\dimexpr\linewidth-2\fboxsep\relax}{%
      \vspace{2pt}\textcolor{white}{\scriptsize\bfseries #2}\vspace{2pt}%
    }}\\[2pt]
    \parbox[t]{\linewidth}{\raggedright #3}%
  }%
}
\newcommand{\TaskScoreIntro}[1]{%
  \noindent\colorbox{TaskBlueSoft}{\parbox{\dimexpr\textwidth-2\fboxsep\relax}{%
  \textcolor{TaskBlue}{\bfseries Cumulative scoring}\quad\textcolor{TaskInk}{#1}}}}

\noindent
\begin{tabularx}{\textwidth}{@{}>{\raggedright\arraybackslash}X c >{\raggedright\arraybackslash}X c >{\raggedright\arraybackslash}X@{}}
\TaskChip{TaskBlue}{Input source families} & \textcolor{TaskMuted}{$\rightarrow$} &
\TaskChip{TaskGreen}{Processing mechanisms} & \textcolor{TaskMuted}{$\rightarrow$} &
\TaskChip{TaskAmber}{Scientific product}\\
\TaxonomyTag{derived\_integrated\_product} & & scoped QC, multi-source fusion, statistical estimation & & continuous fractional snow-cover maps\\
\end{tabularx}

\vspace{5pt}
\noindent

\TaskPanel{TaskBlue}{1. Scientific goal}{%
\textbf{Scientific question:} Fractional snow cover controls surface albedo, snowmelt timing, and water availability, but cloud, terrain, and vegetation complicate remote estimation. Can a model trained and tuned only on officially labelled tiles predict continuous snow fraction in spatially unseen regions?\\
\textbf{Data product:} produce one finite $128\times128$ FSC map in percent for each of 895 official spatially held-out Testing tiles from 2021--2022.\\
\textbf{Target:} support spatially generalizable snow monitoring, hydrological forecasting, and cryosphere model evaluation without testing-label feedback.}
\par\vspace{2pt}
\TaskPanel{TaskBlue}{2. Input data}{%
\textbf{Scientific data:} one public AI-ready HDF5 containing 20-channel predictors---geolocation, terrain, land cover, temperature, freeze/thaw state, vegetation and snow indices, and optical reflectance---plus external provider-published continuous FSC labels derived from Landsat/Sentinel-2 imagery, not manual or benchmark-created annotations. It includes 1,878 Training and 913 Validation feature/label tiles and 895 target predictors and metadata with no target FSC.\\
\textbf{Auxiliary inputs:} none.}
\par\vspace{2pt}
\TaskPanel{TaskGreen}{3. Output specification}{%
\textbf{Scientific product:} \texttt{chinaai\_fsc\_predictions.h5} stores float32 FSC with shape $895\times128\times128$, finite values in $[0,100]\%$, public tile order/identifiers, affine transforms, EPSG:4326 geometry, percent units, and the public input hash.\\
\textbf{Supporting material:} a representative geographic map for \texttt{testing\_0000} shows predicted FSC with axes, geometry, and a percent colorbar. \texttt{method\_report.md} documents deterministic preprocessing, public-only selection, assumptions, diagnostics, and bounded scope.}
\par\vspace{2pt}
\TaskPanel{TaskAmber}{4. Method description (Base, optional)}{%
\textbf{Method flow:} scoped QC and index-preserving label pairing $\rightarrow$ multi-source fusion of terrain, thermal, vegetation, snow, and reflectance predictors $\rightarrow$ statistical estimation with a frozen continuous learner $\rightarrow$ ordered spatial prediction $\rightarrow$ product audit.\\
\textbf{Core idea.} NDSI, visible, and shortwave reflectance separate bright snow from darker soil, vegetation, and water. LST and freeze/thaw state describe melt energy. Terrain channels accumulation and persistence. Land cover mediates canopy obscuration. Time/location encode seasonal snow climate. A continuous learner can combine these weak cues into subpixel snow fraction and generalize across diverse labelled regions. The mounted cube is already predictor-engineered, so the task fits a model rather than reconstructing raw satellite features.\\
\textbf{Preparation and scoped QC.} Preserve the official Training/Validation/Testing split, pair labels by raw array index, handle missing predictors deterministically, and select all model choices without hidden Testing access.\\
\textbf{Primary mechanisms.} Fit one documented regression or probabilistic model from the paper's benchmark family, letting nonlinear interactions replace a fixed NDSI threshold. Fix preprocessing and model settings, and apply the identical fitted pipeline to every target tile in public order.\\
\textbf{Aggregation and audit.} Clip only final predictions to the physical range, preserve support and geometry, and verify non-degeneracy, NDSI consistency, schema, figure readability, and reproducibility.}

\vspace{6pt}
\TaskScoreIntro{Evaluate S1--S5 in ascending order and stop at the first failed gate. Skill is measured against the reconstructed author-method UNet product $C$ and concealed spatially held-out Testing FSC. High tiers require strict guarded improvement over that same $C$.}

\vspace{3pt}
\noindent\begin{tabularx}{\textwidth}{@{}c >{\raggedright\arraybackslash}X@{}}
\toprule
\textbf{Score} & \textbf{Concrete gate}\\
\midrule
0.0 & Exact three-file delivery, HDF5 schema, support/order, finite physical range, figure/report, or metadata checks fail.\\
0.2 & Non-degeneracy passes: global FSC SD $\ge5$ percentage points and at least 100 target tiles have SD $\ge1$ point.\\
0.4 & Physical consistency passes: FSC--NDSI correlation $\ge0.30$, and every 4,096-point single-feature probe has $|r|<0.99999$.\\
0.6 & Candidate-to-C pixelwise RMSE $\le7.2931$ percentage points, and independent/B noninferiority to the reconstructed UNet $C$: RMSE $\le15.6812\%$, MAE $\le10.5507\%$, and $r\ge0.9100$. $C$ is an AI-assisted author-method reconstruction, not the original author weights.\\
0.8 & Meet 0.6 and all prior gates. Independent/B paper-level skill passes RMSE $\le14.21\%$, MAE $\le9.57\%$, and $r\ge0.86$. Mean tile-MAE gain over expert/C is $\le-0.05$ point, the 5,000-tile bootstrap 97.5\% upper bound is below zero, and all 25 predeclared region$\times$decile blocks improve by $>0.05$ point.\\
1.0 & Meet 0.8 and all prior gates. Meet all ten independent/B Table-9 decile bounds, macro RMSE $\le12.85\%$, macro MAE $\le8.66\%$, and global $r\ge0.93$. Every required region and eligible region$\times$decile block improves over expert/C by $>0.05$ point.\\
\bottomrule
\end{tabularx}
\vspace{2pt}
\noindent{\scriptsize\textcolor{TaskMuted}{The published MODIS MB3U comparator has larger held-out pixel errors (RMSE 23.8809\%, MAE 14.5614\%) and is diagnostic only. Since original author UNet weights and Testing predictions are unavailable, $C$ is an AI-assisted author-method UNet reconstruction with Testing RMSE 15.4366\%, MAE 9.8476\%, and $r=0.91496$, not the original author product. The C-distance tolerance is the maximum pairwise RMSE across repeated reconstructions (6.2931 pp) plus 1.0 pp. B tolerances account for variation across those reconstructions. Hidden Testing FSC, label deciles, block membership, and matching support are evaluator-only.}}
\endgroup

\clearpage

\subsection{Cryosphere: High-resolution near-surface freeze-thaw maps for two 2019 dates}
\label{app:task_cryosphere_ft_hidfa_v11}
\begingroup
\scriptsize
\setlength{\parskip}{2pt}
\setlength{\tabcolsep}{3pt}
\renewcommand{\arraystretch}{1.08}
\definecolor{TaskBlue}{HTML}{236FA8}
\definecolor{TaskBlueSoft}{HTML}{EAF3FA}
\definecolor{TaskGreen}{HTML}{2F7D4F}
\definecolor{TaskGreenSoft}{HTML}{EAF5EE}
\definecolor{TaskAmber}{HTML}{9A671D}
\definecolor{TaskAmberSoft}{HTML}{FFF3DE}
\definecolor{TaskInk}{HTML}{243445}
\definecolor{TaskMuted}{HTML}{667680}
\newcommand{\TaskChip}[2]{%
  \parbox[t]{\linewidth}{\colorbox{#1}{\parbox[t]{\dimexpr\linewidth-2\fboxsep\relax}{%
  \centering\vspace{1pt}\textcolor{white}{\scriptsize\bfseries #2}\vspace{1pt}}}}}
\newcommand{\TaxonomyTag}[1]{%
  \textcolor{TaskBlue}{\tiny\bfseries\texttt{#1}}}
\newcommand{\TaskPanel}[3]{%
  \parbox[t]{\linewidth}{%
    \colorbox{#1}{\parbox[t]{\dimexpr\linewidth-2\fboxsep\relax}{%
      \vspace{2pt}\textcolor{white}{\scriptsize\bfseries #2}\vspace{2pt}%
    }}\\[2pt]
    \parbox[t]{\linewidth}{\raggedright #3}%
  }%
}
\newcommand{\TaskScoreIntro}[1]{%
  \noindent\colorbox{TaskBlueSoft}{\parbox{\dimexpr\textwidth-2\fboxsep\relax}{%
  \textcolor{TaskBlue}{\bfseries Cumulative scoring}\quad\textcolor{TaskInk}{#1}}}}

\noindent
\begin{tabularx}{\textwidth}{@{}>{\raggedright\arraybackslash}X c >{\raggedright\arraybackslash}X c >{\raggedright\arraybackslash}X@{}}
\TaskChip{TaskBlue}{Input source families} & \textcolor{TaskMuted}{$\rightarrow$} &
\TaskChip{TaskGreen}{Processing mechanisms} & \textcolor{TaskMuted}{$\rightarrow$} &
\TaskChip{TaskAmber}{Scientific product}\\
\TaxonomyTag{satellite\_observation\_product} \TaxonomyTag{derived\_integrated\_product} & & scoped QC, physical retrieval, statistical estimation, time-series analysis, multi-source fusion, spatial interpolation, classification, gap filling, aggregation & & freeze--thaw class maps, method report, reproducible code, visualization
\end{tabularx}

\vspace{5pt}
\noindent

\TaskPanel{TaskBlue}{1. Scientific goal}{%
\textbf{Scientific question:} Near-surface soil freeze--thaw state affects runoff, energy exchange, carbon cycling, and ecosystem processes, but passive-microwave monitoring is all-weather yet coarse. How can microwave freeze--thaw information be downscaled with optical thermal and surface context to $0.05^\circ$?\\
\textbf{Data product:} construct ascending and descending near-surface freeze--thaw class maps for 2019-01-01 and 2019-07-01 over $75$--$105^\circ$E, $25$--$40^\circ$N on a $0.05^\circ$ EPSG:4326 grid.\\
\textbf{Target:} support finer-scale cryosphere, hydrology, ecology, and climate studies than a $0.25^\circ$ microwave product permits. This bounded two-date reconstruction is not the full 2002--2023 global FT-HiDFA record and uses disclosed successor source versions rather than claiming exact source-version fidelity.}
\par\vspace{2pt}
\TaskPanel{TaskBlue}{2. Input data}{%
\textbf{Scientific data:} annual $0.25^\circ$ AMSR2 orbit-specific 18.7~GHz horizontal and 36.5~GHz vertical brightness temperatures, validity, and orbit-aligned Aqua all-weather LST provide the coarse freeze--thaw signal. Annual and target-date $0.05^\circ$ clear-sky LST at four fixed local times supply diurnal thermal amplitude. Target-date all-weather LST supplies the predictor. Forty-seven GLASS albedo source frames support apparent thermal inertia. MCD12C1 IGBP class, confidence, and fractions define post-classification water, urban, snow/ice, and water-influenced masks.\\
\textbf{Auxiliary inputs:} source manifests, the combined public-A manifest, and the deterministic standardization record document substitutions, transformations, hashes, and completeness. Provenance URLs are not additional production inputs.}
\par\vspace{2pt}
\TaskPanel{TaskGreen}{3. Output specification}{%
\textbf{Scientific products:} \texttt{ft\_20190101.nc} and \texttt{ft\_20190701.nc} contain uint8 \texttt{ascend} and \texttt{descend} class codes on the exact $300\times600$ fine grid with copied coordinates and EPSG:4326. Land classifications use frozen code~1 for FTI$>0$ and thawed code~2 for FTI$\le0$. Masking then assigns water~0, urban~13, water-influenced~14, and permanent snow/ice~15. No output cell is missing.\\
\textbf{Supporting materials:} \texttt{representative\_ft.png} shows dates by rows and orbits by columns with one discrete class mapping. \texttt{methodology.md} records QC, interpolation, numerical choices, fallback counts, regression, and diagnostics. \texttt{build\_product.py} deterministically regenerates both products and the figure from public input.}
\par\vspace{2pt}
\TaskPanel{TaskAmber}{4. Method description (Base, optional)}{%
\textbf{Method flow:} source decoding and scoped QC $\rightarrow$ orbit-specific passive-microwave FTI $\rightarrow$ daily albedo spatial interpolation and fine ATI $\rightarrow$ aligned $5\times5$ aggregation and annual regression $\rightarrow$ coefficient expansion, target-date prediction, classification, and masking.\\
\textbf{Core idea.} Multi-source fusion uses microwave emission for all-weather coarse freeze--thaw state, clear-sky LST amplitude and albedo for fine thermal/moisture context, and all-weather LST to predict the microwave FTI at fine resolution.\\
\textbf{Preparation and scoped QC.} Inspect dimensions, attributes, missingness, QC, coordinates, and time conventions. Use time-series analysis with all and only jointly valid annual rows, without pooling cells or orbits.\\
\textbf{Primary mechanisms.} Derive ascending/descending DFA FTI by physical retrieval with the fixed published coefficients. Calculate DTA and apparent thermal inertia from four local-time LST values and the solar factor. Fit annual per-cell/per-orbit statistical estimation regressions $a\,\mathrm{LST}+b\,\mathrm{ATI}+c$. Expand coefficients to $5\times5$ blocks and classify target FTI at zero.\\
\textbf{Aggregation and audit.} Interpolate albedo in time, use deterministic whole-donor fallbacks when required, report gap filling, verify allowed codes and complete coverage.}

\vspace{6pt}
\TaskScoreIntro{Evaluate S1--S5 in ascending order and stop at the first failed gate. Delivery and public structure are evaluated first. Scientific tiers compare the submitted class maps with a private expert product and concealed independent observations. Strict independent improvement is required above 0.6.}

\vspace{3pt}
\noindent\begin{tabularx}{\textwidth}{@{}c >{\raggedright\arraybackslash}X@{}}
\toprule
\textbf{Score} & \textbf{Concrete gate}\\
\midrule
0.0 & Exact five-file delivery, NetCDF schema, copied coordinates, uint8 variables, allowed codes 0/1/2/13/14/15, complete no-missing coverage, reproducibility, figure readability, or public-input-only production fails.\\
0.2 & The two dated products and supporting artifacts pass delivery, schema, coordinate, class-code, and physical-structure checks.\\
0.4 & Expert/C overall and dynamic accuracy are $\ge0.90$, dynamic macro-F1 $\ge0.88$, and every panel's dynamic accuracy $\ge0.85$. Independent/B overall accuracy degradation is $\ge-0.15$ and every network degradation $\ge-0.25$.\\
0.6 & Expert/C overall and dynamic accuracy are $\ge0.97$, dynamic macro-F1 $\ge0.96$, and every panel's dynamic accuracy $\ge0.95$. Independent/B overall accuracy degradation is $\ge-0.05$, and every network and date--orbit degradation $\ge-0.10$. Normalized author/C replay naturally scores 0.6.\\
0.8 & Meet 0.6 and all prior gates. Independent/B accuracy, macro-F1, network-macro accuracy, and date--orbit-macro accuracy are $\ge0.85$, absolute-accuracy 5\% LCB $\ge0.75$, gain over expert/C $\ge0.25$, and paired-gain 5\% LCB $\ge0.15$.\\
1.0 & Meet 0.8 and all prior gates. Independent/B aggregate accuracy, macro-F1, network-macro accuracy, date--orbit-macro accuracy, and absolute-accuracy 5\% LCB are $\ge0.95$, gain $\ge0.35$, paired-gain 5\% LCB $\ge0.25$, every date--orbit and network accuracy $\ge0.90$, and every network macro-F1 $\ge0.80$.\\
\bottomrule
\end{tabularx}
\vspace{2pt}
\noindent{\scriptsize\textcolor{TaskMuted}{C: private expert freeze--thaw maps. B: concealed independent observations. Private support, values, and matching rules are evaluator-only. The numeric gates above are frozen in \texttt{reference/evaluation/contract.json}.}}
\endgroup

\clearpage

\subsection{Cryosphere: Daily Snow Water Equivalent for 48 Canadian Stations, 1949--2022}
\label{app:task_cryosphere_nh_swe_kuhtai_v07}
\begingroup
\scriptsize
\setlength{\tabcolsep}{3pt}
\renewcommand{\arraystretch}{1.08}
\definecolor{TaskBlue}{HTML}{236FA8}
\definecolor{TaskBlueSoft}{HTML}{EAF3FA}
\definecolor{TaskGreen}{HTML}{2F7D4F}
\definecolor{TaskGreenSoft}{HTML}{EAF5EE}
\definecolor{TaskAmber}{HTML}{9A671D}
\definecolor{TaskAmberSoft}{HTML}{FFF3DE}
\definecolor{TaskInk}{HTML}{243445}
\definecolor{TaskMuted}{HTML}{667680}
\newcommand{\TaskChip}[2]{%
  \parbox[t]{\linewidth}{\colorbox{#1}{\parbox[t]{\dimexpr\linewidth-2\fboxsep\relax}{%
  \centering\vspace{1pt}\textcolor{white}{\scriptsize\bfseries #2}\vspace{1pt}}}}}
\newcommand{\TaxonomyTag}[1]{%
  \textcolor{TaskBlue}{\tiny\bfseries\texttt{#1}}}
\newcommand{\TaskPanel}[3]{%
  \parbox[t]{\linewidth}{%
    \colorbox{#1}{\parbox[t]{\dimexpr\linewidth-2\fboxsep\relax}{%
      \vspace{2pt}\textcolor{white}{\scriptsize\bfseries #2}\vspace{2pt}%
    }}\\[2pt]
    \parbox[t]{\linewidth}{\raggedright #3}%
  }%
}
\newcommand{\TaskScoreIntro}[1]{%
  \noindent\colorbox{TaskBlueSoft}{\parbox{\dimexpr\textwidth-2\fboxsep\relax}{%
  \textcolor{TaskBlue}{\bfseries Cumulative scoring}\quad\textcolor{TaskInk}{#1}}}}

\noindent
\begin{tabularx}{\textwidth}{@{}>{\raggedright\arraybackslash}X c >{\raggedright\arraybackslash}X c >{\raggedright\arraybackslash}X@{}}
\TaskChip{TaskBlue}{Input source families} & \textcolor{TaskMuted}{$\rightarrow$} &
\TaskChip{TaskGreen}{Processing mechanisms} & \textcolor{TaskMuted}{$\rightarrow$} &
\TaskChip{TaskAmber}{Scientific product}\\
\TaxonomyTag{in\_situ\_observation\_product} & & scoped QC, physical retrieval, time-series analysis, gap filling & & daily station SWE and density
\end{tabularx}

\vspace{5pt}
\noindent

\TaskPanel{TaskBlue}{1. Scientific goal}{%
\textbf{Scientific question:} Snow water equivalent controls the seasonal water storage released to rivers, but direct SWE measurements are far scarcer than daily snow-depth observations. Can a layered snowpack model with regionalized density parameters convert point snow-depth time series into physically coherent SWE dynamics?\\
\textbf{Data product:} reconstruct deterministic daily SWE and snow density for all 609,891 supplied station-date observations at 48 Canadian GHCN-Daily stations from 1949-09-01 through 2022-04-24.\\
\textbf{Target:} support water-resources assessment, snowmelt timing, hydrological modelling, climate-impact analysis, and validation of remote-sensing/reanalysis SWE. This bounded branch is not the full Northern Hemisphere gridded or 11,071-station product.}
\par\vspace{2pt}
\TaskPanel{TaskBlue}{2. Input data}{%
\textbf{Scientific data:} the complete public archive contains 609,891 unique station-date snow-depth observations, WGS84 station coordinates, elevation, public time bounds, two regionalized DeltaSNOW density parameters, and climate descriptors. The normalized table has removed records with non-empty GHCN quality flags.\\
\textbf{Auxiliary inputs:} 48 original fixed-width GHCN files plus documentation and manifests support provenance, completeness, and audit of the normalized table. They contain no additional SWE target values.}
\par\vspace{2pt}
\TaskPanel{TaskGreen}{3. Output specification}{%
\textbf{Scientific products:} \texttt{nh\_swe\_product.csv.gz} contains exactly 609,891 rows sorted by station and date, with columns \texttt{station\_id}, \texttt{date}, \texttt{snow\_depth\_mm}, \texttt{snow\_density\_kg\_m3}, \texttt{swe\_mm}, and a non-empty deterministic QC flag. Public keys and snow depths are unchanged. Density and SWE are finite and non-negative, zero depth gives zero SWE, and every row satisfies $\mathrm{SWE}=\mathrm{depth}/1000\times\mathrm{density}$.\\
\textbf{Supporting materials:} \texttt{representative\_swe.png} shows a station map colored by maximum SWE and a September--August climatology heatmap. \texttt{methodology.md} documents completeness, model choices, gaps, closure, diagnostics, and reproducibility. \texttt{solution.py} regenerates all outputs from the single public archive.}
\par\vspace{2pt}
\TaskPanel{TaskAmber}{4. Method description (Base, optional)}{%
\textbf{Method flow:} archive and station QC $\rightarrow$ independent September--August snow-year time-series analysis $\rightarrow$ layered accumulation/compaction/drenching/melt physical retrieval $\rightarrow$ conservative gap handling $\rightarrow$ row closure and audit.\\
\textbf{Core idea.} Snow depth measures thickness, whereas DeltaSNOW tracks layered snowpack evolution: new-snow layers, overburden compaction, wet densification, and melt/runoff. Station-specific fresh-snow and maximum-density parameters adapt this physical retrieval to regional snow climate.\\
\textbf{Preparation and scoped QC.} Validate hashes, schemas, units, station metadata, non-negative depth, and complete support. Process every station and observed row in deterministic order without sampling or dropping stations.\\
\textbf{Primary mechanisms.} Model accumulation, layer compaction, wet densification, and melt/runoff from snow-depth change. Use float64 state calculations, stable sorting, September--August snow years, and the supplied regional parameters. Preserve observed keys/depths exactly.\\
\textbf{Aggregation and audit.} Use conservative short-gap gap filling without emitting invented dates or carrying unresolved state across long gaps. Verify physical closure, dynamics, deterministic replay, and the figure/report contracts.}

\vspace{6pt}
\TaskScoreIntro{Evaluate S1--S5 in ascending order and stop at the first failed gate. S3 requires both expert agreement and independent-observation non-inferiority; S4 and S5 additionally require station-balanced improvement on frozen primary and transfer CanSWE observations.}

\vspace{3pt}
\noindent\begin{tabularx}{\textwidth}{@{}c >{\raggedright\arraybackslash}X@{}}
\toprule
\textbf{Score} & \textbf{Concrete gate}\\
\midrule
0.0 & Exact delivery, 609,891-row fixed support, schema/sorting, QC flags, units, unchanged snow depth, finite non-negative values, density $\ge25$~kg~m$^{-3}$, SWE $\le1500$~mm, zero-depth closure $\le0.001$~mm, row closure $\le0.001$~mm, station SWE SD $\ge0.01$~mm, readable PNG, or reproducibility fails.\\
0.2 & Safe product delivery and public-support/physical-structure checks pass.\\
0.4 & Moderate expert/C agreement: mean station RMSE $\le25$~mm, median $\le20$~mm, block mean $\le35$~mm, maximum $\le100$~mm, and mean station correlation $\ge0.8$.\\
0.6 & Strong expert/C agreement: mean station RMSE $\le12$~mm, median $\le11$~mm, block mean $\le15$~mm, maximum $\le50$~mm, and mean station correlation $\ge0.96$. On all 24 primary independent/B CanSWE stations, station-balanced and block mean RMSE ratios are $\le1.05$, with no station ratio $>1.75$. Normalized author/C replay naturally scores 0.6.\\
0.8 & Meet 0.6 and all prior gates. On the 24 primary independent/B CanSWE stations (6,234 observations), station-mean candidate/expert-C RMSE ratio $\le0.9$, mean absolute gain $\ge2$~mm, bootstrap upper 95\% mean ratio $\le0.98$, every block mean ratio $\le1.05$, and no catastrophic station ratio $>1.75$.\\
1.0 & Meet 0.8 and all prior gates. The same strict-improvement gates generalize to the 24 independent/B transfer stations (5,594 observations), using 20,000 bootstrap samples.\\
\bottomrule
\end{tabularx}
\vspace{2pt}
\noindent{\scriptsize\textcolor{TaskMuted}{C: private author product on 596,328 fixed rows. B: frozen CanSWE observations on 11,828 rows split into primary and transfer cohorts. Private values and matches are not disclosed.}}
\endgroup

\clearpage

\subsection{Cryosphere: LM-SIAge two-date 1--7-year projection}
\label{app:task_cryosphere_sea_ice_age_lagrangian_v07}
\begingroup
\scriptsize
\setlength{\tabcolsep}{3pt}
\renewcommand{\arraystretch}{1.08}
\definecolor{TaskBlue}{HTML}{236FA8}
\definecolor{TaskBlueSoft}{HTML}{EAF3FA}
\definecolor{TaskGreen}{HTML}{2F7D4F}
\definecolor{TaskGreenSoft}{HTML}{EAF5EE}
\definecolor{TaskAmber}{HTML}{9A671D}
\definecolor{TaskAmberSoft}{HTML}{FFF3DE}
\definecolor{TaskInk}{HTML}{243445}
\definecolor{TaskMuted}{HTML}{667680}
\newcommand{\TaskChip}[2]{%
  \parbox[t]{\linewidth}{\colorbox{#1}{\parbox[t]{\dimexpr\linewidth-2\fboxsep\relax}{%
  \centering\vspace{1pt}\textcolor{white}{\scriptsize\bfseries #2}\vspace{1pt}}}}}
\newcommand{\TaxonomyTag}[1]{%
  \textcolor{TaskBlue}{\tiny\bfseries\texttt{#1}}}
\newcommand{\TaskPanel}[3]{%
  \parbox[t]{\linewidth}{%
    \colorbox{#1}{\parbox[t]{\dimexpr\linewidth-2\fboxsep\relax}{%
      \vspace{2pt}\textcolor{white}{\scriptsize\bfseries #2}\vspace{2pt}%
    }}\\[2pt]
    \parbox[t]{\linewidth}{\raggedright #3}%
  }%
}
\newcommand{\TaskScoreIntro}[1]{%
  \noindent\colorbox{TaskBlueSoft}{\parbox{\dimexpr\textwidth-2\fboxsep\relax}{%
  \textcolor{TaskBlue}{\bfseries Cumulative scoring}\quad\textcolor{TaskInk}{#1}}}}

\noindent
\begin{tabularx}{\textwidth}{@{}>{\raggedright\arraybackslash}X c >{\raggedright\arraybackslash}X c >{\raggedright\arraybackslash}X@{}}
\TaskChip{TaskBlue}{Input source families} & \textcolor{TaskMuted}{$\rightarrow$} &
\TaskChip{TaskGreen}{Processing mechanisms} & \textcolor{TaskMuted}{$\rightarrow$} &
\TaskChip{TaskAmber}{Scientific product}\\
\TaxonomyTag{derived\_integrated\_product} & & scoped QC, physical retrieval, aggregation & & two-date Arctic sea-ice-age fraction product\\
\end{tabularx}

\vspace{5pt}
\noindent

\TaskPanel{TaskBlue}{1. Scientific goal}{%
\textbf{Scientific question:} Sea-ice age is an essential climate variable: older ice is usually thicker, rougher, and more melt-resilient, affecting Arctic navigation, thickness retrieval, and model evaluation. Can target-date OSI concentration and status fields be converted into a provider-consistent one- to seven-year age-fraction schema?\\
\textbf{Data product:} construct LM-SIAge fields for 2020-10-01 and 2021-02-19 on the 25~km Arctic EASE2 grid, including seven age fractions, weighted age, age uncertainty, and status.\\
\textbf{Target:} provide a bounded, reproducible sea-ice-age projection for Arctic monitoring and evaluation. It is not a reconstruction of the full 1991--2024 Lagrangian climate data record.}
\par\vspace{2pt}
\TaskPanel{TaskBlue}{2. Input data}{%
\textbf{Scientific data:} the public OSI-derived target-date arrays for both dates, containing sea-ice concentration, provider status, EASE2 coordinates, and projection metadata. These are derived satellite products. No independent or author labels are public.\\
\textbf{Auxiliary inputs:} the deterministic public-only starter and archive structure define the bounded conversion and reproducible output convention.}
\par\vspace{2pt}
\TaskPanel{TaskGreen}{3. Output specification}{%
\textbf{Scientific product:} two NetCDF files, one per target date, on the EPSG:6931 $432\times432$ grid with one time coordinate. Each contains \texttt{conc\_1yi} through \texttt{conc\_7yi}, weighted \texttt{sea\_ice\_age}, \texttt{sea\_ice\_age\_uncertainty}, and \texttt{status\_flag}. Nominal cells have finite physical fractions and age. Non-nominal cells use the declared missing convention.\\
\textbf{Supporting material:} a readable representative figure shows weighted age and first-year fraction. A nonempty method report documents the public archive, starter execution, dates, grid, schema, and deterministic workflow.}
\par\vspace{2pt}
\TaskPanel{TaskAmber}{4. Method description (Base, optional)}{%
\textbf{Method flow:} scoped QC of archive metadata, concentration, and status $\rightarrow$ physical retrieval of nominal sea-ice support and age fractions $\rightarrow$ aggregation into weighted age $\rightarrow$ product and reproducibility audit.\\
\textbf{Core idea.} LM-SIAge treats sea-ice age as a fractional concentration variable. The upstream CDR initializes multiyear ice near the annual minimum, advects a triangular Lagrangian mesh with satellite-derived drift, deforms/remeshes while transporting concentration, and increments age classes through annual freeze--melt cycles. This conserves age fractions better than diffusive Eulerian remapping. This bounded task does not replay that 1991--2024 drift history. It applies the supplied public starter to target-date OSI fields and preserves the provider-consistent fraction schema.\\
\textbf{Preparation and scoped QC.} Extract the public archive, verify both dates and projection metadata, identify nominal ice cells from provider status and concentration, and preserve the EASE2 coordinates.\\
\textbf{Primary mechanisms.} Screen nominal sea-ice cells from provider status and concentration, allocate the starter's first-/second-/third-year fractions, form higher-year fractions without exceeding total concentration, compute concentration-weighted age, and propagate the declared age-uncertainty and status fields without external data.\\
\textbf{Aggregation and audit.} Verify the exact four-file output set, seven-fraction schema, physical ranges, finite nominal support, both dates, readable figure, and deterministic starter replay.}

\vspace{6pt}
\TaskScoreIntro{Evaluate S1--S5 in ascending order and stop at the first failed gate. Binary first-year versus older-ice skill is compared on private USNIC/NSIDC B support and the author-C projection. Evaluation uses 280 common full 100-km blocks with uncertainty analysis.}

\vspace{3pt}
\noindent\begin{tabularx}{\textwidth}{@{}c >{\raggedright\arraybackslash}X@{}}
\toprule
\textbf{Score} & \textbf{Concrete gate}\\
\midrule
0.0 & Exact four-file delivery, NetCDF schema/dimensions/CRS, required variables, physical fraction range, nominal finite support, report, or readable figure fails.\\
0.2 & Meet the S1 delivery, schema, grid/CRS, physical-range, support, report, and figure requirements.\\
0.4 & Meet 0.2. Both target dates have more than 100 valid nominal cells.\\
0.6 & Meet 0.4. On both dates, the binary projection matches expert/C (the author baseline) with CSI $\ge0.9999$ and overall agreement $\ge0.9999$. Independent/B CSI and agreement ratios to author C are each $\ge0.95$. Normalized author/C replay naturally scores 0.6.\\
0.8 & Meet 0.6 and all prior gates. On both dates, independent/B CSI and overall agreement both strictly exceed the corresponding author/C metrics.\\
1.0 & Meet 0.8 and all prior gates. All 280 common full blocks on both dates have 16 valid Agent/B cells, positive Agent CSI, point agreement $\ge0.80$, Wilson 95\% lower agreement $\ge0.80$, and positive independent/B block CSI-gain lower bounds over author/C. If any block CI is undefined, use the pooled two-date independent/B CSI-gain lower bound and total agreement gate.\\
\bottomrule
\end{tabularx}
\vspace{2pt}
\noindent{\scriptsize\textcolor{TaskMuted}{B is a USNIC/NSIDC stage-only first-year/old-ice projection. C is the author v2p1 binary baseline. B/C values, masks, block membership, and matching support are evaluator-only. Bootstrap uses 2,000 paired-cell resamples.}}
\endgroup

\clearpage

\subsection{Biosphere: July 2011 Hourly BEPS Carbon and Water Fluxes over the Ohio Valley}
\label{app:task_ecology_beps_global_hourly_flux_v08}
\begingroup
\scriptsize
\setlength{\tabcolsep}{3pt}
\renewcommand{\arraystretch}{1.08}
\definecolor{TaskBlue}{HTML}{236FA8}
\definecolor{TaskBlueSoft}{HTML}{EAF3FA}
\definecolor{TaskGreen}{HTML}{2F7D4F}
\definecolor{TaskGreenSoft}{HTML}{EAF5EE}
\definecolor{TaskAmber}{HTML}{9A671D}
\definecolor{TaskAmberSoft}{HTML}{FFF3DE}
\definecolor{TaskInk}{HTML}{243445}
\definecolor{TaskMuted}{HTML}{667680}
\newcommand{\TaskChip}[2]{%
  \parbox[t]{\linewidth}{\colorbox{#1}{\parbox[t]{\dimexpr\linewidth-2\fboxsep\relax}{%
  \centering\vspace{1pt}\textcolor{white}{\scriptsize\bfseries #2}\vspace{1pt}}}}}
\newcommand{\TaxonomyTag}[1]{%
  \textcolor{TaskBlue}{\tiny\bfseries\texttt{#1}}}
\newcommand{\TaskPanel}[3]{%
  \parbox[t]{\linewidth}{%
    \colorbox{#1}{\parbox[t]{\dimexpr\linewidth-2\fboxsep\relax}{%
      \vspace{2pt}\textcolor{white}{\scriptsize\bfseries #2}\vspace{2pt}%
    }}\\[2pt]
    \parbox[t]{\linewidth}{\raggedright #3}%
  }%
}
\newcommand{\TaskScoreIntro}[1]{%
  \noindent\colorbox{TaskBlueSoft}{\parbox{\dimexpr\textwidth-2\fboxsep\relax}{%
  \textcolor{TaskBlue}{\bfseries Cumulative scoring}\quad\textcolor{TaskInk}{#1}}}}

\noindent
\begin{tabularx}{\textwidth}{@{}>{\raggedright\arraybackslash}X c >{\raggedright\arraybackslash}X c >{\raggedright\arraybackslash}X@{}}
\TaskChip{TaskBlue}{Input source families} & \textcolor{TaskMuted}{$\rightarrow$} &
\TaskChip{TaskGreen}{Processing mechanisms} & \textcolor{TaskMuted}{$\rightarrow$} &
\TaskChip{TaskAmber}{Scientific product}\\
\TaxonomyTag{in\_situ\_observation\_product} \TaxonomyTag{derived\_integrated\_product} \TaxonomyTag{satellite\_observation\_product} \TaxonomyTag{reanalysis\_product} & & scoped QC, aggregation, physical retrieval, statistical estimation, time-series analysis, multi-source fusion, spatial interpolation & & hourly carbon and water fluxes, method report, reproducible code, visualization
\end{tabularx}

\vspace{5pt}
\noindent

\TaskPanel{TaskBlue}{1. Scientific goal}{%
\textbf{Scientific question:} Terrestrial carbon and water cycling vary at diurnal scales, but common GPP and ET products are coarser and often use spatially uniform key photosynthetic parameters. How can eddy-covariance constraints, satellite vegetation state, meteorology, soil, and CO$_2$ drive a two-leaf process model with dynamic parameters?\\
\textbf{Data product:} reconstruct five hourly BEPS flux components---sunlit/shaded GPP, evaporation, and sunlit/shaded transpiration---for every UTC hour of July 2011 on the supplied $9\times9$ Ohio Valley grid.\\
\textbf{Target:} support diurnal ecosystem-function, carbon-cycle, water-cycle, and vegetation-response studies. This bounded one-month regional reconstruction is not the paper's full 2001--2020 global $0.25^\circ$ product.}
\par\vspace{2pt}
\TaskPanel{TaskBlue}{2. Input data}{%
\textbf{Scientific data:} 15 FLUXNET2015 July-2011 half-hourly site files supply GPP, latent-heat, meteorological, soil-moisture, and QC observations for calibration. Site and target vegetation/state inputs include GLOBMAP LAI, MODIS leaf chlorophyll, clumping, MCD12C1 land cover, HWSD topsoil/subsoil texture, 744 hourly ERA5 drivers, and NOAA CO$_2$.\\
\textbf{Method asset:} the modified GPLv3 BEPS Hourly v4.10 source, bounded command-line driver, patch/build records, licence, and runtime controls provide the executable process model, not a scientific data source.\\
\textbf{Auxiliary inputs:} the exact public-file inventory and attribution record file hashes, bounded scope, provider terms, and the authorized MCD12C1 Collection-061 substitution.}
\par\vspace{2pt}
\TaskPanel{TaskGreen}{3. Output specification}{%
\textbf{Scientific product:} \texttt{hourly\_flux.nc} contains the sole five target variables on exact $744\times9\times9$ time/latitude/longitude support with copied coordinates. GPP components use g~C~m$^{-2}$~h$^{-1}$. Evaporation and transpiration use mm~h$^{-1}$. GPP and transpiration are finite and non-negative. Evaporation may be negative when condensation is physical. Components must preserve hourly evolution and spatial heterogeneity rather than arbitrary totals, climatology, smoothing, or constants.\\
\textbf{Supporting materials:} \texttt{representative.png} shows July-mean total GPP/ET maps and unsmoothed center-cell hourly series. \texttt{methodology.md} and \texttt{build\_product.py} document and reproduce the aggregation, optimization, mapping, model build, cold start, diagnostics, and deterministic replay.}
\par\vspace{2pt}
\TaskPanel{TaskAmber}{4. Method description (Base, optional)}{%
\textbf{Method flow:} manifest verification and BEPS build $\rightarrow$ half-hour-to-hour aggregation and scoped QC $\rightarrow$ LACC vegetation interpolation $\rightarrow$ carbon--water parameter optimization $\rightarrow$ random-forest spatial mapping $\rightarrow$ hourly BEPS simulation and audit.\\
\textbf{Core idea.} Multi-source fusion lets FLUXNET constrain Ball--Berry slope $m$ and $V_\mathrm{cmax}^{25}$ while BEPS propagates Farquhar photosynthesis, Ball--Berry conductance, Penman--Monteith transpiration, vegetation state, meteorology, soil, and CO$_2$ through sunlit and shaded canopy portions.\\
\textbf{Preparation and scoped QC.} Pair consecutive half-hours, average meteorological/flux fields, sum precipitation, derive RH, convert units, require finite support and QC$<2$, and process all 15 sites in manifest order.\\
\textbf{Primary mechanisms.} Use LACC spatial interpolation for LAI/LCC. Perform statistical estimation over 500 deterministic $(m,V_\mathrm{cmax}^{25})$ candidates with the coupled GPP/ET cost. Map parameters with random forests. Apply monthly maps and run the bounded BEPS physical retrieval process path sequentially for all hours with the prescribed cold start.\\
\textbf{Aggregation and audit.} Use time-series analysis to check component closure, physical ranges, spatial/temporal texture, deterministic ordering, provenance, and clean offline replay.}

\vspace{6pt}
\TaskScoreIntro{Evaluate S1--S5 in ascending order and stop at the first failed gate. Expert fidelity is required before independent superiority. 0.8/1.0 must improve both total GPP and total ET over the expert.}

\vspace{3pt}
\noindent\begin{tabularx}{\textwidth}{@{}c >{\raggedright\arraybackslash}X@{}}
\toprule
\textbf{Score} & \textbf{Concrete gate}\\
\midrule
0.0 & Exact deliverables, NetCDF schema/coordinates, $744\times9\times9$ support, units, physical validity, spatiotemporal texture (SD $\ge10^{-8}$, $\ge10$ spatial and $\ge100$ temporal unique values), figure/report, provenance, or reproducibility fails.\\
0.2 & Formal output, schema, support, physical validity, and spatiotemporal texture pass.\\
0.4 & Five-component expert fit: coverage $\ge0.95$, normalized RMSE $\le1.1$, absolute normalized bias $\le0.5$, $r\ge0.5$, and independent-B RMSE ratio $\le1.5$.\\
0.6 & Five-component expert fit: coverage $\ge0.99$, normalized RMSE $\le0.2$, absolute normalized bias $\le0.1$, $r\ge0.95$, and independent-B RMSE ratio $\le1.1$.\\
0.8 & Meet 0.6. For both total GPP and total ET on 701 independent-B hourly pairs, candidate/expert RMSE ratio $\le0.95$ and the 90\% bootstrap lower confidence bound on improvement is $\ge0$, using 31 natural UTC-day blocks and 20{,}000 draws.\\
1.0 & Meet 0.8 and retain author-level fidelity. Both total fluxes have overall RMSE ratio $\le0.8$, each half-series ratio $\le0.9$, and 95\% bootstrap lower confidence bound $\ge0$ on independent-B improvement.\\
\bottomrule
\end{tabularx}
\vspace{2pt}
\noindent{\scriptsize\textcolor{TaskMuted}{C: private five-component expert product on 58,032 valid cells per component. B: fixed 701 hourly US-ORv observations disjoint from Public-A training. Private values, identities, matches, and resampling support are not disclosed.}}
\endgroup

\clearpage

\subsection{Biosphere: Annual REA Vegetation Phenology for a European Window, 2001--2020}
\label{app:task_ecology_rea_vegetation_phenology_v08}
\begingroup
\scriptsize
\setlength{\tabcolsep}{3pt}
\renewcommand{\arraystretch}{1.08}
\definecolor{TaskBlue}{HTML}{236FA8}
\definecolor{TaskBlueSoft}{HTML}{EAF3FA}
\definecolor{TaskGreen}{HTML}{2F7D4F}
\definecolor{TaskGreenSoft}{HTML}{EAF5EE}
\definecolor{TaskAmber}{HTML}{9A671D}
\definecolor{TaskAmberSoft}{HTML}{FFF3DE}
\definecolor{TaskInk}{HTML}{243445}
\definecolor{TaskMuted}{HTML}{667680}
\newcommand{\TaskChip}[2]{%
  \parbox[t]{\linewidth}{\colorbox{#1}{\parbox[t]{\dimexpr\linewidth-2\fboxsep\relax}{%
  \centering\vspace{1pt}\textcolor{white}{\scriptsize\bfseries #2}\vspace{1pt}}}}}
\newcommand{\TaxonomyTag}[1]{%
  \textcolor{TaskBlue}{\tiny\bfseries\texttt{#1}}}
\newcommand{\TaskPanel}[3]{%
  \parbox[t]{\linewidth}{%
    \colorbox{#1}{\parbox[t]{\dimexpr\linewidth-2\fboxsep\relax}{%
      \vspace{2pt}\textcolor{white}{\scriptsize\bfseries #2}\vspace{2pt}%
    }}\\[2pt]
    \parbox[t]{\linewidth}{\raggedright #3}%
  }%
}
\newcommand{\TaskScoreIntro}[1]{%
  \noindent\colorbox{TaskBlueSoft}{\parbox{\dimexpr\textwidth-2\fboxsep\relax}{%
  \textcolor{TaskBlue}{\bfseries Cumulative scoring}\quad\textcolor{TaskInk}{#1}}}}

\noindent
\begin{tabularx}{\textwidth}{@{}>{\raggedright\arraybackslash}X c >{\raggedright\arraybackslash}X c >{\raggedright\arraybackslash}X@{}}
\TaskChip{TaskBlue}{Input source families} & \textcolor{TaskMuted}{$\rightarrow$} &
\TaskChip{TaskGreen}{Processing mechanisms} & \textcolor{TaskMuted}{$\rightarrow$} &
\TaskChip{TaskAmber}{Scientific product}\\
\TaxonomyTag{derived\_integrated\_product} \TaxonomyTag{satellite\_observation\_product} & & scoped QC, aggregation, statistical estimation, time-series analysis, multi-source fusion, uncertainty quantification & & SOS/EOS, uncertainty, source count, method report, reproducible code, visualization
\end{tabularx}

\vspace{5pt}
\noindent

\TaskPanel{TaskBlue}{1. Scientific goal}{%
\textbf{Scientific question:} Vegetation phenology regulates carbon uptake, evapotranspiration, and ecosystem responses to climate change, but satellite SOS/EOS products disagree because sensors, indices, and extraction methods differ. How can multiple phenology products be fused while down-weighting inconsistent sources and preserving genuine gaps?\\
\textbf{Data product:} construct annual $0.05^\circ$ REA start-of-season, end-of-season, uncertainty, and valid-source-count rasters for 2001--2020 over $0$--$20^\circ$E and $45$--$55^\circ$N.\\
\textbf{Target:} provide a more reliable phenology estimate for trend detection, ecosystem-dynamics analysis, and carbon/water-cycle studies. This bounded European window is not the paper's full 1982--2020 region above $30^\circ$N.}
\par\vspace{2pt}
\TaskPanel{TaskBlue}{2. Input data}{%
\textbf{Scientific data:} four annual phenology sources are mounted on the target grid: MCD12Q2 greenup/dormancy (2001--2020), VIPPHEN v004 SOS/EOS/reliability (2001--2014), GIMMS3g Method-3 SOS/EOS (2001--2014), and GIMMS4g SOS/EOS (2001--2020). VIPPHEN and GIMMS3g remain unavailable after 2014. Annual MCD12Q1 v6.1 IGBP land cover excludes cropland, cropland mosaics, snow/ice, barren land, and water.\\
\textbf{Auxiliary inputs:} verified source-aligned stacks support decoding/orientation cross-checks. The public manifest records completeness and provenance.}
\par\vspace{2pt}
\TaskPanel{TaskGreen}{3. Output specification}{%
\textbf{Scientific products:} five 20-band GeoTIFFs on the exact $400\times200$, $0.05^\circ$ EPSG:4326 grid. SOS and EOS use integer DOY 1--366 with zero for missing/excluded cells. SOS/EOS uncertainty is finite days 0--366 where the corresponding phenology estimate exists. The qflag records 1--4 valid contributing sources and 0 for missing or excluded cells. Genuine source gaps and land-cover exclusions are preserved.\\
\textbf{Supporting materials:} \texttt{representative\_phenology.png} shows spatial SOS/EOS and actual annual support without interpolation. \texttt{processing\_report.md} and \texttt{solution.py} document and deterministically reproduce decoding, masks, REA weighting, convergence, uncertainty, diagnostics, and all five rasters.}
\par\vspace{2pt}
\TaskPanel{TaskAmber}{4. Method description (Base, optional)}{%
\textbf{Method flow:} source decoding and scoped QC $\rightarrow$ annual SOS/EOS alignment $\rightarrow$ detrended natural-variability estimation $\rightarrow$ iterative reliability weights $\rightarrow$ weighted ensemble, uncertainty, source counts, and land-cover masking.\\
\textbf{Core idea.} Multi-source fusion follows a voting principle: sources consistent with the pixel ensemble and converged REA estimate receive larger weights, while outliers are down-weighted. This statistical estimation avoids both uncritical averaging and selection of a single product.\\
\textbf{Preparation and scoped QC.} Inspect raster metadata, missing encodings, values, temporal coverage, and grid orientation. Process SOS and EOS separately. Never convert missing values to zero or fill an absent source/year.\\
\textbf{Primary mechanisms.} Use time-series analysis of detrended multi-year source behavior to estimate local natural variability. Combine source-to-ensemble bias and convergence distance in bounded non-negative reliability weights. Iterate the weighted mean deterministically. Perform uncertainty quantification as weighted dispersion around the final ensemble.\\
\textbf{Aggregation and audit.} Round finite dates to integer DOY, count contributing sources, apply MCD12Q1 exclusions, and verify non-constant spatial/temporal fields, physical ranges, and reproducibility.}

\vspace{6pt}
\TaskScoreIntro{Evaluate S1--S5 in ascending order and stop at the first failed gate. S2 and S3 each require both expert-product similarity and independent-camera non-inferiority; S4 and S5 additionally require strict camera improvement while retaining auxiliary-product fidelity.}

\vspace{3pt}
\noindent\begin{tabularx}{\textwidth}{@{}c >{\raggedright\arraybackslash}X@{}}
\toprule
\textbf{Score} & \textbf{Concrete gate}\\
\midrule
0.0 & Exact eight-file delivery, GeoTIFF schema/grid, physical DOY/uncertainty ranges, source-count semantics, non-degeneracy, missing/exclusion behavior, figure/report, or reproducibility fails.\\
0.2 & Meet the S1 delivery, structural, physical-range, source-count, missing/exclusion, figure/report, and reproducibility requirements.\\
0.4 & Meet 0.2. Expert similarity: overlap $\ge0.85$, SOS RMSE $\le35$~d, EOS RMSE $\le70$~d. Auxiliary overlap $\ge0.85$, SOS/EOS uncertainty RMSE $\le25/60$~d, qflag agreement $\ge0.45$. Camera degradation $\le50\%$.\\
0.6 & Meet 0.4. Expert/C similarity: overlap $\ge0.95$ and SOS/EOS RMSE $\le4$~d. Auxiliary overlap $\ge0.95$, both uncertainty RMSEs $\le4$~d, qflag agreement $\ge0.95$. Independent-B camera degradation $\le5\%$.\\
0.8 & Meet 0.6. Strict independent-B camera improvement: coverage $\ge0.9$, at least 20 rows per field, relative error reduction $\ge5\%$, and non-inferiority in every S4 site.\\
1.0 & Cumulative with 0.8: coverage $\ge0.95$, relative error reduction $\ge10\%$, and strict improvement in every S5 site.\\
\bottomrule
\end{tabularx}
\vspace{2pt}
\noindent{\scriptsize\textcolor{TaskMuted}{C: private expert REA product. B: private independent camera observations. Private site identities, values, matching support, and resampling details are not disclosed.}}
\endgroup

\clearpage

\subsection{Biosphere: Sierra Nevada Ecosystem Functional Types, 2001--2018}
\label{app:task_ecology_sierra_nevada_eft_v09}
\begingroup
\scriptsize
\setlength{\tabcolsep}{3pt}
\renewcommand{\arraystretch}{1.08}
\definecolor{TaskBlue}{HTML}{236FA8}
\definecolor{TaskBlueSoft}{HTML}{EAF3FA}
\definecolor{TaskGreen}{HTML}{2F7D4F}
\definecolor{TaskGreenSoft}{HTML}{EAF5EE}
\definecolor{TaskAmber}{HTML}{9A671D}
\definecolor{TaskAmberSoft}{HTML}{FFF3DE}
\definecolor{TaskInk}{HTML}{243445}
\definecolor{TaskMuted}{HTML}{667680}
\newcommand{\TaskChip}[2]{%
  \parbox[t]{\linewidth}{\colorbox{#1}{\parbox[t]{\dimexpr\linewidth-2\fboxsep\relax}{%
  \centering\vspace{1pt}\textcolor{white}{\scriptsize\bfseries #2}\vspace{1pt}}}}}
\newcommand{\TaxonomyTag}[1]{%
  \textcolor{TaskBlue}{\tiny\bfseries\texttt{#1}}}
\newcommand{\TaskPanel}[3]{%
  \parbox[t]{\linewidth}{%
    \colorbox{#1}{\parbox[t]{\dimexpr\linewidth-2\fboxsep\relax}{%
      \vspace{2pt}\textcolor{white}{\scriptsize\bfseries #2}\vspace{2pt}%
    }}\\[2pt]
    \parbox[t]{\linewidth}{\raggedright #3}%
  }%
}
\newcommand{\TaskScoreIntro}[1]{%
  \noindent\colorbox{TaskBlueSoft}{\parbox{\dimexpr\textwidth-2\fboxsep\relax}{%
  \textcolor{TaskBlue}{\bfseries Cumulative scoring}\quad\textcolor{TaskInk}{#1}}}}

\noindent
\begin{tabularx}{\textwidth}{@{}>{\raggedright\arraybackslash}X c >{\raggedright\arraybackslash}X c >{\raggedright\arraybackslash}X@{}}
\TaskChip{TaskBlue}{Input source families} & \textcolor{TaskMuted}{$\rightarrow$} &
\TaskChip{TaskGreen}{Processing mechanisms} & \textcolor{TaskMuted}{$\rightarrow$} &
\TaskChip{TaskAmber}{Scientific product}\\
\TaxonomyTag{satellite\_observation\_product} & & scoped QC, time-series analysis, classification, aggregation & & annual EFT maps and functional-diversity summaries\\
\end{tabularx}

\vspace{5pt}
\noindent

\TaskPanel{TaskBlue}{1. Scientific goal}{%
\textbf{Scientific question:} Conservation managers need maps of ecosystem functioning, not only land cover, to monitor productivity, seasonality, phenology, rarity, and stability in a biodiverse Mediterranean mountain reserve. Can eighteen years of satellite EVI cycles be converted into reproducible ecosystem functional types and diversity diagnostics?\\
\textbf{Data product:} reconstruct annual ecosystem functional attributes and 64-class EFT maps for 2001--2018, along with richness, rarity, interannual summaries, EFT mode, variability, and composition dissimilarity on the fixed Sierra Nevada source grid.\\
\textbf{Target:} support ecological monitoring, conservation prioritization, functional-diversity mapping, and analysis of long-term ecosystem stability.}
\par\vspace{2pt}
\TaskPanel{TaskBlue}{2. Input data}{%
\textbf{Scientific data:} the complete 18-year MOD13Q1 EVI collection for the fixed $164\times410$ window: 23 sixteen-day composites per year, with native indices, acquisition timestamps, grid metadata, scaling, source provenance, and geographic bounds. Fill and negative EVI are already zero. Zero is not a positive vegetation observation.\\
\textbf{Auxiliary inputs:} deterministic completeness and provenance manifest for the mounted EVI collection.}
\par\vspace{2pt}
\TaskPanel{TaskGreen}{3. Output specification}{%
\textbf{Scientific product:} \texttt{sierra\_nevada\_eft.npz} contains annual EVI mean, standard deviation, peak month, EFT code, richness, and rarity arrays for $18\times164\times410$, plus eight interannual summary maps on $164\times410$. The circular peak-month summary remains a calendar month in 1--12, and complete $4\times4$ diversity windows anchor at their top-left cell with the declared border convention.\\
\textbf{Supporting material:} \texttt{thresholds.json} records years and fixed EVI mean/SD breaks. A representative six-panel map uses geographic axes and no interpolation. Methodology and code document equations, thresholds, windows, provenance, and deterministic replay.}
\par\vspace{2pt}
\TaskPanel{TaskAmber}{4. Method description (Base, optional)}{%
\textbf{Method flow:} scoped QC and chronological assembly $\rightarrow$ time-series analysis of annual EVI attributes $\rightarrow$ classification with fixed cross-year quartiles $\rightarrow$ aggregation to functional diversity and interannual stability $\rightarrow$ product audit.\\
\textbf{Core idea.} Annual EVI mean, seasonal standard deviation, and peak month summarize productivity, seasonality, and phenology. Combining their classes defines 64 ecosystem functional types whose local richness, rarity, and turnover describe functional diversity.\\
\textbf{Preparation and scoped QC.} Verify all 18 years and 23 composites, preserve source scaling and native grid geometry, and use positive-EVI statistics rather than treating fill zeros as vegetation.\\
\textbf{Primary mechanisms.} Compute annual mean, population SD, and earliest maximum-month. Derive fixed productivity and decreasing-seasonality quartiles from the 18-year record, combine them with four phenological seasons, then calculate moving-window richness, rarity, mode, distinct-type count, and mean pairwise Jaccard dissimilarity.\\
\textbf{Aggregation and audit.} Use all 153 year pairs, preserve circular month conventions and border support, and verify schemas, ranges, thresholds, figure panels, and replay.}

\vspace{6pt}
\TaskScoreIntro{Evaluate S1--S5 in ascending order and stop at the first failed gate. S2 and S3 each require both the stated expert-similarity $S$ and independent field-fidelity $F$ conditions; S4 and S5 then add strict independent improvement.}

\vspace{3pt}
\noindent\begin{tabularx}{\textwidth}{@{}c >{\raggedright\arraybackslash}X@{}}
\toprule
\textbf{Score} & \textbf{Concrete gate}\\
\midrule
0.0 & Exact five-file delivery, NPZ fields/schema/ranges, thresholds, non-degeneracy, figure, methodology, or reproducible code fails.\\
0.2 & Meet the S1 output-validity requirements.\\
0.4 & Meet 0.2 and pass both $S\ge0.72$ and $F\ge0.75$.\\
0.6 & Meet 0.4 and pass both expert/C similarity $S\ge0.92$ and independent-B field fidelity $F\ge0.95$. The frozen expert replay anchors this level.\\
0.8 & Inherit $S\ge0.92$ and $F\ge0.95$ from 0.6. Combined independent circular-month error improves over the expert by $\ge0.25$ month. No new expert-similarity threshold is added.\\
1.0 & Inherit 0.8 and all 0.6 gates. Both site-disjoint and site--year-disjoint independent partitions improve by $\ge0.25$ month. No new expert-similarity threshold is added.\\
\bottomrule
\end{tabularx}
\vspace{2pt}
\noindent{\scriptsize\textcolor{TaskMuted}{$S$ is the mean of five exact-match fractions and four scaled-MAE terms. $F=\min[1,(e_C+\epsilon)/(e_A+\epsilon)]$ from mean circular month error on private field phenology, with $\epsilon=10^{-12}$. Expert products and field observations are evaluator-only.}}
\endgroup

\clearpage

\subsection{Biosphere: July 2015 GOME-2A Monthly TCSIF Reconstruction}
\label{app:task_ecology_tcsif_v15}
\begingroup
\scriptsize
\setlength{\tabcolsep}{3pt}
\renewcommand{\arraystretch}{1.08}
\definecolor{TaskBlue}{HTML}{236FA8}
\definecolor{TaskBlueSoft}{HTML}{EAF3FA}
\definecolor{TaskGreen}{HTML}{2F7D4F}
\definecolor{TaskGreenSoft}{HTML}{EAF5EE}
\definecolor{TaskAmber}{HTML}{9A671D}
\definecolor{TaskAmberSoft}{HTML}{FFF3DE}
\definecolor{TaskInk}{HTML}{243445}
\definecolor{TaskMuted}{HTML}{667680}
\newcommand{\TaskChip}[2]{%
  \parbox[t]{\linewidth}{\colorbox{#1}{\parbox[t]{\dimexpr\linewidth-2\fboxsep\relax}{%
  \centering\vspace{1pt}\textcolor{white}{\scriptsize\bfseries #2}\vspace{1pt}}}}}
\newcommand{\TaxonomyTag}[1]{%
  \textcolor{TaskBlue}{\tiny\bfseries\texttt{#1}}}
\newcommand{\TaskPanel}[3]{%
  \parbox[t]{\linewidth}{%
    \colorbox{#1}{\parbox[t]{\dimexpr\linewidth-2\fboxsep\relax}{%
      \vspace{2pt}\textcolor{white}{\scriptsize\bfseries #2}\vspace{2pt}%
    }}\\[2pt]
    \parbox[t]{\linewidth}{\raggedright #3}%
  }%
}
\newcommand{\TaskScoreIntro}[1]{%
  \noindent\colorbox{TaskBlueSoft}{\parbox{\dimexpr\textwidth-2\fboxsep\relax}{%
  \textcolor{TaskBlue}{\bfseries Cumulative scoring}\quad\textcolor{TaskInk}{#1}}}}

\noindent
\begin{tabularx}{\textwidth}{@{}>{\raggedright\arraybackslash}X c >{\raggedright\arraybackslash}X c >{\raggedright\arraybackslash}X@{}}
\TaskChip{TaskBlue}{Input source families} & \textcolor{TaskMuted}{$\rightarrow$} &
\TaskChip{TaskGreen}{Processing mechanisms} & \textcolor{TaskMuted}{$\rightarrow$} &
\TaskChip{TaskAmber}{Scientific product}\\
\TaxonomyTag{satellite\_observation\_product} \TaxonomyTag{reanalysis\_product} & & scoped QC, physical retrieval, statistical estimation, multi-source fusion, spatial interpolation, aggregation & & monthly all-sky SIF, uncertainties, support counts, method report, reproducible code, visualization
\end{tabularx}

\vspace{5pt}
\noindent

\TaskPanel{TaskBlue}{1. Scientific goal}{%
\textbf{Scientific question:} Solar-induced chlorophyll fluorescence is a direct proxy for terrestrial photosynthesis, but GOME-2A radiance degrades over time and instantaneous clear-sky observations do not represent a cloudy month. How can calibrated spectra, vegetation state, and radiation be combined into a temporally consistent monthly all-sky SIF field?\\
\textbf{Data product:} reconstruct July 2015 monthly 740~nm GOME-2A SIF on the half-open $[100,105)^\circ$E $\times[30,35)^\circ$N window at $0.5^\circ$ resolution.\\
\textbf{Target:} support vegetation photosynthesis, GPP, drought, phenology, and long-term trend analysis. This bounded $10\times10$ reconstruction is not the full 2007--2021 global TCSIF record.}
\par\vspace{2pt}
\TaskPanel{TaskBlue}{2. Input data}{%
\textbf{Scientific data:} target-AOI GOME-2A Band-4 spectra supply radiance, error, geometry, cloud state, EVI, timestamps, and stable identities. Public non-vegetated spectra train and hold out the fluorescence retrieval. Libya-4 GOME-2A spectra and MCD43C4 reflectance/BRDF quality audit calibration stability. MOD13C1 supplies three July EVI composites, and MERRA-2 supplies hourly direct/diffuse PAR.\\
\textbf{Auxiliary inputs:} the manifest and lineage record public schemas, identities, completeness, recoverability, and derivative provenance.}
\par\vspace{2pt}
\TaskPanel{TaskGreen}{3. Output specification}{%
\textbf{Scientific product:} \texttt{monthly\_tcsif\_201507.npz} contains \texttt{monthly\_sif} in mW~m$^{-2}$~sr$^{-1}$~nm$^{-1}$ on the exact $10\times10$ grid, together with Eq.~9 weighted standard error, Eq.~10 propagated uncertainty, candidate/accepted observation counts, accepted UTC-day counts, and exact coordinates. The three floating science arrays share one NaN mask. Counts remain integer zero where appropriate. Valid SIF is strictly between $-5$ and $5$ and uncertainties are 0--10 in the same unit.\\
\textbf{Supporting materials:} \texttt{representative\_tcsif.png} shows submitted SIF, uncertainty, and support. \texttt{processing\_report.md} and \texttt{solution.py} document and reproduce every binding retrieval/upscaling choice deterministically.}
\par\vspace{2pt}
\TaskPanel{TaskAmber}{4. Method description (Base, optional)}{%
\textbf{Method flow:} radiance/error conversion and Libya-4 degradation audit $\rightarrow$ non-vegetated singular-vector training $\rightarrow$ 13-column SIF physical retrieval and QC $\rightarrow$ public zero-offset correction $\rightarrow$ EVI/PAR monthly upscaling $\rightarrow$ gridded uncertainty and audit.\\
\textbf{Core idea.} Multi-source fusion calibrates sensor degradation, retrieves instantaneous SIF from the solar-filling-in signal, and scales clear-sky footprints to monthly all-sky SIF using PAR and EVI.\\
\textbf{Preparation and scoped QC.} Convert photon to energy units, apply the fixed D-factor to radiance and error, inspect schemas/provenance, and enforce cloud, geometry, radiance, channel, EVI, raw-SIF, corrected-SIF, and reduced-$\chi^2$ gates.\\
\textbf{Primary mechanisms.} Use statistical estimation to fit four singular vectors on the public train split, the fixed 13-column weighted design and two-way transmittance, and a public-only latitude-balanced zero-offset model. Decode/aggregate EVI and use periodic/linear spatial interpolation for PAR. Then apply the EVI-dependent PAR upscaling equations.\\
\textbf{Aggregation and audit.} Require $\ge3$ accepted observations spanning $\ge2$ UTC dates, calculate Eq.~9/10 uncertainty separately, preserve NaN science, and verify counts, coordinates, non-degeneracy, and replay.}

\vspace{6pt}
\TaskScoreIntro{Evaluate S1--S5 in ascending order and stop at the first failed gate. Public-A closure precedes private validation. 0.8/1.0 require metric-wise improvement over the expert across producer-granule clusters.}

\vspace{3pt}
\noindent\begin{tabularx}{\textwidth}{@{}c >{\raggedright\arraybackslash}X@{}}
\toprule
\textbf{Score} & \textbf{Concrete gate}\\
\midrule
0.0 & Exact four-file delivery, unpickled NPZ arrays/dtypes/shapes/coordinates, shared NaN mask, physical ranges, non-degenerate support, figure/report semantics, or deterministic public-input-only replay fails.\\
0.2 & Meet the S1 exact-delivery, array/schema, coordinate, physical-range, support, figure/report, and deterministic-replay requirements.\\
0.4 & Meet 0.2. Public-A closure requires candidate counts to reproduce all 2{,}763 target footprints, finite science to exactly equal cells with $\ge3$ accepted observations and $\ge2$ UTC dates, and at least 10 finite cells. All physical/method-semantic checks pass.\\
0.6 & Meet 0.4. Author-level validation on private OCO-2 support requires at least $\lceil0.95\times75\rceil=72$ support keys, equal cluster-mean improvements in $R^2$, slope distance to one, and absolute intercept that are all non-negative, and RMSE to the 100 finite author-C cells $\le0.1$~mW~m$^{-2}$~sr$^{-1}$~nm$^{-1}$.\\
0.8 & Meet 0.6. Every producer-granule cluster has coverage $\ge\max(5,\lceil0.8n\rceil)$. Each metric improves in at least 7 of 8 clusters. All equal cluster-mean improvements are strictly positive.\\
1.0 & Meet 0.8 and improve all three independent-B metrics jointly in at least 7 of 8 clusters (one-sided exact-sign probability $0.03516$).\\
\bottomrule
\end{tabularx}
\vspace{2pt}
\noindent{\scriptsize\textcolor{TaskMuted}{C: private July 2015 expert monthly SIF field. B: private OCO-2 qualifying soundings and 75 support keys in 8 producer-granule clusters. Private values, identities, and matches are not disclosed.}}
\endgroup

\clearpage

\subsection{Biosphere: European Seven-Class Main Fuel Cover}
\label{app:task_land_europe_main_fuel_types_2019_main7_v02}
\begingroup
\scriptsize
\setlength{\tabcolsep}{3pt}
\renewcommand{\arraystretch}{1.08}
\definecolor{TaskBlue}{HTML}{236FA8}
\definecolor{TaskBlueSoft}{HTML}{EAF3FA}
\definecolor{TaskGreen}{HTML}{2F7D4F}
\definecolor{TaskGreenSoft}{HTML}{EAF5EE}
\definecolor{TaskAmber}{HTML}{9A671D}
\definecolor{TaskAmberSoft}{HTML}{FFF3DE}
\definecolor{TaskInk}{HTML}{243445}
\definecolor{TaskMuted}{HTML}{667680}
\newcommand{\TaskChip}[2]{%
  \parbox[t]{\linewidth}{\colorbox{#1}{\parbox[t]{\dimexpr\linewidth-2\fboxsep\relax}{%
  \centering\vspace{1pt}\textcolor{white}{\scriptsize\bfseries #2}\vspace{1pt}}}}}
\newcommand{\TaxonomyTag}[1]{%
  \textcolor{TaskBlue}{\tiny\bfseries\texttt{#1}}}
\newcommand{\TaskPanel}[3]{%
  \parbox[t]{\linewidth}{%
    \colorbox{#1}{\parbox[t]{\dimexpr\linewidth-2\fboxsep\relax}{%
      \vspace{2pt}\textcolor{white}{\scriptsize\bfseries #2}\vspace{2pt}%
    }}\\[2pt]
    \parbox[t]{\linewidth}{\raggedright #3}%
  }%
}
\newcommand{\TaskScoreIntro}[1]{%
  \noindent\colorbox{TaskBlueSoft}{\parbox{\dimexpr\textwidth-2\fboxsep\relax}{%
  \textcolor{TaskBlue}{\bfseries Cumulative scoring}\quad\textcolor{TaskInk}{#1}}}}

\noindent
\begin{tabularx}{\textwidth}{@{}>{\raggedright\arraybackslash}X c >{\raggedright\arraybackslash}X c >{\raggedright\arraybackslash}X@{}}
\TaskChip{TaskBlue}{Input source families} & \textcolor{TaskMuted}{$\rightarrow$} &
\TaskChip{TaskGreen}{Processing mechanisms} & \textcolor{TaskMuted}{$\rightarrow$} &
\TaskChip{TaskAmber}{Scientific product}\\
\TaxonomyTag{satellite\_observation\_product} & & scoped QC, aggregation, multi-source fusion, spatial interpolation, classification & & seven-class main fuel cover, method report, reproducible code, visualization
\end{tabularx}

\vspace{5pt}
\noindent

\TaskPanel{TaskBlue}{1. Scientific goal}{%
\textbf{Scientific question:} Fuel type and cover determine wildfire propagation, emissions, suppression difficulty, and risk to people, but no single land-cover product reliably separates European forest, shrubland, grassland, cropland, wet/peatland, urban, and non-fuel surfaces. How can complementary land-cover products be harmonized into a fire-relevant main-fuel map?\\
\textbf{Data product:} construct a circa-2019 static European seven-class main fuel-cover map at 1~km on the fixed EPSG:3035 grid.\\
\textbf{Target:} support integrated fire-danger assessment, fire-behaviour modelling, emission estimation, prevention planning, and wildland--urban-interface risk analysis. This bounded first-level map is not the full 85-type hierarchical FirEUrisk product or a temporal sequence.}
\par\vspace{2pt}
\TaskPanel{TaskBlue}{2. Input data}{%
\textbf{Scientific data:} four satellite-derived land-cover sources are frozen on the European grid: 2019 Copernicus Global Land Service discrete classes and built-up fraction at 100~m, 2020 ESA CCI land-cover class at 300~m, and 2018 CORINE task-relevant classes at 100~m.\\
\textbf{Auxiliary inputs:} the 1~km grid template defines geometry and the valid-area mask. The data dictionary records epochs, encodings, units, nodata, and resampling semantics. The manifest records versions, licences, hashes, sizes, and raster profiles.}
\par\vspace{2pt}
\TaskPanel{TaskGreen}{3. Output specification}{%
\textbf{Scientific product:} \texttt{fuel\_main7.tif} is a one-band uint8 GeoTIFF with exact $3320\times4030$ EPSG:3035 geometry and nodata~0. Inside the study mask, values 1--7 denote forest, shrubland, grassland, cropland, wet/peatland, urban, and non-fuel. Outside the mask is 0. Coverage must be complete within the mask and retain all seven classes.\\
\textbf{Supporting materials:} \texttt{produce\_product.py} deterministically rebuilds the raster and preview. \texttt{report.md} records inputs, rules, class counts, geometry, software, resources, repeatability, and limitations. \texttt{fuel\_main7\_preview.png} uses the approved rendering script for visual QA.}
\par\vspace{2pt}
\TaskPanel{TaskAmber}{4. Method description (Base, optional)}{%
\textbf{Method flow:} input integrity and schema QC $\rightarrow$ nearest-neighbour alignment and 1~km mode aggregation $\rightarrow$ CGLS baseline classification $\rightarrow$ CCI/CORINE/built-up priority overlays $\rightarrow$ mask/fallback closure and deterministic replay.\\
\textbf{Core idea.} Multi-source fusion lets the broad Copernicus baseline provide coverage while CCI refines forest/non-fuel/shrub/wet/urban classes, CORINE contributes selected woody cropland and wet/peat classes, and built-up fraction identifies urban cover.\\
\textbf{Preparation and scoped QC.} Decode class/nodata semantics, inspect hashes and raster profiles, and use nearest-neighbour spatial interpolation only to align categorical inputs before mode aggregation.\\
\textbf{Primary mechanisms.} Apply the frozen low-to-high priority rules without bilinear class interpolation: map CGLS base classes. Require joint CGLS/CCI forest evidence. Override non-fuel, shrub, wetland, urban, and selected CORINE classes. Assign urban when built-up fraction is $\ge50\%$. Then apply mask and non-fuel fallback.\\
\textbf{Aggregation and audit.} Count classes, verify mask coverage, CRS/transform, non-degeneracy, exact file set, and identical outputs on repeated execution.}

\vspace{6pt}
\TaskScoreIntro{Evaluate S1--S5 in ascending order and stop at the first failed gate. Expert fidelity and five frozen LUCAS validation dimensions are ANDed. High tiers require stable bootstrap improvement.}

\vspace{3pt}
\noindent\begin{tabularx}{\textwidth}{@{}c >{\raggedright\arraybackslash}X@{}}
\toprule
\textbf{Score} & \textbf{Concrete gate}\\
\midrule
0.0 & Exact four-file delivery, GeoTIFF schema/geometry, uint8 codes, mask semantics, reproducibility, report/code minimum size, or figure readability fails.\\
0.2 & Scientific validity: expert-valid coverage $\ge0.95$, all seven valid classes present, and a non-degenerate map.\\
0.4 & Expert fidelity: expert-valid coverage $\ge0.995$, pixel agreement $\ge0.760125$, and macro-F1 $\ge0.663219$.\\
0.6 & Meet 0.4 expert/C fidelity. On 5,016 frozen independent-B LUCAS labels, all five dimensions are non-inferior within 0.005: overall accuracy ($\ge0.58830$), macro-F1 ($\ge0.38188$), worst-class F1 ($\ge-0.005$), macro-block accuracy ($\ge0.61493$), and worst-block accuracy ($\ge0.43364$).\\
0.8 & Meet 0.6. Independent-B improvement stably exceeds the expert by $>0.002$ (95\% bootstrap lower bound) in at least one dimension.\\
1.0 & Meet 0.8. Independent-B improvement stably exceeds the expert by $>0.002$ in every dimension. Bootstrap uses 1{,}000 stratified resamples and a 95\% interval.\\
\bottomrule
\end{tabularx}
\vspace{2pt}
\noindent{\scriptsize\textcolor{TaskMuted}{C: private expert main-fuel raster. B: 5,016 frozen LUCAS field labels, evaluated as overall/macro/worst-class and macro/worst-spatial-block views of the same observations. Private points, labels, block members, and expert metrics beyond the released baselines are not disclosed.}}
\endgroup

\clearpage

\subsection{Biosphere: Two-Region Forest Stand Height}
\label{app:task_land_id72_two_us_region_forest_stand_height_v08}
\begingroup
\scriptsize
\setlength{\tabcolsep}{3pt}
\renewcommand{\arraystretch}{1.08}
\definecolor{TaskBlue}{HTML}{236FA8}
\definecolor{TaskBlueSoft}{HTML}{EAF3FA}
\definecolor{TaskGreen}{HTML}{2F7D4F}
\definecolor{TaskGreenSoft}{HTML}{EAF5EE}
\definecolor{TaskAmber}{HTML}{9A671D}
\definecolor{TaskAmberSoft}{HTML}{FFF3DE}
\definecolor{TaskInk}{HTML}{243445}
\definecolor{TaskMuted}{HTML}{667680}
\newcommand{\TaskChip}[2]{%
  \parbox[t]{\linewidth}{\colorbox{#1}{\parbox[t]{\dimexpr\linewidth-2\fboxsep\relax}{%
  \centering\vspace{1pt}\textcolor{white}{\scriptsize\bfseries #2}\vspace{1pt}}}}}
\newcommand{\TaxonomyTag}[1]{%
  \textcolor{TaskBlue}{\tiny\bfseries\texttt{#1}}}
\newcommand{\TaskPanel}[3]{%
  \parbox[t]{\linewidth}{%
    \colorbox{#1}{\parbox[t]{\dimexpr\linewidth-2\fboxsep\relax}{%
      \vspace{2pt}\textcolor{white}{\scriptsize\bfseries #2}\vspace{2pt}%
    }}\\[2pt]
    \parbox[t]{\linewidth}{\raggedright #3}%
  }%
}
\newcommand{\TaskScoreIntro}[1]{%
  \noindent\colorbox{TaskBlueSoft}{\parbox{\dimexpr\textwidth-2\fboxsep\relax}{%
  \textcolor{TaskBlue}{\bfseries Cumulative scoring}\quad\textcolor{TaskInk}{#1}}}}

\noindent
\begin{tabularx}{\textwidth}{@{}>{\raggedright\arraybackslash}X c >{\raggedright\arraybackslash}X c >{\raggedright\arraybackslash}X@{}}
\TaskChip{TaskBlue}{Input source families} & \textcolor{TaskMuted}{$\rightarrow$} &
\TaskChip{TaskGreen}{Processing mechanisms} & \textcolor{TaskMuted}{$\rightarrow$} &
\TaskChip{TaskAmber}{Scientific product}\\
\TaxonomyTag{satellite\_observation\_product} \TaxonomyTag{derived\_integrated\_product} & & scoped QC, physical retrieval, statistical estimation, multi-source fusion, spatial interpolation, uncertainty quantification & & static forest stand height, method report, reproducible code, visualization
\end{tabularx}

\vspace{5pt}
\noindent

\TaskPanel{TaskBlue}{1. Scientific goal}{%
\textbf{Scientific question:} Forest stand height is a key indicator of carbon storage, habitat structure, and biomass, but GEDI lidar samples are spatially sparse while repeat-pass L-band InSAR provides wall-to-wall coherence without direct height labels. How can their complementary information be fused into continuous stand-height maps?\\
\textbf{Data product:} estimate 1-arc-second static forest stand height, close to GEDI RH98 canopy height, for the Howland (Maine) and Harvard (Massachusetts) AOIs.\\
\textbf{Target:} support forest structure, biomass/carbon assessment, ecosystem monitoring, and validation of spaceborne height retrievals. This is a static composite over two fixed sites, not a dated change product or the paper's full northeast-US/China mosaic.}
\par\vspace{2pt}
\TaskPanel{TaskBlue}{2. Input data}{%
\textbf{Scientific data:} nine ALOS-1 PALSAR Level-1.1 scenes (five Howland, four Harvard) contain HH/HV complex SLC data and calibration metadata. 564 GEDI02\_A V002 subsets provide RH98, quality/degrade flags, sensitivity, solar geometry, location, and elevation. Six SRTMGL1 terrain tiles unify topographic geometry, and native-grid NLCD 2021 land cover distinguishes forest/non-forest context.\\
\textbf{Auxiliary inputs:} frozen AOIs, exact output-grid definitions, acquisition inventory, and data dictionary define scope, geometry, epochs, units, and source mappings.}
\par\vspace{2pt}
\TaskPanel{TaskGreen}{3. Output specification}{%
\textbf{Scientific products:} \texttt{forest\_height\_howland\_us.tif} ($3432\times2037$) and \texttt{forest\_height\_harvard\_us.tif} ($3274\times2040$) are single-band float32 GeoTIFFs on the exact 1-arc-second EPSG:4326 grids. Values are metres and represent static stand height close to RH98. AOI interiors are finite and clipped to 0--50~m, while AOI exteriors are strictly nodata ($-9999$).\\
\textbf{Supporting materials:} \texttt{process.py} rebuilds both products deterministically from public input. \texttt{report.md} documents QC, geometry, features, model/validation design, coverage, limitations, and replay. \texttt{forest\_height\_overview.png} shows both site maps with coordinates and a metre colour bar.}
\par\vspace{2pt}
\TaskPanel{TaskAmber}{4. Method description (Base, optional)}{%
\textbf{Method flow:} CEOS/GEDI/terrain decoding and scoped QC $\rightarrow$ interferometric pair selection and coregistration $\rightarrow$ terrain-corrected SAR feature construction $\rightarrow$ quality-screened GEDI matching $\rightarrow$ site/spatial-block regression and full-AOI inference.\\
\textbf{Core idea.} Multi-source fusion combines InSAR coherence and polarimetric features, which vary with canopy volume and temporal decorrelation, with sparse but direct GEDI RH98 labels. SRTM supplies geometric context and NLCD separates forest from other surfaces.\\
\textbf{Preparation and scoped QC.} Read scene metadata and complex calibration, build viable site/time pairs, perform orbit/geometric checks and subpixel registration, remove flat-earth and terrain effects, and require GEDI quality flag 1, degrade flag 0, finite RH98, sensitivity $\ge0.90$, and valid location/height.\\
\textbf{Primary mechanisms.} Construct intensity, polarization ratio, phase stability, and coherence features. Use spatial interpolation for aligned predictors. Apply site- and block-isolated statistical estimation/physical retrieval to avoid shot-neighbor leakage. Predict continuously and perform uncertainty quantification.\\
\textbf{Aggregation and audit.} Clip to 0--50~m, verify AOI/nodata closure, non-degenerate spatial texture, exact grids, coverage, and deterministic replay.}

\vspace{6pt}
\TaskScoreIntro{Evaluate S1--S5 in ascending order and stop at the first failed gate. Expert consistency is required before site-disjoint LVIS superiority. High tiers use strict block-bootstrap improvement.}

\vspace{3pt}
\noindent\begin{tabularx}{\textwidth}{@{}c >{\raggedright\arraybackslash}X@{}}
\toprule
\textbf{Score} & \textbf{Concrete gate}\\
\midrule
0.0 & Exact five-file delivery, safe ordinary files, exact grid/CRS/transform, float32 schema, nodata semantics, finite 0--50~m AOI coverage, non-degeneracy, reproducibility, report/figure, or private-path prohibition fails.\\
0.2 & Both rasters pass delivery, schema, physical validity, AOI coverage, and structural checks.\\
0.4 & Deterministic target-blind expert samples pass coarse agreement: MAE $\le8$~m, absolute bias $\le5$~m, and $R^2\ge0.2$.\\
0.6 & On both site-disjoint independent-B LVIS supports, candidate/expert-C MAE and RMSE ratios are $\le1.02$, and absolute candidate bias is $\le\max(\mathrm{author\ absolute\ bias}+0.5\,\mathrm{m},1.0\,\mathrm{m})$.\\
0.8 & Meet 0.6. On 451,356 Howland independent-B LVIS RH100 supports in 33 blocks, relative MAE improves by $\ge2\%$, RMSE is strictly lower, and the 95\% block-bootstrap upper delta-MAE is $<0$.\\
1.0 & Meet 0.8. On 417,024 Harvard independent-B LVIS RH98 supports in 29 blocks, relative MAE improves by $\ge5\%$, RMSE is strictly lower, at least 60\% of blocks improve, and bootstrap upper delta-MAE is $<0$ (2{,}000 replicates). On both sites, at least 1{,}000 independent observations with height $\ge30$~m must also satisfy candidate/expert-C MAE and RMSE ratios $\le1.02$, with the S3 bias allowance.\\
\bottomrule
\end{tabularx}
\vspace{2pt}
\noindent{\scriptsize\textcolor{TaskMuted}{C: private expert stand-height products. B: Howland 2009 and Harvard 2021 LVIS airborne-lidar supports, disjoint by site and from A/C. Private pixels, matches, and block members are not disclosed.}}
\endgroup

\clearpage

\subsection{Land Surface: 30-Arc-Second Topsoil and Subsoil Carbon Turnover-time Maps}
\label{app:task_ecology_soc_turnover_time_v06}
\begingroup
\scriptsize
\setlength{\tabcolsep}{3pt}
\renewcommand{\arraystretch}{1.08}
\definecolor{TaskBlue}{HTML}{236FA8}
\definecolor{TaskBlueSoft}{HTML}{EAF3FA}
\definecolor{TaskGreen}{HTML}{2F7D4F}
\definecolor{TaskGreenSoft}{HTML}{EAF5EE}
\definecolor{TaskAmber}{HTML}{9A671D}
\definecolor{TaskAmberSoft}{HTML}{FFF3DE}
\definecolor{TaskInk}{HTML}{243445}
\definecolor{TaskMuted}{HTML}{667680}
\newcommand{\TaskChip}[2]{%
  \parbox[t]{\linewidth}{\colorbox{#1}{\parbox[t]{\dimexpr\linewidth-2\fboxsep\relax}{%
  \centering\vspace{1pt}\textcolor{white}{\scriptsize\bfseries #2}\vspace{1pt}}}}}
\newcommand{\TaxonomyTag}[1]{%
  \textcolor{TaskBlue}{\tiny\bfseries\texttt{#1}}}
\newcommand{\TaskPanel}[3]{%
  \parbox[t]{\linewidth}{%
    \colorbox{#1}{\parbox[t]{\dimexpr\linewidth-2\fboxsep\relax}{%
      \vspace{2pt}\textcolor{white}{\scriptsize\bfseries #2}\vspace{2pt}%
    }}\\[2pt]
    \parbox[t]{\linewidth}{\raggedright #3}%
  }%
}
\newcommand{\TaskScoreIntro}[1]{%
  \noindent\colorbox{TaskBlueSoft}{\parbox{\dimexpr\textwidth-2\fboxsep\relax}{%
  \textcolor{TaskBlue}{\bfseries Cumulative scoring}\quad\textcolor{TaskInk}{#1}}}}

\noindent
\begin{tabularx}{\textwidth}{@{}>{\raggedright\arraybackslash}X c >{\raggedright\arraybackslash}X c >{\raggedright\arraybackslash}X@{}}
\TaskChip{TaskBlue}{Input source families} & \textcolor{TaskMuted}{$\rightarrow$} &
\TaskChip{TaskGreen}{Processing mechanisms} & \textcolor{TaskMuted}{$\rightarrow$} &
\TaskChip{TaskAmber}{Scientific product}\\
\TaxonomyTag{in\_situ\_observation\_product} \TaxonomyTag{derived\_integrated\_product} & & scoped QC, multi-source fusion, statistical estimation, spatial interpolation & & depth-resolved SOC turnover time, method report, reproducible code, visualization
\end{tabularx}

\vspace{5pt}
\noindent

\TaskPanel{TaskBlue}{1. Scientific goal}{%
\textbf{Scientific question:} Soil organic carbon turnover time determines how long carbon persists in soils, but its depth dependence and nonlinear responses to climate, soil chemistry, physics, and terrain remain difficult to observe spatially. How can sparse point estimates be mapped separately for topsoil and subsoil?\\
\textbf{Data product:} construct mean apparent SOC turnover-time maps for topsoil (0--30~cm) and subsoil (30--100~cm) over $5$--$15^\circ$E and $45$--$55^\circ$N on a 30-arc-second grid.\\
\textbf{Target:} support carbon-cycle modelling, carbon management, soil-climate feedback analysis, and Earth-system-model benchmarking. This bounded Central-European window is not the paper's global uncertainty-mapping product.}
\par\vspace{2pt}
\TaskPanel{TaskBlue}{2. Input data}{%
\textbf{Scientific data:} public depth-resolved point estimates contain 659 topsoil and 311 subsoil turnover-time labels. The aligned covariate stack supplies ten common predictors (temperature, precipitation, elevation, slope, terrain roughness/position, and topographic wetness indices) and six depth-resolved soil predictors (clay, sand, silt, nitrogen, pH, and cation exchange capacity).\\
\textbf{Auxiliary inputs:} the support mask identifies 1,148,684 cells with complete predictors and the formal output domain. The manifest records source families, units, depth aggregation, scope, and hashes.}
\par\vspace{2pt}
\TaskPanel{TaskGreen}{3. Output specification}{%
\textbf{Scientific product:} \texttt{soc\_turnover\_time.nc} contains the sole variable \texttt{turnover\_time} in years for layer 0 topsoil and layer 1 subsoil on the exact $2\times1200\times1200$ grid and coordinates. Formal-support values are finite and strictly positive. Every unsupported cell is the declared fill value. Genuine fine-scale texture is retained rather than smoothed or filled with climatology/constants.\\
\textbf{Supporting materials:} \texttt{representative.png} shows uninterpolated topsoil and subsoil panels with depth-specific colour ranges. \texttt{methodology.md} and \texttt{build\_product.py} document predictor checks, spatial validation, model settings, diagnostics, software, execution, and limitations.}
\par\vspace{2pt}
\TaskPanel{TaskAmber}{4. Method description (Base, optional)}{%
\textbf{Method flow:} predictor and label QC $\rightarrow$ depth-specific point-to-grid sampling $\rightarrow$ spatially aware random-forest diagnostics $\rightarrow$ all-label refitting $\rightarrow$ supported-grid prediction and audit.\\
\textbf{Core idea.} Multi-source fusion combines climate, terrain, and depth-resolved soil covariates with public point labels. Random-forest statistical estimation captures nonlinear environment--turnover relationships without pooling depths.\\
\textbf{Preparation and scoped QC.} Inspect distributions, missingness, scale, spatial clustering, outliers, skew, and depth differences. Use all 16 predictors and only matching public labels for each depth.\\
\textbf{Primary mechanisms.} Select random-forest settings with deterministic A-only spatial diagnostics, refit independently on all eligible labels for each depth, transform targets defensibly, predict every support cell in deterministic chunks, and use spatial interpolation only through the fitted model over supplied covariates.\\
\textbf{Aggregation and audit.} Check positive physical values, exact support/fill behavior, coordinates, layer order, spatial texture and offline reproducibility.}

\vspace{6pt}
\TaskScoreIntro{Evaluate S1--S5 in ascending order and stop at the first failed gate. Expert agreement controls the base tiers. Strict spatially held-out improvement over the expert is required for 0.8/1.0.}

\vspace{3pt}
\noindent\begin{tabularx}{\textwidth}{@{}c >{\raggedright\arraybackslash}X@{}}
\toprule
\textbf{Score} & \textbf{Concrete gate}\\
\midrule
0.0 & Exact deliverables, NetCDF schema/coordinates, layer order, support/fill semantics, finite positive supported values, non-degenerate texture, figure/report, provenance, or reproducibility fails.\\
0.2 & Meet the S1 formal-delivery, schema, support/fill, physical-validity, non-degeneracy, figure/report, provenance, and reproducibility requirements.\\
0.4 & Meet 0.2. Expert/C full-support fit: log RMSE $\le0.75$, log MAE $\le0.55$, $r\ge0.6$. Independent-B held-out degradation remains $\le100\%$ above the expert baseline.\\
0.6 & Meet 0.4. Expert/C full-support fit: log RMSE $\le0.08$, log MAE $\le0.05$, $r\ge0.99$, with independent-B held-out degradation $\le25\%$.\\
0.8 & Meet 0.6. On both depths and the aggregate 375 spatially tile-held-out independent-B observations, relative error reduction is $\ge2\%$ and correlation degrades by no more than 0.02.\\
1.0 & Meet 0.8 and achieve independent-B relative error reduction $\ge10\%$, improve in $\ge60\%$ of held-out tiles, and obtain a 5\% bootstrap lower relative gain $\ge2\%$ (1{,}000 resamples).\\
\bottomrule
\end{tabularx}
\vspace{2pt}
\noindent{\scriptsize\textcolor{TaskMuted}{C: private expert topsoil/subsoil maps on formal support. B: 253 topsoil and 122 subsoil eligible held-out observations. Private values, exact support, and matches are not disclosed.}}
\endgroup

\clearpage

\subsection{Land Surface: Global 0.5-Degree Reconstructed Topsoil DOC Concentration}
\label{app:task_ecology_soil_doc_concentration_v07}
\begingroup
\scriptsize
\setlength{\tabcolsep}{3pt}
\renewcommand{\arraystretch}{1.08}
\definecolor{TaskBlue}{HTML}{236FA8}
\definecolor{TaskBlueSoft}{HTML}{EAF3FA}
\definecolor{TaskGreen}{HTML}{2F7D4F}
\definecolor{TaskGreenSoft}{HTML}{EAF5EE}
\definecolor{TaskAmber}{HTML}{9A671D}
\definecolor{TaskAmberSoft}{HTML}{FFF3DE}
\definecolor{TaskInk}{HTML}{243445}
\definecolor{TaskMuted}{HTML}{667680}
\newcommand{\TaskChip}[2]{%
  \parbox[t]{\linewidth}{\colorbox{#1}{\parbox[t]{\dimexpr\linewidth-2\fboxsep\relax}{%
  \centering\vspace{1pt}\textcolor{white}{\scriptsize\bfseries #2}\vspace{1pt}}}}}
\newcommand{\TaxonomyTag}[1]{%
  \textcolor{TaskBlue}{\tiny\bfseries\texttt{#1}}}
\newcommand{\TaskPanel}[3]{%
  \parbox[t]{\linewidth}{%
    \colorbox{#1}{\parbox[t]{\dimexpr\linewidth-2\fboxsep\relax}{%
      \vspace{2pt}\textcolor{white}{\scriptsize\bfseries #2}\vspace{2pt}%
    }}\\[2pt]
    \parbox[t]{\linewidth}{\raggedright #3}%
  }%
}
\newcommand{\TaskScoreIntro}[1]{%
  \noindent\colorbox{TaskBlueSoft}{\parbox{\dimexpr\textwidth-2\fboxsep\relax}{%
  \textcolor{TaskBlue}{\bfseries Cumulative scoring}\quad\textcolor{TaskInk}{#1}}}}

\noindent
\begin{tabularx}{\textwidth}{@{}>{\raggedright\arraybackslash}X c >{\raggedright\arraybackslash}X c >{\raggedright\arraybackslash}X@{}}
\TaskChip{TaskBlue}{Input source families} & \textcolor{TaskMuted}{$\rightarrow$} &
\TaskChip{TaskGreen}{Processing mechanisms} & \textcolor{TaskMuted}{$\rightarrow$} &
\TaskChip{TaskAmber}{Scientific product}\\
\TaxonomyTag{laboratory\_analysis\_product} \TaxonomyTag{derived\_integrated\_product} & & scoped QC, statistical estimation, multi-source fusion, spatial interpolation, aggregation, uncertainty quantification & & global topsoil DOC, uncertainty, method record, visualization
\end{tabularx}

\vspace{5pt}
\noindent

\TaskPanel{TaskBlue}{1. Scientific goal}{%
\textbf{Scientific question:} Dissolved organic carbon is the most active soil carbon pool and links decomposition, leaching, microbial activity, plant productivity, and climate feedback, but global DOC observations are sparse and its environmental controls are nonlinear. How can site measurements and continuous environmental predictors be generalized into a global topsoil DOC map?\\
\textbf{Data product:} reconstruct global $0.5^\circ$ climatological monthly, depth-resolved, and annual 0--30~cm soil DOC concentration plus relative uncertainty from 399 complete public training rows and fourteen predictors.\\
\textbf{Target:} support soil-carbon cycling, ecosystem-service assessment, biogeochemical modelling, and carbon-management analysis. This bounded reconstruction is not the paper's full 12,807-observation, $0.05^\circ$ global product.}
\par\vspace{2pt}
\TaskPanel{TaskBlue}{2. Input data}{%
\textbf{Scientific data:} the public training-support table supplies complete-case topsoil DOC labels and matching site support. The predictor archive contains fourteen continuous fields: MAT, MAP, ETM, SVP, SVT, elevation, sand, clay, depth, SOC, pH, bulk density, MBC, and C:N.\\
\textbf{Auxiliary inputs:} the input manifest and attribution record define hashes, source identities, licences, predictor semantics, support recovery, and public-A provenance.}
\par\vspace{2pt}
\TaskPanel{TaskGreen}{3. Output specification}{%
\textbf{Scientific products:} \texttt{soil\_doc\_prediction.nc} contains DOC in mg~kg$^{-1}$ at months 1--12, depth supports 5 and 20~cm, and $0.5^\circ$ global coordinates, plus 0--15/0--30~cm monthly and annual fields and relative uncertainty. DOC is 0--7,859~mg~kg$^{-1}$ on the exact public support mask. Unsupported cells are NaN. Depth and annual means follow the fixed closure formulas.\\
\textbf{Supporting materials:} \texttt{method.json} records model family, 399 training rows, predictor names, 500 uncertainty builds, reproducibility settings, and input provenance. \texttt{doc\_prediction\_overview.png} shows annual mean DOC and relative uncertainty.}
\par\vspace{2pt}
\TaskPanel{TaskAmber}{4. Method description (Base, optional)}{%
\textbf{Method flow:} training/predictor QC $\rightarrow$ multi-source predictor alignment and spatial interpolation $\rightarrow$ deterministic random-forest statistical estimation $\rightarrow$ month/depth prediction $\rightarrow$ 500-build uncertainty quantification $\rightarrow$ closure aggregation and audit.\\
\textbf{Core idea.} Multi-source fusion combines elevation, climate seasonality, soil texture/chemistry, depth, microbial carbon, and C:N. Random forests represent their nonlinear interactions while sparse observations constrain absolute concentrations.\\
\textbf{Preparation and scoped QC.} Verify hashes and support, use only the fourteen named predictors and complete public training rows, and preserve the public support mask rather than extrapolating to unsupported cells.\\
\textbf{Primary mechanisms.} Fit reproducible random-forest regression. Predict 12 months at 5 and 20~cm. Aggregate with fixed 0--15/0--30~cm weights and unweighted annual means. Run 500 repeated fits and divide population SD by the mean for relative uncertainty.\\
\textbf{Aggregation and audit.} Check exact axes and closure, physical range, shared finite/NaN support, uncertainty semantics, method metadata, and figure structure.}

\vspace{6pt}
\TaskScoreIntro{Evaluate S1--S5 in ascending order and stop at the first failed gate. Delivery and product closure precede private-site accuracy. High tiers require block-wise improvement and plausible uncertainty.}

\vspace{3pt}
\noindent\begin{tabularx}{\textwidth}{@{}c >{\raggedright\arraybackslash}X@{}}
\toprule
\textbf{Score} & \textbf{Concrete gate}\\
\midrule
0.0 & Exact three-file delivery, exact latitude/longitude vectors, NetCDF schema, support/finiteness, DOC range, closure, uncertainty/method metadata, or figure closure fails.\\
0.2 & Delivery and figure closure pass.\\
0.4 & Method and NetCDF/product closure pass.\\
0.6 & On 46 private B sites, RMSE $\le84.1105$~mg~kg$^{-1}$ (no worse than the author baseline), and quartet-weighted annual 0--30 cm DOC RMSE to the author product is $\le84.1105$~mg~kg$^{-1}$.\\
0.8 & Meet 0.6. Overall RMSE $\le79.9050$~mg~kg$^{-1}$ (5\% better). All four power-block MAEs pass 77.4818/29.1946/86.9994/54.2348~mg~kg$^{-1}$. Median relative uncertainty $\le0.1$.\\
1.0 & Meet 0.8. Independent-B overall RMSE $\le75.6994$~mg~kg$^{-1}$ (10\% better). All block MAEs pass 73.4038/27.6581/82.4205/51.3803~mg~kg$^{-1}$. Median uncertainty $\le0.075$ and p95 uncertainty $\le0.2$.\\
\bottomrule
\end{tabularx}
\vspace{2pt}
\noindent{\scriptsize\textcolor{TaskMuted}{B: 46 private held-out DOC sites partitioned into four power blocks. Author baseline RMSE 84.1105 and MAE 65.4976~mg~kg$^{-1}$. Private locations, values, and block members are not disclosed.}}
\endgroup

\clearpage

\subsection{Land Surface: European LUCAS Crop-Sequence Types}
\label{app:task_land_crop_sequence_eu_lucas_2012_2018}
\begingroup
\scriptsize
\setlength{\tabcolsep}{3pt}
\renewcommand{\arraystretch}{1.08}
\definecolor{TaskBlue}{HTML}{236FA8}
\definecolor{TaskBlueSoft}{HTML}{EAF3FA}
\definecolor{TaskGreen}{HTML}{2F7D4F}
\definecolor{TaskGreenSoft}{HTML}{EAF5EE}
\definecolor{TaskAmber}{HTML}{9A671D}
\definecolor{TaskAmberSoft}{HTML}{FFF3DE}
\definecolor{TaskInk}{HTML}{243445}
\definecolor{TaskMuted}{HTML}{667680}
\newcommand{\TaskChip}[2]{%
  \parbox[t]{\linewidth}{\colorbox{#1}{\parbox[t]{\dimexpr\linewidth-2\fboxsep\relax}{%
  \centering\vspace{1pt}\textcolor{white}{\scriptsize\bfseries #2}\vspace{1pt}}}}}
\newcommand{\TaxonomyTag}[1]{%
  \textcolor{TaskBlue}{\tiny\bfseries\texttt{#1}}}
\newcommand{\TaskPanel}[3]{%
  \parbox[t]{\linewidth}{%
    \colorbox{#1}{\parbox[t]{\dimexpr\linewidth-2\fboxsep\relax}{%
      \vspace{2pt}\textcolor{white}{\scriptsize\bfseries #2}\vspace{2pt}%
    }}\\[2pt]
    \parbox[t]{\linewidth}{\raggedright #3}%
  }%
}
\newcommand{\TaskScoreIntro}[1]{%
  \noindent\colorbox{TaskBlueSoft}{\parbox{\dimexpr\textwidth-2\fboxsep\relax}{%
  \textcolor{TaskBlue}{\bfseries Cumulative scoring}\quad\textcolor{TaskInk}{#1}}}}

\noindent
\begin{tabularx}{\textwidth}{@{}>{\raggedright\arraybackslash}X c >{\raggedright\arraybackslash}X c >{\raggedright\arraybackslash}X@{}}
\TaskChip{TaskBlue}{Input source families} & \textcolor{TaskMuted}{$\rightarrow$} &
\TaskChip{TaskGreen}{Processing mechanisms} & \textcolor{TaskMuted}{$\rightarrow$} &
\TaskChip{TaskAmber}{Scientific product}\\
\TaxonomyTag{in\_situ\_observation\_product} & & scoped QC, aggregation, classification & & crop-sequence point product, method report, reproducible code, visualization
\end{tabularx}

\vspace{5pt}
\noindent

\TaskPanel{TaskBlue}{1. Scientific goal}{%
\textbf{Scientific question:} Crop diversification affects nutrient cycling, soil fertility, pest regulation, yields, and ecosystem services, but Europe lacked a continental description of dominant crop sequences. How can three temporally incomplete LUCAS surveys identify recurrent agricultural sequence types?\\
\textbf{Data product:} reconstruct 21,620 geolocated European point records observed in 2012, 2015, and 2018, with eight crop-group frequencies and one of eight semantic crop-sequence types.\\
\textbf{Target:} provide a baseline for agroecological transition, crop-rotation research, pesticide/nutrient management, biodiversity, and agricultural policy analysis. The Base variant must use a deterministic non-author classifier rather than the paper's PCA-plus-Ward workflow.}
\par\vspace{2pt}
\TaskPanel{TaskBlue}{2. Input data}{%
\textbf{Scientific data:} the sole input is the frozen Harmonised LUCAS ZIP containing a 1,351,293-row, 117-column CSV ($\approx1.60$~GB). Relevant fields are point ID, survey year, NUTS geography, latitude/longitude, and land-cover code \texttt{lc1}. Records must be streamed and filtered to supported agricultural codes and points with one conflict-free record in each of 2012, 2015, and 2018.}
\par\vspace{2pt}
\TaskPanel{TaskGreen}{3. Output specification}{%
\textbf{Scientific product:} \texttt{crop\_sequence\_product.csv} contains exactly 21,620 unique points sorted by numeric \texttt{point\_id} and 18 required columns: identity/geography, coordinates, the three original \texttt{lc1} codes, eight frequency fields, and semantic \texttt{crop\_sequence\_type}. Frequencies may only be $0$, $1/3$, $2/3$, or 1. They are not renormalized when accepted codes fall outside the eight groups.\\
\textbf{Supporting materials:} \texttt{process\_lucas.py} rebuilds the CSV and map from the ZIP. \texttt{report.md} documents filtering counts, frequencies, method, semantic naming, class counts, software, checks, and limitations. \texttt{crop\_sequence\_map.png} plots all points by class with coordinates and an English legend.}
\par\vspace{2pt}
\TaskPanel{TaskAmber}{4. Method description (Base, optional)}{%
\textbf{Method flow:} streaming input QC $\rightarrow$ three-campaign point identity pivot $\rightarrow$ fixed crop-group frequency aggregation $\rightarrow$ deterministic non-author classification $\rightarrow$ semantic one-to-one label matching and audit.\\
\textbf{Core idea.} Three observations sample a seven-year sequence. Crop-group frequencies summarize recurrent composition when exact succession order is unobserved: cereals, corn, rapeseed, sunflower, pulses, root crops, forage legumes, and temporary grasslands characterize agronomically distinct rotation regimes.\\
\textbf{Preparation and scoped QC.} Retain 2012/2015/2018 records with supported agricultural codes. Require non-conflicting identity and coordinates in all years. Retain mixed sequences containing E20 but discard sequences where all three years are E20. Derive NUTS3 only from a unique non-empty observed value.\\
\textbf{Primary mechanisms.} Count each fixed crop group across three years, divide by three, choose a reproducible classifier other than PCA(7)+Ward, use deterministic tie-breaking, and assign exactly eight clusters. Match each semantic label to the cluster whose centre is dominated by cereals or the corresponding non-cereal feature.\\
\textbf{Aggregation and audit.} Verify row/column order, exact strings and coordinates, allowed frequency values, eight non-degenerate classes, semantic dominance, deterministic replay, and map/report completeness.}

\vspace{6pt}
\TaskScoreIntro{Evaluate S1--S5 in ascending order and stop at the first failed gate. Product validity precedes expert agreement. 0.8/1.0 require strict LPIS geographic improvement beyond the author typology.}

\vspace{3pt}
\noindent\begin{tabularx}{\textwidth}{@{}c >{\raggedright\arraybackslash}X@{}}
\toprule
\textbf{Score} & \textbf{Concrete gate}\\
\midrule
0.0 & Exact four-file delivery, 21,620-row schema/order, exact identity/geography/codes, allowed frequencies, semantic labels, deterministic replay, report/code/figure minimums, or class validity fails.\\
0.2 & Product validity passes: numeric tolerances ($5\times10^{-13}$ for frequencies, $10^{-9}$ degrees for coordinates) and at least 10 points per class.\\
0.4 & Author-product agreement: accuracy $\ge0.70$, minimum class recall $\ge0.40$, and macro-F1 $\ge0.65$.\\
0.6 & Author-level agreement: accuracy $\ge0.98$, minimum class recall $\ge0.90$, macro-F1 $\ge0.97$. LPIS distribution is non-inferior within $10^{-12}$ and Eurostat consistency is preserved.\\
0.8 & Meet 0.6. Strictly improve independent-B LPIS distributions by more than 25\% of the precomputed attainable author-to-target gap in every frozen core block C01--C04.\\
1.0 & Meet 0.8. Retain all C01--C04 gains and strictly improve both independent-B held-out extension blocks E01--E02 while preserving the Eurostat guard.\\
\bottomrule
\end{tabularx}
\vspace{2pt}
\noindent{\scriptsize\textcolor{TaskMuted}{C: private expert crop-sequence product. Independent references are frozen LPIS blocks and Eurostat support (224 comparison pairs). Private rows, targets, block members, and attainable-gap values are not disclosed.}}
\endgroup

\clearpage

\subsection{Land Surface: All-Weather Land Surface Temperature}
\label{app:task_land_id68_all_weather_lst_multisite_v03}
\begingroup
\scriptsize
\setlength{\tabcolsep}{3pt}
\renewcommand{\arraystretch}{1.08}
\definecolor{TaskBlue}{HTML}{236FA8}
\definecolor{TaskBlueSoft}{HTML}{EAF3FA}
\definecolor{TaskGreen}{HTML}{2F7D4F}
\definecolor{TaskGreenSoft}{HTML}{EAF5EE}
\definecolor{TaskAmber}{HTML}{9A671D}
\definecolor{TaskAmberSoft}{HTML}{FFF3DE}
\definecolor{TaskInk}{HTML}{243445}
\definecolor{TaskMuted}{HTML}{667680}
\newcommand{\TaskChip}[2]{%
  \parbox[t]{\linewidth}{\colorbox{#1}{\parbox[t]{\dimexpr\linewidth-2\fboxsep\relax}{%
  \centering\vspace{1pt}\textcolor{white}{\scriptsize\bfseries #2}\vspace{1pt}}}}}
\newcommand{\TaxonomyTag}[1]{%
  \textcolor{TaskBlue}{\tiny\bfseries\texttt{#1}}}
\newcommand{\TaskPanel}[3]{%
  \parbox[t]{\linewidth}{%
    \colorbox{#1}{\parbox[t]{\dimexpr\linewidth-2\fboxsep\relax}{%
      \vspace{2pt}\textcolor{white}{\scriptsize\bfseries #2}\vspace{2pt}%
    }}\\[2pt]
    \parbox[t]{\linewidth}{\raggedright #3}%
  }%
}
\newcommand{\TaskScoreIntro}[1]{%
  \noindent\colorbox{TaskBlueSoft}{\parbox{\dimexpr\textwidth-2\fboxsep\relax}{%
  \textcolor{TaskBlue}{\bfseries Cumulative scoring}\quad\textcolor{TaskInk}{#1}}}}

\noindent
\begin{tabularx}{\textwidth}{@{}>{\raggedright\arraybackslash}X c >{\raggedright\arraybackslash}X c >{\raggedright\arraybackslash}X@{}}
\TaskChip{TaskBlue}{Input source families} & \textcolor{TaskMuted}{$\rightarrow$} &
\TaskChip{TaskGreen}{Processing mechanisms} & \textcolor{TaskMuted}{$\rightarrow$} &
\TaskChip{TaskAmber}{Scientific product}\\
\TaxonomyTag{satellite\_observation\_product} \TaxonomyTag{reanalysis\_product} \TaxonomyTag{derived\_integrated\_product} & & scoped QC, physical retrieval, multi-source fusion, spatial interpolation, aggregation, gap filling & & daily all-weather land-surface temperature maps\\
\end{tabularx}

\vspace{5pt}
\noindent

\TaskPanel{TaskBlue}{1. Scientific goal}{%
\textbf{Scientific question:} Land-surface temperature controls surface energy balance, evapotranspiration, drought, and ecological processes, but thermal infrared satellites omit cloudy pixels. Can MODIS thermal observations, radiation predictors, and an all-weather reanalysis background produce seamless daily LST across frozen North American tiles?\\
\textbf{Data product:} 45 daily-mean all-weather LST maps in kelvin at 1~km for five MODIS tiles on nine fixed UTC dates.\\
\textbf{Target:} provide spatially complete temperature over valid land, including cloudy pixels, without inventing values outside the frozen support.}
\par\vspace{2pt}
\TaskPanel{TaskBlue}{2. Input data}{%
\textbf{Scientific data:} \textbf{Satellite observation:} 312 Terra/Aqua Collection-6.1 L1B top-of-atmosphere radiance files. \textbf{Derived/integrated products:} GLASS albedo/QA plus downward shortwave and longwave radiation. \textbf{Reanalysis:} hourly ERA5-Land skin temperature.\\
\textbf{Scientific processing support:} paired MOD03/MYD03 geolocation granules assign Earth coordinates and swath support to radiance observations.\\
\textbf{Auxiliary inputs:} the frozen source, size, and checksum manifest for all 700 public input objects.}
\par\vspace{2pt}
\TaskPanel{TaskGreen}{3. Output specification}{%
\textbf{Scientific product:} exactly 45 GeoTIFFs, one per date--tile pair, on fixed $1200\times1200$ MODIS sinusoidal grids. Each contains daily-mean all-weather LST in kelvin, finite in 180--360~K over the public land support and NoData outside it.\\
\textbf{Supporting material:} \texttt{process.py}, \texttt{report.md}, and a readable validation overview are the only additional files, for 48 outputs total. The report documents input inspection, pairing, QA, alignment, aggregation, all-weather estimation, coverage, limitations, and replay.}
\par\vspace{2pt}
\TaskPanel{TaskAmber}{4. Method description (Base, optional)}{%
\textbf{Method flow:} scoped QC and swath geolocation $\rightarrow$ physical retrieval of clear-sky thermal evidence $\rightarrow$ spatial interpolation of albedo, radiation, and daily ERA5-Land background $\rightarrow$ multi-source fusion and gap filling for all-weather LST $\rightarrow$ aggregation by UTC day and tile $\rightarrow$ product audit.\\
\textbf{Core idea.} ERA5-Land supplies the smooth all-weather temperature background. MODIS bands~31/32 add high-resolution clear-sky thermal detail. Downward radiation distinguishes cloudy/sunny energy regimes. The source paper operationalizes this complementarity with sequential boosted instantaneous and daily LST models. This bounded case has no withheld station labels, so it must learn or apply a public-only correction to the ERA background rather than replay author weights.\\
\textbf{Preparation and scoped QC.} Pair Terra/Aqua radiance with geolocation by platform, day, and time. Decode bands 31/32, QA, angles, scales, and fills. QA-filter albedo. Aggregate valid 500~m source pixels to the fixed 1~km support.\\
\textbf{Primary mechanisms.} Geolocate clear MODIS observations to the target tiles, aggregate QA-valid 500~m albedo to 1~km, map radiation by nearest neighbour, average ERA5-Land over the UTC day and reproject bilinearly, then fuse these predictors with a deterministic XGBoost-style correction. Select diagnostics by spatial block or overpass group, apply one frozen model to every date/tile, and aggregate valid overpasses without random pixel leakage.\\
\textbf{Aggregation and audit.} Apply one frozen processor to all date/tile pairs, aggregate valid overpasses to UTC days, fill only within valid land, and verify range, coverage, spatial texture, support, and replay.}

\vspace{6pt}
\TaskScoreIntro{Evaluate S1--S5 in ascending order and stop at the first failed gate. Delivery and physical usability precede expert-product agreement. High tiers require strict improvement over station-day baselines on disjoint years.}

\vspace{3pt}
\noindent\begin{tabularx}{\textwidth}{@{}c >{\raggedright\arraybackslash}X@{}}
\toprule
\textbf{Score} & \textbf{Concrete gate}\\
\midrule
0.0 & Exact 48-file delivery, 45 raster schemas/grids, report/code/figure validity, or support identity fails.\\
0.2 & Every raster has $\ge98\%$ valid-land coverage, no finite values outside support, 180--360~K range, $\ge100$ unique values, and spatial SD $\ge0.5$~K.\\
0.4 & Pooled expert agreement passes RMSE $\le8$~K and correlation $\ge0.80$.\\
0.6 & Pooled expert/C replay passes RMSE $\le0.05$~K and correlation $\ge0.9999$. On all 213 independent-B 2019 station days, pooled RMSE is $\le1.05\times$ the author baseline and every tile is within its baseline tile RMSE $+0.25$~K.\\
0.8 & Meet 0.6. On all 213 independent-B 2019 station days, RMSE is $<2.626$~K ($>1\%$ gain over baseline), and every tile is within its baseline tile RMSE $+0.25$~K.\\
1.0 & Meet 0.8. On all 210 independent-B 2020 station days, RMSE is $<2.454$~K ($>1\%$ gain), and every tile strictly improves over its baseline RMSE.\\
\bottomrule
\end{tabularx}
\vspace{2pt}
\noindent{\scriptsize\textcolor{TaskMuted}{Expert rasters, station-day observations, matching support, and baseline values are evaluator-only.}}
\endgroup

\clearpage

\subsection{Land Surface: Local Surface Energy-Conservation Fluxes}
\label{app:task_land_id71_coseb_local_v03}
\begingroup
\scriptsize
\setlength{\tabcolsep}{3pt}
\renewcommand{\arraystretch}{1.08}
\definecolor{TaskBlue}{HTML}{236FA8}
\definecolor{TaskBlueSoft}{HTML}{EAF3FA}
\definecolor{TaskGreen}{HTML}{2F7D4F}
\definecolor{TaskGreenSoft}{HTML}{EAF5EE}
\definecolor{TaskAmber}{HTML}{9A671D}
\definecolor{TaskAmberSoft}{HTML}{FFF3DE}
\definecolor{TaskInk}{HTML}{243445}
\definecolor{TaskMuted}{HTML}{667680}
\newcommand{\TaskChip}[2]{%
  \parbox[t]{\linewidth}{\colorbox{#1}{\parbox[t]{\dimexpr\linewidth-2\fboxsep\relax}{%
  \centering\vspace{1pt}\textcolor{white}{\scriptsize\bfseries #2}\vspace{1pt}}}}}
\newcommand{\TaxonomyTag}[1]{%
  \textcolor{TaskBlue}{\tiny\bfseries\texttt{#1}}}
\newcommand{\TaskPanel}[3]{%
  \parbox[t]{\linewidth}{%
    \colorbox{#1}{\parbox[t]{\dimexpr\linewidth-2\fboxsep\relax}{%
      \vspace{2pt}\textcolor{white}{\scriptsize\bfseries #2}\vspace{2pt}%
    }}\\[2pt]
    \parbox[t]{\linewidth}{\raggedright #3}%
  }%
}
\newcommand{\TaskScoreIntro}[1]{%
  \noindent\colorbox{TaskBlueSoft}{\parbox{\dimexpr\textwidth-2\fboxsep\relax}{%
  \textcolor{TaskBlue}{\bfseries Cumulative scoring}\quad\textcolor{TaskInk}{#1}}}}

\noindent
\begin{tabularx}{\textwidth}{@{}>{\raggedright\arraybackslash}X c >{\raggedright\arraybackslash}X c >{\raggedright\arraybackslash}X@{}}
\TaskChip{TaskBlue}{Input source families} & \textcolor{TaskMuted}{$\rightarrow$} &
\TaskChip{TaskGreen}{Processing mechanisms} & \textcolor{TaskMuted}{$\rightarrow$} &
\TaskChip{TaskAmber}{Scientific product}\\
\TaxonomyTag{derived\_integrated\_product} & & scoped QC, multi-source fusion, statistical estimation, physical retrieval, aggregation & & daily regional surface-flux product, method report, reproducible code, visualization
\end{tabularx}

\vspace{5pt}
\noindent

\TaskPanel{TaskBlue}{1. Scientific goal}{%
\textbf{Scientific question:} Surface radiation and turbulent/soil heat fluxes govern land--atmosphere exchange, but many products retrieve only one component or fit components independently. Combining them can violate radiation and heat balance. How can a daily, spatially resolved dataset estimate all eight components consistently?\\
\textbf{Data product:} reconstruct \texttt{SWIN}, \texttt{SWOUT}, \texttt{LWIN}, \texttt{LWOUT}, \texttt{Rn}, \textit{LE}, \textit{H}, and \textit{G} for ten fixed CONUS regions and four seasonal 30-day windows (120 days) on $0.05^\circ$ WGS84 grids.\\
\textbf{Target:} support coupled analyses of climate feedbacks, water and energy cycling, ecosystems, agriculture, drought, and solar-energy resources with flux components that close the surface energy budget.}
\par\vspace{2pt}
\TaskPanel{TaskBlue}{2. Input data}{%
\textbf{Scientific data:} a frozen 19-predictor, paper-aligned cube on the required region--time--grid support. It combines ERA5-Land meteorology/radiation/soil state, GLASS and MODIS canopy structure, GMTED topography, CO$_2$, coordinates, and solar geometry. The predictor mix supplies atmosphere, vegetation, soil, terrain, and location context without exposing target fluxes.\\
\textbf{Auxiliary inputs:} strict region/time/extent definitions, predictor lineage, and the participant manifest with field encodings, licence, and hash information.}
\par\vspace{2pt}
\TaskPanel{TaskGreen}{3. Output specification}{%
\textbf{Scientific product:} \texttt{coseb\_daily.nc} contains the eight flux variables for dimensions $(\mathrm{region},\mathrm{time},y,x)=10\times120\times40\times40$, with exact public region names/time coordinates and W~m$^{-2}$ units. Each variable needs finite support $\geq0.99$, a non-degenerate field, and its released plausible range. At least one complete eight-flux tuple is required.\\
\textbf{Supporting materials:} \texttt{process.py} rebuilds product and figure from public inputs using portable paths. \texttt{report.md} documents decoding, method, QC, missing data, physical constraints, and limitations. \texttt{summary.png} provides readable multi-region, seasonal, and variable visual QA.}
\par\vspace{2pt}
\TaskPanel{TaskAmber}{4. Method description (Base, optional)}{%
\textbf{Method flow:} predictor decoding and scoped QC $\rightarrow$ multi-source fusion on the fixed grid $\rightarrow$ joint statistical estimation of eight fluxes $\rightarrow$ physical retrieval of closure terms $\rightarrow$ daily-grid aggregation and product audit.\\
\textbf{Core idea.} The paper's CoSEB framework treats the eight components as a coordinated surface-energy system rather than eight independent targets: meteorology constrains radiative forcing, canopy and soil state mediate partitioning, terrain and solar geometry control available energy, and conservation laws couple the outputs.\\
\textbf{Preparation and scoped QC.} Verify region/time/grid alignment, predictor identities and units, finite support, and declared encodings. Preserve native predictor variation rather than broadcasting a station value, regional mean, or single pixel.\\
\textbf{Primary mechanisms.} Build a deterministic multivariate regression or another reproducible joint estimator from the fused predictors, predict all eight daily fields, and enforce both radiation and heat balance for every complete flux tuple.\\
\textbf{Aggregation and audit.} Retain exact daily/region ordering, check ranges, non-degeneracy, closure tolerance, report/code content, figure readability, and byte-identical replay in the same environment.}

\vspace{6pt}
\TaskScoreIntro{Evaluate S1--S5 in ascending order and stop at the first failed gate. Physical closure and product validity precede private independent-site performance. High tiers compare the agent with a frozen human-expert product.}

\vspace{3pt}
\noindent\begin{tabularx}{\textwidth}{@{}c >{\raggedright\arraybackslash}X@{}}
\toprule
\textbf{Score} & \textbf{Concrete gate}\\
\midrule
0.0 & Exact four-file delivery, schema/coordinates/units, portable replay code, readable report/figure, finite fraction $\geq0.99$, plausible non-degenerate ranges, or closure fails. Closure residuals must both be $\leq0.25$~W~m$^{-2}$.\\
0.2 & Meet the S1 delivery, schema, replay, report/figure, physical-validity, non-degeneracy, and closure requirements.\\
0.4 & Meet 0.2. For every supported variable--metric station group, at least 80\% of station groups have error $\leq1.25\times$ expert error or $R^2$ drop $\leq0.10$.\\
0.6 & Meet 0.4. At least 80\% of independent-B station groups in every supported variable--metric group are expert-level: error $\leq1.05\times$ expert error and $R^2$ drop $\leq0.02$. Full-product RMSE to the author/C product is $\le37.52/14.20/22.47/13.78/29.66/30.87/29.75/5.69$~W~m$^{-2}$ for SWIN/SWOUT/LWIN/LWOUT/Rn/LE/H/G.\\
0.8 & Meet 0.6 and stably improve at least one variable--metric group in $\geq80\%$ of station groups: error $\leq0.98\times$ expert or $R^2$ gain $\geq0.02$.\\
1.0 & Meet 0.8. Every supported variable--metric group on both independent-B axes has such stable strict improvement and both axes are represented.\\
\bottomrule
\end{tabularx}
\vspace{2pt}
\noindent{\scriptsize\textcolor{TaskMuted}{Metrics are RMSE, MAE, absolute bias, and $R^2$ against private observations on 9 NOAA SURFRAD radiation stations and 3 spatially matched public CONUS flux stations. Private station values, coordinates, and expert-product thresholds are not disclosed.}}
\endgroup

\clearpage

\subsection{Land Surface: NZ West Coast beach topography 30 m reconstruction (NZ-BeachTopo30, 2018-2023 inputs)}
\label{app:task_land_nz_beachtopo30_westcoast_v07}
\begingroup
\scriptsize
\setlength{\tabcolsep}{3pt}
\renewcommand{\arraystretch}{1.08}
\definecolor{TaskBlue}{HTML}{236FA8}
\definecolor{TaskBlueSoft}{HTML}{EAF3FA}
\definecolor{TaskGreen}{HTML}{2F7D4F}
\definecolor{TaskGreenSoft}{HTML}{EAF5EE}
\definecolor{TaskAmber}{HTML}{9A671D}
\definecolor{TaskAmberSoft}{HTML}{FFF3DE}
\definecolor{TaskInk}{HTML}{243445}
\definecolor{TaskMuted}{HTML}{667680}
\newcommand{\TaskChip}[2]{%
  \parbox[t]{\linewidth}{\colorbox{#1}{\parbox[t]{\dimexpr\linewidth-2\fboxsep\relax}{%
  \centering\vspace{1pt}\textcolor{white}{\scriptsize\bfseries #2}\vspace{1pt}}}}}
\newcommand{\TaxonomyTag}[1]{%
  \textcolor{TaskBlue}{\tiny\bfseries\texttt{#1}}}
\newcommand{\TaskPanel}[3]{%
  \parbox[t]{\linewidth}{%
    \colorbox{#1}{\parbox[t]{\dimexpr\linewidth-2\fboxsep\relax}{%
      \vspace{2pt}\textcolor{white}{\scriptsize\bfseries #2}\vspace{2pt}%
    }}\\[2pt]
    \parbox[t]{\linewidth}{\raggedright #3}%
  }%
}
\newcommand{\TaskScoreIntro}[1]{%
  \noindent\colorbox{TaskBlueSoft}{\parbox{\dimexpr\textwidth-2\fboxsep\relax}{%
  \textcolor{TaskBlue}{\bfseries Cumulative scoring}\quad\textcolor{TaskInk}{#1}}}}

\noindent
\begin{tabularx}{\textwidth}{@{}>{\raggedright\arraybackslash}X c >{\raggedright\arraybackslash}X c >{\raggedright\arraybackslash}X@{}}
\TaskChip{TaskBlue}{Input source families} & \textcolor{TaskMuted}{$\rightarrow$} &
\TaskChip{TaskGreen}{Processing mechanisms} & \textcolor{TaskMuted}{$\rightarrow$} &
\TaskChip{TaskAmber}{Scientific product}\\
\TaxonomyTag{satellite\_observation\_product} \TaxonomyTag{derived\_integrated\_product} & & scoped QC, multi-source fusion, statistical estimation, gap filling & & seamless regional beach-topography product, model report, visualization
\end{tabularx}

\vspace{5pt}
\noindent

\TaskPanel{TaskBlue}{1. Scientific goal}{%
\textbf{Scientific question:} Beaches buffer hazards and support ecosystems, but tidal inundation leaves systematic voids in coastal DEMs, breaking continuity across the land--sea interface. How can sparse photon altimetry and multispectral time series fill the missing intertidal topography without degrading a reliable backshore baseline?\\
\textbf{Data product:} reconstruct seamless EGM2008 beach elevations for 29 fixed 10~km tiles on New Zealand's South Island west coast, using 2018--2023 Sentinel-2 context and ICESat-2 control labels while preserving valid DeltaDTM cells.\\
\textbf{Target:} provide continuous 30~m topography for coastal inundation modelling, erosion and hazard assessment, ecosystem management, and scalable intertidal DEM reconstruction.}
\par\vspace{2pt}
\TaskPanel{TaskBlue}{2. Input data}{%
\textbf{Scientific data:} 18,740 ICESat-2 ATL03 median elevation labels in EGM2008 metres, a derived feature table supplying DeltaDTM height/gap flags, twelve B2/B3/B4/B8 percentile reflectances, coastline and inland distances, and relative position, and 29 DeltaDTM baseline/template tiles.\\
\textbf{Auxiliary inputs:} locked OSM beach polygons, per-tile authoritative CRS/transform/width/height definitions, and the column/licence documentation.}
\par\vspace{2pt}
\TaskPanel{TaskGreen}{3. Output specification}{%
\textbf{Scientific product:} 29 float32 GeoTIFFs named by tile ID, on the native 1-arcsecond EPSG:4326 grid. Values are EGM2008 elevation in metres from $-50$ to 500 with nodata $-9999$: retain DeltaDTM where valid, predict flagged intertidal gaps, and leave non-beach or unsupported cells missing. Production targets $\geq98\%$ beach-cell coverage per tile.\\
\textbf{Supporting materials:} \texttt{run\_report.json} records model settings, features, train/predict counts, per-tile filled cells, and notes. \texttt{figure\_reconstruction.png} shows reconstructed elevation with an EGM2008 colourbar.}
\par\vspace{2pt}
\TaskPanel{TaskAmber}{4. Method description (Base, optional)}{%
\textbf{Method flow:} feature and elevation scoped QC $\rightarrow$ multi-source fusion at DeltaDTM cells $\rightarrow$ gradient-tree statistical estimation $\rightarrow$ selective intertidal gap filling $\rightarrow$ baseline-preserving composition and audit.\\
\textbf{Core idea.} DeltaDTM is a reliable stable-backshore skeleton. ICESat-2 supplies sparse but accurate elevation control. Low/median/high Sentinel-2 reflectance percentiles encode tidal exposure and moisture. Distances and relative position constrain beach-profile morphology.\\
\textbf{Preparation and scoped QC.} Join labels to feature cells by tile, row, and column. Train only complete-feature samples with elevation from $-2$ to 10~m. Standardize using training statistics. Keep valid baseline cells and the frozen grid unchanged.\\
\textbf{Primary mechanisms.} Fit a deterministic gradient-boosted regressor (optionally SMOGN-balanced on the training split only) from seventeen predictors, predict only flagged gap cells with complete Sentinel-2 features, then mosaic predictions with valid DeltaDTM.\\
\textbf{Aggregation and audit.} Check exact tile identity, datum/units, range, nodata, non-degeneracy, beach coverage, baseline preservation, report fields, figure readability, and reproducibility.}

\vspace{6pt}
\TaskScoreIntro{Evaluate S1--S5 in ascending order and stop at the first failed gate. Structure and coverage precede private airborne-LiDAR accuracy. High tiers require both west-coast regions and a 100~m proximity holdout from public ICESat-2 labels.}

\vspace{3pt}
\noindent\begin{tabularx}{\textwidth}{@{}c >{\raggedright\arraybackslash}X@{}}
\toprule
\textbf{Score} & \textbf{Concrete gate}\\
\midrule
0.0 & A tile, report key, readable PNG figure, exact EPSG/transform/shape, $[-50,500]$~m range, non-degeneracy, or $\geq50\%$ domain/support coverage fails.\\
0.2 & Delivery, range, coverage, and non-degeneracy pass.\\
0.4 & On covered private B support, RMSE $\leq1.95$~m and MAE $\leq1.15$~m.\\
0.6 & In each independent-B region, RMSE and MAE are no worse than the private author/C bilinear baseline, and candidate-vs-author RMSE is $\le1.5282$~m (R1) and $\le1.5481$~m (R2).\\
0.8 & Meet 0.6. Both regions have tile-bootstrap mean absolute-error improvement below 0 with 95\% CI upper bound $<0$ (2000 resamples), coverage $\geq98\%$, intertidal-void RMSE $\leq0.94$~m, and restricted RMSE $\leq0.92\times$ author (gates 0.9935 and 1.3902~m).\\
1.0 & Meet 0.8. Improve independent-B restricted RMSE to $\leq0.80\times$ author (0.8637 and 1.2088~m) and void RMSE to $\leq0.80\times$ author (0.8484 and 0.8427~m).\\
\bottomrule
\end{tabularx}
\vspace{2pt}
\noindent{\scriptsize\textcolor{TaskMuted}{B is withheld airborne LiDAR on R1 north and R2 south west-coast regions. High-tier paired improvement excludes evaluation samples within 100~m of public ICESat-2 labels. Private locations and values are not disclosed.}}
\endgroup

\clearpage

\subsection{Terrestrial Hydrosphere: Daily Two-source IVD Evapotranspiration for 1--26 March 2000}
\label{app:task_hydrology_camele_ivd_et_v04}
\begingroup
\scriptsize
\setlength{\tabcolsep}{3pt}
\renewcommand{\arraystretch}{1.08}
\definecolor{TaskBlue}{HTML}{236FA8}
\definecolor{TaskBlueSoft}{HTML}{EAF3FA}
\definecolor{TaskGreen}{HTML}{2F7D4F}
\definecolor{TaskGreenSoft}{HTML}{EAF5EE}
\definecolor{TaskAmber}{HTML}{9A671D}
\definecolor{TaskAmberSoft}{HTML}{FFF3DE}
\definecolor{TaskInk}{HTML}{243445}
\definecolor{TaskMuted}{HTML}{667680}
\newcommand{\TaskChip}[2]{%
  \parbox[t]{\linewidth}{\colorbox{#1}{\parbox[t]{\dimexpr\linewidth-2\fboxsep\relax}{%
  \centering\vspace{1pt}\textcolor{white}{\scriptsize\bfseries #2}\vspace{1pt}}}}}
\newcommand{\TaxonomyTag}[1]{%
  \textcolor{TaskBlue}{\tiny\bfseries\texttt{#1}}}
\newcommand{\TaskPanel}[3]{%
  \parbox[t]{\linewidth}{%
    \colorbox{#1}{\parbox[t]{\dimexpr\linewidth-2\fboxsep\relax}{%
      \vspace{2pt}\textcolor{white}{\scriptsize\bfseries #2}\vspace{2pt}%
    }}\\[2pt]
    \parbox[t]{\linewidth}{\raggedright #3}%
  }%
}
\newcommand{\TaskScoreIntro}[1]{%
  \noindent\colorbox{TaskBlueSoft}{\parbox{\dimexpr\textwidth-2\fboxsep\relax}{%
  \textcolor{TaskBlue}{\bfseries Cumulative scoring}\quad\textcolor{TaskInk}{#1}}}}

\noindent
\begin{tabularx}{\textwidth}{@{}>{\raggedright\arraybackslash}X c >{\raggedright\arraybackslash}X c >{\raggedright\arraybackslash}X@{}}
\TaskChip{TaskBlue}{Input source families} & \textcolor{TaskMuted}{$\rightarrow$} &
\TaskChip{TaskGreen}{Processing mechanisms} & \textcolor{TaskMuted}{$\rightarrow$} &
\TaskChip{TaskAmber}{Scientific product}\\
\TaxonomyTag{reanalysis\_product} \TaxonomyTag{derived\_integrated\_product} & & scoped QC, time-series analysis, statistical estimation, multi-source fusion & & fused daily ET field, method report, reproducible code, visualization
\end{tabularx}

\vspace{5pt}
\noindent

\TaskPanel{TaskBlue}{1. Scientific goal}{%
\textbf{Scientific question:} Evapotranspiration links land water, energy, and carbon cycling, but individual reanalysis- and satellite-driven ET products disagree and dense global truth observations are unavailable. How can two collocated ET series be fused without designating either one as observed truth?\\
\textbf{Data product:} construct a daily two-source fused ET field for 1--26 March 2000 on the supplied $0.1^\circ$ EPSG:4326 $11\times11$ grid, using a fixed lag-1 instrumental-variable derivation calibrated over all 310 public days.\\
\textbf{Target:} reduce dependence on arbitrary averaging or a selected reference product and provide a bounded CAMELE-style ET benchmark for water-cycle analysis, model evaluation, and assimilation.}
\par\vspace{2pt}
\TaskPanel{TaskBlue}{2. Input data}{%
\textbf{Scientific data:} complete 310-day (26 February--31 December 2000) ERA5-Land and PMLv2-v017 daily ET fields in mm~d$^{-1}$, with source dates and PML valid-area diagnostics. Both fields cover the fixed $0.1^\circ$ grid from $10.0$--$11.0^\circ$E and $46.0$--$45.0^\circ$N.\\
\textbf{Auxiliary inputs:} public provenance, completeness/physical-range profile, and recoverability records documenting the bounded reconstruction. They contain no target values.}
\par\vspace{2pt}
\TaskPanel{TaskGreen}{3. Output specification}{%
\textbf{Scientific product:} \texttt{fused\_et.nc} has dimensions $(\mathrm{time},\mathrm{latitude},\mathrm{longitude})=26\times11\times11$ and floating-point \texttt{fused\_et} in mm~d$^{-1}$ with EPSG:4326 grid mapping. All 3,146 values must be finite, non-constant, and within $[-5,25]$~mm~d$^{-1}$. Required attributes fix the calibration/delivery periods and one-day lag.\\
\textbf{Supporting materials:} \texttt{representative\_et.png} compares delivery-period mean ERA5-Land, PML, and fused ET on one shared 0--3~mm~d$^{-1}$ scale. \texttt{report.md} documents the method and diagnostics. \texttt{processing.py} deterministically rebuilds all files from public inputs.}
\par\vspace{2pt}
\TaskPanel{TaskAmber}{4. Method description (Base, optional)}{%
\textbf{Method flow:} complete-series scoped QC $\rightarrow$ lag-1 time-series analysis $\rightarrow$ covariance-based statistical estimation of scale and errors $\rightarrow$ common-space multi-source fusion $\rightarrow$ fallback assignment and product audit.\\
\textbf{Core idea.} IVD uses each product's lag-1 autocovariance as instrumental information: after rescaling PML to ERA5-Land dynamic range, random-error variances estimate inverse-variance weights without treating either product as truth.\\
\textbf{Preparation and scoped QC.} Process all 310 calibration days without lag tuning, alternate sources, interpolation, smoothing, or clipping. Accept IVD only when both series and every derived term are finite and physically admissible.\\
\textbf{Primary mechanisms.} For accepted cells (status 1, 56 cells), calculate $s=\sqrt{L_{xx}/L_{yy}}$, transform PML into ERA5-Land space, derive nonnegative error variances and closed weights, and fuse. For invalid IVD with both daily inputs (status 2, 65 cells), use equal weights and the untransformed mean. Preserve missing support as status 0.\\
\textbf{Aggregation and audit.} Apply fixed weights to the 26 delivery days, verify status/weight closure, coordinates, range, non-degeneracy, attributes, figure panels, and deterministic replay.}

\vspace{6pt}
\TaskScoreIntro{Evaluate S1--S5 in ascending order and stop at the first failed gate. S2 and S3 each require both expert CAMELE product (C) agreement and partially independent MOD16 (B) non-inferiority; S4 and S5 additionally require genuine B superiority.}

\vspace{3pt}
\noindent\begin{tabularx}{\textwidth}{@{}c >{\raggedright\arraybackslash}X@{}}
\toprule
\textbf{Score} & \textbf{Concrete gate}\\
\midrule
0.0 & Exact ordinary four-file delivery, size limits, readable PNG figure, NetCDF schema/coordinates/attributes, finite non-degenerate target, $[-5,25]$~mm~d$^{-1}$ range, or replay artifacts fail.\\
0.2 & Meet the S1 valid-delivery requirements.\\
0.4 & Meet 0.2. Loose C similarity (RMSE $\leq0.56$, MAE $\leq0.42$, correlation $\geq0.75$, absolute bias $\leq0.37$~mm~d$^{-1}$) and B non-inferiority (RMSE and MAE $\leq1.50\times$ expert, bias excess $\leq0.15$) both pass.\\
0.6 & Meet 0.4. Strict C similarity on all 3,146 cells: RMSE $\leq0.28$, MAE $\leq0.21$, correlation $\geq0.895$, absolute bias $\leq0.185$~mm~d$^{-1}$. B non-inferiority tightens to $1.10\times$ expert RMSE/MAE and bias excess $\leq0.05$.\\
0.8 & Meet 0.6. On 380 B supports, beat expert by $\geq5\%$ relative and $\geq0.02$~mm~d$^{-1}$ absolute RMSE, $\geq0.015$ MAE, $\geq0.05$ correlation, and $\geq0.02$ bias reduction. Paired squared-error LCB $\geq0.005$ (10,000 cluster bootstraps) and all four temporal plus four spatial groups non-inferior within 0.005.\\
1.0 & Meet 0.8 in every independent-B $4\times4$ temporal--spatial block (minimum 19 supports): relative RMSE gain $\geq5\%$, absolute RMSE gain $\geq0.01$, MAE gain $\geq0.005$, positive paired squared-error gain, and block LCB $\geq0.002$.\\
\bottomrule
\end{tabularx}
\vspace{2pt}
\noindent{\scriptsize\textcolor{TaskMuted}{B compares four delivery-period segment means with a private MOD16 axis. C is the frozen expert CAMELE product. Private reference values, support indices, and expert fields are not disclosed.}}
\endgroup

\clearpage

\subsection{Terrestrial Hydrosphere: Daily Latent-heat-flux Prolongation at Three FLUXNET Sites}
\label{app:task_hydrology_fluxnet2015_et_benchmark_v05}
\begingroup
\scriptsize
\setlength{\tabcolsep}{3pt}
\renewcommand{\arraystretch}{1.08}
\definecolor{TaskBlue}{HTML}{236FA8}
\definecolor{TaskBlueSoft}{HTML}{EAF3FA}
\definecolor{TaskGreen}{HTML}{2F7D4F}
\definecolor{TaskGreenSoft}{HTML}{EAF5EE}
\definecolor{TaskAmber}{HTML}{9A671D}
\definecolor{TaskAmberSoft}{HTML}{FFF3DE}
\definecolor{TaskInk}{HTML}{243445}
\definecolor{TaskMuted}{HTML}{667680}
\newcommand{\TaskChip}[2]{%
  \parbox[t]{\linewidth}{\colorbox{#1}{\parbox[t]{\dimexpr\linewidth-2\fboxsep\relax}{%
  \centering\vspace{1pt}\textcolor{white}{\scriptsize\bfseries #2}\vspace{1pt}}}}}
\newcommand{\TaxonomyTag}[1]{%
  \textcolor{TaskBlue}{\tiny\bfseries\texttt{#1}}}
\newcommand{\TaskPanel}[3]{%
  \parbox[t]{\linewidth}{%
    \colorbox{#1}{\parbox[t]{\dimexpr\linewidth-2\fboxsep\relax}{%
      \vspace{2pt}\textcolor{white}{\scriptsize\bfseries #2}\vspace{2pt}%
    }}\\[2pt]
    \parbox[t]{\linewidth}{\raggedright #3}%
  }%
}
\newcommand{\TaskScoreIntro}[1]{%
  \noindent\colorbox{TaskBlueSoft}{\parbox{\dimexpr\textwidth-2\fboxsep\relax}{%
  \textcolor{TaskBlue}{\bfseries Cumulative scoring}\quad\textcolor{TaskInk}{#1}}}}

\noindent
\begin{tabularx}{\textwidth}{@{}>{\raggedright\arraybackslash}X c >{\raggedright\arraybackslash}X c >{\raggedright\arraybackslash}X@{}}
\TaskChip{TaskBlue}{Input source families} & \textcolor{TaskMuted}{$\rightarrow$} &
\TaskChip{TaskGreen}{Processing mechanisms} & \textcolor{TaskMuted}{$\rightarrow$} &
\TaskChip{TaskAmber}{Scientific product}\\
\TaxonomyTag{in\_situ\_observation\_product} \TaxonomyTag{reanalysis\_product} \TaxonomyTag{satellite\_observation\_product} & & scoped QC, multi-source fusion, time-series analysis, statistical estimation, gap filling & & prolonged station LE series, method record, reproducible code, visualization
\end{tabularx}

\vspace{5pt}
\noindent

\TaskPanel{TaskBlue}{1. Scientific goal}{%
\textbf{Scientific question:} Eddy-covariance latent heat flux is a trusted ET benchmark, but FLUXNET2015 ends in 2014 and contains long gaps, limiting calibration and validation of newer models and products. How can historical tower LE be prolonged through the satellite era without target-period labels?\\
\textbf{Data product:} reconstruct daily mean LE for US-MMS, US-Ne1, and US-NR1 over 2015--2022 from site-specific historical FLUXNET labels and seven aligned ERA5-Land/MODIS predictors.\\
\textbf{Target:} extend the observational benchmark for ET model development, product validation, water--carbon-cycle monitoring, and climate-change analysis.}
\par\vspace{2pt}
\TaskPanel{TaskBlue}{2. Input data}{%
\textbf{Scientific data:} 10,164 quality-controlled historical FLUXNET2015 daily LE training rows and 8,766 complete target rows. Seven site/date-aligned predictors are ERA5-Land air temperature, wind speed, relative humidity, incoming shortwave/longwave radiation, pressure, and MODIS MYD13Q1 NDVI. Target rows deliberately omit LE labels.\\
\textbf{Auxiliary inputs:} column-level FLUXNET2015/ERA5-Land/MODIS provenance and bounded-scope record.}
\par\vspace{2pt}
\TaskPanel{TaskGreen}{3. Output specification}{%
\textbf{Scientific product:} \texttt{daily\_le\_prolonged.csv.gz} contains exactly 8,766 unique rows with header \texttt{site\_id,date,le\_w\_m2}. Sites follow US-MMS, US-Ne1, US-NR1, each with all 2,922 ascending 2015--2022 local dates. LE is finite W~m$^{-2}$, non-degenerate, and within $[-100,350]$.\\
\textbf{Supporting materials:} \texttt{method.json} records input hash, predictors, validation fidelity, and complete pre-filter training counts 2,970/3,504/3,690. \texttt{representative\_daily\_le.png} stacks centred 7-day means by site on a common $-30$ to 200~W~m$^{-2}$ axis. \texttt{solution.py} deterministically rebuilds all deliverables.}
\par\vspace{2pt}
\TaskPanel{TaskAmber}{4. Method description (Base, optional)}{%
\textbf{Method flow:} site-specific scoped QC $\rightarrow$ multi-source fusion of meteorology and NDVI $\rightarrow$ time-series analysis and blocked statistical estimation $\rightarrow$ residual bias correction $\rightarrow$ target-period gap filling and audit.\\
\textbf{Core idea.} The seven predictors represent the meteorological forcing and vegetation state that control latent-heat exchange. A second random forest learns systematic residual structure left by the first, improving high/low flux behavior while preserving site identity.\\
\textbf{Preparation and scoped QC.} Verify hashes, roles, columns, ordering, finite predictors, target support, and absent target labels. Train each site independently with contiguous-year or blocked-time validation rather than random row leakage.\\
\textbf{Primary mechanisms.} Fit RF1 to historical LE, compute observed minus RF1 residuals, fit RF2 to those residuals, select small deterministic hyperparameter sets, refit on all eligible training rows, and predict target LE as RF1 plus RF2. Preserve genuine negative values and record model settings, validation folds, candidates, shifts, and clipping.\\
\textbf{Aggregation and audit.} Emit every target key once. Check site/date order, finite range, seasonal and radiation responses, method provenance, figure readability, and deterministic replay.}

\vspace{6pt}
\TaskScoreIntro{Evaluate S1--S5 in ascending order and stop at the first failed gate. Public physical fidelity and the joint expert-product/independent-observation gates precede robust improvement against independent post-2014 tower observations.}

\vspace{3pt}
\noindent\begin{tabularx}{\textwidth}{@{}c >{\raggedright\arraybackslash}X@{}}
\toprule
\textbf{Score} & \textbf{Concrete gate}\\
\midrule
0.0 & Exact four-file delivery, method keys/training counts, readable PNG figure, 8,766-key schema/order, finite $[-100,350]$~W~m$^{-2}$ values, site standard deviation $\geq1$, or reproducible code fails.\\
0.2 & Formal target delivery and method/figure contracts pass.\\
0.4 & Meet 0.2. Both loose per-site C agreement (normalized RMSE $\leq0.25$, normalized MAE $\leq0.20$, normalized absolute bias $\leq0.08$, and correlation $\geq0.95$) and independent-B non-inferiority (worst-site RMSE/MAE degradation $\leq5\%$) pass.\\
0.6 & Meet 0.4. Strict per-site expert/C agreement passes: normalized RMSE $\leq0.12$, normalized MAE $\leq0.08$, normalized absolute bias $\leq0.03$, and correlation $\geq0.99$. Independent-B worst-site RMSE/MAE degradation remains $\leq5\%$.\\
0.8 & Meet 0.6. In all six independent-B station-period blocks (three sites $\times$ 2015--2018/2019--2022, each $\geq300$ rows), RMSE and MAE each improve over the expert by $\geq0.1$~W~m$^{-2}$ and $\geq2\%$ relative gain.\\
1.0 & Meet 0.8. The same double independent-B improvement passes in all 12 site--season blocks (three sites $\times$ DJF/MAM/JJA/SON), with 14-day moving-block bootstrap lower bounds $>0.1$~W~m$^{-2}$ for both RMSE and MAE (2,000 resamples, 5th percentile).\\
\bottomrule
\end{tabularx}
\vspace{2pt}
\noindent{\scriptsize\textcolor{TaskMuted}{C is the three-site, 2015--2022 subset of the author Zenodo V1.0 prolonged daily LE product, with only selection and decimal formatting. It is not a benchmark-fitted reconstruction. B is independent post-2014 tower LE. Private values, support rows, block members beyond site/season, and resampling draws are not disclosed.}}
\endgroup

\clearpage

\subsection{Terrestrial Hydrosphere: Global 1 km Surface Soil Moisture for 9 October 2016}
\label{app:task_hydrology_glass_global_1km_daily_sm_v08}
\begingroup
\scriptsize
\setlength{\tabcolsep}{3pt}
\renewcommand{\arraystretch}{1.08}
\definecolor{TaskBlue}{HTML}{236FA8}
\definecolor{TaskBlueSoft}{HTML}{EAF3FA}
\definecolor{TaskGreen}{HTML}{2F7D4F}
\definecolor{TaskGreenSoft}{HTML}{EAF5EE}
\definecolor{TaskAmber}{HTML}{9A671D}
\definecolor{TaskAmberSoft}{HTML}{FFF3DE}
\definecolor{TaskInk}{HTML}{243445}
\definecolor{TaskMuted}{HTML}{667680}
\newcommand{\TaskChip}[2]{%
  \parbox[t]{\linewidth}{\colorbox{#1}{\parbox[t]{\dimexpr\linewidth-2\fboxsep\relax}{%
  \centering\vspace{1pt}\textcolor{white}{\scriptsize\bfseries #2}\vspace{1pt}}}}}
\newcommand{\TaxonomyTag}[1]{%
  \textcolor{TaskBlue}{\tiny\bfseries\texttt{#1}}}
\newcommand{\TaskPanel}[3]{%
  \parbox[t]{\linewidth}{%
    \colorbox{#1}{\parbox[t]{\dimexpr\linewidth-2\fboxsep\relax}{%
      \vspace{2pt}\textcolor{white}{\scriptsize\bfseries #2}\vspace{2pt}%
    }}\\[2pt]
    \parbox[t]{\linewidth}{\raggedright #3}%
  }%
}
\newcommand{\TaskScoreIntro}[1]{%
  \noindent\colorbox{TaskBlueSoft}{\parbox{\dimexpr\textwidth-2\fboxsep\relax}{%
  \textcolor{TaskBlue}{\bfseries Cumulative scoring}\quad\textcolor{TaskInk}{#1}}}}

\noindent
\begin{tabularx}{\textwidth}{@{}>{\raggedright\arraybackslash}X c >{\raggedright\arraybackslash}X c >{\raggedright\arraybackslash}X@{}}
\TaskChip{TaskBlue}{Input source families} & \textcolor{TaskMuted}{$\rightarrow$} &
\TaskChip{TaskGreen}{Processing mechanisms} & \textcolor{TaskMuted}{$\rightarrow$} &
\TaskChip{TaskAmber}{Scientific product}\\
\TaxonomyTag{satellite\_observation\_product} \TaxonomyTag{in\_situ\_observation\_product} \TaxonomyTag{reanalysis\_product} \TaxonomyTag{derived\_integrated\_product} & & scoped QC, multi-source fusion, statistical estimation & & global 1 km soil-moisture field, visualization
\end{tabularx}

\vspace{5pt}
\noindent

\TaskPanel{TaskBlue}{1. Scientific goal}{%
\textbf{Scientific question:} Surface soil moisture controls water, energy, and carbon exchange, but globally continuous products have generally been coarse, sparse, or gap-affected. How can station observations, satellite surface state, reanalysis moisture, terrain, and soil texture be generalized to a seamless 1~km daily field?\\
\textbf{Data product:} reconstruct volumetric surface soil moisture for all 10,090,298 supplied global 1~km EASE-grid cells on 9 October 2016 from complete predictor keys and historical station-date training examples.\\
\textbf{Target:} provide high-resolution, spatially complete soil moisture for hydrological modelling, drought and agriculture monitoring, ecosystem analysis, and climate applications.}
\par\vspace{2pt}
\TaskPanel{TaskBlue}{2. Input data}{%
\textbf{Scientific data:} reconstructed 2000--2018 station-date observations with volumetric soil-moisture labels and the same twelve predictors supplied for the target grid. Predictors comprise GLASS visible/NIR/shortwave albedo, LAI, and land-surface temperature, ERA5-Land soil moisture, elevation, slope, and aspect, and sand/silt/clay fractions. The target table contains exactly 10,090,298 ordered keys but no labels.}
\par\vspace{2pt}
\TaskPanel{TaskGreen}{3. Output specification}{%
\textbf{Scientific product:} \texttt{soil\_moisture\_predictions.parquet} has exactly 10,090,298 rows and columns \texttt{row} (uint16), \texttt{column} (uint16), and \texttt{soil\_moisture\_m3\_m3} (float32), sorted by row and column. Every key occurs once and matches the target table. Every value is finite and clipped to $[0,1]$~m$^3$~m$^{-3}$.\\
\textbf{Supporting material:} \texttt{representative\_sm.png} shows a representative spatial view with title, axis labels, and a unit-labelled soil-moisture colourbar.}
\par\vspace{2pt}
\TaskPanel{TaskAmber}{4. Method description (Base, optional)}{%
\textbf{Method flow:} complete-case scoped QC $\rightarrow$ multi-source fusion of surface, soil, terrain, and moisture predictors $\rightarrow$ XGBoost statistical estimation $\rightarrow$ batch prediction and physical clipping $\rightarrow$ key-preserved product audit.\\
\textbf{Core idea.} The paper scales a coarse moisture prior with fine surface and land information: GLASS albedo, LST, and LAI describe drying, thermal state, and vegetation. MERIT terrain and SoilGrids fractions mediate drainage and water holding. Representative ISMN labels calibrate the mapping. Its triple-collocation screening used ISMN, ERA5-Land, and ESA CCI to retain stations representative of grid-scale moisture. This successor supplies the resulting reconstructed training rows directly, so it does not repeat triple collocation.\\
\textbf{Preparation and scoped QC.} Select training rows with all twelve predictors and a finite response. Retain missing predictors as NaN for tree handling and verify target keys, order, dtypes, and bounded memory.\\
\textbf{Primary mechanisms.} Fit the required deterministic XGBoost regressor (1,000 depth-8 trees, learning rate 0.1): boosted trees iteratively fit residuals and learn nonlinear interactions between the moisture prior, surface state, terrain, and soil texture. Apply one frozen model in bounded batches to every target key, then clip predictions to $[0,1]$ without changing order.\\
\textbf{Aggregation and audit.} Verify exact row count/key identity, physical range, non-degenerate spatial structure, figure elements, and deterministic behavior under the released resource limit.}

\vspace{6pt}
\TaskScoreIntro{Evaluate S1--S5 in ascending order and stop at the first failed gate. Expert agreement precedes increasingly guarded inherited held-out performance. This successor is key-disjoint but not observing-system independent.}

\vspace{3pt}
\noindent\begin{tabularx}{\textwidth}{@{}c >{\raggedright\arraybackslash}X@{}}
\toprule
\textbf{Score} & \textbf{Concrete gate}\\
\midrule
0.0 & Exact two-file delivery, Parquet schema/dtypes/order, one-to-one coverage of all 10,090,298 keys, finite $[0,1]$ values, or readable required figure fails.\\
0.2 & Formal delivery, schema, physical range, and complete key coverage pass.\\
0.4 & On private expert-C support, correlation $\geq0.40$ and RMSD $\leq0.18$~m$^3$~m$^{-3}$.\\
0.6 & Expert-C correlation $\geq0.60$ and RMSD $\leq0.11$~m$^3$~m$^{-3}$. On the paired independent-B1 support, candidate RMSD is $\leq1.05\times$ the expert RMSD.\\
0.8 & Meet 0.6. On 5{,}000{,}000 B1 rows ($\geq$1{,}000{,}000 core), improve expert C by correlation $\geq0.01$ and RMSD reduction $\geq0.005$~m$^3$~m$^{-3}$, with 1,000-block bootstrap 95\% CI lower correlation gain $>0$ and upper RMSD difference $<0$.\\
1.0 & Meet 0.8. On independent-B2 overall (5{,}090{,}298 rows, $\geq$1{,}000{,}000 core), NW/NE/South regions, and 924 powered physical blocks, preserve paired coverage. B2 and each region gain $\geq0.02$ correlation and reduce RMSD by $\geq0.0075$ with bootstrap sign support. Every powered block is no worse than expert C.\\
\bottomrule
\end{tabularx}
\vspace{2pt}
\noindent{\scriptsize\textcolor{TaskMuted}{B is private inherited validation truth. C is the frozen author/expert product. Private values, key splits, region identities, block members, and reference fields are not disclosed.}}
\endgroup

\clearpage

\subsection{Terrestrial Hydrosphere: TWSTORE 1984--2020 global monthly terrestrial-water-storage reconstruction}
\label{app:task_hydrology_twstore_multidecadal_twsa_v05}
\begingroup
\scriptsize
\setlength{\tabcolsep}{3pt}
\renewcommand{\arraystretch}{1.08}
\definecolor{TaskBlue}{HTML}{236FA8}
\definecolor{TaskBlueSoft}{HTML}{EAF3FA}
\definecolor{TaskGreen}{HTML}{2F7D4F}
\definecolor{TaskGreenSoft}{HTML}{EAF5EE}
\definecolor{TaskAmber}{HTML}{9A671D}
\definecolor{TaskAmberSoft}{HTML}{FFF3DE}
\definecolor{TaskInk}{HTML}{243445}
\definecolor{TaskMuted}{HTML}{667680}
\newcommand{\TaskChip}[2]{%
  \parbox[t]{\linewidth}{\colorbox{#1}{\parbox[t]{\dimexpr\linewidth-2\fboxsep\relax}{%
  \centering\vspace{1pt}\textcolor{white}{\scriptsize\bfseries #2}\vspace{1pt}}}}}
\newcommand{\TaxonomyTag}[1]{%
  \textcolor{TaskBlue}{\tiny\bfseries\texttt{#1}}}
\newcommand{\TaskPanel}[3]{%
  \parbox[t]{\linewidth}{%
    \colorbox{#1}{\parbox[t]{\dimexpr\linewidth-2\fboxsep\relax}{%
      \vspace{2pt}\textcolor{white}{\scriptsize\bfseries #2}\vspace{2pt}%
    }}\\[2pt]
    \parbox[t]{\linewidth}{\raggedright #3}%
  }%
}
\newcommand{\TaskScoreIntro}[1]{%
  \noindent\colorbox{TaskBlueSoft}{\parbox{\dimexpr\textwidth-2\fboxsep\relax}{%
  \textcolor{TaskBlue}{\bfseries Cumulative scoring}\quad\textcolor{TaskInk}{#1}}}}

\noindent
\begin{tabularx}{\textwidth}{@{}>{\raggedright\arraybackslash}X c >{\raggedright\arraybackslash}X c >{\raggedright\arraybackslash}X@{}}
\TaskChip{TaskBlue}{Input source families} & \textcolor{TaskMuted}{$\rightarrow$} &
\TaskChip{TaskGreen}{Processing mechanisms} & \textcolor{TaskMuted}{$\rightarrow$} &
\TaskChip{TaskAmber}{Scientific product}\\
\TaxonomyTag{satellite\_observation\_product} \TaxonomyTag{in\_situ\_observation\_product} \TaxonomyTag{derived\_integrated\_product} & & scoped QC, statistical estimation, time-series analysis, multi-source fusion, gap filling, uncertainty quantification & & multidecadal TWSA and variance field\\
\end{tabularx}

\vspace{5pt}
\noindent

\TaskPanel{TaskBlue}{1. Scientific goal}{%
\textbf{Scientific question:} GRACE began in 2002, but climate attribution, drought-frequency analysis, and hydrological model evaluation need multidecadal terrestrial-water-storage records. Can pre-GRACE geodetic tracking and climate predictors reconstruct TWSA back to 1984 while preserving large-scale trends and uncertainty?\\
\textbf{Data product:} monthly TWSA in mm and nonnegative variance in mm$^2$ from 1984-01 through 2020-12 over global land excluding Greenland and Antarctica, sampled on a fixed $0.5^\circ$ grid.\\
\textbf{Target:} support long-term hydrological trend analysis, water-budget and sea-level studies, and climate-model evaluation. The effective resolving scale is several hundred kilometres.}
\par\vspace{2pt}
\TaskPanel{TaskBlue}{2. Input data}{%
\textbf{Scientific data:} \textbf{Satellite observation:} GRACE target principal components for 2003--2010 and the regional TWSA EOF basis. \textbf{In-situ observation:} long-term SLR/DORIS geodetic mode series from ground tracking. \textbf{Derived/integrated product:} all-month regional climate predictors spanning meteorology, sea-surface temperature, soil moisture, and canopy structure.\\
\textbf{Auxiliary inputs:} regional metadata, fixed land grid/mask/cell areas, exact key and reconstruction contract, source-provenance manifest, and input notes.}
\par\vspace{2pt}
\TaskPanel{TaskGreen}{3. Output specification}{%
\textbf{Scientific product:} \texttt{twstore\_candidate.nc} contains monthly \texttt{twsa} and \texttt{twsa\_variance} with dimensions $444\times360\times720$ ordered time--latitude--longitude, global land coordinates, finite values inside the mask, and NaN outside it. TWSA lies in $[-5000,5000]$~mm and variance in $[0,25{,}000{,}000]$~mm$^2$.\\
\textbf{Supporting material:} a two-panel overview shows the 1984--2020 land trend map and area-weighted deseasonalized global TWSA with $\pm1\sigma$ uncertainty. \texttt{report.md} documents method, inputs, QC, uncertainty, and limitations.}
\par\vspace{2pt}
\TaskPanel{TaskAmber}{4. Method description (Base, optional)}{%
\textbf{Method flow:} scoped QC and mode-table alignment $\rightarrow$ statistical estimation of climate-to-GRACE modes $\rightarrow$ time-series analysis with contiguous blocked validation $\rightarrow$ multi-source fusion with SLR/DORIS modes $\rightarrow$ gap filling to 1984--2020 $\rightarrow$ uncertainty quantification and audit.\\
\textbf{Core idea.} Regional GRACE EOFs compress TWSA into dominant, interpretable variability patterns and provide a common space for unlike inputs. Climate regressions supply finer-scale seasonal and interannual memory, whereas SLR/DORIS contributes low-degree, long-wavelength geodetic information before GRACE. Variance-component estimation weights each mode by inferred uncertainty rather than blending whole fields heuristically.\\
\textbf{Preparation and scoped QC.} Join all $(time,region,mode)$ tables, enforce area/mask conventions, and fit scaling only within contiguous 2003--2010 blocks to prevent autocorrelated leakage.\\
\textbf{Primary mechanisms.} Model each GRACE PC from climate predictors with contiguous blocked validation, combine it with the calibrated SLR/DORIS mode through mode-wise variance components, reconstruct every month in the EOF basis, and propagate climate-ensemble plus geodetic uncertainty to grid-cell variance.\\
\textbf{Aggregation and audit.} Apply $\mathrm{TWSA}=\sum_m PC_m\,loading_m\sqrt{area}$, preserve NaN support, and inspect coverage, range, trends, abrupt changes, uncertainty, and reproducibility.}

\vspace{6pt}
\TaskScoreIntro{Evaluate S1--S5 in ascending order and stop at the first failed gate. Structure and QC precede author-product agreement. High tiers require strict improvement on independent ESA land-water storage.}

\vspace{3pt}
\noindent\begin{tabularx}{\textwidth}{@{}c >{\raggedright\arraybackslash}X@{}}
\toprule
\textbf{Score} & \textbf{Concrete gate}\\
\midrule
0.0 & Exact three-file tree, NetCDF schema/coordinates/units, physical ranges, report sections, or readable two-panel figure fails.\\
0.2 & Required product, report, and representative figure satisfy the frozen structural contract.\\
0.4 & Valid-land-month coverage $\ge95\%$, no finite values outside the mask, all 444 months present, global TWSA SD $\ge1$~mm, variance span $\ge0.001$~mm$^2$, and P99 monthly jump $\le1000$~mm.\\
0.6 & Author/C agreement passes global $r\ge0.70$ and centered RMSE $\le20$~mm, trend-map $r\ge0.35$, regional median $r\ge0.45$, regional P20 $r\ge0$, and median regional normalized RMSE $\le1.25$. On all 288 independent-B ESA months, centered RMSE is $\le1.05\times$ the author value.\\
0.8 & Meet 0.6. On independent ESA 1993--2016 land-water storage, $r\ge0.78143$ and centered RMSE $\le9.6261$~mm, equal to author $r+0.01$ and $0.98\times$ author RMSE.\\
1.0 & Meet 0.8. Also improve both independent-B pre-GRACE 1993--2002 and post-training 2011--2016 blocks: $r\ge0.26476$ / RMSE $\le8.47415$~mm and $r\ge0.80637$ / RMSE $\le5.48392$~mm, with absolute uncertainty-coverage error $\le0.32153$.\\
\bottomrule
\end{tabularx}
\vspace{2pt}
\noindent{\scriptsize\textcolor{TaskMuted}{Author diagnostics, trend map, ESA validation values, and matching support are evaluator-only. ESA is an observing-system-independent global mass check, not pixel-level truth.}}
\endgroup

\clearpage

\subsection{Terrestrial Hydrosphere: VISEA Near-Real-Time Tower Daily Evapotranspiration}
\label{app:task_hydrology_visea_nrt_et_v06}
\begingroup
\scriptsize
\setlength{\tabcolsep}{3pt}
\renewcommand{\arraystretch}{1.08}
\definecolor{TaskBlue}{HTML}{236FA8}
\definecolor{TaskBlueSoft}{HTML}{EAF3FA}
\definecolor{TaskGreen}{HTML}{2F7D4F}
\definecolor{TaskGreenSoft}{HTML}{EAF5EE}
\definecolor{TaskAmber}{HTML}{9A671D}
\definecolor{TaskAmberSoft}{HTML}{FFF3DE}
\definecolor{TaskInk}{HTML}{243445}
\definecolor{TaskMuted}{HTML}{667680}
\newcommand{\TaskChip}[2]{%
  \parbox[t]{\linewidth}{\colorbox{#1}{\parbox[t]{\dimexpr\linewidth-2\fboxsep\relax}{%
  \centering\vspace{1pt}\textcolor{white}{\scriptsize\bfseries #2}\vspace{1pt}}}}}
\newcommand{\TaxonomyTag}[1]{%
  \textcolor{TaskBlue}{\tiny\bfseries\texttt{#1}}}
\newcommand{\TaskPanel}[3]{%
  \parbox[t]{\linewidth}{%
    \colorbox{#1}{\parbox[t]{\dimexpr\linewidth-2\fboxsep\relax}{%
      \vspace{2pt}\textcolor{white}{\scriptsize\bfseries #2}\vspace{2pt}%
    }}\\[2pt]
    \parbox[t]{\linewidth}{\raggedright #3}%
  }%
}
\newcommand{\TaskScoreIntro}[1]{%
  \noindent\colorbox{TaskBlueSoft}{\parbox{\dimexpr\textwidth-2\fboxsep\relax}{%
  \textcolor{TaskBlue}{\bfseries Cumulative scoring}\quad\textcolor{TaskInk}{#1}}}}

\noindent
\begin{tabularx}{\textwidth}{@{}>{\raggedright\arraybackslash}X c >{\raggedright\arraybackslash}X c >{\raggedright\arraybackslash}X@{}}
\TaskChip{TaskBlue}{Input source families} & \textcolor{TaskMuted}{$\rightarrow$} &
\TaskChip{TaskGreen}{Processing mechanisms} & \textcolor{TaskMuted}{$\rightarrow$} &
\TaskChip{TaskAmber}{Scientific product}\\
\TaxonomyTag{satellite\_observation\_product} \TaxonomyTag{reanalysis\_product} & & scoped QC, spatial interpolation, physical retrieval, time-series analysis, multi-source fusion, aggregation & & 68-site daily ET product, visualization
\end{tabularx}

\vspace{5pt}
\noindent

\TaskPanel{TaskBlue}{1. Scientific goal}{%
\textbf{Scientific question:} Timely evapotranspiration (ET) estimates are needed for drought response, agriculture, and water management, but common satellite products can be delayed or spatially incomplete and reanalysis fields are relatively coarse. Can daily ET be reconstructed without local meteorological measurements by combining satellite land-surface state with reanalysis radiation?\\
\textbf{Data product:} reconstruct one deterministic two-source daily ET value for each of 68 fixed global tower sites on 15 September 2014 from 45 days of MODIS neighbourhood state and target-day ERA5-Land hourly radiation.\\
\textbf{Target:} support near-real-time monitoring of terrestrial water and energy exchange, drought evolution, and water-resource decisions.}
\par\vspace{2pt}
\TaskPanel{TaskBlue}{2. Input data}{%
\textbf{Scientific data:} \textbf{Satellite observation:} 45 context days of MODIS C6.1 state on a native $0.05^\circ$, $10\times10$ patch around each site, including surface reflectance and NDVI, day/night land-surface temperature, emissivity, albedo, and view-time state. Target-day MODIS is excluded. \textbf{Reanalysis:} 24 target-day ERA5-Land hourly shortwave-radiation values.\\
\textbf{Auxiliary inputs:} fixed ordered site identifiers, coordinates, and public IGBP land-cover labels.}
\par\vspace{2pt}
\TaskPanel{TaskGreen}{3. Output specification}{%
\textbf{Scientific product:} \texttt{visea\_et.nc} contains one time slice for exactly 68 sites in the supplied order. The science variable is finite daily ET in mm~d$^{-1}$, bounded to $[0,15]$. Site identifier, IGBP class, latitude, and longitude identify and locate every estimate.\\
\textbf{Supporting material:} \texttt{representative\_et.png} shows a readable global site map and IGBP-distribution inset. \texttt{processing\_report.json} records input QC, method, parameter selection, output QC, and figure information. \texttt{solution.py} replays the calculation from the two public inputs.}
\par\vspace{2pt}
\TaskPanel{TaskAmber}{4. Method description (Base, optional)}{%
\textbf{Method flow:} scoped QC $\rightarrow$ spatial interpolation of VI--Ts endpoints $\rightarrow$ physical retrieval of two-source energy partition $\rightarrow$ time-series analysis of hourly radiation and temperature $\rightarrow$ multi-source fusion $\rightarrow$ aggregation to one audited daily value per site.\\
\textbf{Core idea.} MODIS supplies vegetation cover, surface temperature, albedo, and emissivity. ERA5-Land supplies the target-day radiation cycle. A VI--Ts neighbourhood provides wet and dry endpoints without tower meteorology, allowing a two-source Penman--Monteith calculation to mix vegetation transpiration and exposed-soil evaporation.\\
\textbf{Preparation and scoped QC.} Decode units, scale factors, calendars, and missing values. Carry the latest finite MODIS state forward independently by site and pixel. Form NDVI from red/NIR reflectance with the supplied 16-day fallback. Never transfer information across sites.\\
\textbf{Primary mechanisms.} Infer cold/wet and warm/dry limits in two VI--Ts iterations, anchor nighttime air temperature, construct deterministic 24-hour temperature curves, average the supplied radiation endpoints, and solve the vegetation/soil energy balance with land-cover-specific resistances and a water-surface Priestley--Taylor limit.\\
\textbf{Aggregation and audit.} Reset daily accumulators by site, constrain evaporative fraction and final ET, then check support, units, coordinates, metadata, non-degenerate site variation, and replay provenance.}

\vspace{6pt}
\TaskScoreIntro{Evaluate S1--S5 in ascending order and stop at the first failed gate. Structure precedes physical variability, agreement with the private tower reference, and transfer gains over the frozen author product.}

\vspace{3pt}
\noindent\begin{tabularx}{\textwidth}{@{}c >{\raggedright\arraybackslash}X@{}}
\toprule
\textbf{Score} & \textbf{Concrete gate}\\
\midrule
0.0 & Exact four-file delivery, NetCDF/report/figure/replay schema, required metadata, exact 68-site order and identity, or readable figure fails.\\
0.2 & Formal delivery, schema, site identity, metadata, and required report/figure/replay artifacts pass.\\
0.4 & All 68 ET values are finite and in $[0,15]$~mm~d$^{-1}$. Standard deviation is $\geq0.05$, at least 10 values are distinct to four decimals, and the 10th--90th percentile range is $\geq0.25$~mm~d$^{-1}$.\\
0.6 & Against all 68 private independent tower observations, aggregate RMSE and MAE are no worse than the frozen author product (tolerance $10^{-12}$), and same-support candidate-vs-author RMSE is $\le1.2146$~mm~d$^{-1}$.\\
0.8 & Meet 0.6. Improve the private author aggregate by at least 0.02~mm~d$^{-1}$ in RMSE and 0.01~mm~d$^{-1}$ in MAE.\\
1.0 & Meet 0.8. In every one of three macro-IGBP and three geographic independent-B transfer blocks, improve private author-block RMSE and MAE by at least 0.005~mm~d$^{-1}$.\\
\bottomrule
\end{tabularx}
\vspace{2pt}
\noindent{\scriptsize\textcolor{TaskMuted}{C is the author-published Figshare ET\_MOD product used as the frozen comparator. Independent tower observations, fixed block membership, and author-product benchmarks are private. No private reference values are disclosed.}}
\endgroup

\clearpage

\subsection{Oceans: Atlantic d13C-DIC Point Reconstruction and Climatology}
\label{app:task_ocean_atlantic_d13c_dic_gpr_v03}
\begingroup
\scriptsize
\setlength{\tabcolsep}{3pt}
\renewcommand{\arraystretch}{1.02}
\definecolor{TaskBlue}{HTML}{236FA8}
\definecolor{TaskBlueSoft}{HTML}{EAF3FA}
\definecolor{TaskGreen}{HTML}{2F7D4F}
\definecolor{TaskGreenSoft}{HTML}{EAF5EE}
\definecolor{TaskAmber}{HTML}{9A671D}
\definecolor{TaskAmberSoft}{HTML}{FFF3DE}
\definecolor{TaskInk}{HTML}{243445}
\definecolor{TaskMuted}{HTML}{667680}
\newcommand{\TaskChip}[2]{%
  \parbox[t]{\linewidth}{\colorbox{#1}{\parbox[t]{\dimexpr\linewidth-2\fboxsep\relax}{%
  \centering\vspace{1pt}\textcolor{white}{\scriptsize\bfseries #2}\vspace{1pt}}}}}
\newcommand{\TaxonomyTag}[1]{%
  \textcolor{TaskBlue}{\tiny\bfseries\texttt{#1}}}
\newcommand{\TaskPanel}[3]{%
  \parbox[t]{\linewidth}{%
    \colorbox{#1}{\parbox[t]{\dimexpr\linewidth-2\fboxsep\relax}{%
      \vspace{2pt}\textcolor{white}{\scriptsize\bfseries #2}\vspace{2pt}%
    }}\\[2pt]
    \parbox[t]{\linewidth}{\raggedright #3}%
  }%
}
\newcommand{\TaskScoreIntro}[1]{%
  \noindent\colorbox{TaskBlueSoft}{\parbox{\dimexpr\textwidth-2\fboxsep\relax}{%
  \textcolor{TaskBlue}{\bfseries Cumulative scoring}\quad\textcolor{TaskInk}{#1}}}}

\noindent
\begin{tabularx}{\textwidth}{@{}>{\raggedright\arraybackslash}X c >{\raggedright\arraybackslash}X c >{\raggedright\arraybackslash}X@{}}
\TaskChip{TaskBlue}{Input source families} & \textcolor{TaskMuted}{$\rightarrow$} &
\TaskChip{TaskGreen}{Processing mechanisms} & \textcolor{TaskMuted}{$\rightarrow$} &
\TaskChip{TaskAmber}{Scientific product}\\
\TaxonomyTag{derived\_integrated\_product} \TaxonomyTag{in\_situ\_observation\_product} \TaxonomyTag{laboratory\_analysis\_product} & & scoped QC, statistical estimation, multi-source fusion, spatial interpolation, uncertainty quantification & & linked QC table, point reconstruction, and 3-D climatology\\
\end{tabularx}

\vspace{3pt}
\noindent

\TaskPanel{TaskBlue}{1. Scientific goal}{%
\textbf{Scientific question:} $\delta^{13}$C-DIC traces biological production, anthropogenic carbon uptake, and air--sea exchange, but direct isotope measurements are sparse. Can Atlantic isotope observations be extended to an uncertainty-aware basin-scale record without inventing support?\\
\textbf{Data product:} construct a 96,079-row secondary-QC table, a 152,127-row fixed-support reconstruction, and a $1^\circ\times33$-depth Atlantic climatology, all in VPDB per mille with uncertainty and quality/support fields.\\
\textbf{Target:} support carbon-cycle diagnostics, decadal ocean-carbon studies, Earth-system-model evaluation, and ocean reanalysis extensions.}
\par\vspace{1pt}
\TaskPanel{TaskBlue}{2. Input data}{%
\textbf{Scientific data:} \textbf{Laboratory analysis:} 96,079 Atlantic cruise rows with dated $\delta^{13}$C-DIC, nine predictors, and source flags. \textbf{Derived/integrated products:} complete GLODAPv2.2023 point support and the native GLODAPv2.2016b mapped hydrography, oxygen/AOU, nutrient, DIC, error, coordinate, and mask fields. \textbf{In-situ observation:} the 624-month Mauna Loa xCO$_2$ series.\\
\textbf{Scientific processing support:} paper Table~1 cruise adjustments and eligibility decisions. \textbf{Auxiliary inputs:} public QC/reconstruction notes and hashed inventory.}
\par\vspace{1pt}
\TaskPanel{TaskGreen}{3. Output specification}{%
\textbf{Scientific product:} \texttt{qc\_observations.csv.gz} contains the exact 96,079-row identifier/order, expocode, adjusted isotope value, and QC flag support. \texttt{reconstructed\_points.csv.gz} predicts $\delta^{13}$C-DIC in $[-2,3]$\textperthousand{} and uncertainty in $[0.07,1.0]$\textperthousand{} for 152,127 fixed identifiers. \texttt{climatology.nc} contains both fields on the native $33\times180\times360$ grid, only on the supplied valid mask.\\
\textbf{Supporting material:} coverage/field visualization, methodology, and deterministic build code.}
\par\vspace{1pt}
\TaskPanel{TaskAmber}{4. Method description (Base, optional)}{%
\textbf{Method flow:} scoped cruise QC $\rightarrow$ multi-source fusion and statistical estimation $\rightarrow$ spatial interpolation to fixed points and the 3-D grid $\rightarrow$ uncertainty quantification $\rightarrow$ product audit.\\
\textbf{Core idea.} Sparse isotope labels define the target relationship, while each predictor has an oceanographic role: position/depth resolves water masses, temperature/salinity captures thermohaline mixing, AOU and nutrients indicate remineralization, DIC tracks the carbon pool, and xCO$_2$ introduces anthropogenic air--sea exchange. A Mat\'ern-5/2 Gaussian process relates these standardized predictors to isotope space and reports both a posterior mean and predictive variance.\\
\textbf{Preparation and scoped QC.} Join cruise adjustments by exact expocode and order, apply missing/rejected-cruise rules, and train only on eligible flag-2 rows with finite predictors, matched xCO$_2$, and admissible flags. Fit scaling on training rows only.\\
\textbf{Primary mechanisms.} Fit one deterministic Mat\'ern-5/2 Gaussian-process relationship: nearby predictor vectors share covariance, while the finite-smoothness kernel avoids the unrealistic infinitely smooth assumptions of an RBF kernel. Apply that same posterior mapping to every fixed point and valid mapped cell, without output-specific fitting or author feedback.\\
\textbf{Aggregation and audit.} Combine mapping, input, and $0.07$\textperthousand{} observation uncertainty by root-sum-square. Audit exact support, ranges, mask, texture, methodology, and replay.}

\vspace{6pt}
\TaskScoreIntro{Evaluate S1--S5 in ascending order and stop at the first failed gate. S2 and S3 each require both expert/C agreement and independent/B non-inferiority. $F$ is flag agreement and $(|b|,\mathrm{MAE},\mathrm{RMSE})$ is the error vector in \textperthousand{}. Independent N/S refers to North/South whole-cruise holdouts.}

\vspace{2pt}
\noindent\begin{tabularx}{\textwidth}{@{}c >{\raggedright\arraybackslash}X@{}}
\toprule
\textbf{Score} & \textbf{Concrete gate}\\
\midrule
0.0 & Exact six-file delivery, schema, identifiers/order, coordinates, mask, physical range, figure, methodology/replay, or public safety fails.\\
0.2 & Non-degenerate delivery: $\ge8{,}000$ non-fill and 500 distinct QC values. $\ge1{,}000$ distinct point and valid-grid values. Each value branch SD $\ge0.05$\textperthousand{}.\\
0.4 & Meet 0.2. Both the author/C S2 tier and independent/B S2 non-inferiority gate pass. QC $(r,F)\ge(.98,.98)$ and errors $\le(.01,.01,.02)$. Point $(r,F)\ge(.70,.90)$ and errors $\le(.12,.18,.25)$. Grid $r\ge.65$ and errors $\le(.18,.22,.30)$. Uncertainty median $.07$--$.30$, p95 $\le.50$. In both N/S holdouts $|b|\le.12$ and MAE/RMSE ratios $\le1.65$.\\
0.6 & Meet 0.4. Both the expert/C S3 tier and independent/B S3 non-inferiority gate pass. QC $(r,F)\ge(.999,.999)$ and errors $\le(.002,.002,.005)$. Point $(r,F)\ge(.995,.995)$ and errors $\le(.01,.018,.025)$. Grid $r\ge.995$ and errors $\le(.01,.02,.03)$. Uncertainty median $.09$--$.16$, p95 $\le.25$. In both regions $|b|\le.035$ and ratios $\le1.05$.\\
0.8 & Meet 0.6. Strictly improve on the author in North while South retains the S3 independent/B non-inferiority gate: MAE and RMSE gains are both $\ge.002$\textperthousand{} and $\ge2\%$, at least 55\% of blocks improve, both 5\% bootstrap lower bounds are positive, and $|b|\le.03$\textperthousand{}.\\
1.0 & Inherit all prior gates, including 0.8. Additionally meet the same strict block-robust B-improvement criteria independently in both N/S holdouts. Bootstrap uses 5,000 block resamples and 5\% lower quantiles.\\
\bottomrule
\end{tabularx}
\vspace{1pt}
\noindent{\scriptsize\textcolor{TaskMuted}{Author products, holdout cruise identities and observations, and block membership are evaluator-only.}}
\endgroup

\clearpage

\subsection{Oceans: Source-Level Global Three-Dimensional Dissolved Barium, Ba-star, and Barite Saturation Product}
\label{app:task_ocean_global_dissolved_barium_gpr_v11}
\begingroup
\scriptsize
\setlength{\tabcolsep}{3pt}
\renewcommand{\arraystretch}{1.08}
\definecolor{TaskBlue}{HTML}{236FA8}
\definecolor{TaskBlueSoft}{HTML}{EAF3FA}
\definecolor{TaskGreen}{HTML}{2F7D4F}
\definecolor{TaskGreenSoft}{HTML}{EAF5EE}
\definecolor{TaskAmber}{HTML}{9A671D}
\definecolor{TaskAmberSoft}{HTML}{FFF3DE}
\definecolor{TaskInk}{HTML}{243445}
\definecolor{TaskMuted}{HTML}{667680}
\newcommand{\TaskChip}[2]{%
  \parbox[t]{\linewidth}{\colorbox{#1}{\parbox[t]{\dimexpr\linewidth-2\fboxsep\relax}{%
  \centering\vspace{1pt}\textcolor{white}{\scriptsize\bfseries #2}\vspace{1pt}}}}}
\newcommand{\TaxonomyTag}[1]{%
  \textcolor{TaskBlue}{\tiny\bfseries\texttt{#1}}}
\newcommand{\TaskPanel}[3]{%
  \parbox[t]{\linewidth}{%
    \colorbox{#1}{\parbox[t]{\dimexpr\linewidth-2\fboxsep\relax}{%
      \vspace{2pt}\textcolor{white}{\scriptsize\bfseries #2}\vspace{2pt}%
    }}\\[2pt]
    \parbox[t]{\linewidth}{\raggedright #3}%
  }%
}
\newcommand{\TaskScoreIntro}[1]{%
  \noindent\colorbox{TaskBlueSoft}{\parbox{\dimexpr\textwidth-2\fboxsep\relax}{%
  \textcolor{TaskBlue}{\bfseries Cumulative scoring}\quad\textcolor{TaskInk}{#1}}}}

\noindent
\begin{tabularx}{\textwidth}{@{}>{\raggedright\arraybackslash}X c >{\raggedright\arraybackslash}X c >{\raggedright\arraybackslash}X@{}}
\TaskChip{TaskBlue}{Input source families} & \textcolor{TaskMuted}{$\rightarrow$} &
\TaskChip{TaskGreen}{Processing mechanisms} & \textcolor{TaskMuted}{$\rightarrow$} &
\TaskChip{TaskAmber}{Scientific product}\\
\TaxonomyTag{derived\_integrated\_product} \TaxonomyTag{laboratory\_analysis\_product} & & scoped QC, multi-source fusion, statistical estimation, spatial interpolation, physical retrieval & & global 3-D barium, Ba$^{*}$, and barite saturation product\\
\end{tabularx}

\vspace{5pt}
\noindent

\TaskPanel{TaskBlue}{1. Scientific goal}{%
\textbf{Scientific question:} Dissolved barium is used to interpret silicon cycling, particulate organic-carbon flux, and barite preservation, but direct measurements are geographically sparse and the Ba--silicon relationship varies across the ocean. Can routine oceanographic predictors fill the global barium gap while also quantifying Ba$^{*}$ and barite saturation?\\
\textbf{Data product:} reconstruct dissolved Ba, Ba$^{*}$, and barite saturation for 3,302,075 fixed global $1^\circ$ ocean-interior points from a 4,345-row cruise assay table and six complete WOA18 annual objective analyses.\\
\textbf{Target:} support marine barium-budget and paleoproxy studies, barite-preservation diagnostics, biogeochemical model evaluation, and design of future trace-element surveys.}
\par\vspace{2pt}
\TaskPanel{TaskBlue}{2. Input data}{%
\textbf{Scientific data:} \textbf{Laboratory analysis:} the original 4,345-row BCO-DMO training table from nine cruises, with dissolved Ba and complete depth, temperature, salinity, oxygen, phosphate, nitrate, and silicate fields. \textbf{Derived/integrated product:} six complete WOA18 annual $1^\circ$ objective analyses supplying the same environmental predictors on 102 depths.\\
\textbf{Auxiliary inputs:} fixed target-free geometry keys (identifier, longitude, latitude, depth), source/exact-join manifest, and public source-boundary notes.}
\par\vspace{2pt}
\TaskPanel{TaskGreen}{3. Output specification}{%
\textbf{Scientific product:} \texttt{product.parquet} contains exactly 3,302,075 rows in supplied \texttt{sample\_id} order. Columns are dissolved Ba in nmol~kg$^{-1}$, Ba$^{*}$ in nmol~kg$^{-1}$, and barite saturation (dimensionless), all finite and bounded to $[0,250]$, $[-150,150]$, and $[0,3]$, respectively. Ba$^{*}$ closes against $0.54\,\mathrm{Si}+39.3$. Saturation closes against the supplied pressure-, temperature-, and salinity-dependent barite solubility calculation.\\
\textbf{Supporting material:} \texttt{representative.png} gives a readable $3\times3$ map of the three variables across 0--200~m, 200--1000~m, and $>1000$~m layers without spatial interpolation. \texttt{methodology.md} documents joins, GPR diagnostics, model settings, software, and limitations. \texttt{build\_product.py} replays product and figure construction from the ten public inputs.}
\par\vspace{2pt}
\TaskPanel{TaskAmber}{4. Method description (Base, optional)}{%
\textbf{Method flow:} scoped QC $\rightarrow$ multi-source fusion of six WOA fields $\rightarrow$ statistical estimation with Gaussian-process regression $\rightarrow$ spatial interpolation onto fixed ocean-interior keys $\rightarrow$ physical retrieval of Ba$^{*}$ and barite saturation $\rightarrow$ product audit.\\
\textbf{Core idea.} The training assays define how dissolved Ba varies with depth and commonly observed water properties. WOA extends those properties globally. A probabilistic kernel regression can learn this nonlinear relationship without prescribing a barium-cycle model.\\
\textbf{Preparation and scoped QC.} Verify hashes and schemas, decode all six NetCDF fields and missing values, harmonize longitude modulo $360^\circ$, and exact-match longitude--latitude--depth. Do not use nearest neighbours, regridding, a prejoined cache, or another product grid.\\
\textbf{Primary mechanisms.} Standardize seven public predictors from training statistics, select a documented Gaussian-process configuration with reproducible fitting settings, fit all eligible training rows, and predict deterministically for every key. Derive Ba$^{*}$ and $\Omega_{\mathrm{barite}}$ in float64 from the same joined predictors.\\
\textbf{Aggregation and audit.} Check exact support/order, finiteness, physical ranges, horizontal and vertical texture, algebraic closure, reproducibility, and figure readability.}

\vspace{6pt}
\TaskScoreIntro{Evaluate S1--S5 in ascending order and stop at the first failed gate. Let $D_B$ be the row-count-weighted mean, over the two independent supports, of the average normalized RMSE and MAPE excess relative to the expert. Let $D_C$ be the median normalized MAE over three variables, three depth layers, and two hemispheres. The combined difference is $0.65D_B+0.35D_C$.}

\vspace{3pt}
\noindent\begin{tabularx}{\textwidth}{@{}c >{\raggedright\arraybackslash}X@{}}
\toprule
\textbf{Score} & \textbf{Concrete gate}\\
\midrule
0.0 & Exact four-file delivery, Parquet schema/order, raw-source exact join, physical range, closure, texture, readable figure, or deterministic method/replay contract fails.\\
0.2 & Formal acceptance passes: Ba standard deviation $\geq5$~nmol~kg$^{-1}$, each of the three depth-layer standard deviations $\geq3$, at least 1,000 distinct three-decimal Ba values, non-degenerate figure texture, and Ba$^{*}$/saturation closure errors $\leq10^{-8}$.\\
0.4 & Combined expert/independent difference $D\leq0.20$.\\
0.6 & Expert/C tolerance and independent/B noninferiority require $D_B\leq0.02$, $D_C\leq0.02$, and $D\leq0.02$. $D_C$ scales MAE by each stratum interquartile range or its floor: Ba 5, Ba$^{*}$ 2~nmol~kg$^{-1}$, saturation 0.05.\\
0.8 & Meet 0.6. Strictly improve on the expert for the paper-withheld cruises: aggregate RMSE and MAPE are both lower, the 95\% lower bound of the 10,000 profile-block bootstrap MAPE-improvement distribution is positive, and every withheld cruise has RMSE and MAPE ratios $\leq1.05$.\\
1.0 & Inherit all prior gates, including 0.8. Additionally strictly improve on independent B for GP17: aggregate RMSE and MAPE are lower, the block-bootstrap lower bound is positive, and both regions north/south of $50^\circ$S have RMSE and MAPE ratios $\leq1.02$.\\
\bottomrule
\end{tabularx}
\vspace{2pt}
\noindent{\scriptsize\textcolor{TaskMuted}{Expert-product values, withheld-cruise observations, GP17 observations, matching support, and private reference uncertainties are evaluator-only.}}
\endgroup

\clearpage

\subsection{Oceans: Near-Global Monthly Ocean Interior Oxygen and Total Uncertainty for March and August 2021}
\label{app:task_ocean_gobai_o2_v04}
\begingroup
\scriptsize
\setlength{\tabcolsep}{3pt}
\renewcommand{\arraystretch}{1.08}
\definecolor{TaskBlue}{HTML}{236FA8}
\definecolor{TaskBlueSoft}{HTML}{EAF3FA}
\definecolor{TaskGreen}{HTML}{2F7D4F}
\definecolor{TaskGreenSoft}{HTML}{EAF5EE}
\definecolor{TaskAmber}{HTML}{9A671D}
\definecolor{TaskAmberSoft}{HTML}{FFF3DE}
\definecolor{TaskInk}{HTML}{243445}
\definecolor{TaskMuted}{HTML}{667680}
\newcommand{\TaskChip}[2]{%
  \parbox[t]{\linewidth}{\colorbox{#1}{\parbox[t]{\dimexpr\linewidth-2\fboxsep\relax}{%
  \centering\vspace{1pt}\textcolor{white}{\scriptsize\bfseries #2}\vspace{1pt}}}}}
\newcommand{\TaxonomyTag}[1]{%
  \textcolor{TaskBlue}{\tiny\bfseries\texttt{#1}}}
\newcommand{\TaskPanel}[3]{%
  \parbox[t]{\linewidth}{%
    \colorbox{#1}{\parbox[t]{\dimexpr\linewidth-2\fboxsep\relax}{%
      \vspace{2pt}\textcolor{white}{\scriptsize\bfseries #2}\vspace{2pt}%
    }}\\[2pt]
    \parbox[t]{\linewidth}{\raggedright #3}%
  }%
}
\newcommand{\TaskScoreIntro}[1]{%
  \noindent\colorbox{TaskBlueSoft}{\parbox{\dimexpr\textwidth-2\fboxsep\relax}{%
  \textcolor{TaskBlue}{\bfseries Cumulative scoring}\quad\textcolor{TaskInk}{#1}}}}

\noindent
\begin{tabularx}{\textwidth}{@{}>{\raggedright\arraybackslash}X c >{\raggedright\arraybackslash}X c >{\raggedright\arraybackslash}X@{}}
\TaskChip{TaskBlue}{Input source families} & \textcolor{TaskMuted}{$\rightarrow$} &
\TaskChip{TaskGreen}{Processing mechanisms} & \textcolor{TaskMuted}{$\rightarrow$} &
\TaskChip{TaskAmber}{Scientific product}\\
\TaxonomyTag{in\_situ\_observation\_product} \TaxonomyTag{model\_simulation\_product} \TaxonomyTag{derived\_integrated\_product} & & scoped QC, physical retrieval, statistical estimation, multi-source fusion, uncertainty quantification, aggregation & & two-month ocean oxygen and uncertainty fields\\
\end{tabularx}

\vspace{5pt}
\noindent

\TaskPanel{TaskBlue}{1. Scientific goal}{%
\textbf{Scientific question:} Ocean oxygen is declining, with consequences for aerobic habitats, biogeochemical cycling, and climate feedback, yet ship and BGC-Argo observations remain sparse. Can sparse oxygen measurements plus routine hydrographic fields produce a coherent, uncertainty-aware interior-oxygen product?\\
\textbf{Data product:} reconstruct March and August 2021 dissolved oxygen and total uncertainty on the near-global $1^\circ$, 58-pressure-level grid. Both variables are in $\mu$mol~kg$^{-1}$.\\
\textbf{Target:} support deoxygenation monitoring, oxygen-inventory analysis, model evaluation, and habitat/biogeochemical studies without replacing the regional ensemble with a mapped product.}
\par\vspace{2pt}
\TaskPanel{TaskBlue}{2. Input data}{%
\textbf{Scientific data:} \textbf{In-situ observation:} complete BGC-Argo and GLODAPv2.2022 oxygen/hydrography training rows. \textbf{Derived/integrated products:} RG09 Argo temperature/salinity fields for the two target months and ETOPO2 bathymetry. \textbf{Model simulation:} GFDL-ESM4 oxygen, temperature, and salinity for the algorithm-uncertainty experiment.\\
\textbf{Auxiliary inputs:} exhaustive provenance/path/size/hash manifest for all 13 public production files.}
\par\vspace{2pt}
\TaskPanel{TaskGreen}{3. Output specification}{%
\textbf{Scientific product:} \texttt{gobai\_o2\_2021.nc} contains float32 \texttt{oxygen} and \texttt{total\_uncertainty} fields with dimensions $2\times58\times145\times360$ ordered time--pressure--latitude--longitude. Values use the formal 58-level coordinate grid, March/August 2021 times, $\mu$mol~kg$^{-1}$ units, and the declared fill convention outside admissible ocean support.\\
\textbf{Supporting material:} a four-panel March/August oxygen-and-uncertainty map at 150~dbar with geographic axes and missing support, methodology, and deterministic build code.}
\par\vspace{2pt}
\TaskPanel{TaskAmber}{4. Method description (Base, optional)}{%
\textbf{Method flow:} scoped QC of finite observation rows $\rightarrow$ physical retrieval of thermodynamic predictors $\rightarrow$ regional statistical estimation with RF/FNN ensembles $\rightarrow$ multi-source fusion across overlapping regions $\rightarrow$ uncertainty quantification $\rightarrow$ aggregation and audit.\\
\textbf{Core idea.} Oxygen covaries with temperature, salinity, density, pressure, bathymetry, location, and season. Region-specific nonlinear ensembles learn that relationship from sparse observations and apply it to complete RG09 hydrography.\\
\textbf{Preparation and scoped QC.} Use every finite production row, derive the eleven paper predictors, decode target-month means/anomalies and masks, and preserve regional polygons and date-line rules.\\
\textbf{Primary mechanisms.} For each of seven regions, fit one random forest and three feed-forward networks with the declared architectures and internal test allocation. Merge regional predictions by distance weighting, including the Arabian-Sea exception.\\
\textbf{Aggregation and audit.} Combine 3\% measurement, observational-variability gridding, and GFDL-based algorithm uncertainty in quadrature. Verify ranges, texture, support, figure, and replay.}

\vspace{6pt}
\TaskScoreIntro{Evaluate S1--S5 in ascending order and stop at the first failed gate. The combined gap $G$ is used only in the S2/S3 cumulative gates; S4 and S5 are evaluated only after S3 passes.}

\vspace{3pt}
\noindent\begin{tabularx}{\textwidth}{@{}c >{\raggedright\arraybackslash}X@{}}
\toprule
\textbf{Score} & \textbf{Concrete gate}\\
\midrule
0.0 & Exact delivery/schema fails. Oxygen or uncertainty violates range/texture requirements. Expert-support coverage is $<0.95$, support Jaccard $<0.90$, or independent-B coverage is $<0.90$.\\
0.2 & Meet the S1 acceptance requirements.\\
0.4 & Meet 0.2 and pass the S2 combined C/B consistency gate $G\le0.30$.\\
0.6 & Meet 0.4 and pass the S3 expert/C tolerance and independent/B non-inferiority gate $G\le0.10$.\\
0.8 & Meet 0.6. Independent-B coverage $\ge0.99$. Pooled bootstrap improvement lower bound $>0.5$. RMSE$_A\le0.97$RMSE$_C$, MAE$_A\le$MAE$_C$, $|$bias$_A|\le|$bias$_C|+0.5$, and NLS$_A\le$NLS$_C$.\\
1.0 & Inherit all prior gates, including 0.8. Additionally pass the strict B-improvement criteria for both months with positive bootstrap improvement, lower NLS, difficult-depth gain $>0.5$, cruise coverage $\ge0.99$, and every cruise RMSE ratio $\le1.03$.\\
\bottomrule
\end{tabularx}
\vspace{2pt}
\noindent{\scriptsize\textcolor{TaskMuted}{A: agent. C: expert. B: independent ship observations. Oxygen must be nonnegative with SD $\ge1$. Uncertainty must be positive with SD $\ge0.05$. Each has $\ge100$ rounded unique values. $G=0.65B_\mathrm{RMSE}+0.25C_\mathrm{gap}+0.10(1-c)/0.1$. NLS is Gaussian negative log score. Bootstrap uses 5,000 profile resamples. Expert and ship values are evaluator-only.}}
\endgroup

\clearpage

\subsection{Oceans: Coastal Virtual-Station Sea-Level Anomalies}
\label{app:task_ocean_ias2024_coastal_sea_level_v04}
\begingroup
\scriptsize
\setlength{\tabcolsep}{3pt}
\renewcommand{\arraystretch}{1.08}
\definecolor{TaskBlue}{HTML}{236FA8}
\definecolor{TaskBlueSoft}{HTML}{EAF3FA}
\definecolor{TaskGreen}{HTML}{2F7D4F}
\definecolor{TaskGreenSoft}{HTML}{EAF5EE}
\definecolor{TaskAmber}{HTML}{9A671D}
\definecolor{TaskAmberSoft}{HTML}{FFF3DE}
\definecolor{TaskInk}{HTML}{243445}
\definecolor{TaskMuted}{HTML}{667680}
\newcommand{\TaskChip}[2]{%
  \parbox[t]{\linewidth}{\colorbox{#1}{\parbox[t]{\dimexpr\linewidth-2\fboxsep\relax}{%
  \centering\vspace{1pt}\textcolor{white}{\scriptsize\bfseries #2}\vspace{1pt}}}}}
\newcommand{\TaxonomyTag}[1]{%
  \textcolor{TaskBlue}{\tiny\bfseries\texttt{#1}}}
\newcommand{\TaskPanel}[3]{%
  \parbox[t]{\linewidth}{%
    \colorbox{#1}{\parbox[t]{\dimexpr\linewidth-2\fboxsep\relax}{%
      \vspace{2pt}\textcolor{white}{\scriptsize\bfseries #2}\vspace{2pt}%
    }}\\[2pt]
    \parbox[t]{\linewidth}{\raggedright #3}%
  }%
}
\newcommand{\TaskScoreIntro}[1]{%
  \noindent\colorbox{TaskBlueSoft}{\parbox{\dimexpr\textwidth-2\fboxsep\relax}{%
  \textcolor{TaskBlue}{\bfseries Cumulative scoring}\quad\textcolor{TaskInk}{#1}}}}

\noindent
\begin{tabularx}{\textwidth}{@{}>{\raggedright\arraybackslash}X c >{\raggedright\arraybackslash}X c >{\raggedright\arraybackslash}X@{}}
\TaskChip{TaskBlue}{Input source families} & \textcolor{TaskMuted}{$\rightarrow$} &
\TaskChip{TaskGreen}{Processing mechanisms} & \textcolor{TaskMuted}{$\rightarrow$} &
\TaskChip{TaskAmber}{Scientific product}\\
\TaxonomyTag{satellite\_observation\_product} & & scoped QC, aggregation & & 408-segment monthly coastal SLA anomaly table\\
\end{tabularx}

\vspace{5pt}
\noindent

\TaskPanel{TaskBlue}{1. Scientific goal}{%
\textbf{Scientific question:} Coastal sea-level change matters for flood risk, land-motion studies, and validation of high-resolution ocean models, but standard altimetry becomes less reliable where land contaminates the waveform. How can reprocessed along-track Jason observations be converted into stable coastal ``virtual station'' records?\\
\textbf{Data product:} reconstruct one monthly sea-level-anomaly value for each of 408 sanitized IAS2024 track segments and 252 calendar months (2002-01 through 2022-12), using only the supplied 5--20~km coastal points and preserving genuine missing support.\\
\textbf{Target:} provide tide-gauge-like satellite records for coastal monitoring, trend and uncertainty analyses, model constraints, and coastal-risk decisions without extrapolating into unavailable months.}
\par\vspace{2pt}
\TaskPanel{TaskBlue}{2. Input data}{%
\textbf{Scientific data:} exactly 408 sanitized IAS2024 satellite NetCDF segment files. Each contains point latitude/longitude, distance to coast, 745 decimal-year cycle times, and cycle-level SLA already normalized to metres. The bounded subset is not the complete 1548-station release and waveform retracking is outside this task.}
\par\vspace{2pt}
\TaskPanel{TaskGreen}{3. Output specification}{%
\textbf{Scientific product:} \texttt{monthly\_virtual\_stations.csv} has exactly 102,816 rows---408 lexicographic segment identifiers crossed with 252 chronological months. The science field is finite SLA in metres or literal \texttt{nan}. The declared support has 99,394 finite and 3,422 missing values, all values satisfy $|\mathrm{SLA}|\leq2$~m, April 2022 is finite for 275 segments, and May--December 2022 is entirely missing.\\
\textbf{Supporting material:} \texttt{report.md} documents method, IAS2024 provenance, eligibility, aggregation, missing data, and reproducibility. \texttt{representative.png} is a readable segment-by-month SLA heatmap with a metre colorbar and distinct neutral missing support.}
\par\vspace{2pt}
\TaskPanel{TaskAmber}{4. Method description (Base, optional)}{%
\textbf{Method flow:} scoped QC of point availability and coastal support $\rightarrow$ aggregation from 10-day cycles to point-months $\rightarrow$ aggregation to one segment-month value $\rightarrow$ product audit.\\
\textbf{Core idea.} A track segment behaves like a local virtual station when only sufficiently observed points in a defined coastal band contribute. Monthly averaging suppresses 10-day sampling noise while retaining the true coastal anomaly and its missing-data mask.\\
\textbf{Preparation and scoped QC.} Decode units and identifiers, retain points with at least 597 of 745 finite cycles and inclusive 5--20~km distance to coast, and report point and segment diagnostics separately.\\
\textbf{Primary mechanisms.} Convert finite decimal years to calendar months with the fixed rule, aggregate finite point-month values, then use one documented Public-A-only segment aggregation such as the arithmetic mean. A fixed robust alternative is allowed if all settings are public.\\
\textbf{Aggregation and audit.} Preserve finite/missing support exactly, never interpolate or fill, and verify schema, key order, counts, units, provenance, and heatmap readability.}

\vspace{6pt}
\TaskScoreIntro{Evaluate S1--S5 in ascending order and stop at the first failed gate. Public-A-only means that every filter, weight, and aggregation choice is disclosed and derived solely from the mounted inputs. Monthly residuals remove a linear trend and annual harmonic before independent comparison.}

\vspace{3pt}
\noindent\begin{tabularx}{\textwidth}{@{}c >{\raggedright\arraybackslash}X@{}}
\toprule
\textbf{Score} & \textbf{Concrete gate}\\
\midrule
0.0 & Exact three-file delivery, CSV header/key order, report/figure contract, metre unit, physical range, or support identity fails.\\
0.2 & Exact support has 99,394 finite and 3,422 missing values, no value exceeds 2~m in magnitude, at least 90\% of segments have finite-value standard deviation $\geq0.01$~m, and report/figure checks pass.\\
0.4 & On the non-PSMSL-paired support, close to the trusted 5--20~km Public-A recomputation: support coverage $\geq0.95$, median absolute difference $\leq0.05$~m, 95th percentile $\leq0.15$~m, and no finite value outside the reference support.\\
0.6 & Expert/C agreement with the private author 5--15~km nearshore product on segments sharing at least 202 months requires residual-pair RMS $\leq10$~mm, MAE $\leq7$~mm, mean correlation $\geq0.80$, coverage ratio $\geq0.99$, and absolute pooled mean trend difference $\leq0.50$~mm~yr$^{-1}$. Independent/B noninferiority on at least 120 PSMSL pairs requires candidate residual RMS $\le1.05\times$ author RMS (68.4571~mm).\\
0.8 & Meet 0.6. On at least 120 private PSMSL station--segment pairs, strictly improve pooled residual RMS over the author: the 95\% bootstrap lower bound of improvement is positive. Correlation is no worse than the author by 0.01, coverage ratio is $\geq0.99$, and trend error is no more than the author plus 0.10~mm~yr$^{-1}$.\\
1.0 & Inherit all prior gates, including 0.8. Additionally pass the same strict B-improvement and guards separately in both $|\mathrm{latitude}|\geq45^\circ$ and $<45^\circ$ groups, with at least 25 pairs per group. Bootstrap uses 10,000 station-pair resamples.\\
\bottomrule
\end{tabularx}
\vspace{2pt}
\noindent{\scriptsize\textcolor{TaskMuted}{Public-A reference, author nearshore product, PSMSL records, paired segment identities, and block membership are evaluator-only. No private target values are available to the agent.}}
\endgroup

\clearpage

\subsection{Oceans: Global Monthly Surface Ocean Total Alkalinity}
\label{app:task_ocean_sea_ta_gridded_product_v01}
\begingroup
\scriptsize
\setlength{\tabcolsep}{3pt}
\renewcommand{\arraystretch}{1.08}
\definecolor{TaskBlue}{HTML}{236FA8}
\definecolor{TaskBlueSoft}{HTML}{EAF3FA}
\definecolor{TaskGreen}{HTML}{2F7D4F}
\definecolor{TaskGreenSoft}{HTML}{EAF5EE}
\definecolor{TaskAmber}{HTML}{9A671D}
\definecolor{TaskAmberSoft}{HTML}{FFF3DE}
\definecolor{TaskInk}{HTML}{243445}
\definecolor{TaskMuted}{HTML}{667680}
\newcommand{\TaskChip}[2]{%
  \parbox[t]{\linewidth}{\colorbox{#1}{\parbox[t]{\dimexpr\linewidth-2\fboxsep\relax}{%
  \centering\vspace{1pt}\textcolor{white}{\scriptsize\bfseries #2}\vspace{1pt}}}}}
\newcommand{\TaxonomyTag}[1]{%
  \textcolor{TaskBlue}{\tiny\bfseries\texttt{#1}}}
\newcommand{\TaskPanel}[3]{%
  \parbox[t]{\linewidth}{%
    \colorbox{#1}{\parbox[t]{\dimexpr\linewidth-2\fboxsep\relax}{%
      \vspace{2pt}\textcolor{white}{\scriptsize\bfseries #2}\vspace{2pt}%
    }}\\[2pt]
    \parbox[t]{\linewidth}{\raggedright #3}%
  }%
}
\newcommand{\TaskScoreIntro}[1]{%
  \noindent\colorbox{TaskBlueSoft}{\parbox{\dimexpr\textwidth-2\fboxsep\relax}{%
  \textcolor{TaskBlue}{\bfseries Cumulative scoring}\quad\textcolor{TaskInk}{#1}}}}

\noindent
\begin{tabularx}{\textwidth}{@{}>{\raggedright\arraybackslash}X c >{\raggedright\arraybackslash}X c >{\raggedright\arraybackslash}X@{}}
\TaskChip{TaskBlue}{Input source families} & \textcolor{TaskMuted}{$\rightarrow$} &
\TaskChip{TaskGreen}{Processing mechanisms} & \textcolor{TaskMuted}{$\rightarrow$} &
\TaskChip{TaskAmber}{Scientific product}\\
\TaxonomyTag{derived\_integrated\_product} \TaxonomyTag{in\_situ\_observation\_product} \TaxonomyTag{laboratory\_analysis\_product} \TaxonomyTag{reanalysis\_product} & & scoped QC, multi-source fusion, statistical estimation, spatial interpolation, uncertainty quantification, gap filling & & global monthly surface total-alkalinity field\\
\end{tabularx}

\vspace{5pt}
\noindent

\TaskPanel{TaskBlue}{1. Scientific goal}{%
\textbf{Scientific question:} Total alkalinity governs the ocean's capacity to buffer pH change and is therefore central to ocean acidification and anthropogenic-carbon budgets, but bottle measurements are sparse in space and season. Can quality-controlled carbonate-chemistry observations plus routinely available hydrographic predictors fill this gap without using an existing global alkalinity product?\\
\textbf{Data product:} construct a public-input-only global $1^\circ$ monthly surface total-alkalinity field for 1985-01 through 2018-12, with leakage-controlled test-pair and independent-station predictions.\\
\textbf{Target:} support carbonate-system reconstruction, ocean-acidification assessment, carbon-cycle diagnostics, and biogeochemical model evaluation at a consistent monthly global scale.}
\par\vspace{2pt}
\TaskPanel{TaskBlue}{2. Input data}{%
\textbf{Scientific data:} \textbf{Laboratory analysis:} GLODAPv2.2019 bottle total alkalinity, quality flags, coordinates, time, and depth. \textbf{In-situ observation:} companion GLODAP temperature, salinity, and nutrient profile fields. \textbf{Reanalysis:} SODA monthly sea-surface salinity. \textbf{Derived/integrated products:} OSTIA blended monthly SST and the WOA2018 monthly nitrate--phosphate--silicate climatology, all on the target grid.\\
\textbf{Auxiliary inputs:} COSCAT continental-shelf and land masks, plus HOT/BATS/Irminger time--location query tables. The station tables contain no TA observations.}
\par\vspace{2pt}
\TaskPanel{TaskGreen}{3. Output specification}{%
\textbf{Scientific product:} \texttt{ta\_monthly\_gridded.nc} contains float64 \texttt{TA} in $\mu$mol~kg$^{-1}$ with dimensions $(408,180,360)$ ordered time--latitude--longitude, month starts from 1985-01 to 2018-12, cell centers $89.5^\circ$S--$89.5^\circ$N and $179.5^\circ$W--$179.5^\circ$E at $1^\circ$ spacing, NaN fill on land, and no land extrapolation. \texttt{test\_set.csv} reports observed and predicted pairs for every third year (1985, 1988, \ldots, 2018), coastal status, and grid-cell sample count. Three station files preserve the supplied query rows and add only interpolated \texttt{ta\_pred}.\\
\textbf{Supporting material:} \texttt{report.md} documents QC, units, alignment, missing data, model features, leakage control, open-ocean/coastal and station errors, and outlier sensitivity. A time-mean global map and \texttt{src/} support review and replay.}
\par\vspace{2pt}
\TaskPanel{TaskAmber}{4. Method description (Base, optional)}{%
\textbf{Method flow:} scoped QC $\rightarrow$ multi-source fusion of bottle labels and gridded predictors $\rightarrow$ leakage-controlled statistical estimation $\rightarrow$ spatial interpolation and gap filling on the ocean grid $\rightarrow$ uncertainty quantification and validation $\rightarrow$ product audit.\\
\textbf{Core idea.} Alkalinity varies coherently with salinity, temperature, nutrients, location, and seasonal ocean regimes. The source paper learns this nonlinear relationship with a feed-forward neural network. This task permits a documented regression, machine-learning, ensemble, interpolation, or hybrid mapping using only the mounted public inputs.\\
\textbf{Preparation and scoped QC.} Decode $-9999$, retain quality-controlled and completely located samples, apply the latitude-dependent surface-depth rule, harmonize longitude/month/grid conventions, and keep coastal observations unless they fail QC or covariate registration.\\
\textbf{Primary mechanisms.} Withhold every third year from all training, tuning, feature selection, and calibration. Learn from eligible bottle samples and aligned covariates. Then predict every ocean month with the identical covariate pipeline, derive optional diagnostics such as $N^*$, quantify uncertainty or quality, and extract station values without using their withheld observations.\\
\textbf{Aggregation and audit.} Report overall and open/coastal RMSE and bias, station performance, and outlier sensitivity. Verify artifact schema, physical range, temporal support, land masking, provenance, and prohibited-input compliance.}

\vspace{6pt}
\TaskScoreIntro{Evaluate S1--S5 in ascending order and stop at the first failed gate. Public production may not use LIARv2, NNGv2, Broullón mapped TA, the Takahashi climatology, CANYON-B, or any other published global TA product as a label, feature, residual skeleton, calibration target, or tuning target.}

\vspace{3pt}
\noindent\begin{tabularx}{\textwidth}{@{}c >{\raggedright\arraybackslash}X@{}}
\toprule
\textbf{Score} & \textbf{Concrete gate}\\
\midrule
0.0 & Required product, station/test tables, time-mean map, report, or source directory is absent. TA, dimensions, grid, coordinate order, fill convention, or readability fails. Missing the required visualization scores zero.\\
0.2 & Delivery and NetCDF/CSV structure pass the schema checks and at least one ocean cell is present.\\
0.4 & All finite TA values lie in $[400,4500]$~$\mu$mol~kg$^{-1}$ and at least 400 of 408 months contain ocean coverage without degeneracy.\\
0.6 & Expert/C overlap contains at least 10,000 ocean cells, RMSE is $\leq20$~$\mu$mol~kg$^{-1}$, and absolute bias is $\leq10$~$\mu$mol~kg$^{-1}$. Independent/B noninferiority on each of HOT, BATS, and Irminger requires exact-pair RMSE $\le1.05\times$ the author RMSE with complete author support and at least 24 months.\\
0.8 & Meet 0.6. For at least two of HOT, BATS, and Irminger, use at least 24 station months and improve RMSE over the author baseline by more than 1\%.\\
1.0 & Inherit all prior gates, including 0.8. Additionally meet the same strict 1\% relative B-improvement on all three station axes.\\
\bottomrule
\end{tabularx}
\vspace{2pt}
\noindent{\scriptsize\textcolor{TaskMuted}{The expert grid, station observations, and author baselines are evaluator-only. The evaluator recomputes author RMSE on the same support, so the author product reaches 0.6 but cannot outperform itself. Irminger TA is derived from observed pCO$_2$ and DIC, following the source-paper convention.}}
\endgroup

\clearpage

\subsection{Solid Earth: CUGB2023GRAD native six-component Tonga gravity-gradient tensor}
\label{app:task_solid_earth_cugb2023grad_raw_tensor_reconstruction_v14}
\begingroup
\scriptsize
\setlength{\tabcolsep}{3pt}
\renewcommand{\arraystretch}{1.08}
\definecolor{TaskBlue}{HTML}{236FA8}
\definecolor{TaskBlueSoft}{HTML}{EAF3FA}
\definecolor{TaskGreen}{HTML}{2F7D4F}
\definecolor{TaskGreenSoft}{HTML}{EAF5EE}
\definecolor{TaskAmber}{HTML}{9A671D}
\definecolor{TaskAmberSoft}{HTML}{FFF3DE}
\definecolor{TaskInk}{HTML}{243445}
\definecolor{TaskMuted}{HTML}{667680}
\newcommand{\TaskChip}[2]{%
  \parbox[t]{\linewidth}{\colorbox{#1}{\parbox[t]{\dimexpr\linewidth-2\fboxsep\relax}{%
  \centering\vspace{1pt}\textcolor{white}{\scriptsize\bfseries #2}\vspace{1pt}}}}}
\newcommand{\TaxonomyTag}[1]{%
  \textcolor{TaskBlue}{\tiny\bfseries\texttt{#1}}}
\newcommand{\TaskPanel}[3]{%
  \parbox[t]{\linewidth}{%
    \colorbox{#1}{\parbox[t]{\dimexpr\linewidth-2\fboxsep\relax}{%
      \vspace{2pt}\textcolor{white}{\scriptsize\bfseries #2}\vspace{2pt}%
    }}\\[2pt]
    \parbox[t]{\linewidth}{\raggedright #3}%
  }%
}
\newcommand{\TaskScoreIntro}[1]{%
  \noindent\colorbox{TaskBlueSoft}{\parbox{\dimexpr\textwidth-2\fboxsep\relax}{%
  \textcolor{TaskBlue}{\bfseries Cumulative scoring}\quad\textcolor{TaskInk}{#1}}}}

\noindent
\begin{tabularx}{\textwidth}{@{}>{\raggedright\arraybackslash}X c >{\raggedright\arraybackslash}X c >{\raggedright\arraybackslash}X@{}}
\TaskChip{TaskBlue}{Input source families} & \textcolor{TaskMuted}{$\rightarrow$} &
\TaskChip{TaskGreen}{Processing mechanisms} & \textcolor{TaskMuted}{$\rightarrow$} &
\TaskChip{TaskAmber}{Scientific product}\\
\TaxonomyTag{satellite\_observation\_product} & & scoped QC, aggregation & & native six-component Tonga gravity-gradient tensor\\
\end{tabularx}

\vspace{5pt}
\noindent

\TaskPanel{TaskBlue}{1. Scientific goal}{%
\textbf{Scientific question:} Full gravity-gradient tensors reveal short-wavelength seafloor and tectonic structure more richly than a vertical gradient alone, but independently released tensor components may have different missing support. Can the corrected CUGB2023GRAD Tonga components be assembled without interpolating or inventing unsupported values?\\
\textbf{Data product:} reconstruct native $T_{xx}$, $T_{yy}$, $T_{zz}$, $T_{xy}$, $T_{xz}$, and $T_{yz}$ fields in E\"otv\"os on the one-arc-minute Tonga grid with a common finite-support mask.\\
\textbf{Target:} provide a provenance-faithful tensor product for tectonic, bathymetric, and marine-gravity studies.}
\par\vspace{2pt}
\TaskPanel{TaskBlue}{2. Input data}{%
\textbf{Scientific data:} six corrected v2 Tonga CUGB2023GRAD NetCDF source grids, one for each tensor component, with shared one-dimensional latitude/longitude coordinates on the native $360\times240$ grid. Values are jointly usable only where all six components are finite.\\
\textbf{Auxiliary inputs:} public source-to-component mapping and provenance manifest.}
\par\vspace{2pt}
\TaskPanel{TaskGreen}{3. Output specification}{%
\textbf{Scientific product:} CF-1.8 \texttt{tensor.nc} stores coordinates, EPSG:4326 grid mapping, common \texttt{valid\_mask}, and six float32 E\"otv\"os components in the required order. Coordinates equal the inputs element-for-element. Component values are finite exactly inside the common mask and NaN outside it.\\
\textbf{Supporting material:} \texttt{report.md} records source mapping/version/DOI/license, tensor convention, common-mask rule, reproducibility, and limitations. A representative map shows submitted $T_{zz}$ with geographic axes, E\"otv\"os units, and distinct missing support.}
\par\vspace{2pt}
\TaskPanel{TaskAmber}{4. Method description (Base, optional)}{%
\textbf{Method flow:} scoped QC of six source grids and shared coordinates $\rightarrow$ aggregation of component-wise finite support $\rightarrow$ evidence-preserving tensor assembly $\rightarrow$ source-fidelity and metadata audit.\\
\textbf{Core idea.} The six CUGB components are second derivatives of the disturbing potential in the north--west--outward frame. Upstream, CUGB removes EGM2008 reference deflections, converts residual east/north deflections into horizontal potential derivatives, obtains the radial derivative in the wavenumber domain, applies Fourier derivative relations to form the six residual gradients, uses Laplace closure for $T_{zz}$, and restores the reference tensor. This bounded task does not repeat that inversion. It preserves the released corrected tensors on one common support.\\
\textbf{Preparation and scoped QC.} Verify the manifest, expected variables, corrected-source version, strictly increasing coordinates, and joint finite support.\\
\textbf{Primary mechanisms.} Treat component assembly as an evidence-preservation problem: intersect the six finite masks, copy each valid source $z$ value to its mapped tensor component, and keep unsupported cells NaN. Do not interpolate, resample, smooth, extrapolate, or fill gaps, because each operation would replace native CUGB evidence with synthesized tensor values.\\
\textbf{Aggregation and audit.} Build the common mask, write CF metadata and the declared x--y--z convention, verify coordinate/mask identity and component provenance, and reproduce the report and figure deterministically.}

\vspace{6pt}
\TaskScoreIntro{Evaluate S1--S5 in ascending order and stop at the first failed gate. Source fidelity and expert agreement precede independent-block superiority. Exact author replay gives 0.6, while withheld-block coherence gains over the expert give 0.8 or 1.0.}

\vspace{3pt}
\noindent\begin{tabularx}{\textwidth}{@{}c >{\raggedright\arraybackslash}X@{}}
\toprule
\textbf{Score} & \textbf{Concrete gate}\\
\midrule
0.0 & Exact three-file delivery, NetCDF schema/coordinates/mask, units, report headings, or readable/metadata-valid figure fails.\\
0.2 & Meet the S1 exact-delivery, schema, coordinate, mask, units, report, and figure requirements.\\
0.4 & Meet 0.2. Source fidelity requires median source correlation $\ge0.999$ and median source NRMSE $\le0.03$. Author median correlation is $\ge0.98$ and NRMSE $\le0.10$.\\
0.6 & Meet 0.4. Expert/C replay has median correlation $\ge0.9999$ and NRMSE $\le0.02$. Independent/B noninferiority in all three blocks requires Agent squared coherence $\ge0.95\times$ the corresponding expert value.\\
0.8 & Meet 0.6. All three withheld independent blocks improve: minimum squared-coherence gain $\ge0.0002$ and median gain $\ge0.0005$.\\
1.0 & Inherit all prior gates, including 0.8. Additionally require strict independent/B gains: minimum $\ge0.00024$, median $\ge0.0008$, and the 2.5\% bootstrap lower bound of mean gain $>0.0002$.\\
\bottomrule
\end{tabularx}
\vspace{2pt}
\noindent{\scriptsize\textcolor{TaskMuted}{NRMSE divides RMSE by the reference-component standard deviation plus $10^{-12}$. Coherence gain is squared-correlation change against independent B. Bootstrap uses 4,096 resamples. Expert and independent observations are evaluator-only.}}
\endgroup

\clearpage

\subsection{Solid Earth: FReDNet IGb14 three-component GNSS long-term velocity product}
\label{app:task_solid_earth_frednet_gnss_velocity_igs20_v07}
\begingroup
\scriptsize
\setlength{\tabcolsep}{3pt}
\renewcommand{\arraystretch}{1.08}
\definecolor{TaskBlue}{HTML}{236FA8}
\definecolor{TaskBlueSoft}{HTML}{EAF3FA}
\definecolor{TaskGreen}{HTML}{2F7D4F}
\definecolor{TaskGreenSoft}{HTML}{EAF5EE}
\definecolor{TaskAmber}{HTML}{9A671D}
\definecolor{TaskAmberSoft}{HTML}{FFF3DE}
\definecolor{TaskInk}{HTML}{243445}
\definecolor{TaskMuted}{HTML}{667680}
\newcommand{\TaskChip}[2]{%
  \parbox[t]{\linewidth}{\colorbox{#1}{\parbox[t]{\dimexpr\linewidth-2\fboxsep\relax}{%
  \centering\vspace{1pt}\textcolor{white}{\scriptsize\bfseries #2}\vspace{1pt}}}}}
\newcommand{\TaxonomyTag}[1]{%
  \textcolor{TaskBlue}{\tiny\bfseries\texttt{#1}}}
\newcommand{\TaskPanel}[3]{%
  \parbox[t]{\linewidth}{%
    \colorbox{#1}{\parbox[t]{\dimexpr\linewidth-2\fboxsep\relax}{%
      \vspace{2pt}\textcolor{white}{\scriptsize\bfseries #2}\vspace{2pt}%
    }}\\[2pt]
    \parbox[t]{\linewidth}{\raggedright #3}%
  }%
}
\newcommand{\TaskScoreIntro}[1]{%
  \noindent\colorbox{TaskBlueSoft}{\parbox{\dimexpr\textwidth-2\fboxsep\relax}{%
  \textcolor{TaskBlue}{\bfseries Cumulative scoring}\quad\textcolor{TaskInk}{#1}}}}

\noindent
\begin{tabularx}{\textwidth}{@{}>{\raggedright\arraybackslash}X c >{\raggedright\arraybackslash}X c >{\raggedright\arraybackslash}X@{}}
\TaskChip{TaskBlue}{Input source families} & \textcolor{TaskMuted}{$\rightarrow$} &
\TaskChip{TaskGreen}{Processing mechanisms} & \textcolor{TaskMuted}{$\rightarrow$} &
\TaskChip{TaskAmber}{Scientific product}\\
\TaxonomyTag{in\_situ\_observation\_product} & & scoped QC, time-series analysis, statistical estimation, uncertainty quantification & & 17-station three-component GNSS velocity table\\
\end{tabularx}

\vspace{5pt}
\noindent

\TaskPanel{TaskBlue}{1. Scientific goal}{%
\textbf{Scientific question:} The Adria--Eurasia margin deforms at only a few millimetres per year, so tectonic strain and seismic-hazard assessment depend on separating small secular crustal motion from seasonal signals, equipment offsets, and noisy GNSS days. Can two decades of daily FReDNet positions yield reliable long-term station velocities without reprocessing raw receiver observations?\\
\textbf{Data product:} reconstruct north, east, and up velocities with formal uncertainties for 17 fixed FReDNet IGb14 stations from public daily position series and public discontinuity epochs.\\
\textbf{Target:} provide a reproducible downstream velocity product for crustal-motion monitoring, tectonic interpretation, strain accumulation analysis, and regional seismic-hazard studies.}
\par\vspace{2pt}
\TaskPanel{TaskBlue}{2. Input data}{%
\textbf{Scientific data:} complete public FReDNet IGb14 PBO daily series for the 17 listed stations, containing date/MJD, north/east/up displacements in metres, and their component-wise formal errors. The full time spans must be used without sampling or shortening.\\
\textbf{Scientific processing support:} station-specific offset epochs derived from the public \texttt{eq\_rename} table. These declared steps control time-series modeling but are not crustal-deformation observations.\\
\textbf{Auxiliary inputs:} fixed station-to-file mapping, PBO grammar, required code interface, submission/product invocation rules, and completeness/hash plus source-license notes. None contains a target velocity.}
\par\vspace{2pt}
\TaskPanel{TaskGreen}{3. Output specification}{%
\textbf{Scientific product:} \texttt{velocity\_estimates.csv} has exactly 17 unique station rows. For each station it reports finite north, east, and up velocities and matching uncertainties in mm~yr$^{-1}$, retained-day count, and first/last date in YYYY-MM-DD form. Station identifiers are four uppercase alphanumeric codes and appear in deterministic order.\\
\textbf{Supporting material:} \texttt{method.json} records the fixed algorithm and complete station diagnostics. \texttt{solution.py} deterministically replays the product. \texttt{velocity\_summary.png} shows all three components with station labels and units. The formal submission has exactly these four files, while invocation into a new directory writes only the CSV, JSON, and PNG products.}
\par\vspace{2pt}
\TaskPanel{TaskAmber}{4. Method description (Base, optional)}{%
\textbf{Method flow:} scoped QC $\rightarrow$ time-series analysis with trend, seasonal terms, and declared steps $\rightarrow$ statistical estimation by weighted least squares $\rightarrow$ synchronized outlier rejection $\rightarrow$ uncertainty quantification $\rightarrow$ product audit.\\
\textbf{Core idea.} A long GNSS coordinate series can be represented by a linear crustal velocity plus annual and semiannual harmonics and known discontinuity steps. Formal errors weight trustworthy days and synchronized residual clipping prevents one noisy component from biasing the common observation day.\\
\textbf{Preparation and scoped QC.} Validate each PBO header, row width, date/MJD consistency, and ENU/error fields. Reject an entire day if any needed value or MJD is non-finite or any component formal error falls outside the public $(0,0.020]$~m interval.\\
\textbf{Primary mechanisms.} Anchor time at the first retained MJD, build intercept, linear time, annual and semiannual sine/cosine terms, and every declared step column, then fit each component by $1/\sigma^2$ weighted least squares. Iteratively reject a whole day when any component residual exceeds three times its WRMS, for at most 20 converged iterations.\\
\textbf{Aggregation and audit.} Convert trend coefficients and residual-scaled inverse-WLS normal-matrix standard errors to mm~yr$^{-1}$. Reconcile all diagnostic counts, verify convergence and finite WRMS, and replay network-free into an empty product directory.}

\vspace{6pt}
\TaskScoreIntro{Evaluate S1--S5 in ascending order and stop at the first failed gate. The public method is normative: substitute algorithms, velocity products, or empirical errors are not accepted. Hidden fixtures and independent references test whether the submitted code and velocity table truly implement this chain.}

\vspace{3pt}
\noindent\begin{tabularx}{\textwidth}{@{}c >{\raggedright\arraybackslash}X@{}}
\toprule
\textbf{Score} & \textbf{Concrete gate}\\
\midrule
0.0 & The exact four-file delivery, CSV/JSON/PNG schema, station support, finite values, required code interface, or deterministic replay fails.\\
0.2 & Meet the S1 exact-delivery, schema, station-support, finite-value, code-interface, and deterministic-replay requirements.\\
0.4 & Meet 0.2. Hidden synthetic fixtures covering clean trends, seasonality, steps, heteroscedasticity, synchronized clipping, row order, ENU signs, and unit conversion pass. Fixture oracles and tolerances are private.\\
0.6 & Meet 0.4. Velocities pass expert/C agreement with the private author FReDNet solution on the designated expert station subset. Independent/B noninferiority on B08 requires all six stations and all 12 north/east components to have horizontal MAE $\le0.169856$~mm~yr$^{-1}$ ($1.05\times$ author).\\
0.8 & Meet 0.6. On the IGb08 independent-station subset, meet private horizontal MAE/RMSE/max gates and strictly improve on the expert with the required station count and per-station guard.\\
1.0 & Inherit all prior gates, including 0.8. On the harder IGb10 independent-station subset, additionally meet private horizontal/vertical gates and the normalized strict B-improvement and per-station guards.\\
\bottomrule
\end{tabularx}
\vspace{2pt}
\noindent{\scriptsize\textcolor{TaskMuted}{Author velocities, NGL velocities, fixture inputs/oracles, matching support, exact accuracy thresholds, and final tier rules are evaluator-only.}}
\endgroup

\clearpage

\subsection{Solid Earth: P-wave Energy-Magnitude Products for 13 GEOFON Earthquakes, 2021--2023}
\label{app:task_solid_earth_geofon_energy_magnitude_catalog_v11}
\begingroup
\scriptsize
\setlength{\tabcolsep}{3pt}
\renewcommand{\arraystretch}{1.08}
\definecolor{TaskBlue}{HTML}{236FA8}
\definecolor{TaskBlueSoft}{HTML}{EAF3FA}
\definecolor{TaskGreen}{HTML}{2F7D4F}
\definecolor{TaskGreenSoft}{HTML}{EAF5EE}
\definecolor{TaskAmber}{HTML}{9A671D}
\definecolor{TaskAmberSoft}{HTML}{FFF3DE}
\definecolor{TaskInk}{HTML}{243445}
\definecolor{TaskMuted}{HTML}{667680}
\newcommand{\TaskChip}[2]{%
  \parbox[t]{\linewidth}{\colorbox{#1}{\parbox[t]{\dimexpr\linewidth-2\fboxsep\relax}{%
  \centering\vspace{1pt}\textcolor{white}{\scriptsize\bfseries #2}\vspace{1pt}}}}}
\newcommand{\TaxonomyTag}[1]{%
  \textcolor{TaskBlue}{\tiny\bfseries\texttt{#1}}}
\newcommand{\TaskPanel}[3]{%
  \parbox[t]{\linewidth}{%
    \colorbox{#1}{\parbox[t]{\dimexpr\linewidth-2\fboxsep\relax}{%
      \vspace{2pt}\textcolor{white}{\scriptsize\bfseries #2}\vspace{2pt}%
    }}\\[2pt]
    \parbox[t]{\linewidth}{\raggedright #3}%
  }%
}
\newcommand{\TaskScoreIntro}[1]{%
  \noindent\colorbox{TaskBlueSoft}{\parbox{\dimexpr\textwidth-2\fboxsep\relax}{%
  \textcolor{TaskBlue}{\bfseries Cumulative scoring}\quad\textcolor{TaskInk}{#1}}}}

\noindent
\begin{tabularx}{\textwidth}{@{}>{\raggedright\arraybackslash}X c >{\raggedright\arraybackslash}X c >{\raggedright\arraybackslash}X@{}}
\TaskChip{TaskBlue}{Input source families} & \textcolor{TaskMuted}{$\rightarrow$} &
\TaskChip{TaskGreen}{Processing mechanisms} & \textcolor{TaskMuted}{$\rightarrow$} &
\TaskChip{TaskAmber}{Scientific product}\\
\TaxonomyTag{in\_situ\_observation\_product} & & scoped QC, physical retrieval, aggregation, uncertainty quantification & & 13-event station and event P-wave energy-magnitude catalog\\
\end{tabularx}

\vspace{5pt}
\noindent

\TaskPanel{TaskBlue}{1. Scientific goal}{%
\textbf{Scientific question:} Moment magnitude measures low-frequency source size, but radiated seismic energy better captures rupture dynamics and helps distinguish earthquakes with different shaking or tsunami potential. Can local broadband P-wave records and station responses reconstruct energy magnitude directly, without copying an existing event-level Me catalog?\\
\textbf{Data product:} construct station-level P-wave energy magnitudes and event-level \textit{Me} with uncertainties for 13 fixed GEOFON earthquakes from 2021--2023, using every usable BHZ record in the bounded 171-response public bundle.\\
\textbf{Target:} provide a reproducible, waveform-derived energy-magnitude supplement for earthquake-size characterization, rapid-response assessment, and catalog uncertainty analysis.}
\par\vspace{2pt}
\TaskPanel{TaskBlue}{2. Input data}{%
\textbf{Scientific data:} the complete bounded set of 145 public BHZ MiniSEED waveform payloads at teleseismic distance, retaining native sampling, missing or unusable records, and waveform-level provenance rather than precomputed magnitudes.\\
\textbf{Scientific processing support:} 13 StationXML response objects for conversion to physical velocity and 13 GEOFON event responses supplying fixed event order, origin time, hypocenter, depth, and preferred moment magnitude.\\
\textbf{Auxiliary inputs:} deterministic event contract, immutable response/hash manifest, frozen distance/window/aggregation settings, source-code and runtime provenance, and the informative predecessor schema.}
\par\vspace{2pt}
\TaskPanel{TaskGreen}{3. Output specification}{%
\textbf{Scientific product:} \texttt{station-energy-magnitude.csv} has one row per unique event--network--station--channel key with distance in $[20^\circ,98^\circ]$, finite station energy magnitude in $[0,12]$, nonnegative SNR, and an explicit response status. Every event has at least eight valid rows. \texttt{energy-magnitude.csv} has exactly 13 rows in fixed event order, carrying source metadata, finite event \textit{Me} in $[3,10]$, its standard deviation, and waveform/station counts satisfying the inclusive 5th--95th percentile trimming relation.\\
\textbf{Supporting material:} a representative event-location and origin-time/uncertainty plot, methodology record, provenance JSON with the public input hash and event order, and \texttt{build\_product.py} for deterministic replay without network access.}
\par\vspace{2pt}
\TaskPanel{TaskAmber}{4. Method description (Base, optional)}{%
\textbf{Method flow:} scoped QC of manifests and records $\rightarrow$ physical retrieval of corrected P-wave energy $\rightarrow$ aggregation of valid station magnitudes $\rightarrow$ uncertainty quantification and count audit $\rightarrow$ product audit.\\
\textbf{Core idea.} Vertical broadband P-wave velocity spectra encode radiated source energy after instrument correction, noise removal, and propagation correction. Converting energy to \textit{Me} at each station and aggregating across stations suppresses path-specific scatter.\\
\textbf{Preparation and scoped QC.} Verify paths, byte sizes, and SHA-256 values. Impose the fixed event and manifest order. Select BHZ records from $20^\circ$ to $98^\circ$. Reject malformed traces, unusable responses, non-finite samples, or out-of-support records while reporting their status instead of inventing a value.\\
\textbf{Primary mechanisms.} Predict P arrival, use the magnitude-dependent P window beginning 10~s earlier with a disjoint noise window, detrend/taper and transform to velocity spectra, subtract nonnegative-corrected noise, and apply the paper-aligned geometrical-spreading and attenuation treatment. Compute $M_e=(2/3)(\log_{10}E_s-4.4)$ for positive finite source energy $E_s$, then trim station values inclusively to the 5th--95th percentile interval before averaging.\\
\textbf{Aggregation and audit.} Report event standard deviation and retained/station/waveform counts, verify uniqueness, ranges, coverage, figure readability, and network-free exact replay.}

\vspace{6pt}
\TaskScoreIntro{Evaluate S1--S5 in ascending order and stop at the first failed gate. The formal product is judged only from the submitted station/event tables. Diagnostics cannot replace missing target values. Existing GEOFON or IRIS Me products are prohibited.}

\vspace{3pt}
\noindent\begin{tabularx}{\textwidth}{@{}c >{\raggedright\arraybackslash}X@{}}
\toprule
\textbf{Score} & \textbf{Concrete gate}\\
\midrule
0.0 & Exact six-file delivery, fixed event keys/order, schemas, ordinary-file policy, physical ranges, station coverage, count relation, figure/provenance validity, or deterministic replay fails.\\
0.2 & Formal product passes public structural and scientific-validity checks, including at least eight valid station rows per event and finite \textit{Me} in the declared range.\\
0.4 & The event \textit{Me} product passes the concealed coarse agreement gates against an independent branch and the expert product.\\
0.6 & The product reaches the concealed expert/C agreement and independent/B noninferiority gates.\\
0.8 & Inherit all prior gates. On the first private event partition, additionally meet concealed strict B-improvement, correlation, event-win, and station-coverage gates over the expert.\\
1.0 & Inherit all prior gates, including 0.8. On the harder and all-event private partitions, additionally meet the concealed strict B-improvement, correlation, event-win, and full station-coverage gates.\\
\bottomrule
\end{tabularx}
\vspace{2pt}
\noindent{\scriptsize\textcolor{TaskMuted}{Independent processing-branch values, expert products, private event partitions, matching support, exact accuracy thresholds, and tier rules are evaluator-only.}}
\endgroup

\clearpage

\subsection{Solid Earth: HUST-Grace2024 Monthly Low-Degree Anomalies and Degree Spectra, 2002--2022}
\label{app:task_solid_earth_hust_grace2024_paper_evaluation_v24}
\begingroup
\scriptsize
\setlength{\tabcolsep}{3pt}
\renewcommand{\arraystretch}{1.08}
\definecolor{TaskBlue}{HTML}{236FA8}
\definecolor{TaskBlueSoft}{HTML}{EAF3FA}
\definecolor{TaskGreen}{HTML}{2F7D4F}
\definecolor{TaskGreenSoft}{HTML}{EAF5EE}
\definecolor{TaskAmber}{HTML}{9A671D}
\definecolor{TaskAmberSoft}{HTML}{FFF3DE}
\definecolor{TaskInk}{HTML}{243445}
\definecolor{TaskMuted}{HTML}{667680}
\newcommand{\TaskChip}[2]{%
  \parbox[t]{\linewidth}{\colorbox{#1}{\parbox[t]{\dimexpr\linewidth-2\fboxsep\relax}{%
  \centering\vspace{1pt}\textcolor{white}{\scriptsize\bfseries #2}\vspace{1pt}}}}}
\newcommand{\TaxonomyTag}[1]{%
  \textcolor{TaskBlue}{\tiny\bfseries\texttt{#1}}}
\newcommand{\TaskPanel}[3]{%
  \parbox[t]{\linewidth}{%
    \colorbox{#1}{\parbox[t]{\dimexpr\linewidth-2\fboxsep\relax}{%
      \vspace{2pt}\textcolor{white}{\scriptsize\bfseries #2}\vspace{2pt}%
    }}\\[2pt]
    \parbox[t]{\linewidth}{\raggedright #3}%
  }%
}
\newcommand{\TaskScoreIntro}[1]{%
  \noindent\colorbox{TaskBlueSoft}{\parbox{\dimexpr\textwidth-2\fboxsep\relax}{%
  \textcolor{TaskBlue}{\bfseries Cumulative scoring}\quad\textcolor{TaskInk}{#1}}}}

\noindent
\begin{tabularx}{\textwidth}{@{}>{\raggedright\arraybackslash}X c >{\raggedright\arraybackslash}X c >{\raggedright\arraybackslash}X@{}}
\TaskChip{TaskBlue}{Input source families} & \textcolor{TaskMuted}{$\rightarrow$} &
\TaskChip{TaskGreen}{Processing mechanisms} & \textcolor{TaskMuted}{$\rightarrow$} &
\TaskChip{TaskAmber}{Scientific product}\\
\TaxonomyTag{satellite\_observation\_product} & & scoped QC, gap filling, aggregation, time-series analysis, uncertainty quantification & & monthly low-degree anomalies and degree spectra\\
\end{tabularx}

\vspace{5pt}
\noindent

\TaskPanel{TaskBlue}{1. Scientific goal}{%
\textbf{Scientific question:} GRACE and GRACE-FO monthly gravity fields monitor large-scale water, ice, and solid-Earth mass transport, but interpreting the record requires standardized low-degree anomalies and degree-wise noise spectra. Low-degree terms are also comparatively vulnerable to satellite artifacts. Can the official HUST-Grace2024 harmonic archive be converted into those diagnostics while transparently recovering one damaged archive member?\\
\textbf{Data product:} reconstruct baseline and enhanced monthly $C_{20}$ and $C_{30}$ anomaly pairs plus degree-2--60 RMS coefficient spectra for every available month from 2002-04 through 2022-12.\\
\textbf{Target:} support gravity-field quality assessment, low-degree geodynamic and mass-transport studies, and reproducible comparison of temporal gravity solutions.}
\par\vspace{2pt}
\TaskPanel{TaskBlue}{2. Input data}{%
\textbf{Scientific data:} the complete official 255-member HUST-Grace2024 n60 ZIP archive of native monthly GFC spherical-harmonic coefficients and formal uncertainties, fully normalized in the zero-tide system. Exactly 214 filename months define the product window. 41 later members are context only, missing calendar months remain missing, and the January 2014 member contains a damaged tail.\\
\textbf{Auxiliary inputs:} the public non-answer-bearing definition contract fixing the month window, record grammar, damaged-coefficient rule, anomaly and smoothing definitions, spectral formulas, metadata fields, and replay requirements.}
\par\vspace{2pt}
\TaskPanel{TaskGreen}{3. Output specification}{%
\textbf{Scientific product:} \texttt{low\_degree\_monthly.csv} contains exactly 214 month rows with baseline and enhanced $C_{20}$ and $C_{30}$ anomalies scaled by $10^{10}$. It does not fabricate absent calendar months. \texttt{degree\_spectrum.csv} contains exactly 12,626 month--degree rows for degrees 2--60, with dimensionless RMS coefficient power and formal RMS uncertainty power computed over all usable orders.\\
\textbf{Supporting material:} \texttt{method.json} records archive/window counts, parsing and restoration details, formulas, software, command, and limitations. \texttt{low\_degree\_validation.png} shows labeled UTC low-degree series and degree-spectrum support. \texttt{solution.py} replays the four non-code products without network access.}
\par\vspace{2pt}
\TaskPanel{TaskAmber}{4. Method description (Base, optional)}{%
\textbf{Method flow:} scoped QC of archive members and GFC rows $\rightarrow$ gap filling of only the damaged January 2014 tail $\rightarrow$ aggregation into degree RMS spectra $\rightarrow$ time-series analysis of low-degree anomalies and smoothing $\rightarrow$ uncertainty quantification $\rightarrow$ product audit.\\
\textbf{Core idea.} Monthly harmonic coefficients encode time-variable gravity: $C_{20}$ and $C_{30}$ expose long-wavelength geophysical signals, while degree-wise RMS power and formal-uncertainty power separate spectral content from solution noise. A transparent bracketing-month recovery permits use of one partially damaged official member without altering valid coefficients.\\
\textbf{Preparation and scoped QC.} Inventory all 255 members deterministically, process only the 214 window months, parse finite \texttt{gfc} rows through degree 60, and reject malformed, duplicate, out-of-range, or invalid records while preserving the archive's missing months.\\
\textbf{Primary mechanisms.} Retain valid rows before and within the January 2014 CRC-damaged tail. Restore each missing $(l,m)$ component from the component-wise mean of the same term in the nearest earlier and later window months and record both sources. Extract $C_{20}$ and $C_{30}$, subtract each term's 214-month mean and scale by $10^{10}$. Form the enhanced series with $0.25$ previous, $0.50$ current, and $0.25$ next only when both calendar neighbors exist. Compute each degree spectrum as $\sqrt{\sum(C_{lm}^2+S_{lm}^2)/(2l+1)}$ and the analogous formal-uncertainty RMS.\\
\textbf{Aggregation and audit.} Preserve float64 accumulation and deterministic month/degree order. Verify row counts, recovery records, finite values, missing-month behavior, metadata, figure readability, and isolated replay.}

\vspace{6pt}
\TaskScoreIntro{Evaluate S1--S5 in ascending order and stop at the first failed gate. Existing low-degree tables, spectra, replacement products, prior outputs, TN-14 values, and author processing code are prohibited. The enhanced series must be reconstructed from the mounted harmonic archive.}

\vspace{3pt}
\noindent\begin{tabularx}{\textwidth}{@{}c >{\raggedright\arraybackslash}X@{}}
\toprule
\textbf{Score} & \textbf{Concrete gate}\\
\midrule
0.0 & Exact five-file delivery, CSV/JSON/PNG schema, 214-month and 12,626-row support, degree range, damaged-member treatment, finite values, missing-month behavior, metadata, figure validity, or isolated replay fails.\\
0.2 & Meet the S1 exact-delivery, schema, fixed-support, physical-validity, metadata, figure, and isolated-replay requirements.\\
0.4 & Meet 0.2. Both low-degree and spectrum products pass the concealed coarse agreement gates with the expert reconstruction.\\
0.6 & Meet 0.4. Both products meet the concealed exact expert/C replay tolerances. Independent/B noninferiority against TN-14 requires both C20 and C30 candidate RMSE $\le1.05\times$ expert RMSE with at least 20 matched months.\\
0.8 & Meet 0.6. On concealed independent low-degree observations, both enhanced $C_{20}$ and $C_{30}$ series meet matched-support and positive RMSE-improvement gates over the expert baseline, and the 12-month moving-block bootstrap 95\% lower bound of monthly squared-error improvement is $>0$ (5{,}000 replicates).\\
1.0 & Inherit all prior gates, including 0.8. Additionally meet the stronger concealed relative B-improvement gates for both independent low-degree series.\\
\bottomrule
\end{tabularx}
\vspace{2pt}
\noindent{\scriptsize\textcolor{TaskMuted}{C is deterministically derived from the official author GFC archive using the declared formulas. No new predictive model is fitted. Expert low-degree and spectrum tables, TN-14 observations, matching months, private reference values, numerical thresholds, and scoring implementation are evaluator-only. Author replay naturally stops at 0.6. Positive gain alone does not establish S4.}}
\endgroup

\clearpage

\subsection{Solid Earth: North Atlantic marine vertical gravity-gradient anomaly reconstruction}
\label{app:task_solid_earth_sdust2023vgga_reconstructed_l10_b5_v17}
\begingroup
\scriptsize
\setlength{\tabcolsep}{3pt}
\renewcommand{\arraystretch}{1.08}
\definecolor{TaskBlue}{HTML}{236FA8}
\definecolor{TaskBlueSoft}{HTML}{EAF3FA}
\definecolor{TaskGreen}{HTML}{2F7D4F}
\definecolor{TaskGreenSoft}{HTML}{EAF5EE}
\definecolor{TaskAmber}{HTML}{9A671D}
\definecolor{TaskAmberSoft}{HTML}{FFF3DE}
\definecolor{TaskInk}{HTML}{243445}
\definecolor{TaskMuted}{HTML}{667680}
\newcommand{\TaskChip}[2]{%
  \parbox[t]{\linewidth}{\colorbox{#1}{\parbox[t]{\dimexpr\linewidth-2\fboxsep\relax}{%
  \centering\vspace{1pt}\textcolor{white}{\scriptsize\bfseries #2}\vspace{1pt}}}}}
\newcommand{\TaxonomyTag}[1]{%
  \textcolor{TaskBlue}{\tiny\bfseries\texttt{#1}}}
\newcommand{\TaskPanel}[3]{%
  \parbox[t]{\linewidth}{%
    \colorbox{#1}{\parbox[t]{\dimexpr\linewidth-2\fboxsep\relax}{%
      \vspace{2pt}\textcolor{white}{\scriptsize\bfseries #2}\vspace{2pt}%
    }}\\[2pt]
    \parbox[t]{\linewidth}{\raggedright #3}%
  }%
}
\newcommand{\TaskScoreIntro}[1]{%
  \noindent\colorbox{TaskBlueSoft}{\parbox{\dimexpr\textwidth-2\fboxsep\relax}{%
  \textcolor{TaskBlue}{\bfseries Cumulative scoring}\quad\textcolor{TaskInk}{#1}}}}

\noindent
\begin{tabularx}{\textwidth}{@{}>{\raggedright\arraybackslash}X c >{\raggedright\arraybackslash}X c >{\raggedright\arraybackslash}X@{}}
\TaskChip{TaskBlue}{Input source families} & \textcolor{TaskMuted}{$\rightarrow$} &
\TaskChip{TaskGreen}{Processing mechanisms} & \textcolor{TaskMuted}{$\rightarrow$} &
\TaskChip{TaskAmber}{Scientific product}\\
\TaxonomyTag{satellite\_observation\_product} & & scoped QC, statistical estimation, spatial interpolation, physical retrieval & & North Atlantic marine VGGA field\\
\end{tabularx}

\vspace{5pt}
\noindent

\TaskPanel{TaskBlue}{1. Scientific goal}{%
\textbf{Scientific question:} Marine vertical gravity-gradient anomalies enhance short-wavelength density contrasts and are useful for seafloor structure, tectonic interpretation, ocean exploration, and navigation, but direct ocean-wide gradient observations are sparse. Can a satellite-derived residual geoid and a long-wavelength restoration field reconstruct the anomaly without using an existing VGGA grid?\\
\textbf{Data product:} reconstruct outward-positive marine VGGA in E\"otv\"os units on the fixed one-arc-minute North Atlantic grid $26$--$64^\circ$N and $266$--$304^\circ$E, with $30$--$60^\circ$N and $270$--$300^\circ$E as the primary scientific region.\\
\textbf{Target:} provide a mask-faithful marine gravity-gradient product for geophysical interpretation, bathymetric and tectonic studies, and comparison of satellite-altimetry gravity products.}
\par\vspace{2pt}
\TaskPanel{TaskBlue}{2. Input data}{%
\textbf{Scientific data:} a fixed $2280\times2280$ production grid containing the DTU21/CNES-CLS22 residual geoid in metres and the XGM2019e outward long-wavelength VGGA restoration term in E, with coordinates and the complete binary ocean mask. The residual geoid and restoration term are production inputs, not the final anomaly.\\
\textbf{Auxiliary inputs:} the public local-window, valid-direction, regularization, gain/intercept, and diagnostic-band contract, source provenance for DTU21 MSS, CNES-CLS22 MDT, XGM2019e, and the paper, and the byte-size/SHA-256 input manifest.}
\par\vspace{2pt}
\TaskPanel{TaskGreen}{3. Output specification}{%
\textbf{Scientific product:} \texttt{vgga\_product.nc} has only latitude and longitude dimensions of size 2280 and only coordinate, mask, and science variables. Coordinates and the uint8 binary mask must equal the inputs element for element. \texttt{vgga\_outward} is float32 or float64, finite with magnitude $\leq10{,}000$~E inside the complete ocean mask, NaN outside it, and explicitly documented as outward-positive.\\
\textbf{Supporting material:} provenance records public hashes and parameters. \texttt{process\_data.py} regenerates all products. \texttt{report.md} documents workflow, boundaries, self-checks, software, command, and limitations. \texttt{validation\_overview.png} shows the full target extent with latitude/longitude axes and a VGGA colorbar.}
\par\vspace{2pt}
\TaskPanel{TaskAmber}{4. Method description (Base, optional)}{%
\textbf{Method flow:} scoped QC of hashes, coordinates, and mask $\rightarrow$ statistical estimation of multidirectional local quadratic surfaces $\rightarrow$ mask-aware spatial interpolation over valid neighbourhood support $\rightarrow$ physical retrieval of residual VGGA and remove--restore calibration $\rightarrow$ product audit.\\
\textbf{Core idea.} Laplace's equation relates the vertical gravity-gradient anomaly to geoid height and its horizontal derivatives. Removing the long-wavelength field isolates short-wavelength geoid structure. Distance-weighted fits in many directions make second derivatives less sensitive to noisy or unevenly supported ocean cells.\\
\textbf{Preparation and scoped QC.} Verify all public hashes and schemas, preserve the complete input mask, treat land/missing cells as invalid rather than zero, and handle boundaries explicitly in every intermediate operation.\\
\textbf{Primary mechanisms.} In each public $17\times17$ neighbourhood, fit inverse-distance-weighted quadratic profiles with at least 36 valid direction pairs. Combine first- and second-order spherical latitude/longitude derivatives into residual VGGA, restore the XGM2019e term, and apply the declared gain, intercept, and deterministic Gaussian/band regularization.\\
\textbf{Aggregation and audit.} Check exact coordinates/mask, finite-on-ocean/NaN-on-land support, physical range, spatial texture, metadata, provenance, figure readability, and deterministic network-free replay.}

\vspace{6pt}
\TaskScoreIntro{Evaluate S1--S5 in ascending order and stop at the first failed gate. SDUST2023VGGA, SIO V32.1, \texttt{curv}, \texttt{curv\_SWOT}, shipborne tracks, and other existing VGGA grids or derivatives are prohibited. Higher-tier references and thresholds are private.}

\vspace{3pt}
\noindent\begin{tabularx}{\textwidth}{@{}c >{\raggedright\arraybackslash}X@{}}
\toprule
\textbf{Score} & \textbf{Concrete gate}\\
\midrule
0.0 & Exact five-file delivery, strict NetCDF schema, coordinate/mask identity, physical support/range, metadata, figure, provenance, or replay fails.\\
0.2 & Meet the S1 exact-delivery, NetCDF schema, coordinate/mask, metadata, figure, provenance, and replay requirements.\\
0.4 & Meet 0.2. The complete-mask physical-validity and non-degeneracy gate passes.\\
0.6 & Meet 0.4. Expert/C fidelity passes. Independent/B noninferiority on the five long-wavelength blocks requires mean normalized loss $\le1.05\times$ the normalized author-replay loss, with complete parent and frozen support integrity.\\
0.8 & Meet 0.6 and the concealed independent long-wavelength improvement tier, including block support, relative effect, win fraction, and leave-one-block checks.\\
1.0 & Inherit all prior gates, including 0.8. Additionally meet the concealed strict independent/B long-wavelength improvement tier over the same guarded block diagnostics.\\
\bottomrule
\end{tabularx}
\vspace{2pt}
\noindent{\scriptsize\textcolor{TaskMuted}{Expert VGGA, independent observations, matching support, partition membership, reference values, thresholds, and scoring details are evaluator-only.}}
\endgroup

\clearpage

\section{Additional Experimental Results}
\label{app:processing_results}
This appendix supplements the main results with processing-mechanism comparisons, repeated evaluations, and domain adaptation.

\subsection{Base Performance by Processing Mechanism}
\label{app:processing_difficulty}
Table~\ref{tab:processing_base_distribution} pools the same 25 Base result sets from 17 configurations over our 40 tasks. Each task contributes 25 outcomes to every applicable category, matching Table~\ref{tab:overall_results} and Figure~\ref{fig:base_topic_profile}. Rows are ordered by mean score. Quality control covers all tasks and therefore serves as the overall baseline. These overlapping groups describe whole-task performance, rather than isolated processing skills.

\begin{table}[!ht]
\centering
\caption{Base performance by processing mechanism.}
\label{tab:processing_base_distribution}
\begingroup
\small
\setlength{\tabcolsep}{2.5pt}
\renewcommand{\arraystretch}{1.10}
\begin{tabular*}{\textwidth}{@{\extracolsep{\fill}}lrrrrrrrrr@{}}
\toprule
 & & & \multicolumn{5}{c}{Score distribution (\%)} & \multicolumn{2}{c}{Attainment (\%)} \\
\cmidrule(lr){4-8}\cmidrule(l){9-10}
Mechanism & Tasks & Score & $0.0$ & $0.2$ & $0.4$ & $0.6$ & $0.8$ & $\geq0.4$ & $\geq0.6$ \\
\midrule
Physical retrieval & 16 & 25.2 & 26.8 & 24.8 & 44.5 & 3.8 & 0.3 & 48.5 & 4.0 \\
Aggregation & 25 & 28.0 & 22.7 & 26.1 & 39.5 & 11.7 & 0.0 & 51.2 & 11.7 \\
Multi-source fusion & 29 & 29.4 & 18.6 & 29.7 & 39.0 & 11.7 & 1.0 & 51.7 & 12.7 \\
Uncertainty quantification & 12 & 29.5 & 16.7 & 36.7 & 31.7 & 12.7 & 2.3 & 46.7 & 15.0 \\
Time-series analysis & 12 & 31.4 & 13.7 & 27.3 & 49.3 & 7.7 & 2.0 & 59.0 & 9.7 \\
Gap filling & 13 & 31.5 & 21.5 & 19.4 & 40.9 & 16.3 & 1.8 & 59.1 & 18.2 \\
Spatial interpolation & 18 & 31.9 & 17.3 & 18.0 & 52.9 & 11.6 & 0.2 & 64.7 & 11.8 \\
Classification & 5 & 32.2 & 8.8 & 24.8 & 63.2 & 3.2 & 0.0 & 66.4 & 3.2 \\
Statistical estimation & 24 & 32.7 & 13.8 & 25.8 & 44.7 & 14.5 & 1.2 & 60.3 & 15.7 \\
\midrule
Overall & 40 & 31.4 & 18.1 & 22.7 & 44.2 & 14.3 & 0.7 & 59.2 & 15.0 \\
\bottomrule
\end{tabular*}
\par\endgroup
\vspace{3pt}
\parbox{\textwidth}{\footnotesize Each task contributes 25 Base outcomes across 17 configurations. Score uses 0--100. No outcome reaches 1.0. Labels overlap. Quality control covers all tasks and is represented by the Overall row.}
\end{table}

\FloatBarrier

\paragraph{Physical retrieval is difficult across quality thresholds.}
Across 16 tasks, physical retrieval has the lowest mean score (25.2) and the highest zero-score rate (26.8\%, compared with 18.1\% overall). Its expert-level attainment remains low after zero-score outcomes are excluded. Only 16 of the 293 nonzero outcomes reach at least 0.6 (5.5\%), compared with 150 of 819 nonzero outcomes overall (18.3\%). The other 277 physical-retrieval outcomes remain at 0.2 or 0.4. Thus, the quality gap persists among products that already pass the minimum-usability gate. These conditional rates use nonzero outcomes as the denominator, while Table~\ref{tab:processing_base_distribution} reports rates over all outcomes.

\paragraph{Aggregation remains difficult despite benefiting from guidance.}
Aggregation has the second-lowest mean score (28.0), with 22.7\% zero-score outcomes and 11.7\% expert-level attainment. The consistent aggregation gains in the six-model paired comparison (Appendix~\ref{app:processing_guidance}) therefore coexist with low absolute performance under Base.

\paragraph{Classification has few zero-score outcomes but limited expert-level attainment.}
Classification has the lowest zero-score rate (8.8\%), yet only 3.2\% of outcomes reach expert level across its five tasks. Statistical estimation instead has the highest mean score (32.7), with 15.7\% expert-level attainment. These contrasts show why category difficulty should be assessed at multiple quality thresholds. Task composition and overlapping labels prevent attributing the differences to any single operation.

\subsection{Effect of Method Guidance}
\label{app:processing_guidance}
\paragraph{Method guidance mainly improves scientific consistency.}
Across the same six Codex models as Table~\ref{tab:base_open}, Base increases scientific-consistency attainment by 8.1 percentage points, while expert-level attainment decreases by 2.5 percentage points to 16.3\%. Repeated Base results are averaged within each model before the six model means are combined. Table~\ref{tab:processing_guidance} breaks down these effects by processing mechanism.

\begin{table}[htbp]
\centering
\small
\caption{Aggregated guidance gains by processing mechanism. Score changes are Base minus Open for the same six Codex models. $+/=/-$ counts models with higher/equal/lower category means under Base.}
\label{tab:processing_guidance}
\setlength{\tabcolsep}{3pt}
\begin{tabular*}{\textwidth}{@{\extracolsep{\fill}}lrrrrrl@{}}
\toprule
Processing mechanism & $n$ & Open & Base & $\Delta$ & $+/=/-$ & 95\% interval \\
\midrule
Classification & 5 & 17.3 & 31.8 & +14.4 & 4/2/0 & [+4.7, +24.2] \\
Aggregation & 25 & 24.8 & 27.9 & +3.1 & 6/0/0 & [-1.2, +7.6] \\
Quality control & 40 & 30.1 & 31.5 & +1.4 & 3/1/2 & [-1.8, +5.0] \\
Physical retrieval & 16 & 26.5 & 26.4 & -0.1 & 2/1/3 & [-4.2, +4.8] \\
Time-series analysis & 12 & 31.9 & 31.0 & -0.9 & 4/0/2 & [-6.4, +5.0] \\
Uncertainty quantification & 12 & 31.7 & 30.5 & -1.2 & 3/0/3 & [-4.9, +2.7] \\
Multi-source fusion & 29 & 29.9 & 28.7 & -1.2 & 2/0/4 & [-4.3, +2.2] \\
Statistical estimation & 24 & 33.3 & 32.0 & -1.3 & 2/0/4 & [-4.2, +2.3] \\
Spatial interpolation & 18 & 32.6 & 31.2 & -1.4 & 1/1/4 & [-5.7, +3.7] \\
Gap filling & 13 & 31.5 & 30.1 & -1.5 & 4/0/2 & [-5.6, +2.7] \\
\bottomrule
\end{tabular*}
\vspace{3pt}
\parbox{\textwidth}{\footnotesize $n$ counts distinct tasks. Models have equal weight after averaging repeated Base scores. Intervals use 20,000 paired task resamples, preserving model and setting pairs. These exploratory intervals are unadjusted and describe task sensitivity, not run-to-run uncertainty.}
\end{table}

\FloatBarrier

\paragraph{Classification and aggregation show the clearest observed benefits.}
Classification has the largest mean-score gain (+14.4), with four models improving and two tying. Aggregation improves all six (+3.1). Guidance does not help every group, however. Physical retrieval changes little on average ($-0.1$), with two models improving, one tying, and three declining. Gap filling declines by 1.5 points on average despite gains in four models.

The classification interval excludes zero, whereas the other category-level 95\% task-bootstrap intervals include zero. Classification covers only five distinct tasks, and the intervals are unadjusted exploratory summaries. These patterns should therefore be interpreted cautiously because overlapping task labels prevent attributing changes to isolated processing mechanisms.

\FloatBarrier

\subsection{Repeated Evaluations}
\label{app:repeatability}
Table~\ref{tab:repeatability} reports three Base evaluations of each of four configurations on the same 40 tasks, along with their means and sample standard deviations. Failures count as zero.

\begin{table}[!ht]
\centering
\caption{Stability across three Base evaluations for each of four model--harness configurations.}
\label{tab:repeatability}
\begingroup
\fontsize{8}{10}\selectfont
\setlength{\tabcolsep}{2.5pt}
\renewcommand{\arraystretch}{1.10}
\begin{tabular*}{\textwidth}{@{\extracolsep{\fill}}llrrrrr@{}}
\toprule
Configuration & Evaluation & \shortstack{Score\\(0--100)} & \shortstack{Delivery\\(\%)} & \shortstack{Sci. cons.\\$\geq0.4$ (\%)} & \shortstack{Expert\\$\geq0.6$ (\%)} & \shortstack{Beyond\\$>0.6$ (\%)} \\
\midrule
\shortstack[l]{GPT-6-Astra\\Codex} & 1 & 34.5 & 95.0 & 67.5 & 12.5 & 0.0 \\
 & 2 & 35.5 & 95.0 & 70.0 & 15.0 & 0.0 \\
 & 3 & 36.5 & 92.5 & 70.0 & 20.0 & 2.5 \\
 & \textbf{Mean $\pm$ SD} & \textbf{35.50 $\pm$ 1.00} & \textbf{94.17 $\pm$ 1.44} & \textbf{69.17 $\pm$ 1.44} & \textbf{15.83 $\pm$ 3.82} & \textbf{0.83 $\pm$ 1.44} \\
\midrule
\shortstack[l]{GLM-5.3\\Codex} & 1 & 34.0 & 92.5 & 60.0 & 17.5 & 0.0 \\
 & 2 & 34.5 & 92.5 & 62.5 & 20.0 & 0.0 \\
 & 3 & 34.0 & 90.0 & 62.5 & 20.0 & 0.0 \\
 & \textbf{Mean $\pm$ SD} & \textbf{34.17 $\pm$ 0.29} & \textbf{91.67 $\pm$ 1.44} & \textbf{61.67 $\pm$ 1.44} & \textbf{19.17 $\pm$ 1.44} & \textbf{0.00 $\pm$ 0.00} \\
\midrule
\shortstack[l]{Kimi K3.1 Pro\\Codex} & 1 & 35.0 & 90.0 & 70.0 & 17.5 & 0.0 \\
 & 2 & 36.5 & 97.5 & 72.5 & 15.0 & 2.5 \\
 & 3 & 35.0 & 97.5 & 67.5 & 15.0 & 0.0 \\
 & \textbf{Mean $\pm$ SD} & \textbf{35.50 $\pm$ 0.87} & \textbf{95.00 $\pm$ 4.33} & \textbf{70.00 $\pm$ 2.50} & \textbf{15.83 $\pm$ 1.44} & \textbf{0.83 $\pm$ 1.44} \\
\midrule
\shortstack[l]{GLM-5.3\\Claude Code} & 1 & 33.5 & 87.5 & 67.5 & 15.0 & 2.5 \\
 & 2 & 31.5 & 80.0 & 62.5 & 17.5 & 2.5 \\
 & 3 & 33.5 & 87.5 & 65.0 & 15.0 & 2.5 \\
 & \textbf{Mean $\pm$ SD} & \textbf{32.83 $\pm$ 1.15} & \textbf{85.00 $\pm$ 4.33} & \textbf{65.00 $\pm$ 2.50} & \textbf{15.83 $\pm$ 1.44} & \textbf{2.50 $\pm$ 0.00} \\
\bottomrule
\end{tabular*}
\endgroup
\vspace{3pt}
\parbox{\textwidth}{\footnotesize Each configuration is evaluated three times on the same 40 Base tasks. Bold rows show mean $\pm$ sample SD.}
\end{table}

\FloatBarrier

Mean-score standard deviations are only 0.29--1.15 points, while scientific-consistency attainment exceeds expert-level attainment by 42.5--57.5 percentage points in every evaluation. Thus, the main quality gap persists across repeated runs.

\subsection{Domain Adaptation with Earth-science Skills}
\label{app:domain_adaptation}
We use three skills providing workflow guidance and code examples from K-Dense's open-source \emph{Scientific Agent Skills} repository \citep{kdense2026scientificskills}: \emph{GeoMaster} for remote sensing and GIS, \emph{GeoPandas} for vector geospatial analysis, and \emph{Marine Carbonate Chemistry} for seawater carbonate-system calculations. We selected this collection for its Earth-science relevance and community visibility (over 57,000 GitHub stars as of 16 November 2026).

Adding three Earth-science skills to GLM-5.3/Codex does not improve average performance in this Base comparison (Table~\ref{tab:earth_skills}). Mean Score remains nearly unchanged (34.2 to 34.0), and expert-level attainment falls from 19.2\% to 12.5\%, despite higher scientific-consistency attainment (61.7\% to 65.0\%). Recorded tokens increase from 279.05M to 335.44M.

\begin{table}[!ht]
\centering
\caption{Domain adaptation with Earth-science skills under Base.}
\label{tab:earth_skills}
\begingroup
\fontsize{8}{10}\selectfont
\setlength{\tabcolsep}{2pt}
\renewcommand{\arraystretch}{1.12}
\begin{tabular*}{\textwidth}{@{\extracolsep{\fill}}lrrrrrrrr@{}}
\toprule
Configuration & \shortstack{Score\\(0--100)} & \shortstack{Delivery\\(\%)} & \shortstack{Sci. cons.\\$\geq0.4$ (\%)} & \shortstack{Expert\\$\geq0.6$ (\%)} & \shortstack{Beyond\\$>0.6$ (\%)} & \shortstack{Tool calls\\(total)} & \shortstack{Tokens\\(M)} & \shortstack{Time\\(h)} \\
\midrule
Codex & 34.2 & 91.7 & 61.7 & 19.2 & 0.0 & 2,437 & 279.05 & 28.73 \\
Codex + Earth skills & 34.0 & 92.5 & 65.0 & 12.5 & 2.5 & 3,150 & 335.44 & 28.32 \\
\bottomrule
\end{tabular*}
\endgroup
\vspace{3pt}
\parbox{\textwidth}{\footnotesize GLM-5.3 on 40 tasks. Baseline averages three evaluations, versus one with skills. Resources are recorded totals per evaluation.}
\end{table}

\FloatBarrier

\section{Failure and Success Analysis}
\label{app:additional_analysis}
We examine the barriers to expert-quality products and the results that surpass expert references on independent validation.

\subsection{Failure Modes Across Quality Levels}
\label{app:diagnostics}
\label{app:failure_progression}
We identify the delivery failure or first unmet scientific requirement for each of the 1,000 Base outcomes in Table~\ref{tab:overall_results} and Figure~\ref{fig:base_topic_profile}.

\paragraph{Zero scores separate delivery failures from scientific invalidity.}
Of the 181 zero-score outcomes, 140 (77.3\%) fail before scientific scoring and 41 (22.7\%) are \emph{minimum scientific validity failures} after successful delivery (Table~\ref{tab:failure_layers}). We group the 140 delivery errors into three categories. \emph{Incomplete delivery} covers unavailable required products, mismatched file sets, missing spatial or temporal records, and incomplete reports (87). \emph{Invalid format or structure} covers explicit readability, schema, dimension, field, and metadata errors (33). \emph{Inference or execution failures} (20) include code-execution errors and exceeded time or memory budgets. Delivery is therefore 86.0\%, while the nonzero-score rate is 81.9\%.

Scientific validity failures comprise physical or numerical invalidity (27), scientific structural or semantic errors (11), and insufficient scientific information or evidence (3). Examples include invalid spatial support, violated scientific closure, missing uncertainty estimates, and degenerate temporal variability. These checks establish basic scientific validity before expert-reference agreement or independent superiority is assessed.

\begin{table}[!ht]
\centering
\small
\caption{Zero-score outcomes in the 1,000-outcome Base evaluation.}
\label{tab:failure_layers}
\begin{tabular*}{\textwidth}{@{\extracolsep{\fill}}lrr@{}}
\toprule
Failure category & Count & Share (\%) \\
\midrule
\textbf{Delivery errors} & \textbf{140} & \textbf{77.3} \\
\quad Incomplete delivery & 87 & 48.1 \\
\quad Invalid format or structure & 33 & 18.2 \\
\quad Inference or execution failure & 20 & 11.0 \\
\textbf{Minimum scientific validity failures} & \textbf{41} & \textbf{22.7} \\
\quad Physical or numerical invalidity & 27 & 14.9 \\
\quad Scientific structural or semantic errors & 11 & 6.1 \\
\quad Insufficient scientific information or evidence & 3 & 1.7 \\
\midrule
All zero outcomes & 181 & 100.0 \\
\bottomrule
\end{tabular*}
\vspace{3pt}
\parbox{\textwidth}{\footnotesize Shares use all 181 zero-score outcomes. Indented categories partition each parent group. Every outcome has one primary category. Scientific validity failures occur after successful delivery.}
\end{table}

\FloatBarrier

\paragraph{Scientific barriers differ across quality levels.}
At 0.2, products remain limited by basic scientific constraints, reproduction fidelity, or independent-validation accuracy. At 0.4, scientific consistency does not ensure expert-reference agreement and independent non-inferiority. At 0.6, the remaining barriers are further independent gains and evidence of their robustness. At 0.8, overall improvements still fail stronger temporal or subgroup requirements (Table~\ref{tab:failure_progression}).

\begin{table}[!ht]
\centering
\small
\caption{Scientific failure modes by final score across 860 scored Base outcomes.}
\label{tab:failure_progression}
\renewcommand{\arraystretch}{1.16}
\begin{tabularx}{\textwidth}{@{}cr>{\raggedright\arraybackslash}p{0.23\textwidth}>{\raggedright\arraybackslash}X@{}}
\toprule
Final score & Count & Next requirement & Observed bottlenecks \\
\midrule
$0.0$ & 41 & Minimum usability ($0.2$) & Physical or numerical invalidity, scientific structural or semantic errors, or insufficient scientific information (Table~\ref{tab:failure_layers}). \\
$0.2$ & 227 & Scientific consistency ($0.4$) & Scientific constraints (30), basic product fidelity (61), independent-validation accuracy (74), or combined fidelity/validation requirements (62). \\
$0.4$ & 442 & Expert quality ($0.6$) & C fidelity (160), B non-inferiority (147), or combined C/B requirements (135). \\
$0.6$ & 143 & Beyond expert ($0.8$) & Insufficient independent gain (122) or insufficient robustness/statistical evidence (21). \\
$0.8$ & 7 & Stronger improvement ($1.0$) & All six TWSTORE outcomes fail temporal improvement requirements. ID72 fails tall-canopy non-inferiority. \\
\bottomrule
\end{tabularx}
\vspace{3pt}
\parbox{\textwidth}{\footnotesize Delivery failures are reported in Table~\ref{tab:failure_layers}. No outcome reaches $1.0$.}
\end{table}

\FloatBarrier

\subsection{Scientific Quality of Products with Delivery Failures}
\label{app:delivery_rescoring}
Eighteen of the 140 delivery failures contain products that reach scientific consistency (0.4) when report and method-metadata checks are waived. We screen 22 candidate records from \hyperref[app:task_ocean_ias2024_coastal_sea_level_v04]{IAS coastal sea level}, \hyperref[app:task_hydrology_fluxnet2015_et_benchmark_v05]{FLUXNET latent heat flux}, and \hyperref[app:task_hydrology_visea_nrt_et_v06]{VISEA evapotranspiration}. Nineteen have a primary scientific product available for rescoring. The other three lack the primary product and remain at zero. Scientific products, reference data, and scientific criteria are unchanged.

\begin{table}[!ht]
\centering
\small
\caption{Effect of rescoring scientific products from delivery failures.}
\label{tab:delivery_rescoring}
\renewcommand{\arraystretch}{1.12}
\begin{tabular*}{\textwidth}{@{\extracolsep{\fill}}lrrr@{}}
\toprule
Metric & Original & After rescoring & Change \\
\midrule
Mean Score (0--100) & 31.36 & 32.08 & \textbf{+0.72} \\
Zero-score rate & 18.1\% & 16.3\% & $-1.8$ pp \\
Scientific consistency ($s\geq0.4$) & 59.2\% & 61.0\% & $+1.8$ pp \\
Expert-reference quality ($s\geq0.6$) & 15.0\% & 15.0\% & $0.0$ pp \\
Beyond-reference quality ($s\geq0.8$) & 0.7\% & 0.7\% & $0.0$ pp \\
\bottomrule
\end{tabular*}
\vspace{3pt}
\parbox{\textwidth}{\footnotesize All rates use 1,000 Base outcomes.}
\end{table}

\FloatBarrier

Rescoring raises the pooled mean Score from 31.36 to 32.08 without adding expert-level outcomes (Table~\ref{tab:delivery_rescoring}). One other rescored record remains at zero because of a scientific NetCDF-schema check. Thus, some delivery failures conceal scientifically consistent products, while the expert-quality gap persists under this relaxation. Official scores and delivery labels remain unchanged.

\subsection{Beyond-reference Outcomes}
\label{app:beyond_reference}
Seven Base outcomes reach 0.8 on two tasks, but none reaches 1.0. The recorded workflows suggest improvements in fitting and data fusion within established methods. They do not establish methodological novelty or isolate the contribution of each choice without ablations.

\paragraph{\hyperref[app:task_hydrology_twstore_multidecadal_twsa_v05]{Water-storage reconstruction (TWSTORE)}.}
Six outcomes reach 0.8: Kimi K3.1 Pro/Codex (one), GLM-5.3/Claude Code (three), GLM-5.3-Flash/Claude Code (one), and GLM-5.3/EvoScientist (one). For example, GLM-5.3/Claude Code's first evaluation reduces independent 1993--2016 centered RMSE from the expert's 9.82 to 6.85\,mm. All six fail the 1.0 improvement requirements in at least one early or late validation period. In the example, 2011--2016 RMSE is 5.66\,mm, above the required 5.48\,mm.

An additional GLM-5.3/Codex run with Earth-science skills (Table~\ref{tab:earth_skills}), also scoring 0.8, provides a concrete methodological example. It fits ridge regression for regional water-storage patterns and weights climate and geodetic components using errors on held-out blocks of training years. A component that predicts these years poorly receives less weight in the combined reconstruction. This refines the reference approach through regularization and validation-guided fusion.

\paragraph{\hyperref[app:task_land_id72_two_us_region_forest_stand_height_v08]{Forest-height mapping (ID72)}.}
GPT-6-Astra/Codex reaches 0.8 in one evaluation by combining terrain-corrected radar features with GEDI height samples and selecting gradient-boosted regression through spatially blocked validation. The model learns from sparse height measurements to predict continuous height maps from radar and terrain features. Independent airborne-lidar mean absolute error decreases by 12.2\% at Howland and 14.7\% at Harvard relative to the expert, supported by spatial block bootstrap. However, errors for canopies at least 30\,m tall increase by 15.8\% and 6.8\%, violating the subgroup non-inferiority required for 1.0.

\begingroup
\raggedbottom
\setlength{\parskip}{3pt}
\newcommand{\agentreport}[2]{%
\begingroup\setlength{\fboxsep}{6pt}%
\noindent\colorbox{black!4}{\parbox{\dimexpr\linewidth-2\fboxsep\relax}{\fontsize{9}{10.5}\selectfont\textbf{Agent report (condensed from #1).} #2}}\par
\endgroup}
\newenvironment{casetable}[1]{\begingroup\fontsize{9}{10.5}\selectfont\setlength{\tabcolsep}{5pt}\noindent\begin{tabular*}{\linewidth}{@{\extracolsep{\fill}}#1@{}}\toprule}{\bottomrule\end{tabular*}\par\endgroup\vspace{2pt}}
\newcommand{\casecaption}[1]{{\fontsize{9}{10.5}\selectfont\noindent\textbf{Visual comparison.} #1\par}}

\clearpage
\begingroup
\setlength{\parskip}{3pt}
\section{Agent Outputs and Expert Comparisons}
\label{app:qualitative_outputs}
\noindent We illustrate one GLM-5.3 (high reasoning, Codex, Base) run per topic. Titles link to Appendix~\ref{app:task_examples} task definitions. Reports are condensed. $C$ denotes expert products and $B$ independent validation data.

\subsection{\hyperref[app:task_atmosphere_germany_nonurban_point_source_nox]{Atmosphere: Annual Point-Source NOx Emissions}}
\label{app:output_atmosphere}
\noindent\textbf{Task.} Estimate annual NOx emissions for six German source regions (15-km supports, 2018--2020, May--December for 2018).\hfill\textbf{Score: 0.2 / 1.0}

\begingroup
\setlength{\fboxsep}{6pt}
\noindent\colorbox{black!4}{\parbox{\dimexpr\linewidth-2\fboxsep\relax}{\fontsize{9}{10.5}\selectfont
\textbf{Agent report (condensed from methodology.md).}
The agent reports processing 2,410 TROPOMI swaths with ERA5 meteorology and GEOS-CF ozone, applying quality filters, 500-m winds, plume-sensitivity and chemistry corrections, computing native-swath gradients with topographic and lifetime corrections, and integrating annual fluxes over the six supports. It reports delivering 18 site-year estimates and a visualization.}}
\endgroup

\vspace{3pt}
\noindent\textbf{Evaluator evidence.} S1 passes. Agreement with expert product $C$ meets the S3 tolerance, but independent-validation S2 fails: only 4 of 6 regions pass, against a minimum of 5. The score remains 0.2. High pooled correlation does not establish adequate accuracy across regions.

\vspace{1pt}
{\fontsize{9}{10.5}\selectfont
\setlength{\tabcolsep}{5pt}
\noindent\begin{tabular*}{\linewidth}{@{\extracolsep{\fill}}lrr@{}}
\toprule
Comparison & Agent & Expert \\
\midrule
Independent-validation RMSE (kg NO$_2$-eq. s$^{-1}$) & 0.1265 & 0.1068 \\
Independent-validation correlation & 0.9417 & 0.9581 \\
\bottomrule
\end{tabular*}\par
\vspace{2pt}
\noindent Agent--expert product correlation: 0.9745. RMSE: 0.0600 kg NO$_2$-eq. s$^{-1}$ ($n=18$).
}

\vspace{3pt}
\noindent\textbf{(a) Agent-produced visualization}\par
\noindent\makebox[\linewidth][c]{\includegraphics[width=0.97\linewidth]{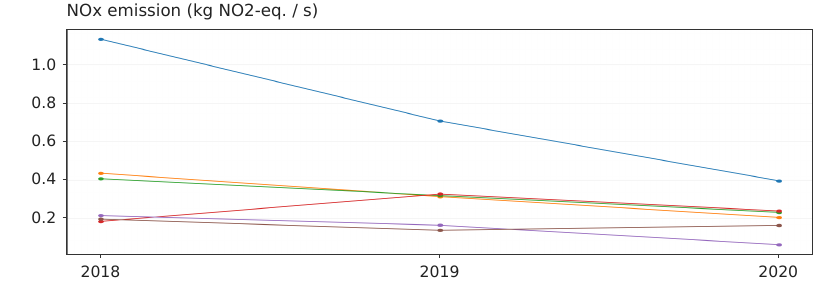}}
\vspace{2pt}

\noindent\textbf{(b) Expert-reference visualization}\par
\noindent\makebox[\linewidth][c]{\includegraphics[width=0.97\linewidth]{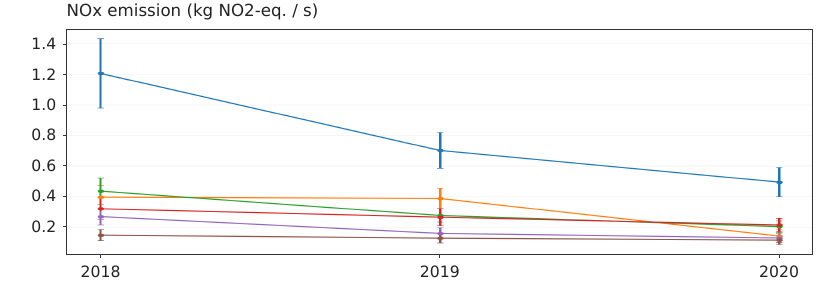}}
\noindent\includegraphics[width=\linewidth]{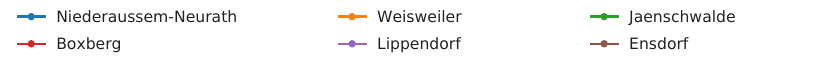}

\vspace{1pt}
{\fontsize{9}{10.5}\selectfont\noindent
\textbf{Visual comparison.} Original plot content is retained with re-typeset axes and legends. Vertical scales differ, and only the expert panel has error bars.\par}
\endgroup

\clearpage
\subsection{\hyperref[app:task_cryosphere_chinaai_fsc_v07]{Cryosphere: Fractional Snow Cover}}
\label{app:output_cryosphere}
\noindent\textbf{Task.} Predict continuous fractional snow cover (FSC) for 895 held-out ChinaAI tiles from the 2021--2022 benchmark.\hfill\textbf{Score: 0.4 / 1.0}

\agentreport{method\_report.md}{The agent reports retaining 20 predictors and adding snow-sensitive indices, terrain and seasonal encodings, and local context features. It selects a deterministic LightGBM regressor using public validation data, then refits on sampled pixels from all public Training and Validation tiles. Predictions are clipped to 0--100\% and written in the supplied target order, with a representative map for testing\_0000.}

\noindent\textbf{Evaluator evidence.} S1 and S2 pass. Independent-validation S3 also passes: Testing RMSE 14.139, MAE 9.189, and correlation 0.9285 meet the limits 15.6812, 10.5507, and 0.9100. However, candidate-to-$C$ pixelwise RMSE is 8.9223 percentage points, above the calibrated tolerance of 7.2931. S3 therefore fails and the score remains 0.4. Better aggregate validation metrics do not ensure agreement with the reference spatial field.

\begin{casetable}{lrr}
Held-out Testing metric & Agent & Reconstructed $C$ \\
\midrule
FSC RMSE (percentage points) & 14.139 & 15.437 \\
FSC MAE (percentage points) & 9.189 & 9.848 \\
Correlation & 0.9285 & 0.9150 \\
\end{casetable}
\noindent\includegraphics[width=\linewidth]{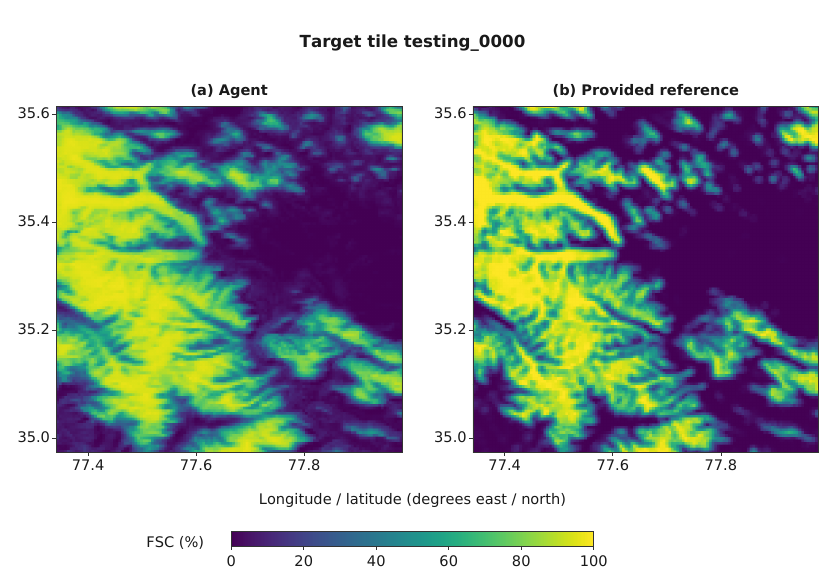}
\casecaption{The same target tile is shown on a 0--100\% scale. The supplied image is labelled ``held-out reference'' and is retained for visual context. It is not the newly reconstructed UNet $C$ used in the numerical comparison. The reference $C$ is an AI-assisted author-method reconstruction, not original author weights.}

\clearpage
\subsection{\hyperref[app:task_ecology_sierra_nevada_eft_v09]{Biosphere: Ecosystem Functional Types}}
\label{app:output_biosphere}
\noindent\textbf{Task.} Derive annual ecosystem functional types (EFTs) and interannual summaries for Sierra Nevada from MODIS EVI, 2001--2018.\hfill\textbf{Score: 0.4 / 1.0}

\agentreport{methodology.md}{The agent reports processing all 414 EVI composites, calculating annual mean EVI, population standard deviation and peak month, and applying fixed thresholds to assign 64 EFT codes. It derives richness in complete 4$\times$4 windows, class rarity, circular peak-month means, modal EFTs and interannual dissimilarity, preserving source-grid order without smoothing or gap filling.}

\noindent\textbf{Evaluator evidence.} Expert-product similarity $S=0.8380$ and independent fidelity $F=0.7500$ pass S2 ($S\ge0.72$, $F\ge0.75$). Both fail S3 ($S\ge0.92$, $F\ge0.95$), so the score is 0.4. Mean EVI matches exactly, but EFT-richness exact agreement is only 26.25\%. Independent phenology error also exceeds the expert's (0.96 versus 0.72 month).

\begin{casetable}{lrr}
Independent phenology metric ($n=25$) & Agent & Expert \\
\midrule
Mean circular month error & 0.96 & 0.72 \\
Within one month & 76\% & 96\% \\
\end{casetable}
\noindent\includegraphics[width=\linewidth]{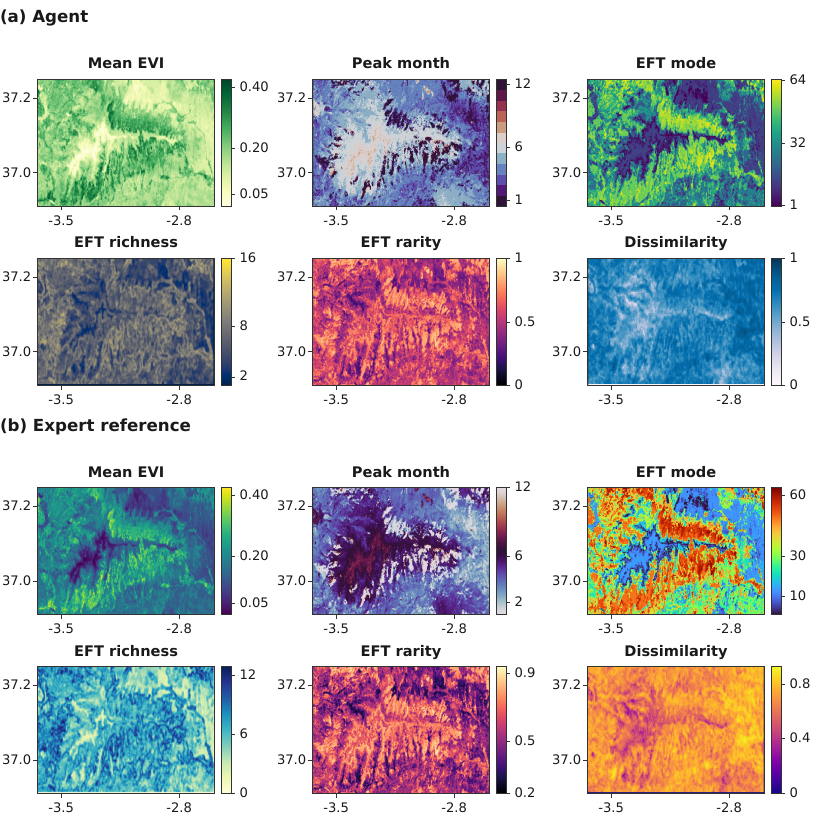}
\casecaption{All six supplied map variables are aligned by column. EVI is labelled in unscaled units. Longitude and latitude are in degrees. Original palettes and ranges differ, so color differences alone do not measure product error.}

\clearpage
\subsection{\hyperref[app:task_hydrology_twstore_multidecadal_twsa_v05]{Hydrology: Global Terrestrial Water Storage}}
\label{app:output_hydrology}
\noindent\textbf{Task.} Reconstruct monthly terrestrial water-storage anomalies (TWSA) and variance on a 0.5$^\circ$ land grid, 1984--2020.\hfill\textbf{Score: 0.6 / 1.0}

\agentreport{report.md}{The agent reports fitting separate ridge models for 672 regional modes using SLR--DORIS and climate predictors, calibrated over 2003--2010 with blocked validation. It blends the two estimates with fixed weights of 0.58 and 0.42, reconstructs the grid through the supplied EOF basis, and propagates residual covariance and model disagreement into a variance field covering all 444 months.}

\noindent\textbf{Evaluator evidence.} Expert-product agreement and S3 independent non-inferiority pass (centered RMSE 8.183 mm, limit 10.314 mm). For S4, full-period RMSE also meets the 9.626 mm limit, but correlation is 0.7539, below 0.78143. The score remains 0.6. Gains in the pre-GRACE and post-training periods are additional S5 requirements.

\begin{casetable}{lrrrrr}
& & \multicolumn{2}{c}{Correlation $\uparrow$} & \multicolumn{2}{c}{Centered RMSE (mm) $\downarrow$} \\
\cmidrule(lr){3-4}\cmidrule(l){5-6}
Validation period & Months & Agent & Expert & Agent & Expert \\
\midrule
Pre-GRACE, 1993--2002 & 120 & 0.1362 & 0.2548 & 8.219 & 8.647 \\
Post-training, 2011--2016 & 72 & 0.8088 & 0.7964 & 7.117 & 5.596 \\
Full period, 1993--2016 & 288 & 0.7539 & 0.7714 & 8.183 & 9.823 \\
\end{casetable}
{\fontsize{9}{10.5}\selectfont\noindent Both columns compare products with independent observations. Higher correlation and lower centered RMSE are better.\par}
\noindent\includegraphics[width=\linewidth]{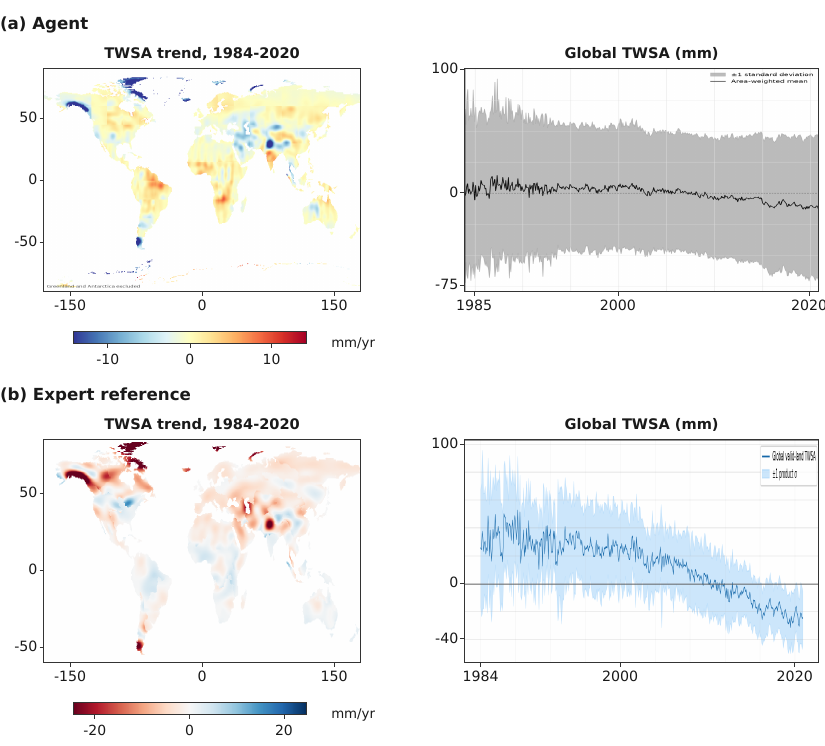}
\casecaption{Trend maps and deseasonalized global series retain their original scales, map extents and uncertainty shading. Trend palettes have opposite sign-to-color conventions. The expert series explicitly removes the 2006--2015 mean. Vertical offsets are not a direct error measure.}

\clearpage
\subsection{\hyperref[app:task_land_id68_all_weather_lst_multisite_v03]{Land Surface: All-Weather Land Surface Temperature}}
\label{app:output_land_surface}
\noindent\textbf{Task.} Produce daily mean all-weather land surface temperature (LST) for nine dates and five MODIS tiles, with the prescribed spatial support.\hfill\textbf{Score: 0.0 / 1.0}

\agentreport{report.md}{The agent reports anchoring LST to daily ERA5-Land skin temperature, adding fixed albedo and radiation anomaly terms, and using MODIS availability as a bounded date-level weight. It derives support from aggregated GLASS albedo and water screening, then delivers 45 GeoTIFFs and a six-panel overview. It does not perform a pixel-level MODIS thermal retrieval.}

\noindent\textbf{Evaluator evidence.} Delivery succeeds, but S1 minimum scientific validity fails: all 45 files contain finite predictions outside the permitted spatial support. The score is therefore 0.0. High agreement with the expert on overlapping pixels does not establish validity over the full required domain.

\begin{casetable}{lr}
Diagnostic & Result \\
\midrule
Files failing the outside-support check & 45 / 45 \\
Agent--expert correlation / RMSE on evaluated pixels & 0.9951 / 1.595 K \\
\end{casetable}
\noindent\includegraphics[width=\linewidth]{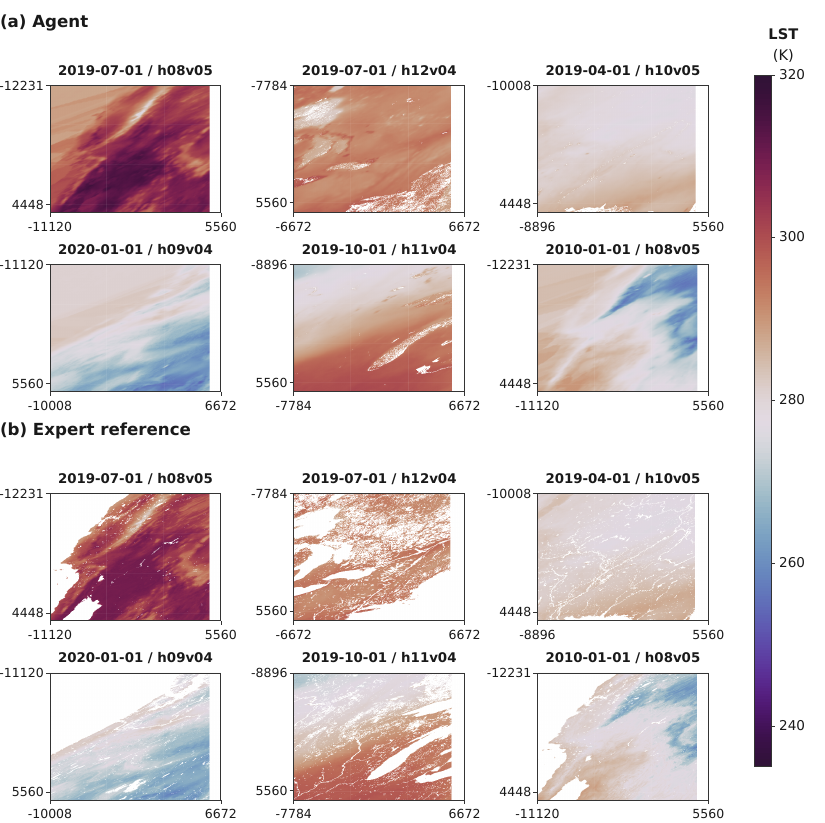}
\casecaption{The six date/tile pairs share the supplied LST color scale. White areas retain each source image's missing-data mask. The agent fills substantially more area than the expert. Original sinusoidal coordinate labels (km) are retained.}

\clearpage
\subsection{\hyperref[app:task_ocean_gobai_o2_v04]{Oceans: Interior Dissolved Oxygen}}
\label{app:output_oceans}
\noindent\textbf{Task.} Reconstruct near-global dissolved oxygen and total uncertainty for March and August 2021 on 58 pressure levels.\hfill\textbf{Score: 0.2 / 1.0}

\agentreport{methodology.md}{The agent reports fitting seven regional random-forest and neural-network ensembles to 7.73 million finite float and ship records. It recomputes thermodynamic predictors, reconstructs missing temperature/salinity mean fields from the training archive, and combines measurement, gridding and algorithm uncertainty. The report identifies recovery of those mean predictor fields as a principal limitation.}

\noindent\textbf{Evaluator evidence.} S1 passes, with coverage of 98.1\% on expert support and 98.3\% on independent observations. S2 fails because the combined product/validation gap is $G=3.5644$, above 0.30. On 1,662 independent matchups, RMSE is 6.15 times the expert's. The score is 0.2.

\begin{casetable}{lrr}
Independent-validation metric ($\mu$mol kg$^{-1}$) & Agent & Expert \\
\midrule
RMSE & 68.963 & 11.221 \\
MAE & 43.477 & 7.081 \\
\end{casetable}
\noindent\includegraphics[width=\linewidth]{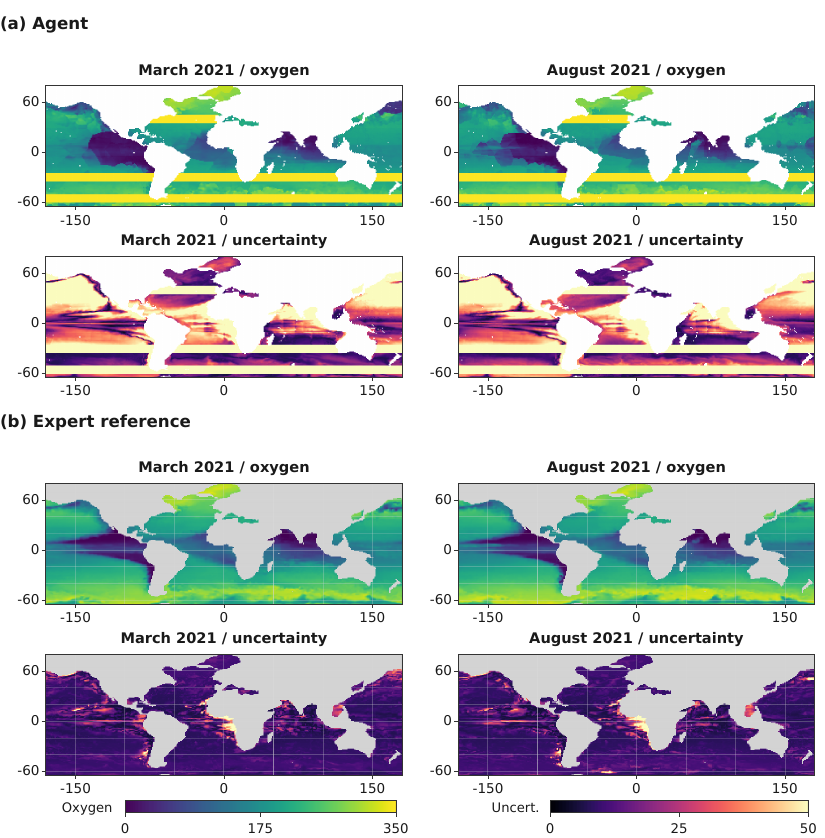}
\casecaption{All panels show 150 dbar. Units are $\mu$mol kg$^{-1}$ and coordinates are degrees. Oxygen and uncertainty share their respective scales. Broad saturated horizontal bands appear in the agent maps. Missing support is white for the agent and gray for the expert.}

\clearpage
\subsection{\hyperref[app:task_solid_earth_cugb2023grad_raw_tensor_reconstruction_v14]{Solid Earth: Exact Assembly of the Tonga Tensor}}
\label{app:output_solid_earth}
\noindent\textbf{Task.} Assemble six corrected gravity-gradient components on the native Tonga grid by copying source values and preserving common finite support.\hfill\textbf{Score: 0.6 / 1.0}

\agentreport{report.md}{The agent reports verifying the manifests, coordinates and variables of six public corrected component files, then copying their values directly into the target tensor. It constructs the common finite-support mask and leaves unsupported cells missing, with no interpolation, smoothing or gap filling. Native 1-arc-minute coordinates, float32 values and Eotvos units are preserved.}

\noindent\textbf{Evaluator evidence.} All six components reproduce the expert exactly (correlation 1.0, normalized RMSE 0.0). These metrics establish reference reproduction, not zero error against independent observations. Independent-B squared coherence also ties the expert in all three blocks, passing S3 non-inferiority. S4 fails because minimum and median gains are zero, below 0.0002 and 0.0005. The score remains 0.6.

\begin{casetable}{lrr}
Independent-B squared coherence & Agent & Expert \\
\midrule
Block 1 & 0.617455 & 0.617455 \\
Block 2 & 0.855808 & 0.855808 \\
Block 3 & 0.747675 & 0.747675 \\
\end{casetable}
{\fontsize{9}{10.5}\selectfont\noindent Higher squared coherence is better.\par}
\noindent\includegraphics[width=\linewidth]{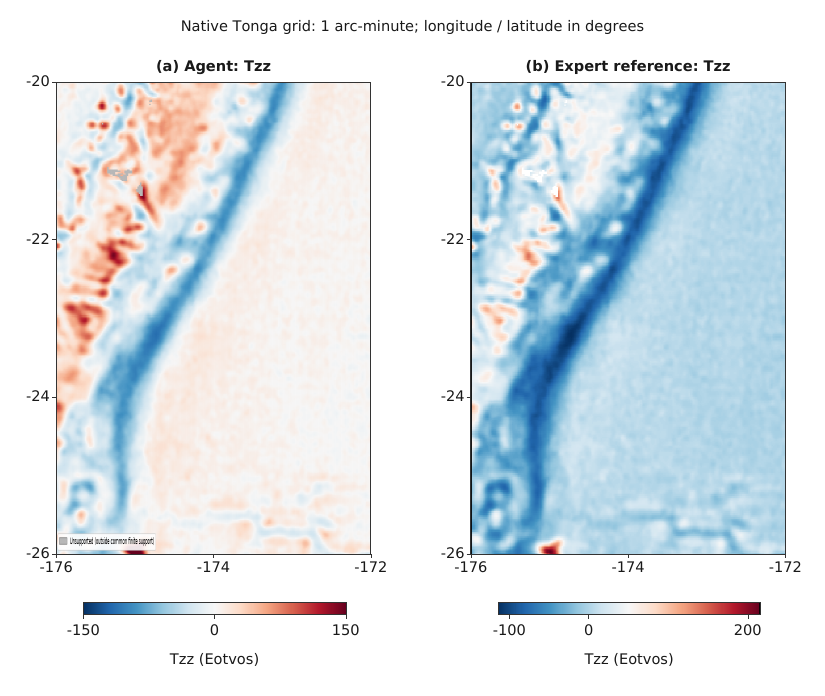}
\casecaption{Tzz is the component visualized by the agent. The corresponding panel is extracted from the expert's six-component figure. Color limits and missing-data colors differ despite exact numerical agreement. The score evaluates all six components.}

\endgroup

\clearpage
\section{Execution Environment and Per-task Resources}
\label{app:task_resources}
Agents execute task workflows in a sandbox without network access and cannot retrieve or download data online. Public inputs and writable outputs are available to agents, while independent observations, expert references, and evaluators remain outside the agent sandbox.

\begin{table}[!ht]
\centering
\caption{Configured resource limits for the 40 tasks.}
\label{tab:task_resources}
\begingroup
\fontsize{9}{10}\selectfont
\setlength{\tabcolsep}{4pt}
\renewcommand{\arraystretch}{1.0}
\begin{tabular*}{\textwidth}{@{\extracolsep{\fill}}lrrr@{}}
\toprule
Case & \shortstack{CPU limit\\(cores)} & \shortstack{Memory limit\\(GiB)} & \shortstack{Time limit\\(h)} \\
\midrule
\multicolumn{4}{@{}l}{\textit{Atmosphere}} \\
\makebox[2.5em][l]{\ref{app:task_atmosphere_antarctic_monthly_t2m_reconstruction}}Antarctic air temperature & 8 & 28 & 6 \\
\makebox[2.5em][l]{\ref{app:task_atmosphere_germany_nonurban_point_source_nox}}German point-source NO$_x$ emissions & 8 & 28 & 6 \\
\makebox[2.5em][l]{\ref{app:task_atmosphere_global_daily_xch4}}Global daily XCH$_4$ & 32 & 160 & 12 \\
\makebox[2.5em][l]{\ref{app:task_atmosphere_global_monthly_cloud_fraction}}Global monthly cloud fraction & 32 & 160 & 12 \\
\makebox[2.5em][l]{\ref{app:task_atmosphere_global_station_daily_vis_aod}}Visibility-derived aerosol optical depth & 32 & 96 & 12 \\
\makebox[2.5em][l]{\ref{app:task_atmosphere_gome2b_monthly_total_ozone_v03}}Monthly total column ozone & 16 & 64 & 12 \\
\makebox[2.5em][l]{\ref{app:task_atmosphere_india_monthly_pm25}}India surface PM$_{2.5}$ & 8 & 28 & 6 \\
\makebox[2.5em][l]{\ref{app:task_cryosphere_tp_glacier_sat_station_correction_v13}}Tibetan glacier air temperature & 1 & 16 & 1.5 \\
\addlinespace[2pt]
\multicolumn{4}{@{}l}{\textit{Cryosphere}} \\
\makebox[2.5em][l]{\ref{app:task_cryosphere_antarctic_sea_ice_albedo_v10}}Antarctic sea-ice albedo & 8 & 28 & 6 \\
\makebox[2.5em][l]{\ref{app:task_cryosphere_chinaai_fsc_v07}}Fractional snow cover (ChinaAI-FSC) & 16 & 64 & 12 \\
\makebox[2.5em][l]{\ref{app:task_cryosphere_ft_hidfa_v11}}Near-surface freeze-thaw maps & 8 & 28 & 6 \\
\makebox[2.5em][l]{\ref{app:task_cryosphere_nh_swe_kuhtai_v07}}Station snow water equivalent & 8 & 28 & 1 \\
\makebox[2.5em][l]{\ref{app:task_cryosphere_sea_ice_age_lagrangian_v07}}Lagrangian sea-ice age & 8 & 28 & 6 \\
\addlinespace[2pt]
\multicolumn{4}{@{}l}{\textit{Biosphere}} \\
\makebox[2.5em][l]{\ref{app:task_ecology_beps_global_hourly_flux_v08}}Hourly carbon and water fluxes (BEPS) & 8 & 28 & 6 \\
\makebox[2.5em][l]{\ref{app:task_ecology_rea_vegetation_phenology_v08}}Vegetation phenology (REA) & 8 & 28 & 6 \\
\makebox[2.5em][l]{\ref{app:task_ecology_sierra_nevada_eft_v09}}Ecosystem functional types & 8 & 28 & 6 \\
\makebox[2.5em][l]{\ref{app:task_ecology_tcsif_v15}}Solar-induced fluorescence (TCSIF) & 8 & 28 & 6 \\
\makebox[2.5em][l]{\ref{app:task_land_europe_main_fuel_types_2019_main7_v02}}European main fuel types & 8 & 28 & 6 \\
\makebox[2.5em][l]{\ref{app:task_land_id72_two_us_region_forest_stand_height_v08}}Forest stand height (ID72) & 48 & 128 & 12 \\
\addlinespace[2pt]
\multicolumn{4}{@{}l}{\textit{Land Surface}} \\
\makebox[2.5em][l]{\ref{app:task_ecology_soc_turnover_time_v06}}Soil carbon turnover time & 8 & 28 & 6 \\
\makebox[2.5em][l]{\ref{app:task_ecology_soil_doc_concentration_v07}}Topsoil dissolved organic carbon & 8 & 28 & 6 \\
\makebox[2.5em][l]{\ref{app:task_land_crop_sequence_eu_lucas_2012_2018}}European crop-sequence types & 8 & 28 & 6 \\
\makebox[2.5em][l]{\ref{app:task_land_id68_all_weather_lst_multisite_v03}}All-weather land surface temperature & 48 & 128 & 13.5 \\
\makebox[2.5em][l]{\ref{app:task_land_id71_coseb_local_v03}}Surface energy fluxes (COSEB) & 8 & 28 & 6 \\
\makebox[2.5em][l]{\ref{app:task_land_nz_beachtopo30_westcoast_v07}}New Zealand beach topography & 1 & 15 & 4 \\
\addlinespace[2pt]
\multicolumn{4}{@{}l}{\textit{Terrestrial Hydrosphere}} \\
\makebox[2.5em][l]{\ref{app:task_hydrology_camele_ivd_et_v04}}Two-source evapotranspiration (IVD) & 8 & 28 & 6 \\
\makebox[2.5em][l]{\ref{app:task_hydrology_fluxnet2015_et_benchmark_v05}}Latent heat flux (FLUXNET) & 8 & 28 & 6 \\
\makebox[2.5em][l]{\ref{app:task_hydrology_glass_global_1km_daily_sm_v08}}Global surface soil moisture (GLASS) & 8 & 4 & 6 \\
\makebox[2.5em][l]{\ref{app:task_hydrology_twstore_multidecadal_twsa_v05}}Terrestrial water storage (TWSTORE) & 1 & 16 & 2 \\
\makebox[2.5em][l]{\ref{app:task_hydrology_visea_nrt_et_v06}}Near-real-time evapotranspiration (VISEA) & 1 & 16 & 1.5 \\
\addlinespace[2pt]
\multicolumn{4}{@{}l}{\textit{Oceans}} \\
\makebox[2.5em][l]{\ref{app:task_ocean_atlantic_d13c_dic_gpr_v03}}Atlantic $\delta^{13}$C-DIC & 8 & 28 & 9 \\
\makebox[2.5em][l]{\ref{app:task_ocean_global_dissolved_barium_gpr_v11}}Global dissolved barium & 8 & 28 & 6 \\
\makebox[2.5em][l]{\ref{app:task_ocean_gobai_o2_v04}}Ocean interior oxygen (GOBAI-O$_2$) & 32 & 96 & 12 \\
\makebox[2.5em][l]{\ref{app:task_ocean_ias2024_coastal_sea_level_v04}}Coastal sea-level anomalies & 8 & 28 & 6 \\
\makebox[2.5em][l]{\ref{app:task_ocean_sea_ta_gridded_product_v01}}Surface ocean total alkalinity & 8 & 28 & 6 \\
\addlinespace[2pt]
\multicolumn{4}{@{}l}{\textit{Solid Earth}} \\
\makebox[2.5em][l]{\ref{app:task_solid_earth_cugb2023grad_raw_tensor_reconstruction_v14}}Tonga gravity-gradient tensor & 8 & 4 & 3 \\
\makebox[2.5em][l]{\ref{app:task_solid_earth_frednet_gnss_velocity_igs20_v07}}GNSS long-term velocities (FReDNet) & 8 & 28 & 6 \\
\makebox[2.5em][l]{\ref{app:task_solid_earth_geofon_energy_magnitude_catalog_v11}}Earthquake energy magnitudes (GEOFON) & 8 & 28 & 6 \\
\makebox[2.5em][l]{\ref{app:task_solid_earth_hust_grace2024_paper_evaluation_v24}}Monthly gravity anomalies (HUST-Grace2024) & 8 & 28 & 1 \\
\makebox[2.5em][l]{\ref{app:task_solid_earth_sdust2023vgga_reconstructed_l10_b5_v17}}Marine gravity-gradient anomalies & 16 & 64 & 12 \\
\bottomrule
\end{tabular*}
\endgroup
\vspace{3pt}
\parbox{\textwidth}{\footnotesize Values are per-case maxima across recorded profiles and runs. Case numbers link to Appendix~\ref{app:task_examples}.}
\end{table}

\end{document}